\documentclass[11pt]{article}
\pdfoutput=1

\usepackage{mathrsfs}
\usepackage{amsmath,amssymb}
\usepackage{bm}
\usepackage{natbib}
\usepackage[usenames]{color}
\usepackage{amsthm}
\usepackage{subcaption}

\usepackage{multirow} 
\usepackage{enumitem}

\usepackage{amsmath,amsfonts,bm}

\def\1{\bm{1}}

\DeclareMathAlphabet{\mathsfit}{\encodingdefault}{\sfdefault}{m}{sl}
\SetMathAlphabet{\mathsfit}{bold}{\encodingdefault}{\sfdefault}{bx}{n}

\newcommand{\E}{\mathbb{E}}

\newcommand{\R}{\mathbb{R}}

\DeclareMathOperator*{\argmax}{arg\,max}

\input{utility}
\usepackage{mathtools}
\newcommand{\Pp}{\mathbb P}
\newcommand{\op}{\mathrm{op}}

\usepackage[utf8]{inputenc} 
\usepackage[T1]{fontenc}    
\usepackage{url}            
\usepackage{booktabs}       
\usepackage{amsfonts}       
\usepackage{nicefrac}       
\usepackage{microtype}      
\usepackage{xcolor}         

\usepackage[colorlinks,
linkcolor=red,
anchorcolor=blue,
citecolor=blue
]{hyperref}

\allowdisplaybreaks

\usepackage{setspace}
\usepackage[left=1in, right=1in, top=1in, bottom=1in]{geometry}

\usepackage{xcolor}

\ifdefined\final
\usepackage[disable]{todonotes}
\else
\usepackage[textsize=tiny]{todonotes}
\fi
\usepackage[skip=8pt, indent=0pt]{parskip}

\title{\huge Understanding Generalization and Memorization in Diffusion Models through Feature Learning}

\author
{
Lyumin Wu\thanks{
\scriptsize School of Computing \& Data Science, The University of Hong Kong; {\tt lyuminwu001@connect.hku.hk}}
\qquad
Yuan Cao\thanks{
\scriptsize School of Computing \& Data Science, 
	The University of Hong Kong;  {\tt yuancao@hku.hk}}
}

\date{}

\begin{document}

\maketitle

\begin{abstract}
Understanding the interplay between generalization and memorization is a central problem in diffusion models. Recent studies have investigated the transition from generalization to memorization during training, but existing analyses have largely focused on fixed-feature or effectively linearized settings. How diffusion models learn features that shape generalization and memorization remains poorly understood. In this work, we address this gap by analyzing the training dynamics of a softmax network trained by denoising score matching on samples from a nonzero-mean Gaussian distribution. We show that training undergoes a generalization-to-memorization transition characterized by two qualitatively distinct stages of feature learning. In the first stage, gradient descent induces ``feature condensation'': all trainable feature vectors concentrate around a single direction aligned with the Gaussian mean, enabling the network to recover the population score function and achieve good generalization. As training progresses, gradient descent drives ``feature specialization'': features separate to fit individual training samples, collectively approximating the empirical score. This yields vanishing training loss but non-vanishing excess test loss, marking the transition to memorization. Our results provide theoretical insight into how learned features govern the transition between generalization and memorization in diffusion models.
\end{abstract}

\section{Introduction}

Diffusion models have become a prominent class of generative models, achieving remarkable performance across a wide range of domains, including image synthesis \citep{ho2020denoising,rombach2022high}, video generation \citep{ho2022video}, audio generation \citep{kong2021diffwave,liu2023audioldm}, and scientific applications such as molecular docking and protein design \citep{corso2023diffdock,watson2023novo}. Despite these advances, diffusion models have been shown to exhibit unintended memorization, producing near-duplicates of training examples and, in some cases, enabling direct extraction of individual training samples \citep{somepalli2023diffusion,carlini2023extracting,somepalli2023understanding}. As diffusion models are increasingly deployed across a broad range of applications, understanding how they balance generalization and memorization has become a fundamental question.

Several recent theoretical works have studied the interplay between generalization and memorization in diffusion models through training dynamics analysis. \citet{li2023generalization} derive time-dependent generalization bounds for score-based diffusion models and show that early stopping yields vanishing generalization error in a random-feature model. \citet{han2024neural,he2026theory} analyze neural score estimation under gradient descent in the neural tangent kernel (NTK) regime \citep{jacot2018neural,du2018gradientdeep,allen2018convergence,zou2019gradient,cao2019generalization}, relating the training dynamics to kernel regression and establishing optimization and early-stopping generalization guarantees. On the memorization side, \citet{wu2025taking} show that sufficiently large learning rates prevent stable convergence toward the irregular empirical optimum in a two-layer ReLU model with fixed inner slopes. \citet{George2026Denoising} derive asymptotically precise train and test errors for denoising score matching with random features and characterize generalization and memorization regimes as functions of sample size, model complexity, and the number of noise samples per training example. \citet{Bonnaire2025Why} further identify distinct generalization and memorization timescales in a high-dimensional random-feature model, while \citet{latourellevigeant2026generalization} derive exact risk trajectories in a lazy high-dimensional regime and identify successive phases of generalization, interpolation, and memorization.

However, existing studies on the training dynamics have largely been limited to fixed-feature or effectively linearized settings. 
How feature learning shapes the transition from generalization to memorization during training remains poorly understood. In this work, we study this question by investigating the training dynamics of a softmax network under a denoising score-matching objective for a nonzero-mean Gaussian. Our analysis reveals a generalization-to-memorization transition, in which feature learning proceeds through two qualitatively distinct stages.

\noindent\textbf{Contributions.} \hspace{0.05cm} We summarize the main contributions of this work as follows.
\begin{itemize}[leftmargin=*,nosep]
\item We characterize a generalization-to-memorization transition along the gradient-descent trajectory of a softmax network trained by denoising score matching on a nonzero-mean Gaussian (Theorems~\ref{thm:stage-I-population} and~\ref{thm:stage-II-empirical}).  We prove that the network, starting from random initialization, first approaches the population score function of the target distribution, achieving vanishing excess test loss and good generalization. With further training, the network instead approaches the empirical score, yielding vanishing training loss while the excess test loss remains bounded away from zero. To the best of our knowledge, this is the first work to explain the generalization-to-memorization transition through feature-learning dynamics, complementing recent analyses that largely focus on fixed-feature or effectively linearized settings~\citep{li2023generalization,han2024neural,George2026Denoising,Bonnaire2025Why,latourellevigeant2026generalization}.


\item We further identify the feature-learning mechanism underlying the transition from population score learning to empirical score learning. We show that gradient descent initially induces \emph{feature condensation}: all trainable feature vectors concentrate around one direction aligned with the population mean. As training progresses, \emph{feature specialization} occurs: a set of dominant features emerges, each aligned with a distinct sample-specific direction. These results offer theoretical insight into how learned features govern generalization and memorization in diffusion models. They also connect to recent work on shallow neural networks and condensation phenomena \citep{luo2021phase,zhou2022towards,dandi2024two,boursier2025early,li2026gradient}, where neurons first concentrate around a few dominant directions and later split into more specialized clusters. Our analysis extends this line of work by showing that similar feature-learning phenomena arise in diffusion models.

\item From a technical perspective, our work presents several
proof techniques that may be of independent interest.
To analyze ``feature condensation'', we introduce a linearization of the GD updates around the evolving mean of the feature vectors, enabling us to capture the feature-learning dynamics beyond the
standard NTK approximation, which
linearizes the network output around the initialization.
For ``feature specialization'', the key challenge lies in showing how each training sample acquires a distinct feature, especially
because features specialize asynchronously across samples.
To overcome this difficulty, we devise Gaussian and integral
comparison arguments to bound the influence of early-specializing
features on the updates of features learned for other samples.
We also derive a Gaussian anti-concentration bound via a perturbation argument on a continuous reference flow, preventing two features from remaining nearly tied for dominance on the same sample.
\end{itemize}
\noindent\textbf{Notation.}
For a vector $\bv \in \RR^d$, we denote its $\ell_2$-norm by $\|\bv\|_2$. 
For a matrix $\Ab \in \RR^{m \times n}$, we denote by $\|\Ab\|_{\rm op}$ its spectral norm and by $\|\Ab\|_{\mathsf{max}}$ its maximum absolute entry. For a symmetric matrix $\Ab$, we denote by $\lambda_{\min}(\Ab)$ its smallest eigenvalue. The notation $\Ab_{:,j} \in \RR^{m}$ refers to the $j$-th column of $\Ab$, while $\Ab_{i,:} \in \RR^{n}$ refers to its $i$-th row. We denote by $\Ib_d$ the $d$-dimensional identity matrix, 
and by $\Ib$ the identity matrix when the dimension is clear from the context. 
For an integer $n$, we denote $[n] = \{ 1,2, \ldots, n \}$. For any $\alpha \in \RR$, let $\lfloor \alpha \rfloor$ denote the largest integer that is smaller than or equal to $\alpha$. 
Let $\{a_n\}$ and $\{b_n\}$ be two sequences. We write $a_n = O(b_n)$ if there exists a constant $C > 0$ such that $|a_n| \leq C|b_n|$ for all sufficiently large $n$. We write $a_n = \Omega(b_n)$ if $b_n = O(a_n)$ and $a_n = \Theta(b_n)$ if both $a_n = O(b_n)$ and $a_n = \Omega(b_n)$ hold. Furthermore, we write $a_n = o(b_n)$ if $\lim_{n \to \infty} |a_n/b_n| = 0$ and $a_n = \omega(b_n)$ if $\lim_{n \to \infty} |a_n/b_n| = \infty$. We also write $a_n \gtrsim b_n$ if there exists a constant $C > 0$, independent of $n$, such that $a_n \geq Cb_n$. Similarly, we write $a_n \lesssim b_n$ if $b_n \gtrsim a_n$ and $a_n \asymp b_n$ if both $a_n \lesssim b_n$ and $a_n \gtrsim b_n$ hold.

\section{Related Work}

\noindent\textbf{Memorization in diffusion models.} Memorization and generalization in diffusion models have attracted increasing attention, with recent work studying the phenomenon from both empirical and theoretical perspectives. On the empirical side, early studies showed that diffusion models can reproduce individual training examples and enable direct extraction of training data. They also identified dataset size, data duplication, and text conditioning as important factors associated with replication \citep{carlini2023extracting,somepalli2023diffusion,somepalli2023understanding}. Later work proposed quantitative measures of memorization and studied how it depends on the data distribution, model configuration, and training procedure \citep{gu2025memorization,ma2025inversion}. \citet{li2024understanding} observed that overparameterized diffusion models first learn the Gaussian structure of the data before memorizing individual training samples. Several studies also examined signals and mechanisms related to memorization during sampling, including conditional prediction magnitude, concentrated cross-attention patterns, attraction basins along denoising trajectories, and the effect of classifier-free guidance \citep{wen2024detecting,ren2024unveiling,jain2025classifier}. More recent work suggests that memorized generation can arise from overestimating training-sample content during early denoising, which reduces sample diversity and drives trajectories toward memorized examples \citep{kim2025how}. Memorization has also been studied in distilled models, where consistency distillation can substantially reduce memorization inherited from the teacher model while maintaining generation quality \citep{Jiang2026Memorization}.

On the theoretical side, a central question is why diffusion models can generalize beyond the training set when, for a finite dataset, the unconstrained empirical optimum of denoising score matching is the score of a noise-smoothed empirical distribution and therefore favors reproducing training samples \citep{gu2025memorization,baptista2025memorization}. Existing work has approached this question from several directions. Analyses of reverse dynamics study transitions from capturing global data structure to concentrating around individual training samples, and characterize when probability flow trajectories converge to training points, combinations of training points, or other locations on the data manifold \citep{Biroli2024Dynamical,zeno2025when,dodson2026two}. Other studies explain generalization through explicit or implicit regularization arising from early stopping, stochasticity in the DSM target, large learning rates, or architectural inductive biases such as locality and equivariance \citep{baptista2025memorization,vastola2025generalization,wu2025taking,kamb2025analytic}. High-dimensional analyses further study how memorization and generalization depend on sample size, model capacity, training time, and noise sampling \citep{Bonnaire2025Why,George2026Denoising,Buchanan2025Edge}. \citet{ye2026provable} establishes statistical and approximation-theoretic separations between empirical and population scores. More recent work studies how these regimes relate to learned representations and score functions, including spiky versus balanced representations, smoothing of sample-dominated empirical scores, and distinct generalization, interpolation, and memorization stages in tractable training dynamics \citep{Zhang2026Generalization,zhou2026smoothing,latourellevigeant2026generalization}. Theoretical work on consistency distillation further shows that distillation can suppress unstable modes associated with memorization while preserving modes that support generalization \citep{Jiang2026Memorization}.

\noindent\textbf{Training dynamics of softmax attention.}
The  softmax network studied in our work is closely related to recent theoretical analyses of softmax attention in transformer training. A substantial line of work focuses on in-context learning: \citet{Zhang2024Trained} characterized the gradient-flow dynamics of linear self-attention for in-context linear regression, while \citet{Huang2024context} analyzed gradient descent on a one-layer softmax-attention transformer for learning linear functions in context. \citet{siyu2024training} extended this analysis to multi-head attention and identified task allocation, whereby individual heads specialize to different tasks during training. Related works study other in-context problems, including one-nearest-neighbor classification \citep{Li2024One}, in-context $K$-nearest-neighbor prediction \citep{wu2026one}, multi-step gradient descent induced by chain-of-thought training \citep{Huang2025Transformers}, and symbolic multi-step reasoning through head specialization and coordination \citep{Yang2025Multi}. More recently, \citet{zhang2026logistic} showed that softmax transformers can perform in-context logistic regression via normalized gradient descent by recurrently applying a trained self-attention layer, while \citet{wu2026looped} proved that gradient descent on looped linear transformers with layer normalization converges to solutions implementing the power method for principal-component prediction. Beyond in-context learning, \citet{Edelman2024evolution} studied the multi-phase emergence of statistical induction heads for Markov-chain prediction, \citet{Nichani2024How} showed that gradient descent on a simplified two-layer transformer can recover latent causal structure, with induction heads arising as a special case, and \citet{Chen2024Unveiling} characterized gradient-flow dynamics leading to generalized induction heads with learned features on $n$-gram Markov data. Other works show that trained attention can recover task-relevant structure: \citet{zhang2025group} established optimal variable selection in group-sparse classification, \citet{shi2025towards} showed that gradient-trained softmax attention acts as a token selector for random-walk prediction, and \citet{zhang2026teacher} proved recovery of the parameter blocks of a broad class of structured teacher models using one-layer transformers with position-only softmax attention.

\noindent\textbf{Feature-learning dynamics.}
Our analysis of the feature-learning mechanism underlying the transition from population score learning to empirical score learning is closely related to a growing theoretical literature on feature-learning dynamics.
In classification, analyses of two-layer convolutional networks characterize signal learning and noise memorization during training and relate these dynamics to benign and harmful overfitting \citep{cao2022benign,kou2023benign}.
Related analyses have established benign overfitting beyond linearized or kernel regimes.
For high-dimensional noisy data with an underlying linear classification structure, \citet{frei2022benign} showed that finite-width two-layer neural networks trained by gradient descent can interpolate corrupted labels while attaining near-optimal test error, even though the weights move far from initialization and the resulting training dynamics are fundamentally nonlinear.
Moving to intrinsically nonlinear classification problems, \citet{meng2023benign} studied two-layer ReLU convolutional networks on noisy XOR-type data and established matching benign- and harmful-overfitting regimes: depending on the sample size and signal-to-noise ratio, gradient descent either yields near-Bayes-optimal generalization or incurs a constant excess test error.
In a related XOR-cluster model, \citet{xu2023benign} provided a more explicit characterization of the temporal feature-learning dynamics, showing that the network can first interpolate the noisy training labels while behaving as a non-generalizable linear classifier, and only later learn nonlinear, generalizable features and transition to near-optimal test performance.

Training procedures can also substantially alter which features are ultimately learned.
In a multi-view classification model, \citet{allen2020towards} showed that independently trained neural networks can learn different subsets of task-relevant features, so that ensembling combines complementary learned features and improves generalization; knowledge distillation can then transfer this advantage back to a single network.
Their analysis and experiments further distinguish this mechanism from ensemble learning with fixed random or NTK features, motivating a view of deep-network training as feature learning rather than selection among prescribed features.
Similarly, \citet{zou2023benefits} showed that Mixup enables the learning of rare features that standard training can fail to capture.
More recently, \citet{han2025feature} developed a feature-learning framework for diffusion models and showed, in a two-layer convolutional model, that the denoising objective promotes more balanced learning of signal and noise features, whereas classification tends to favor one over the other depending on the signal-to-noise regime.
Another line of work studies the geometric organization of learned features under small initialization.
\citet{luo2021phase} identified a condensed training regime and empirically observed that active neurons concentrate around several discrete orientations, while \citet{zhou2022towards} studied the formation of condensation at the initial training stage and theoretically characterized the number of condensed orientations in several settings.
\citet{boursier2025early} provided a quantitative analysis of early alignment, showing that neurons align toward key directions and thereby induce a sparse representation.
Beyond early alignment, \citet{dandi2024two} showed, for high-dimensional Gaussian multi-index models, that successive gradient steps can progressively learn additional target directions under a staircase condition, while sufficiently large batches can enable neurons to specialize to multiple relevant directions.
Most recently, \citet{li2026gradient} characterized the two-phase symmetry-breaking dynamics in a two-neuron ReLU teacher--student model under population gradient flow, in which the student neurons first approach a shared bisector direction and subsequently split and specialize toward distinct teacher directions.

\section{Preliminaries}
\label{sec:preliminaries}
In this section, we briefly review diffusion models, discuss generalization and memorization through the lens of population and empirical scores, and specify the problem setup considered in our study.


\noindent\textbf{Diffusion model.} Diffusion models learn to generate samples by progressively perturbing data toward a reference distribution and then learning to reverse this process. Let $P_0$ be a data distribution on $\RR^d$, and consider the Ornstein--Uhlenbeck (OU) forward process \citep{Gardiner2009Stochastic}
\begin{equation}
    \mathrm d\Xb_t=-\Xb_t\,\mathrm dt+\sqrt{2}\,\mathrm d\Bb_t,
    \qquad \Xb_0\sim P_0,
    \label{eq:ou-forward}
\end{equation}
where $\Bb_t$ is standard Brownian motion. For the OU process in \eqref{eq:ou-forward}, $\Xb_t$ admits the explicit form
\begin{equation}
\Xb_t=a_t\Xb_0+\sigma_t\bxi,
\qquad
a_t=e^{-t},
\qquad
\sigma_t^2=1-e^{-2t},
\qquad
\bxi\sim\mathcal N(0,\Ib_d).
\label{eq:ou-transition}
\end{equation}
Here, $\bxi$ is independent of $\Xb_0$. Denote by $P_t$ the distribution of $\Xb_t$, and let $p_t$ be its density. As $t\to\infty$, we have $a_t\to 0$ and $\sigma_t^2\to 1$, and hence $P_t$ converges to the standard Gaussian distribution $\mathcal N(0,\Ib_d)$. Generation is performed by reversing the process in \eqref{eq:ou-forward} using the score function $\nabla_{\bx}\log p_t(\bx)$:
\begin{equation*}
    -\mathrm d\Yb_t
    =
    \left[
        \Yb_t+2\nabla\log p_t(\Yb_t)
    \right]\mathrm dt
    +\sqrt{2}\,\mathrm d\overline \Bb_t,
    \label{eq:ou-reverse}
\end{equation*}
where $\Yb_T\sim P_T$ and $\overline \Bb_t$ denotes the Brownian motion of the reverse-time process. For sufficiently large $T$, $P_T$ is close to $\mathcal N(0,\Ib_d)$, so generation can be initialized with $\Yb_T\sim\mathcal N(0,\Ib_d)$ and approximately recover $P_0$ by solving the reverse-time process, provided that the score $\nabla\log p_t$ is accurately estimated. As shown in \citep{Vincent2011connection,George2026Denoising}, we can train a neural network $\bs_{\btheta}(\bx_t,t)$ to approximate the score $\nabla\log p_t(\bx_t)$ by minimizing the denoising score matching loss:
\begin{equation}
    \mathcal L({\btheta})
    :=
    \int_0^T
    \rho(t)
    \E
    \left\|
        \bs_{\btheta}(\Xb_t,t)
        -
        \nabla_{\Xb_t}\log p_t(\Xb_t\mid \Xb_0)
    \right\|_2^2
    \mathrm dt ,
    \label{eq:dsm-population}
\end{equation}
where $\rho(t)>0$ is a weighting function, and the expectation is with respect to $\Xb_0$ and $\Xb_t$. For the OU forward process, the conditional score can be computed explicitly from \eqref{eq:ou-transition} as $\nabla_{\Xb_t}\log p_t(\Xb_t\mid \Xb_0)=-(\Xb_t-a_t\Xb_0)/\sigma_t^2=-\bxi/\sigma_t$. Following \citet{Song2020Score,George2026Denoising}, we consider $\rho(t)=\left(\E\left\|\nabla_{\Xb_t}\log p_t(\Xb_t\mid \Xb_0)\right\|_2^2\right)^{-1}=\sigma_t^2/d$. In practice, we replace the expectation over $P_0$ with the empirical distribution of the i.i.d.\ training samples $\bx_1,\ldots,\bx_n$. Substituting this empirical approximation together with the above choice of $\rho(t)$ into \eqref{eq:dsm-population} yields the practical training objective
\begin{equation}
    \mathcal L_{\mathrm{train}}({\btheta})
    =
    \int_0^T
    \frac{1}{dn}
    \sum_{i=1}^n
    \E_{\bxi\sim\mathcal N(0,\Ib_d)}
    \left\|
        \sigma_t
        \bs_{\btheta}(a_t\bx_i+\sigma_t\bxi,t)
        +\bxi
    \right\|_2^2
    \mathrm dt .
    \label{eq:diffusion-training-loss}
\end{equation}
\noindent\textbf{Data Model.} We consider a target distribution $P_0$ given by a nonzero-mean Gaussian: $P_0=N(\bmu,\tau^2\Ib_d)$, where $\bmu$ is the mean and $\tau>0$ denotes the standard deviation. Gaussian data model has been studied in several prior works on diffusion models \citep{Pierret2025Diffusion,hurault2025score,zhang2026convergence,benita2026spectral,George2026Denoising}. In particular, independent samples $\bx_i\sim P_0$ can be represented as $\bx_i=\bmu+\tau\bz_i$, where $\bz_i\stackrel{\mathrm{iid}}{\sim}\mathcal N(0,\Ib_d)$. 
Moreover, the score function $\nabla_{\bx}\log p_t(\bx)$ associated to $P_0$ admits the closed-form expression (see, e.g., \citet{shah2023learning,Biroli2024Dynamical}):
\begin{equation}\label{eq:t pop score}
    \nabla_{\bx}\log p_t(\bx)=-\frac{\bx}{\sigma_t^2+a_t^2\tau^2}+\frac{a_t\bmu}{\sigma_t^2+a_t^2\tau^2}.
\end{equation}

\noindent\textbf{Network parameterization.} Following \citet{cui2024analysis,Bonnaire2025Why,han2025feature,George2026Denoising},
we consider the case where a separate network is used to learn the score function at each diffusion time $t$. Inspired by recent memory-augmented architectures \citep{lample2019large,berges2024memory,huang2025ultra} and the Hopfield network \citep{ramsauer2020hopfield}, we  consider a softmax network with a trainable skip connection:
\begin{equation}
    \bs_{\btheta}(\bx)
    =
    \lambda \bx
    +
    \Kb\operatorname{softmax}(\Kb^\top \bx),
    \qquad
    \Kb=[\bk_1,\ldots,\bk_m]\in\RR^{d\times m},  \label{eq:score-network-matrix}
\end{equation}
where $\operatorname{softmax}(\Ab)$ applies the softmax operator to each column of the matrix $\Ab$. 
Equivalently,
\begin{equation*}
    \bs_{\btheta}(\bx)
    =
    \lambda \bx+\sum_{j=1}^m\alpha_j(\bx)\bk_j,
    \qquad
    \alpha_j(\bx)
    =
    \frac{\exp(\bk_j^\top \bx)}
         {\sum_{h=1}^m\exp(\bk_h^\top \bx)}.
\end{equation*}
The trainable parameters are therefore $\btheta:= (\lambda,\bk_1,\ldots,\bk_m)$. Since a separate network is trained at each diffusion time, the risk in \eqref{eq:diffusion-training-loss} decouples over the time index $t$. For a fixed $t>0$, we write $a:=a_t=e^{-t}$ and $\sigma^2:=\sigma_t^2=1-e^{-2t}$. The corresponding training loss then becomes
\begin{equation}\label{eq:loss function}
\mathcal L_{\mathrm{train}}({\btheta})
=
\frac{1}{dn}
\sum_{i=1}^n
\E_{\bxi\sim\mathcal N(0,\Ib_d)}
\left\|
\sigma
\bs_{\btheta}(a\bx_i+\sigma\bxi)
+\bxi
\right\|_2^2.
\end{equation}
We also define the test loss corresponding to
\eqref{eq:loss function} by
\begin{equation}\label{eq:test-loss}
    \mathcal L_{\rm test}({\btheta})
    :=
    \frac{1}{d}
    \E_{\bx\sim P_0,\bxi\sim\mathcal N(0,\Ib_d)}
    \left\|
        \sigma \bs_{\btheta}(a\bx+\sigma\bxi)+\bxi
    \right\|_2^2.
\end{equation}

\noindent\textbf{Generalization and memorization.}
When the score estimator is optimized over all square-integrable measurable vector fields, the loss function in \eqref{eq:loss function} has a unique minimizer, commonly referred to as the \emph{empirical score} \citep{li2024good,Biroli2024Dynamical,Bonnaire2025Why}, given by
\begin{equation}
    \nabla \log p_{\rm emp}(\bx)
    =
    -\frac{\bx}{\sigma^2}
    +  
    \sum_{i=1}^n
    \frac{
        \exp(
            \frac{a\bx_i^\top}{\sigma^2} \bx -\frac{a^2}{2\sigma^2}\|\bx_i\|_2^2
        )
    }{
        \sum_{\ell=1}^n
        \exp(
            \frac{a\bx_\ell^\top}{\sigma^2} \bx -\frac{a^2}{2\sigma^2}\|\bx_\ell\|_2^2
        )
    }\frac{a\bx_i}{\sigma^2}.
    \label{eq:empirical-score}
\end{equation}
In fact, the training loss in \eqref{eq:loss function} admits the following decomposition (see Lemma~\ref{lem:loss-decomposition})
\begin{equation}\label{eq:train-loss-decomposition}
    \mathcal L_{\mathrm{train}}({\btheta})
    =
    \mathcal L_{\mathrm{train}}^{\star}
    +
    \frac{\sigma^2}{dn}
    \sum_{i=1}^n
    \E_{\bxi\sim\mathcal N(0,\Ib_d)}
    \left\|
        \bs_{\btheta}(a\bx_i+\sigma\bxi)
        -\nabla\log p_{\rm emp}(a\bx_i+\sigma\bxi)
    \right\|_2^2,
\end{equation}
where
$
    \mathcal L_{\rm train}^{\star}
:=
\frac{1}{dn}
\sum_{i=1}^n
\E_{\bxi\sim\mathcal N(0,\Ib_d)}
\|
\sigma\nabla\log p_{\rm emp}(a\bx_i+\sigma\bxi)+\bxi
\|_2^2
$
is the minimum training loss attained by
the empirical score $\nabla\log p_{\rm emp}$. Moreover, under our data
model, when $n$ grows polynomially in $d$ and $\tau>0$ is fixed,
$\mathcal L_{\rm train}^{\star}\to0$ with high probability as
$d\to\infty$  (see Lemma~\ref{lem:loss-decomposition}).
A reverse process driven by the empirical score is known to
reproduce samples from the training set at the end of the generative process, and therefore corresponds to memorization \citep{Biroli2024Dynamical}. 

We refer to the score in \eqref{eq:t pop score} at the fixed time considered here as the \emph{population score},
\begin{equation}\label{eq:pop score}
    \nabla_{\bx}\log p_{\rm pop}(\bx)=-\frac{\bx}{\sigma^2+a^2\tau^2}+\frac{a\bmu}{\sigma^2+a^2\tau^2}.
\end{equation}
In contrast to the empirical score, which is determined by the finite training set, the population score is determined by the underlying data distribution and therefore serves as the ideal target for generalization. Specifically, the test loss in \eqref{eq:test-loss} admits the decomposition (see Lemma~\ref{lem:loss-decomposition})
\begin{equation*}\label{eq:test-loss-decomposition}
    \mathcal L_{\rm test}({\btheta})
    =
    \mathcal L_{\rm test}^{\star}
    +
    \frac{\sigma^2}{d}
    \E_{\bx\sim P_0,\bxi\sim\mathcal N(0,\Ib_d)}
    \left\|
        \bs_{\btheta}(a\bx+\sigma\bxi)
        -\nabla\log p_{\rm pop}(a\bx+\sigma\bxi)
    \right\|_2^2,
\end{equation*}
where
$
    \mathcal L_{\rm test}^{\star}
:=
\frac{1}{d}
\E_{\bx\sim P_0,\bxi\sim\mathcal N(0,\Ib_d)}
\|
\sigma\nabla\log p_{\rm pop}(a\bx+\sigma\bxi)+\bxi
\|_2^2
$
is the minimum test loss, attained by the population score
$\nabla\log p_{\rm pop}$. We refer to
$\mathcal L_{\rm test}({\btheta})-\mathcal L_{\rm test}^{\star}$
as the \emph{excess test risk}.

The population score and empirical score correspond to two qualitatively different target configurations of our network parameters.  For the population score,
define
\begin{equation*}
    \lambda_{\rm pop}^{\star}
    :=
    -\frac{1}{\sigma^2+a^2\tau^2},
    \qquad
    \bk_{{\rm pop}}^{\star}
    :=
    \frac{a\bmu}{\sigma^2+a^2\tau^2}.
    \label{eq:population-parameter-target}
\end{equation*}
Then the softmax network in \eqref{eq:score-network-matrix} recovers the population score when $\lambda=\lambda_{\rm pop}^{\star}$ and $\bk_1,\ldots,\bk_m$ consist of $m$ copies of $\bk_{{\rm pop}}^{\star}$. For the empirical score, define
\begin{equation*}
    \lambda_{\rm emp}^{\star}
    :=
    -\frac{1}{\sigma^2},
    \qquad
    \bk_{{\rm emp},i}^{\star}
    :=
    \frac{a}{\sigma^2}\bx_i,
    \qquad i\in[n].
    \label{eq:empirical-parameter-target}
\end{equation*}
Then the softmax network can be shown to approximate the empirical score, in the sense of minimizing the second term in  \eqref{eq:train-loss-decomposition}, when $\lambda \approx \lambda_{\rm emp}^{\star}$ and, for every $i\in[n]$, there exists an associated feature vector $\bk_{j_i}$ that approximates $\bk_{{\rm emp},i}^{\star}$ and $\langle \bk_{j_i}, \bk_{{\rm emp},i}^{\star} \rangle$ dominates $\langle \bk_{j}, \bk_{{\rm emp},i}^{\star} \rangle$, $j\neq j_i$.

\noindent\textbf{Training algorithm.}
 We consider training the softmax network in \eqref{eq:score-network-matrix} by gradient descent with learning rate $\eta$ to minimize the loss function in \eqref{eq:loss function}:
\begin{equation*}\label{eq:training-gd}
    \lambda^{(r+1)}
    =
    \lambda^{(r)}
    -\eta\,\partial_\lambda\mathcal L_{\mathrm{train}}({\btheta}^{(r)}),
    \quad
    \bk_j^{(r+1)}
    =
    \bk_j^{(r)}
    -\eta\,\nabla_{\bk_j}\mathcal L_{\mathrm{train}}({\btheta}^{(r)}). 
\end{equation*}
We initialize $\lambda^{(0)}=0$, and consider Gaussian random initialization for the feature vectors, where $\bk_j^{(0)}$ are sampled independently from $\mathcal N(\mathbf{0},\omega_0^2/d\Ib_d)$. The initialization is independent of the training samples $\bx_1,\ldots,\bx_n$. Here, $\omega_0>0$ denotes the initialization scale.

\section{Main Results}\label{sec: main results}
In this section, we present our main theoretical results which are based on the following assumptions.


\begin{assumption}\label{assumption}\label{assumption:memorization}
Suppose that $m>n>d$ and that, for a sufficiently large constant $C_0>1$, $
 \eta\in(0,C_0^{-1}],
$
$
 \|\bmu\|_2,$ and $\tau\in[C_0^{-1},1].$
For $\alpha,\beta\in(1/2,1)$ and $\gamma>0$,
\begin{align*}
     \log(n/d)=\Theta(\log^\alpha d),\quad
 \log m=\Theta(d^\beta),\quad \omega_0=\Theta(d^{-1/2-\gamma}).
\end{align*}
\end{assumption}


 Assumption~\ref{assumption:memorization} keeps both the mean norm $\|\bmu\|_2$ and the noise level $\tau$ at constant order, avoiding regimes in which the population structure either vanishes or becomes trivially easy to identify. We take the sample size to be polynomially large in $d$, so that, early in training, no individual sample has a dominant effect and gradient descent is driven primarily by the structure shared across the data. Meanwhile, the network is wide enough to allow different training samples to eventually be represented by different features. Notably, our settings differ from those in a recent line of work studying feature learning in two-layer feedforward networks \citep{frei2022benign,xu2023benign}, convolutional networks \citep{allen2020towards,cao2022benign,kou2023benign}, and diffusion models \citep{han2025feature,han2025can}, where over-parameterization is modeled by a dominating input dimension $d$. In our setting, the network width $m$ dominates the input dimension $d$ and sample size $n$. The initialization scale $\omega_0$ is chosen so that sample-specific differences are negligible at the beginning of training, yet remain large enough to be amplified later by gradient descent. Finally, the learning rate is sufficiently small to ensure stable gradient-descent dynamics. 

Based on these assumptions, we give our main result in the following two theorems.

\begin{theorem}
\label{thm:stage-I-population}
Under Assumption~\ref{assumption:memorization}, there exist constants $c_1,c_2>0$ such that, for all sufficiently large
$d$, with probability at least $1-c_1d^{-2}$, there exists
$T_{\rm pop}\le c_1(dm/\eta)(n/d)^{1/4}$ such that
\begin{enumerate}[label=(\arabic*),leftmargin=*]
\item
The scalar parameter satisfies
$|\lambda^{(T_{\rm pop})}-\lambda_{\rm pop}^{\star}|\le c_2/d$.

\item The feature vectors satisfy
$\|\bk_j^{(T_{\rm pop})}-\bk_{{\rm pop}}^{\star}\|_2
\le c_2(d/n)^{1/2}$.

\item
The excess test risk vanishes:
$\mathcal L_{\rm test}(\btheta^{(T_{\rm pop})})
-\mathcal L_{\rm test}^{\star}
\le c_2/n$.
\end{enumerate}
\end{theorem}
We defer the detailed proof to Appendix~\ref{app:stage-I-population-proof}. Theorem~\ref{thm:stage-I-population} characterizes the \emph{feature condensation} phenomenon arising during gradient descent. Specifically, at $T_{\rm pop}$, the scalar parameter $\lambda^{(T_{\rm pop})}$ is close to $\lambda_{\rm pop}^{\star}$, while all feature vectors form one cluster, concentrating around $\bk_{{\rm pop}}^{\star}$. This parameter configuration approximates the population-score representation in~\eqref{eq:pop score}, enabling the softmax network to achieve vanishing excess test risk and thereby exhibit good generalization.

\begin{theorem}
\label{thm:stage-II-empirical} Suppose that $d$ is sufficiently large.
Under Assumption~\ref{assumption:memorization}, with $T_{\rm pop}$ as in
Theorem~\ref{thm:stage-I-population}, there exist constants $c_3,c_4>0$ and $T_{\rm emp}\le T_{\rm pop}+md^{1+o(1)}/\eta$ such that,  with probability at least $1-c_3d^{-2}$, for every $T_{\rm emp}\le r\le T_{\rm emp}+\left\lfloor{\exp({c_{3}d}})/{2\eta}\right\rfloor$, the following results hold:
\begin{enumerate}[label=(\arabic*),leftmargin=*]
\item
The scalar parameter satisfies
$|\lambda^{(r)}-\lambda_{\rm emp}^{\star}|\le \exp{(-c_4d)}$.

\item \label{item:momorization_indices} There exist pairwise distinct
labels $j_1,\ldots,j_n\in[m]$ independent of $r$ such that, for every
$i\in[n]$,
$\|\bk_{j_i}^{(r)}-\bk_{{\rm emp},i}^{\star}\|_2\le \exp{(-c_4d)}$.

\item
The training loss vanishes:
$\mathcal L_{\mathrm{train}}(\btheta^{(r)})\le \exp{(-c_4d)}$, whereas the excess test risk is bounded away from zero:
$\mathcal L_{\rm test}(\btheta^{(r)})-\mathcal L_{\rm test}^{\star}
\ge
a^4\tau^4[2\sigma^2(\sigma^2+a^2\tau^2)]^{-1}$.
\end{enumerate}
\end{theorem}
We defer the detailed proof to Appendix~\ref{app:stage-II-empirical-proof}. Theorem~\ref{thm:stage-II-empirical} establishes the subsequent transition from generalization to memorization through \emph{feature specialization}. Specifically, gradient descent drives the features toward a sample-specific configuration: each training sample $\bx_i$ is associated with a distinct feature vector concentrating around $\bk_{{\rm emp},i}^{\star}$, while $\lambda$ approaches $\lambda_{\rm emp}^{\star}$. Together, these specialized features approximate the empirical-score representation in~\eqref{eq:empirical-score}, yielding vanishing training loss while the excess test risk remains bounded away from zero. Thus, the softmax network transitions from the good generalization characterized in Theorem~\ref{thm:stage-I-population} to memorization as its features specialize toward the empirical-score configuration.

Notably, several recent works \citep{li2023generalization,han2024neural,George2026Denoising,Bonnaire2025Why,latourellevigeant2026generalization}
study generalization and memorization in diffusion models in the random-feature or lazy training regime. In random-feature models, the hidden features are fixed throughout training, reducing denoising score matching to a linear least-squares problem in the output weights. A similar simplification arises in the lazy training regime, where the training dynamics can be analyzed through kernel regression or approximated using the NTK. These settings substantially simplify the optimization analysis but do not capture how feature learning contributes to the transition from generalization to memorization. Our work instead establishes this transition for a fully trainable softmax network without freezing the features or assuming that the training dynamics remain in the NTK regime. Another related work \citep{Zhang2026Generalization} characterizes local minimizers of the denoising loss for two-layer ReLU networks and identifies the representations associated with generalization and memorization in the underparameterized and overparameterized regimes, respectively. However, their theoretical analysis does not address how these representations are learned during training. By analyzing the training dynamics of a softmax network, we characterize how the learned representations evolve as the network transitions from generalization to memorization


\section{Proof Ideas}
\label{sec:proof-sketch}
In this section, we briefly outline the proof ideas of Theorems~\ref{thm:stage-I-population} and~\ref{thm:stage-II-empirical}. 
A more detailed proof sketch is given in Appendix~\ref{app:proof_structure}.

\noindent\textbf{Proof idea for Theorem~\ref{thm:stage-I-population}.}
Motivated by the fact that adding the same vector to all $\bk_j$ leaves the softmax scores
$\alpha_j(\bx)$'s unchanged, throughout training, we define $\bar\bk^{(r)}=m^{-1}\sum_j\bk_j^{(r)}$ and $\widetilde\bk_j^{(r)}=\bk_j^{(r)} - \bar\bk^{(r)}$. With this decomposition, we can write $\bm s_{\bm\theta^{(r)}}(\bx)=\lambda^{(r)}\bx+\bar\bk^{(r)}+\sum_j\alpha_j^{(r)}(\bx)\widetilde\bk_j^{(r)}$,
with $\alpha_j^{(r)}(\bx)=e^{\widetilde\bk_j^{(r)\top}\bx}/\sum_g e^{\widetilde\bk_g^{(r)\top}\bx}$. With this decomposition, we observe that is that the model approximates the population score when $\bar\bk \approx \bk_{\rm pop}^*$ and $\tilde\bk_j$'s are small. This inspires us to give the following lemma.



\begin{lemma}[Informal version of Lemma~\ref{lem:softmax}]
\label{lem:ideas-initial}
With probability at least $1-c_2d^{-2}$, the following approximations
hold for every $r\ge0$ satisfying
$\max_j\|\widetilde\bk_j^{(r)}\|_2\le c_1/\sqrt d$,
where $\bar\bx=n^{-1}\sum_i\bx_i$ and
$\widehat{\bm\Sigma}=n^{-1}\sum_i\bx_i\bx_i^\top$.
\begin{align}
 &\lambda^{(r+1)}-\lambda^{(r)}\approx-2\eta\sigma^2[
 (\sigma^2+\frac{a^2\tr\widehat{\bm\Sigma}}d)\lambda^{(r)}
 +1+\frac{a\bar\bx^\top\bar\bk^{(r)}}d],
 \label{eq:ideas-lambda}
 \\
 &\bar\bk^{(r+1)}-\bar\bk^{(r)}
 \approx-\frac{2\eta\sigma^2}{dm}
 (\bar\bk^{(r)}+a\lambda^{(r)}\bar\bx),
 \label{eq:ideas-mean}
 \\
 &\widetilde\bk_j^{(r+1)}\approx[\Ib_d-\frac{4\eta\sigma^2}{dm}
((1+\sigma^2\lambda^{(r)})\Ib_d+a^2\lambda^{(r)}\widehat{\bm\Sigma}
 +\frac a2(\bar\bk^{(r)}\bar\bx^\top+
 \bar\bx\bar\bk^{(r)\top}))]\widetilde\bk_j^{(r)}.
 \label{eq:ideas-differences}
\end{align}
\end{lemma}

Lemma~\ref{lem:ideas-initial} provides a linear approximation to the
GD updates when the $\widetilde\bk_j$ are small, which substantially
simplifies the analysis of the generalization stage. This linear approximation is similar in spirit to the NTK approximation~\citep{jacot2018neural}, with a fundamental difference in the point of linearization. The standard NTK approximation linearizes the network output around the initial parameters. Here, at each iteration $r$, we linearize the GD updates around the current feature average $\bar\bk^{(r)}$. Thus the approximation remains valid even as the feature vectors move far from initialization, as long as they remain sufficiently close to their average. This allows us to analyze the training of the model in the feature learning regime. Using Lemma~\ref{lem:ideas-initial}, we obtain the following result (Lemma~\ref{lem:population-time}).

\begin{lemma}
\label{lem:ideas-population}
With probability at least $1-c_2d^{-2}$, there exists
$T_{\rm pop}=O((dm/\eta)(n/d)^{1/4})$ such that
$\max_{0\le r\le T_{\rm pop}}\max_j
\|\widetilde\bk_j^{(r)}\|_2=O(d^{-1/2-\gamma})$, and
\begin{equation*}
\begin{aligned}
 &|\lambda^{(T_{\rm pop})}-\lambda_{\rm pop}^{\star}|
 =O(d^{-1}),\,
 \max_j\|\bk_j^{(T_{\rm pop})}-\bk_{\rm pop}^{\star}\|_2
 =O(\sqrt{d/n}),\,
 \mathcal L_{\rm test}(\bm\theta^{(T_{\rm pop})})
 -\mathcal L_{\rm test}^{\star}=O(n^{-1}).
 \end{aligned}
\end{equation*}
\end{lemma}
This gives the results in Theorem~\ref{thm:stage-I-population}.
\begin{figure*}[!htb]
\centering
\begingroup
\setlength{\unitlength}{1bp}%
\fontsize{10.95}{13}\selectfont
\definecolor{StageIIInk}{HTML}{101F29}%
\definecolor{StageIIAxis}{HTML}{194257}%
\definecolor{StageIIMuted}{HTML}{8EA5B2}%
\definecolor{StageIIBox}{HTML}{FCFDFE}%
\definecolor{StageIIComp}{HTML}{4266AE}%
\definecolor{StageIIGrow}{HTML}{D66B1C}%
\definecolor{StageIIHold}{HTML}{00816F}%
\definecolor{StageIINow}{HTML}{222F3C}%
\setlength{\fboxsep}{0pt}%
\setlength{\fboxrule}{.48bp}%
\newcommand{\SIIeq}[4]{%
  \put(#1,#2){\makebox(0,0){\scalebox{#3}{$\textstyle #4$}}}}%
\newcommand{\SIIbox}[3]{%
  \put(#1,#2){\makebox(0,0){\fcolorbox{StageIIMuted}{StageIIBox}{%
  \rule{0pt}{54bp}\rule{\dimexpr#3bp-1bp\relax}{0pt}}}}}%
\newcommand{\SIImark}[2]{%
  \SIIeq{#1}{#2}{1.64}{\color{white}\bullet}%
  \SIIeq{#1}{#2}{1.19}{\bullet}}%
\newcommand{\SIItrack}[4]{%
  \color{StageIIInk}
  \SIIeq{32}{#2}{1.05}{\bm x_{#1}}%
  \linethickness{1.35bp}
  \color{StageIIComp}\put(52,#2){\line(1,0){\numexpr#3-52\relax}}%
  \color{StageIIGrow}\put(#3,#2){\line(1,0){\numexpr#4-#3\relax}}%
  \color{StageIIHold}\put(#4,#2){\line(1,0){\numexpr362-#4\relax}}%
  \color{StageIIAxis}
  \SIImark{#3}{#2}\SIImark{#4}{#2}%
  \SIIeq{#3}{\numexpr#2+11\relax}{.97}{T_{#1}^\circ}%
  \SIIeq{#4}{\numexpr#2+11\relax}{.97}{T_{#1}}%
}%
\resizebox{\linewidth}{!}{%
\begin{picture}(468,171)
  \color{StageIIAxis}
  \linethickness{.95bp}
  \put(4,148){\line(1,0){457}}%
  \SIIeq{462}{148}{.89}{\blacktriangleright}%
  \linethickness{.63bp}
  \put(17,148){\line(0,1){5}}%
  \SIImark{17}{148}\SIIeq{17}{163}{1}{T_{\rm pop}}%
  \put(52,148){\line(0,1){5}}%
  \SIImark{52}{148}\SIIeq{52}{163}{1}{T_0}%
  \put(362,148){\line(0,1){5}}%
  \SIImark{362}{148}\SIIeq{352}{163}{.95}{\max_i T_i}%
  \put(414,148){\line(0,1){5}}%
  \SIImark{414}{148}\SIIeq{414}{163}{1}{T_{\rm emp}}%
  \put(414,141){\line(1,0){45}}%
  \put(414,141){\line(0,1){3}}\put(459,141){\line(0,1){3}}%
  \SIIeq{436}{129}{.90}{\eta^{-1}e^{\Omega(d)}}%
  \color{StageIIMuted}
  \linethickness{.5bp}
  \put(52,68){\line(0,1){77}}%
  \put(362,68){\line(0,1){77}}%
  \color{StageIINow}
  \put(210,148){\line(0,1){5}}%
  \SIImark{210}{148}\SIIeq{210}{163}{1.09}{r}%
  \multiput(209.68,65)(0,4){20}{\rule{.64bp}{2bp}}%
  \SIItrack{1}{126}{107}{172}%
  \SIItrack{2}{102}{246}{322}%
  \SIItrack{n}{68}{146}{269}%
  \color{StageIIHold}\SIImark{210}{126}%
  \color{StageIIComp}\SIImark{210}{102}%
  \color{StageIIGrow}\SIImark{210}{68}%
  \color{StageIIAxis}
  \SIIeq{32}{90}{.88}{\vdots}%
  \SIIeq{110}{90}{.88}{\vdots}%
  \SIIeq{301}{90}{.88}{\vdots}%
  \color{StageIIInk}
  \put(416,92){\makebox(0,0){\fcolorbox{StageIIMuted}{StageIIBox}{%
      \rule{0pt}{39bp}\rule{95bp}{0pt}}}}%
  \SIIeq{416}{100}{.9}{\mathcal L_{\rm train}=e^{-\Omega(d)}}%
  \SIIeq{416}{84}{.83}{\mathcal L_{\rm test}-\mathcal L_{\rm test}^{\star}=\Omega(1)}%
  \SIIbox{71}{29}{140}%
  \SIIeq{71}{48}{1}{\color{StageIIAxis}T_0}%
  \SIIeq{71}{35}{.85}{\mathcal P_i\ne\varnothing,\quad
    \mathcal P_i\cap\mathcal P_{i'}=\varnothing\ \ (i\ne i')}
  \SIIeq{71}{23}{.79}{\forall\,j\in\mathcal P_i,\;
    q_{i,j}=(\tfrac12+o(1))\log(n/d)}
  \SIIeq{71}{10}{.82}{\max_{i'\ne i,\,j\in\mathcal P_i}
    |q_{i',j}|=o(\log(n/d))}
  \SIIbox{196}{29}{99}%
  \SIIeq{196}{48}{1}{\color{StageIIAxis}T_i^\circ}%
  \SIIeq{196}{30}{.90}{q_{i,j_i}-q_{i,j'}\ge\log d}%
  \SIIeq{196}{14}{.9}{j'\in\mathcal P_i\setminus\{j_i\}}%
  \SIIbox{302}{29}{99}%
  \SIIeq{302}{48}{1}{\color{StageIIAxis}T_i}%
  \SIIeq{302}{30}{.90}{q_{i,j_i}-q_{i,j'}=\Omega(d)}%
  \SIIeq{302}{14}{.9}{j'\in[m]\setminus\{j_i\}}%
  \SIIbox{412}{29}{110}%
  \SIIeq{412}{48}{1}{\color{StageIIAxis}T_{\rm emp}}%
  \SIIeq{412}{30}{.94}{\lambda\approx\lambda_{\rm emp}^{\star}}%
  \SIIeq{412}{14}{.94}{\bm k_{j_i}\approx\bm k_{{\rm emp},i}^{\star}}%
\end{picture}%
}%
\endgroup%
\caption{A schematic timeline of asynchronous feature specialization.}
\label{fig:ideas-stage-ii}
\end{figure*}
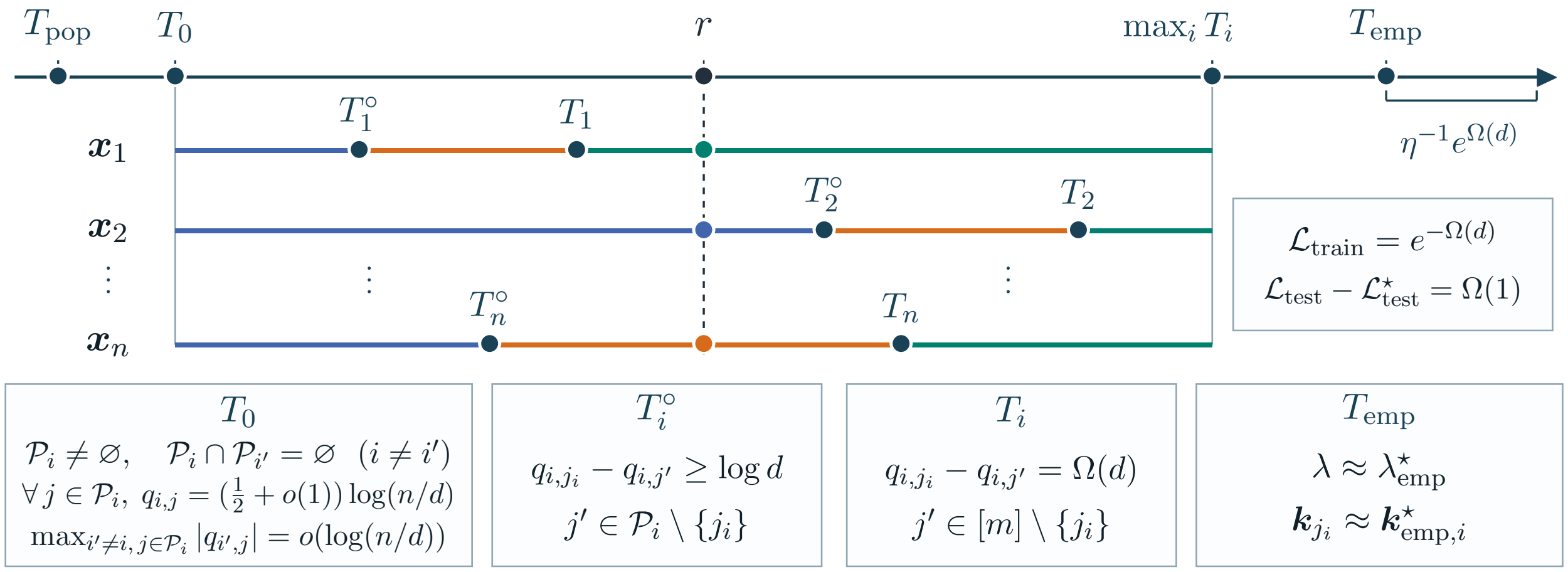

\noindent\textbf{Proof idea for Theorem~\ref{thm:stage-II-empirical}.} Our analysis of the generalization stage relies on the approximations in Lemma~\ref{lem:ideas-initial}. However, these approximations cannot hold as training goes on, as $\widetilde\bk_j$'s cannot stay small forever. To see this, 
consider the update of
$\widetilde\bk_j$ at $T_{\rm pop}$. Combining Lemmas~\ref{lem:ideas-initial} and \ref{lem:ideas-population}, we have
\begin{equation*}
\begin{aligned}
 \widetilde\bk_j^{(T_{\rm pop}+1)}
 \approx(\Ib_d+\bGamma)\widetilde\bk_j^{(T_{\rm pop})},\quad
 \text{where}\quad
 \bGamma:=\frac{4\eta\sigma^2a^2}{dm(\sigma^2+a^2\tau^2)}
 \left(\widehat{\bm\Sigma}-\bar\bx\bar\bx^\top
 -\frac{\tr(\widehat{\bm\Sigma}-\bar\bx\bar\bx^\top)}{d}\Ib_d\right).
\end{aligned}
\end{equation*}
Clearly, $\tr(\bGamma)=0$. Since $\bGamma$ is almost surely nonzero, $\Ib_d+\bGamma$ has at least one eigenvalue greater than one. This suggests that repeated updates amplify $\widetilde\bk_j$ along the corresponding eigendirections, and $\widetilde\bk_j$ will eventually grow too large. Therefore, the linear approximations in Lemma~\ref{lem:ideas-initial} eventually break down, making the analysis more challenging. 

To overcome the challenge, we introduce a different training dynamic analysis focusing on the \emph{sample-specific logits} of the softmax model during training. Specifically, we define $$q_{i,j}^{(r)}:=a(\bx_i-\bar\bx)^\top\widetilde\bk_j^{(r)}.$$
Our proof is based on a series of careful controls and analyses of the logits during training. For simplicity, here we only provide a high-level discussion. A more detailed explanation of the proof sketch is provided in Appendix~\ref{app:proof_structure}. The dynamics of the logits are illustrated in Figure~\ref{fig:ideas-stage-ii}.


\noindent\textit{1. Initial logit growth.} We first identify a training time $T_0 = \Theta((dm/\eta)\sqrt{n/d}\log d)$ that ensures logarithmic logit growths (Lemma~\ref{lem:s2-linear-scale}). Specifically, we introduce auxiliary sequences
$(\lambda_*^{(r)},\bar\bk_*^{(r)},\widetilde\bk_{j,*}^{(r)})_{r\ge0}$
initialized at $(0,\bm0, \bk_{j}^{(0)})$ and updated according to
\eqref{eq:ideas-lambda}--\eqref{eq:ideas-differences}
with $\approx$ replaced by $=$.
We then define $q_{i,j,*}^{(T_0)} = a(\bx_i-\bar{\mathbf x})^\top\widetilde\bk_{j,*}^{(T_0)}$ and
\begin{align*}
\mathcal P_i=\{j:
q_{i,j,*}^{(T_0)}
 \ge\log(n/d)/2-\log^{1/4} (d) \cdot \log^{1/2}(n/d)\}.
\end{align*}
It can be shown that $\mathcal P_i\ne\varnothing$ and $\mathcal P_i\cap\mathcal P_{i'}=\varnothing$ for all $i\ne i'$. The training time $T_0$ and the index sets $\mathcal P_i$ offer us a solid starting point of the training analysis. Since $\mathcal P_i\ne\varnothing$, by controlling the difference between $q_{i,j}^{(T_0)}$ and its auxiliary counterpart $q_{i,j,*}^{(T_0)}$, we know that for each $\bx_i$, there exists $q_{i,j}^{(T_0)} = \Omega(\log(n/d))$ (Lemma \ref{lem:s2-tracking}). Intuitively, as the gaps between logits grow, the softmax increasingly amplifies their relative differences. This leads to two effects: (i) the training speeds of different feature vectors become significantly different, and (ii) each feature vector tends to become increasingly aligned with a specific data point. These two effects are the fundamental reason of feature specialization. Based on them, we aim to show that a logit $q_{i,j_i}$ with $j_i \in \cP_i$ will eventually beat all $q_{i,j'}$, $j'\neq j$. 


\noindent\textit{2. Within-group dominance.} Despite the identification of index sets $\cP_i$'s at $T_0$, challenge still remains. By the definition of $\cP_i$'s and the conclusion that $\mathcal P_i\cap\mathcal P_{i'}=\varnothing$, $i\ne i'$, we see that at time $T_0$, $\argmax_{j'\in [m]} q_{i,j'}^{(T_0)} \in \cP_i$. This is a positive evidence that an index at $\cP_i$ will eventually ``win'' and give the dominating logit for $\xb_i$. However, due to the drastically different training speeds of different feature vectors, the training becomes highly chaotic, and this property at $T_0$ does not hold as training goes on. As illustrated in Figure \ref{fig:ideas-stage-ii},  at a time $r > T_0$, it is possible for $q_{1,j}$, $j\in\cP_1$, to grow to $\Omega(d)$ while all $q_{2,j}$, $j\in\cP_2$, still remain in $\Theta(\log d)$, which is fundamentally due to the scale differences between feature vectors in $\cP_1$ and $\cP_2$. Under such a drastic scale difference, it is also possible that $\argmax_{j'\in[m]} q_{2,j'}^{(t)} \in \cP_1$.

To handle this challenge, our strategy is to first identify the ``within-group winner'' in each $\cP_i$. We achieve this by combining Gaussian and integral comparisons with a Gaussian anti-concentration bound. As illustrated in Figure \ref{fig:ideas-stage-ii}, Lemma~\ref{lem:s2-gd-hit-transfer} shows that no matter how fast/slow the feature vectors and logits outside $\cP_i$ are trained, there exists a training time $T_i^\circ$ such that a particular index $j_i \in \cP_i$ achieves
\begin{align*}
    q_{i,j_i}^{(T_i^\circ)}-q_{i,j'}^{(T_i^\circ)}\ge\log d,~~j'\in \cP_i\setminus\{j_i\}.
\end{align*}
While such a within-group dominance property itself is far from our final goal, it is a key step in our proof. First of all, it identifies the $n$ winner indices $j_i$, $i\in [n]$, which are exactly the indices in conclusion \ref{item:momorization_indices} of Theorem~\ref{thm:stage-II-empirical}. Moreover, this within-group dominance property allows us to show that the training of $\kb_{j'}$ for $j'\in \cP_i\setminus\{j_i\}$ is significantly suppressed by the dominance of $q_{i,j_i}$. Consequently, it suffices to focus on the training of the $n$ winning feature vectors $\kb_{j_1},\ldots,\kb_{j_n}$, which greatly simplifies the subsequent analysis.

\noindent\textit{3. Global dominance and memorization.} Thanks to the within-group dominance property, for each $i\in[n]$, we can eventually show that there exists a training time $T_i$ such that
\[
q_{i,j_i}^{(T_i)}-q_{i,j'}^{(T_i)}=\Omega(d), ~~j'\neq j_i,
\]
thereby upgrading within-group dominance to global dominance (Lemma~\ref{lem:s2-gd-amplification}). Moreover, this result strengthens the dominance gap from $\log d$ to $\Omega(d)$.
With such a large dominance gap,
$\E_{\bxi}\alpha_{j_i}(a\bx_i+\sigma\bxi)\approx1$,
and the training loss simplifies to
\begin{equation*}
\mathcal L_{\rm train}(\bm\theta)
\approx (1+\sigma^2\lambda)^2
+\frac{\sigma^2}{dn}\sum\nolimits_{i=1}^n
\|\bk_{j_i}+a\lambda\bx_i\|_2^2,
\end{equation*}
which is approximately jointly convex in $\{\bk_{j_i}\}_{i=1}^n$ and $\lambda$, with minimizers $\{\bk_{{\rm emp},i}^{\star}\}_{i=1}^n$ and $\lambda_{\rm emp}^{\star}$. This allows us to complete the relatively simple near-convergence analysis and show that $\{\bk_{j_i}\}_{i=1}^n$ and $\lambda$ indeed converge sufficiently close to $\{\bk_{{\rm emp},i}^{\star}\}_{i=1}^n$ and $\lambda_{\rm emp}^{\star}$, respectively (Lemma~\ref{lem:s2-gd-convergence}). This finishes the proof of Theorem~\ref{thm:stage-II-empirical}.

\section{Numerical Experiments}\label{sec:numerical experiment}
In this section, we conduct numerical experiments to empirically validate our theoretical results. We examine the evolution of the feature vectors $\bk_j$, the scalar parameter $\lambda$, and the training and test losses along gradient descent, and show that they closely follow the dynamics predicted by our theory.

\noindent\textbf{Experimental setup.} We train the softmax network in \eqref{eq:score-network-matrix} on synthetic data generated from the nonzero-mean Gaussian. Specifically, we set $t=0.55$, $\bmu=0.8\bz$, where $\bz$ is sampled uniformly from the unit sphere, and choose the component standard deviation $\tau=1$. We set sample size $n=32$, dimension $d=12$, and network width $m=64$, which allow us to clearly visualize the training dynamics. We initialize $\lambda^{(0)}=0$ and each feature vector independently as $\bk_j^{(0)}\sim\mathcal N(0,\omega_0^2 \Ib_d/d)$ with $\omega_0=0.0001$. 

We train the model for $65000$ iterations with learning rate $\eta=0.6$. At each iteration, the expectation over the diffusion noise is approximated using $256$ Gaussian noise samples per training example. For evaluation, we compute the training loss using a fixed independent set of $256$ noise samples per training example, and we compute the test loss on a fixed set of $2048$ test samples.

\begin{figure*}[t]
    \centering
    \begin{subfigure}[t]{0.32\textwidth}
        \centering
        \includegraphics[width=\linewidth]{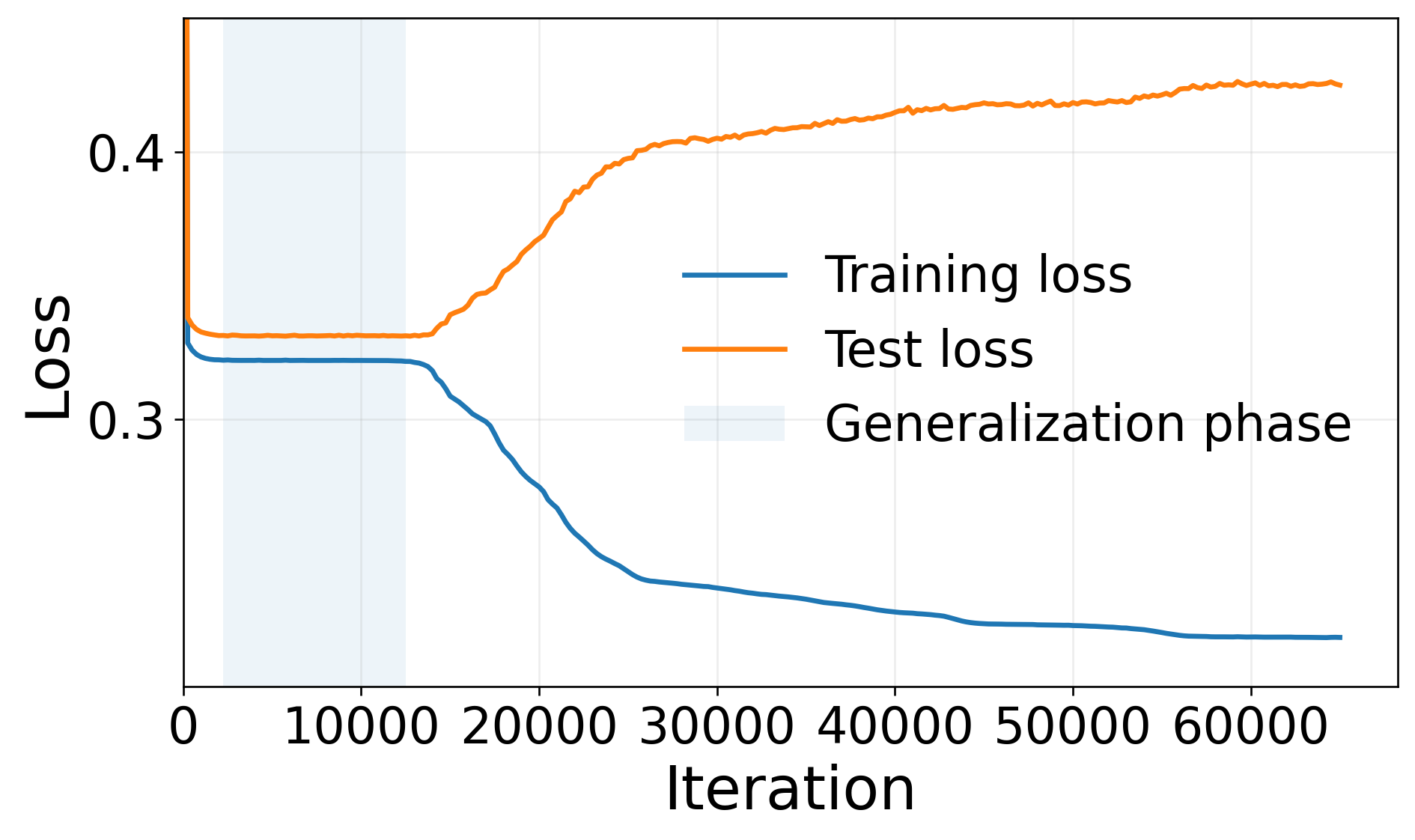}
        \caption{Loss}
        \label{fig:loss}
    \end{subfigure}
    \hfill
    \begin{subfigure}[t]{0.32\textwidth}
        \centering
        \includegraphics[width=\linewidth]{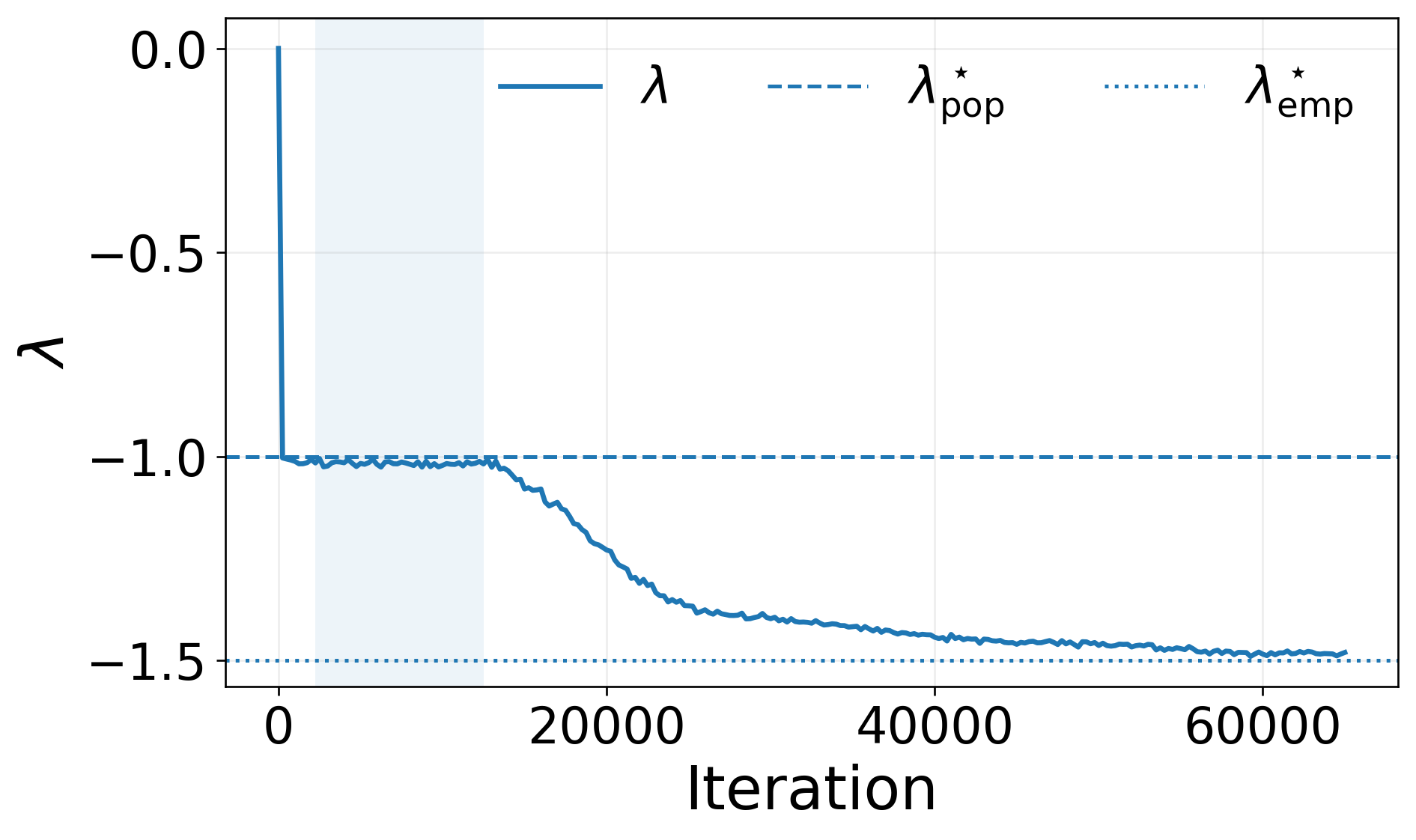}
        \caption{$\lambda$}
        \label{fig:lambda}
    \end{subfigure}
    \hfill
    \begin{subfigure}[t]{0.32\textwidth}
        \centering
        \includegraphics[width=\linewidth]{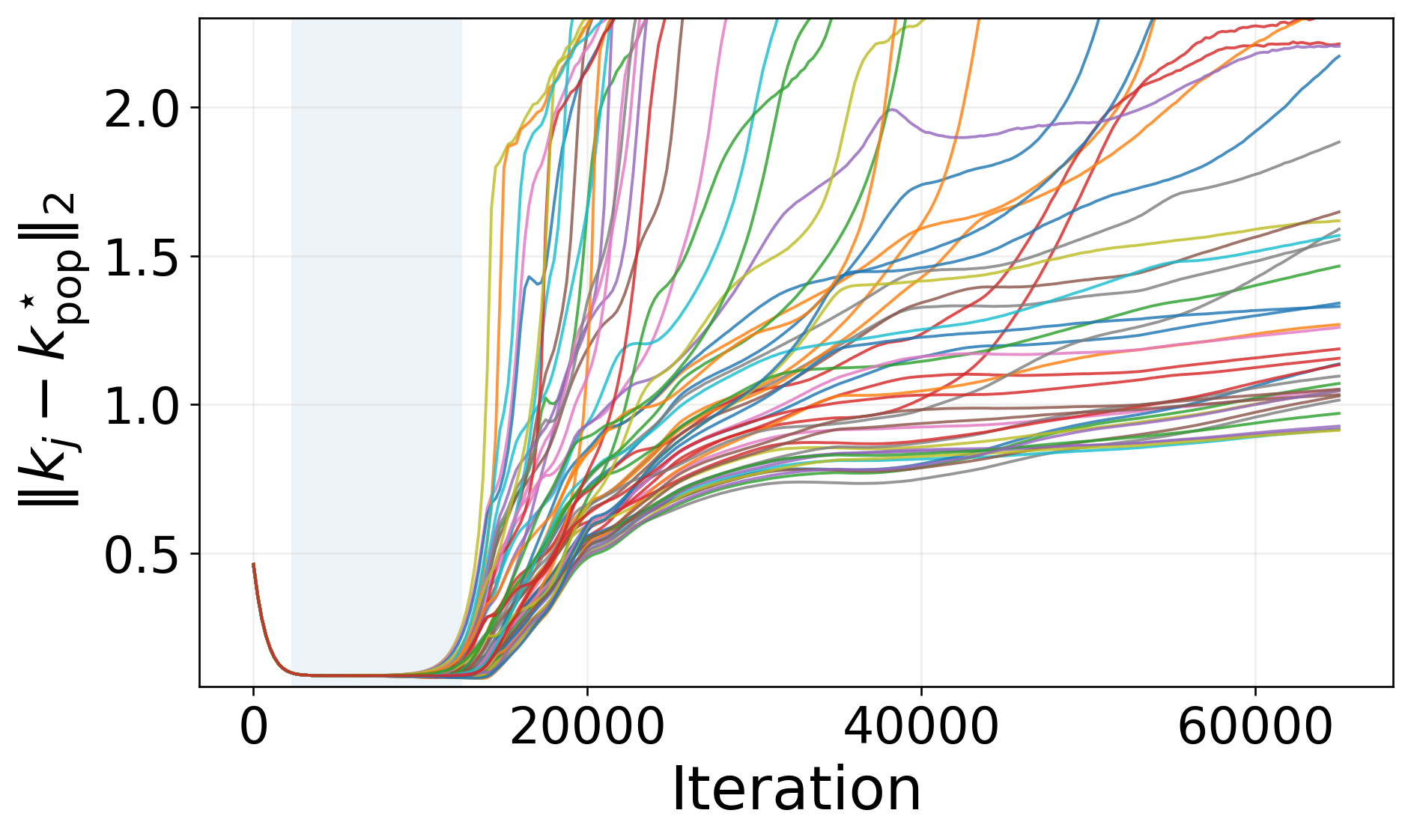}
        \caption{$\|k_j-k^\star_{\mathrm{pop}}\|_2$}
        \label{fig:population}
    \end{subfigure}


    \begin{subfigure}[t]{0.32\textwidth}
        \centering
        \includegraphics[width=\linewidth]{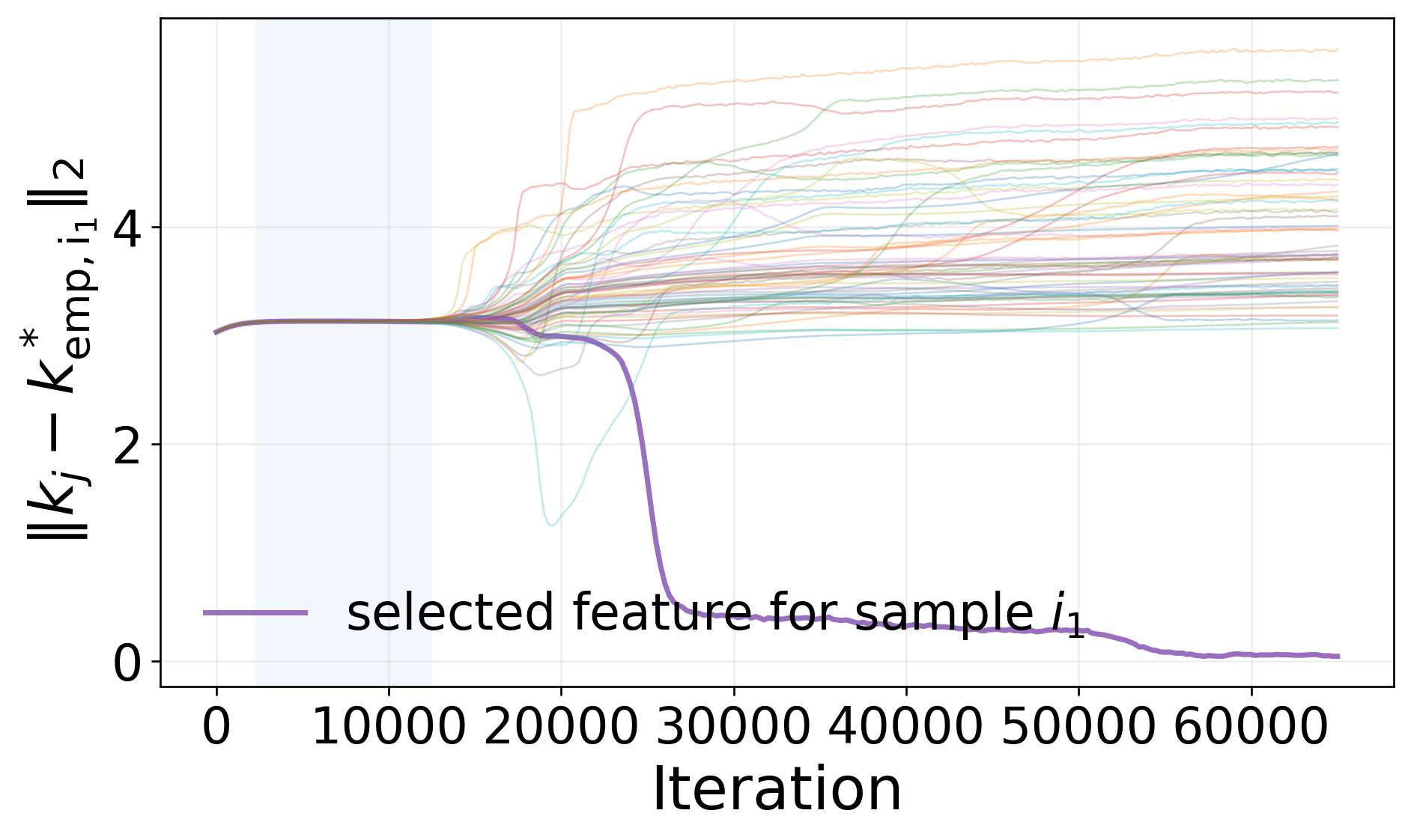}
        \caption{$\|k_j-k^\star_{\mathrm{emp},i_1}\|_2$}
        \label{fig:empirical-i1}
    \end{subfigure}
    \hfill
    \begin{subfigure}[t]{0.32\textwidth}
        \centering
        \includegraphics[width=\linewidth]{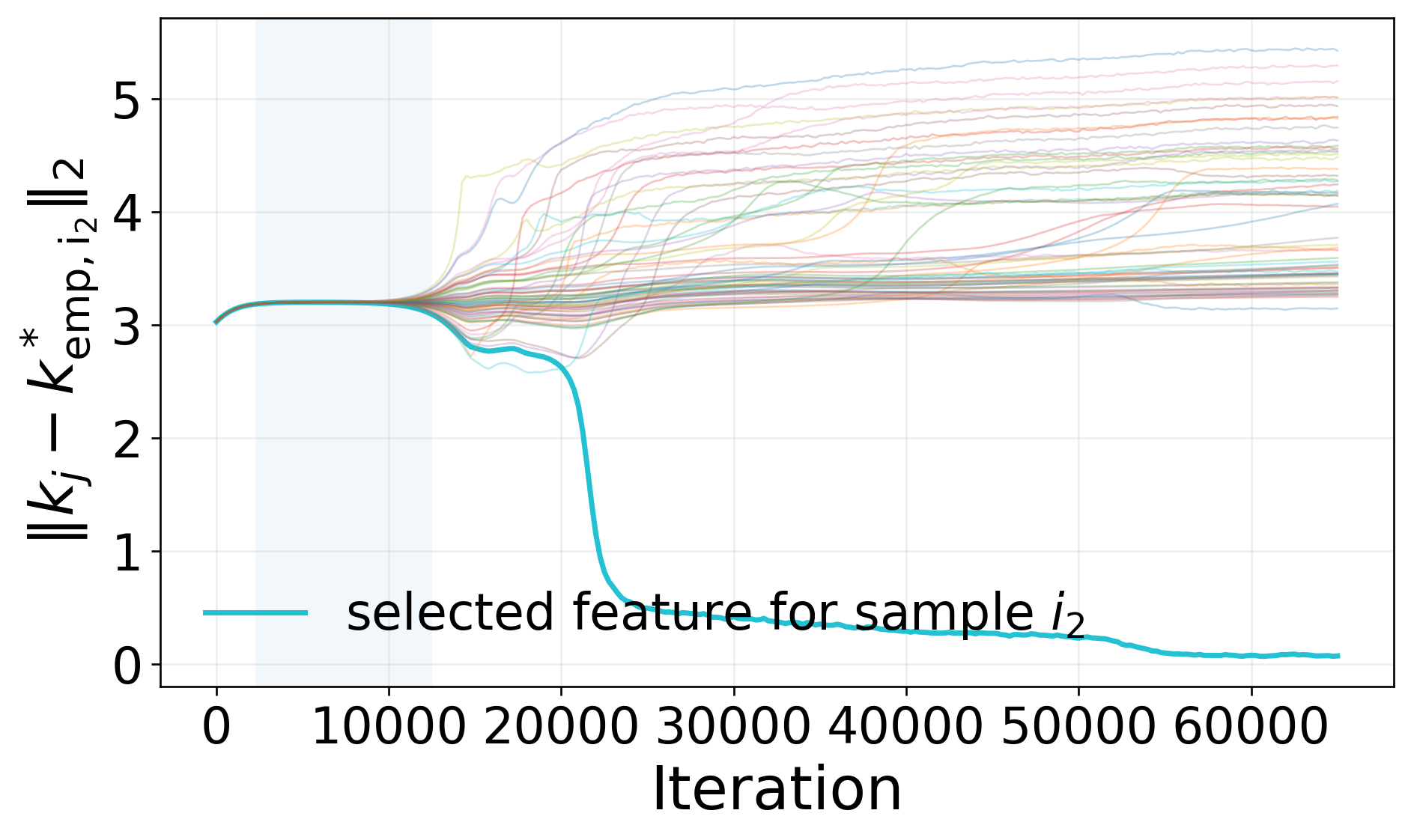}
        \caption{$\|k_j-k^\star_{\mathrm{emp},i_2}\|_2$}
        \label{fig:empirical-i2}
    \end{subfigure}
    \hfill
    \begin{subfigure}[t]{0.32\textwidth}
        \centering
        \includegraphics[width=\linewidth]{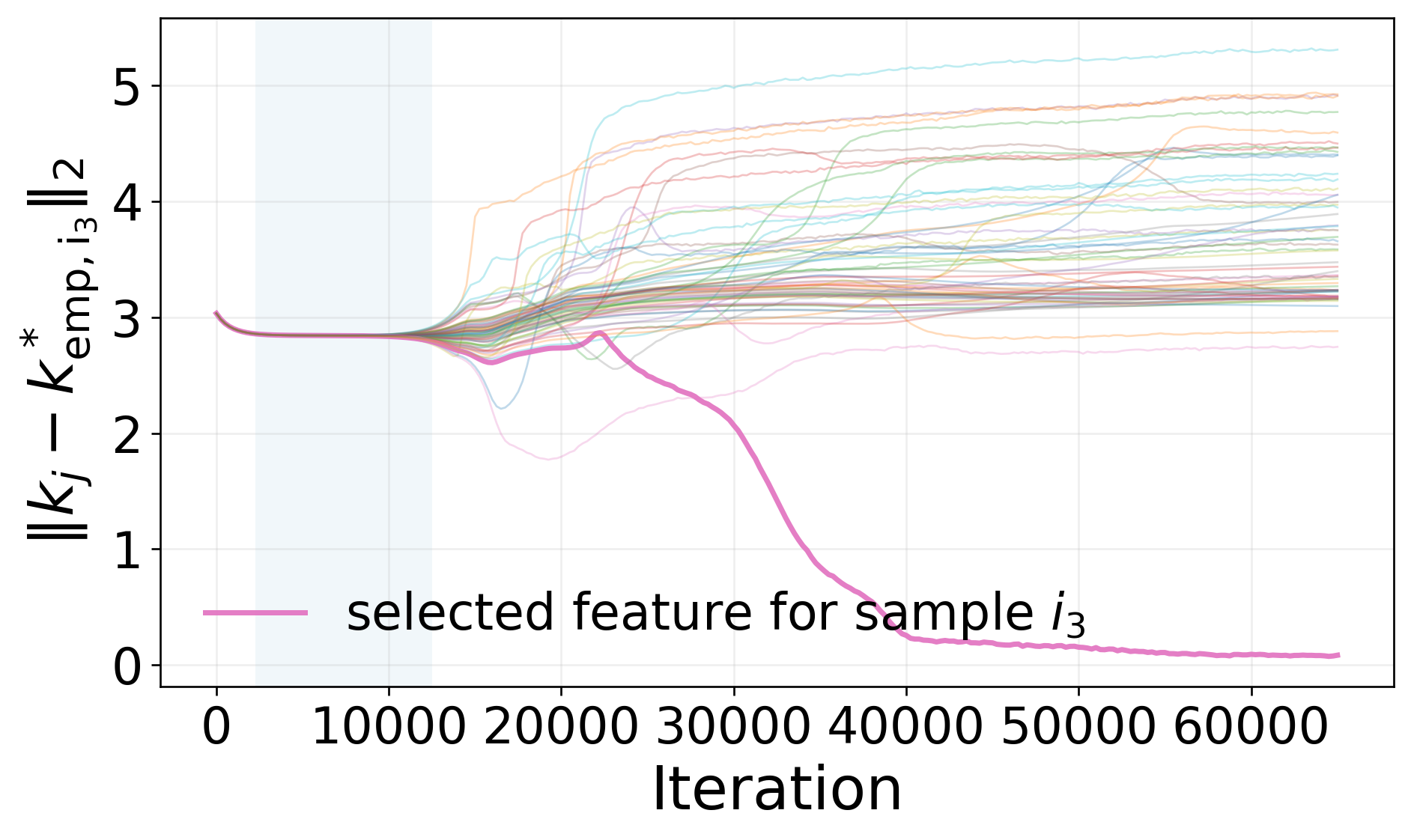}
        \caption{$\|k_j-k^\star_{\mathrm{emp},i_3}\|_2$}
        \label{fig:empirical-i3}        
    \end{subfigure}

    \begin{subfigure}[t]{0.32\textwidth}
        \centering
        \includegraphics[width=\linewidth]{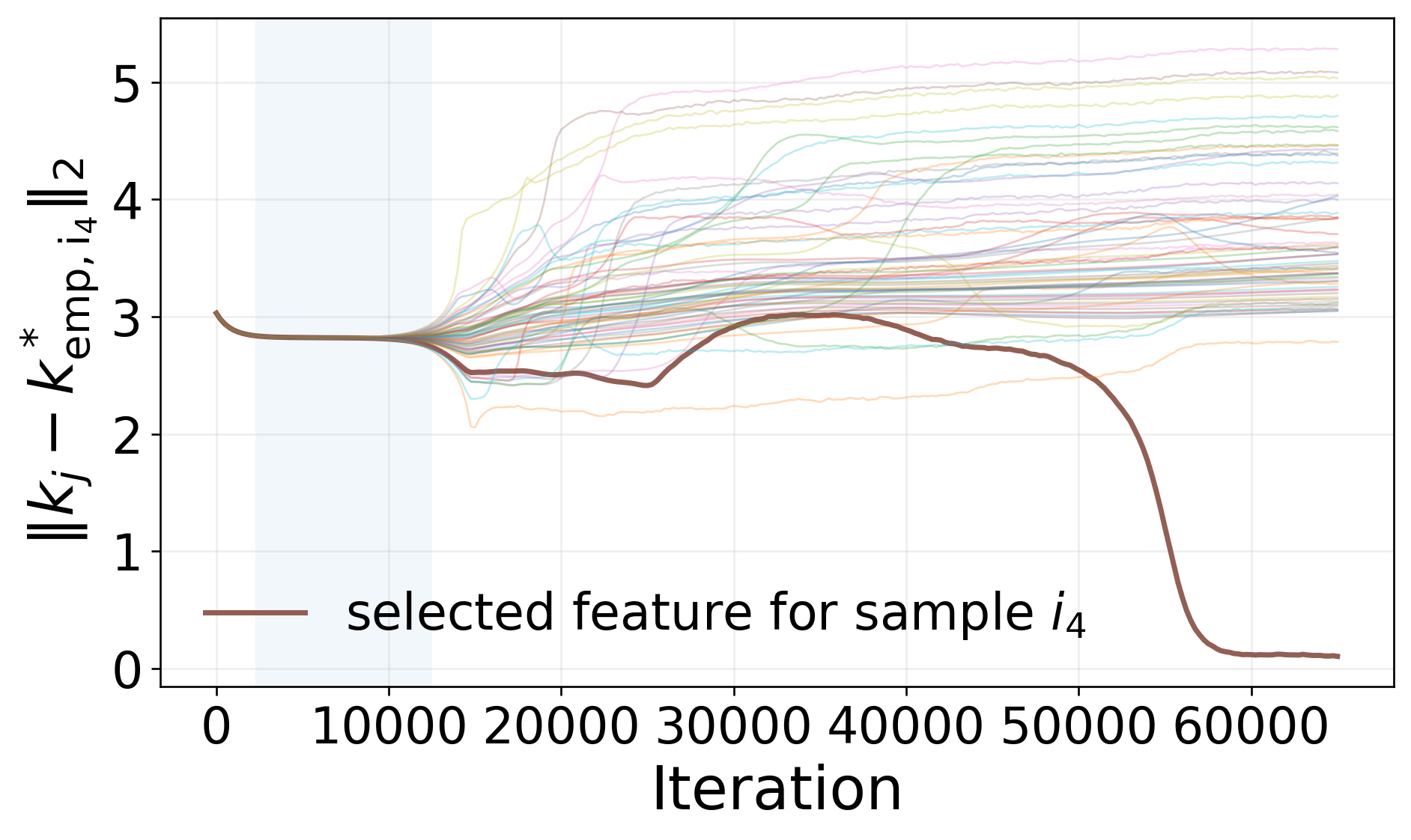}
        \caption{$\|k_j-k^\star_{\mathrm{emp},i_4}\|_2$}
        \label{fig:empirical-i4}
    \end{subfigure}
    \hfill
    \begin{subfigure}[t]{0.32\textwidth}
        \centering
        \includegraphics[width=\linewidth]{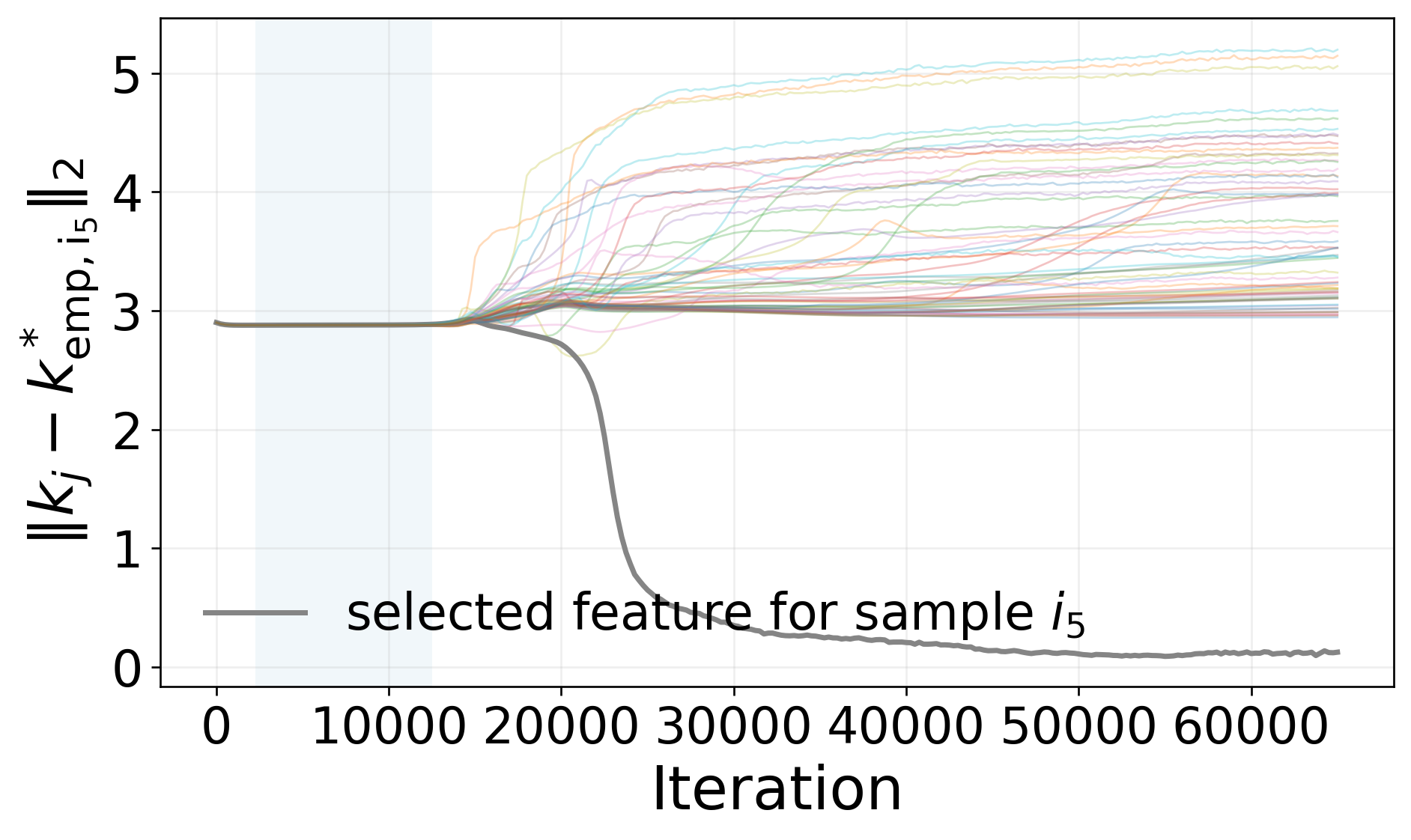}
        \caption{$\|k_j-k^\star_{\mathrm{emp},i_5}\|_2$}
        \label{fig:empirical-i5}
    \end{subfigure}
    \hfill
    \begin{subfigure}[t]{0.32\textwidth}
        \centering
        \includegraphics[width=\linewidth]{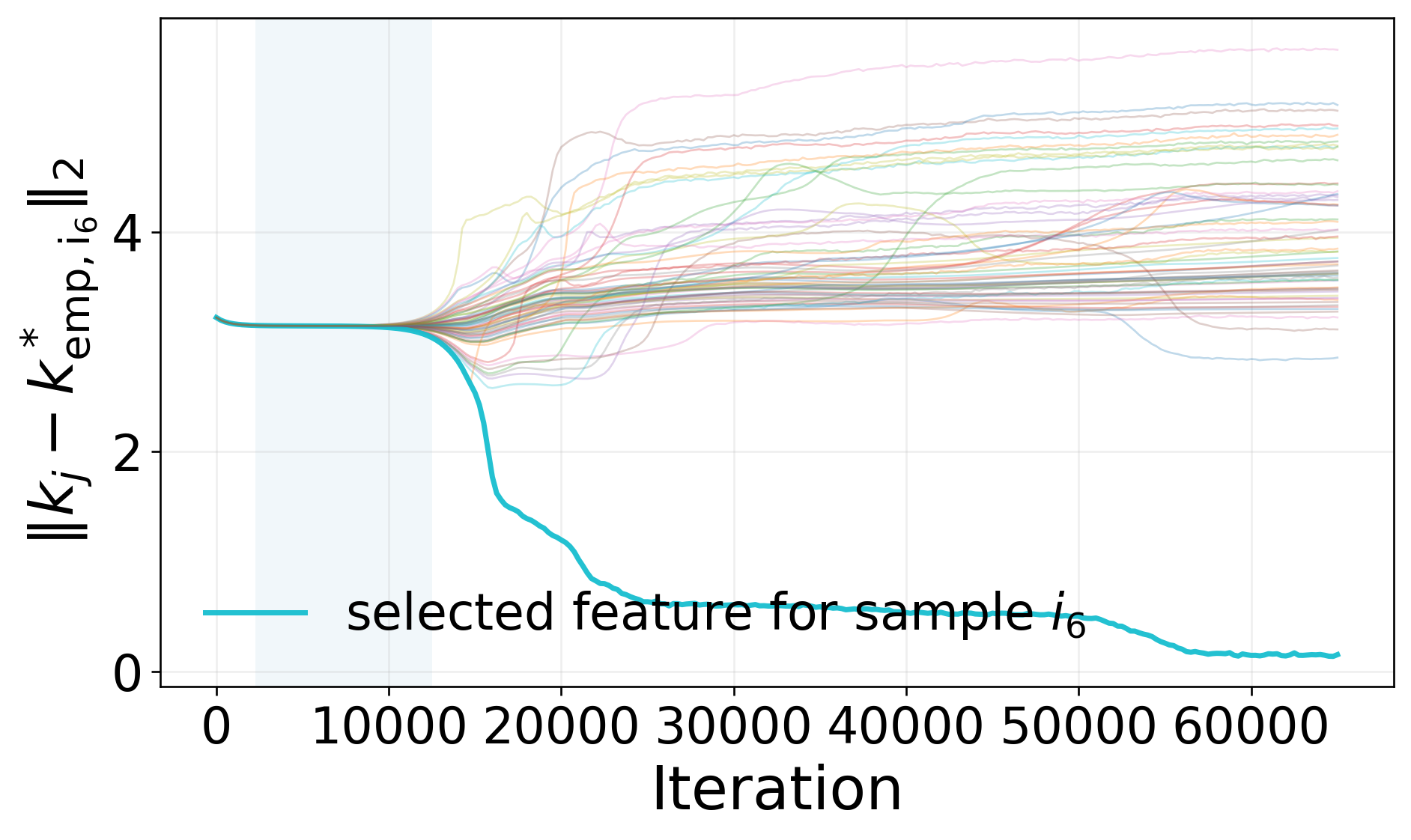}
        \caption{$\|k_j-k^\star_{\mathrm{emp},i_5}\|_2$}
        \label{fig:empirical-i6}        
    \end{subfigure}

    \caption{
        Training and test losses, the evolution of the distances
        $\|k_j-k^\star_{\mathrm{pop}}\|_2$ and the distance
        $\|k_j-k^\star_{\mathrm{emp},i}\|_2$ for six randomly selected samples $i_1$, $i_2$, $i_3$, $i_4$, $i_5$, and $i_6$.
    }
    \label{fig:results}
\end{figure*}

\noindent\textbf{Results.}
We first plot the training and test losses against the number of iterations in Figure \ref{fig:loss}. Both losses decrease during the early stage of training, and the test loss reaches its minimum around the population phase. As training continues, the training loss keeps decreasing while the test loss increases, showing the transition from good generalization to memorization predicted by Theorems~\ref{thm:stage-I-population} and~\ref{thm:stage-II-empirical}.

We next plot the learned scalar parameter $\lambda^{(r)}$ against the number of iterations in Figure \ref{fig:lambda}, together with the theoretical values $\lambda_{\rm pop}^{\star}$ and $\lambda_{\rm emp}^{\star}$. We observe that $\lambda^{(r)}$ first approaches $\lambda_{\rm pop}^{\star}$ and stays close to it during the population phase. With further training, $\lambda^{(r)}$ moves away from $\lambda_{\rm pop}^{\star}$ and gradually approaches $\lambda_{\rm emp}^{\star}$, consistent with the two stages characterized in our theory.

Finally, we plot the distances between the feature vectors and the population and empirical target features against the number of gradient-descent iterations. Figure \ref{fig:population} shows the distance $\|\bk_j^{(r)}-\bk_{{\rm pop}}^{\star}\|_2$ for all $j\in[m]$. During the population phase, the feature vectors condense into one group and concentrate near the population features, as predicted by Theorem~\ref{thm:stage-I-population}. To examine the subsequent specialization, Figures \ref{fig:empirical-i1}, \ref{fig:empirical-i2}, \ref{fig:empirical-i3}, \ref{fig:empirical-i4}, \ref{fig:empirical-i5} and \ref{fig:empirical-i6} plot $\|\bk_j^{(r)}-\bk_{{\rm emp},i}^{\star}\|_2$ for 6 randomly selected training samples $\bx_i$. For each sample, one feature separates from the others and becomes increasingly close to the corresponding empirical feature, illustrating the sample-specific feature specialization predicted by Theorem~\ref{thm:stage-II-empirical}.

\section{Conclusions and Limitations}

In this work, we study the generalization-to-memorization transition in diffusion models from the perspective of feature-learning dynamics. Focusing on a softmax network trained by gradient descent with a denoising score-matching objective over a nonzero-mean Gaussian, our analysis reveals two qualitatively different stages of feature learning. During the first stage, gradient descent induces \emph{feature condensation}: all trainable feature vectors concentrate around one direction aligned with the population mean. The resulting representation allows the network to approximate the population score, leading to vanishing excess test loss and good generalization. With continued training, the dynamics enter a \emph{feature specialization} stage, in which individual training samples acquire distinct aligned features. These specialized features enable the network to approximate the empirical score, driving the training loss to zero while the excess test loss remains at a constant order. These results provide theoretical insights into how learned features govern generalization and memorization in diffusion models. Our analysis is limited to a stylized setting with a simplified softmax network and a simple data model. A natural next step is to extend the analysis to more realistic network architectures and training settings, as well as to move beyond the single Gaussian.

\appendix

\section{Proof Structure}\label{app:proof_structure}
In this section, we provide a detailed structure of our proof.

\paragraph{Stage I.}
Motivated by the fact that adding the same vector to all $\bk_j$ leaves $\alpha_j(\bx)$ unchanged, we decompose $\bk_j=\bar\bk+\widetilde\bk_j$, where $\bar\bk=m^{-1}\sum_j\bk_j$. Then
\begin{equation}\label{eq:outline-decomposition}
\bm s_{\bm\theta}(\bx)=\lambda\bx+\bar\bk+\sum_j\alpha_j(\bx)\widetilde\bk_j,
\qquad \alpha_j(\bx)={e^{\widetilde\bk_j^\top\bx}/}{\sum_g e^{\widetilde\bk_g^\top\bx}}.
\end{equation}
Intuitively, to approximate the population score $-\bx/(\sigma^2+a^2\tau^2)+a\bmu/(\sigma^2+a^2\tau^2)$, we expect $\lambda\approx-(\sigma^2+a^2\tau^2)^{-1}$ and $\bar\bk\approx a\bmu/(\sigma^2+a^2\tau^2)$ while $\|\widetilde\bk_j\|$ remain small. By this intuition, we characterize the updates of $\lambda$, $\bar\bk$ and $\widetilde\bk_j$ when $\|\widetilde\bk_j\|$ is small in the following lemma.
\begin{lemma}\label{lem:outline-small}
Under Assumption~\ref{assumption:memorization}, there exist constants $c_1,c_2>0$ such that, for all sufficiently large $d$, with probability at least $1-c_2d^{-2}$, if $\sqrt d\max_j\|\widetilde\bk_j^{(r)}\|_2\le c_1$, then for every $j\in[m]$,
\begin{gather}
\Big|\lambda^{(r+1)}-\Big\{\lambda^{(r)}-2\eta\sigma^2\Big[\Big(\sigma^2+\frac{a^2\tr\widehat{\bm\Sigma}}d\Big)\lambda^{(r)}+1+\frac{a\bar\bx^\top\bar\bk^{(r)}}d\Big]\Big\}\Big|
\le\frac{c_2\eta}d\max_j\|\widetilde\bk_j^{(r)}\|_2^2,\label{eq:outline-lambda}\\
\Big\|\bar\bk^{(r+1)}-\Big\{\Big(1-\frac{2\eta\sigma^2}{dm}\Big)\bar\bk^{(r)}-\frac{2\eta\sigma^2a}{dm}\lambda^{(r)}\bar\bx\Big\}\Big\|_2
\le\frac{c_2\eta}{dm}\max_j\|\widetilde\bk_j^{(r)}\|_2^2,\label{eq:outline-mean}\\
\begin{aligned}
&\Big\|\widetilde\bk_j^{(r+1)}-\Big\{\Ib_d-\frac{4\eta\sigma^2}{dm}\Big[(1+\sigma^2\lambda^{(r)})\Ib_d+a^2\lambda^{(r)}\widehat{\bm\Sigma}
+\tfrac a2(\bar\bk^{(r)}\bar\bx^\top+\bar\bx\bar\bk^{(r)\top})\Big]\Big\}\widetilde\bk_j^{(r)}\Big\|_2\\
&\hspace{15mm}\le\frac{c_2\eta}{m\sqrt d}(1+|\lambda^{(r)}|+\|\bar\bk^{(r)}\|_2)\max_g\|\widetilde\bk_g^{(r)}\|_2^2.
\end{aligned}\label{eq:outline-differences}
\end{gather}
\end{lemma}
Lemma~\ref{lem:outline-small} gives two important observations. First, the updates of $\bar\bk$ and $\widetilde\bk_j$ in \eqref{eq:outline-mean}--\eqref{eq:outline-differences} contain an additional factor $1/(dm)$ compared with \eqref{eq:outline-lambda}, suggesting that $\lambda$ evolves on a much faster track. Second, if $\|\widetilde\bk_j\|$ remains small, \eqref{eq:outline-lambda}--\eqref{eq:outline-mean} suggest contraction toward $-(\sigma^2+a^2\tau^2)^{-1}$ for $\lambda$ and $a\bmu/(\sigma^2+a^2\tau^2)$ for $\bar\bk$. With these two observations, we first establish the faster convergence of $\lambda$.
\begin{lemma}\label{lem:outline-fast}
Under Assumption~\ref{assumption:memorization}, for all sufficiently large $d$, with probability at least $1-c_3d^{-2}$, there is an integer $0\le T_\lambda\le c_3\eta^{-1}\log d$ such that
\begin{equation}\label{eq:outline-fast}
\sup_{0\le r\le T_\lambda}\left(\|\bar\bk^{(r)}\|_2+\max_j\|\widetilde\bk_j^{(r)}\|_2\right)\le c_3d^{-\gamma-1/2},\qquad
\left|\lambda^{(T_\lambda)}+\frac1{\sigma^2+a^2\tau^2}\right|\le c_3/d.
\end{equation}
\end{lemma}
Lemma~\ref{lem:outline-fast} shows the faster convergence of $\lambda$. For the longer convergence of $\bar\bk$, we prove $\|\widetilde\bk_j\|$ remains small by bounding products of the matrices in \eqref{eq:outline-differences} and controling the errors (Lemma~\ref{lem:population-time}). The next lemma summaries the result.

\begin{lemma}\label{lem:outline-pop}
Under Assumption~\ref{assumption:memorization}, for all sufficiently large $d$, with probability at least $1-c_4d^{-2}$, there is an integer $T_{\rm pop}$ with $0<T_{\rm pop}-T_\lambda\le c_4(dm/\eta)(n/d)^{1/4}$ such that
\begin{gather}
\sup_{0\le r\le T_{\rm pop}}\max_j\|\widetilde\bk_j^{(r)}\|_2\le c_4d^{-\gamma-1/2},\nonumber\\
\left|\lambda^{(T_{\rm pop})}+\frac1{\sigma^2+a^2\tau^2}\right|\le c_4/d,\quad
\left\|\bar\bk^{(T_{\rm pop})}-\frac{a\bmu}{\sigma^2+a^2\tau^2}\right\|_2\le c_4(d/n)^{1/2}.
\label{eq:outline-pop}
\end{gather}
\end{lemma}
Lemma~\ref{lem:outline-pop} and \eqref{eq:outline-decomposition} show that $\bm s_{\bm\theta^{(T_{\rm pop})}}(\bx)$ approximates the population score for $\|\bx\|_2\lesssim\sqrt d$.

\paragraph{Stage II.}
The small $\widetilde\bk_j$ left after $T_{\rm pop}$ can subsequently grow. To motivate this,
at $T_{\rm pop}$, omitting the error in \eqref{eq:outline-differences}, it can be shown that
\begin{equation}\label{eq:outline-growth-matrix}
\widetilde\bk_j^{(T_{\rm pop}+1)}
\approx\left[\Ib_d+\frac{4\eta\sigma^2a^2}{dm(\sigma^2+a^2\tau^2)}
\left(\widehat{\bm\Sigma}-\bar\bx\bar\bx^\top-\frac{\tr(\widehat{\bm\Sigma}-\bar\bx\bar\bx^\top)}d\Ib_d\right)\right]\widetilde\bk_j^{(T_{\rm pop})}.
\end{equation}
The matrix in \eqref{eq:outline-growth-matrix} has eigenvalues greater than one along eigenvectors of $\widehat{\bm\Sigma}-\bar\bx\bar\bx^\top$ whose eigenvalues exceed $d^{-1}\tr(\widehat{\bm\Sigma}-\bar\bx\bar\bx^\top)$.
To characterize the growth, we define auxiliary sequences
$(\lambda_*^{(r)},\bar\bk_*^{(r)},\widetilde\bk_{j,*}^{(r)})_{r\ge0}$
by $(\lambda_*^{(0)},\bar\bk_*^{(0)},\widetilde\bk_{j,*}^{(0)})=(0,\bm0,\bk_j^{(0)})$
and \eqref{eq:outline-lambda}--\eqref{eq:outline-differences},
with $\lambda,\bar\bk,\widetilde\bk_j$ replaced by
$\lambda_*,\bar\bk_*,\widetilde\bk_{j,*}$ and all three right-hand sides set to zero.
Thanks to the introduction of these auxiliary sequences, we can characterize the separation of $\tilde \bk_j$ in the following lemma.

\begin{lemma}\label{lem:outline-linear}
Under Assumption~\ref{assumption:memorization}, for all sufficiently large $d$, with probability at least $1-c_5d^{-2}$, there exist a finite integer $T_0>T_{\rm pop}$, and nonempty, pairwise disjoint sets $\mathcal P_i\subset[m]$, $i\in[n]$, such that
\begin{gather}
\max_{0\le r\le T_0,\;j\in[m]}\|\widetilde\bk_j^{(r)}-\widetilde\bk_{j,*}^{(r)}\|_2=o(d^{-1/2}),\label{eq:outline-linear}\\
a(\bx_i-\bar\bx)^\top\widetilde\bk_j^{(T_0)}=(\tfrac12+o(1))\log(n/d),\quad
\max_{i'\ne i}|a(\bx_{i'}-\bar\bx)^\top\widetilde\bk_j^{(T_0)}|=o(\log(n/d))\quad(j\in\mathcal P_i).
\label{eq:outline-candidates}
\end{gather}
\end{lemma}
Lemma~\ref{lem:outline-linear} gives a nonempty feature set $\mathcal P_i$ for every sample. 
We further show that $a(\bx_i-\bar\bx)^\top\widetilde\bk_j$ grows from order $\log(n/d)$ to order $\log d$ for at least one $j\in\mathcal P_i$ for each $i$.
\begin{lemma}\label{lem:outline-first}
Under Assumption~\ref{assumption:memorization}, for all sufficiently large $d$, with probability at least $1-c_6d^{-2}$, the times
$
T_i^\circ:=\inf\{r\in\mathbb Z_{\ge T_0}:\max_{j\in\mathcal P_i}a(\bx_i-\bar\bx)^\top\widetilde\bk_j^{(r)}\ge c_6\log d\},$ $ T_*^\circ:=\min_iT_i^\circ
$
satisfy $T_0<T_*^\circ<\infty$. For integers $T_0\le r\le T_*^\circ$, $i\in[n]$ and $j\in\mathcal P_i$,
\begin{align}
&\widetilde\bk_j^{(r)}=\widetilde\bk_{j,*}^{(r)}+\frac{2a\eta\sigma^2}{dmn}\sum_{s=T_0}^{r-1}(-\lambda^{(s)})(\bx_i-\bar\bx)(1+a(\bx_i-\bar\bx)^\top\widetilde\bk_j^{(s)})e^{a(\bx_i-\bar\bx)^\top\widetilde\bk_j^{(s)}}+o(d^{-1/2}),\notag\\
&\min_i\max_{j\in\mathcal P_i}a(\bx_i-\bar\bx)^\top\widetilde\bk_j^{(T_*^\circ)}\ge\tfrac14\log d.\label{eq:outline-first-all}
\end{align}
For $j\notin\bigcup_i\mathcal P_i$ and $T_0\le r\le T_*^\circ$, $\widetilde\bk_j^{(r)}=\widetilde\bk_{j,*}^{(r)}+o(d^{-1/2})$.
\end{lemma}
Lemma \ref{lem:outline-first} provides the self enforce mechanism of $\widetilde\bk_j$ with $j\in\mathcal P_i$. For every $i$, \eqref{eq:outline-first-all} supplies $j\in\mathcal P_i$ with order $\log d$. It remains to distinguish $j,j'\in\mathcal P_i$ with nearly equal $a(\bx_i-\bar\bx)^\top\widetilde\bk_j$ and $a(\bx_i-\bar\bx)^\top\widetilde\bk_{j'}$.

\begin{lemma}\label{lem:outline-selection}
Under Assumption~\ref{assumption:memorization}, for all sufficiently large $d$, with probability at least $1-c_7d^{-2}$, all $T_i^\circ$ are finite. For $i\in[n]$ and $j\in\mathcal P_i$ with $a(\bx_i-\bar\bx)^\top\widetilde\bk_j^{(T_*^\circ)}\ge\frac14\log d$ and integers $T_*^\circ\le r<r'\le T_i^\circ$,
\begin{equation}\label{eq:outline-selection-growth}
a(\bx_i-\bar\bx)^\top(\widetilde\bk_j^{(r')}-\widetilde\bk_j^{(r)})
=\Theta\!\left(\frac\eta{mn}\sum_{s=r}^{r'-1}(1+a(\bx_i-\bar\bx)^\top\widetilde\bk_j^{(s)})e^{a(\bx_i-\bar\bx)^\top\widetilde\bk_j^{(s)}}\right)+o(1).
\end{equation}
There are distinct $j_i\in\mathcal P_i$ such that
\begin{equation}\label{eq:outline-selection-gap}
a(\bx_i-\bar\bx)^\top(\widetilde\bk_{j_i}^{(T_i^\circ)}-\widetilde\bk_{j'}^{(T_i^\circ)})\ge\log d\qquad(j'\in\mathcal P_i\setminus\{j_i\}).
\end{equation}
Moreover, for $j\in\mathcal P_i$, $T_*^\circ\le r<T_i^\circ$ and $i'\in[n]$,
$a(\bx_{i'}-\bar\bx)^\top(\widetilde\bk_j^{(r)}-\widetilde\bk_j^{(T_*^\circ)})=o(1)$ if $i'\ne i$ or $a(\bx_i-\bar\bx)^\top\widetilde\bk_j^{(T_*^\circ)}<\frac14\log d$.
For $j\notin\bigcup_i\mathcal P_i$ and $T_*^\circ\le r\le T_i^\circ$, $a(\bx_{i'}-\bar\bx)^\top(\widetilde\bk_j^{(r)}-\widetilde\bk_j^{(T_*^\circ)})=o(1)$.
\end{lemma}
Establishing these results is highly nontrivial because of two
main difficulties.
First, the times $T_i^\circ$ need not coincide, so we must control
the effect of $\bk_{j_{i'}}$ on the updates of $\bk_j$,
$j\in\mathcal P_i$, when $T_{i'}^\circ<T_i^\circ$.
Second, \eqref{eq:outline-selection-growth} does not exclude
nearly equal values of
$a(\bx_i-\bar\bx)^\top\widetilde\bk_j^{(T_i^\circ)}$
for different $j\in\mathcal P_i$.
Consequently, this estimate alone does not show that there are
distinct indices $j_i\in\mathcal P_i$ for which
$a(\bx_i-\bar\bx)^\top
(\widetilde\bk_{j_i}^{(T_i^\circ)}
-\widetilde\bk_{j'}^{(T_i^\circ)})\ge\log d$
for every $j'\in\mathcal P_i\setminus\{j_i\}$.

To control the asynchronous effect when $T_{i'}^\circ<T_i^\circ$,
we develop Gaussian comparison to bound the effect of
$\bk_{j_{i'}}$ on the gradient of the loss for $\bx_i$
with respect to $\bk_j$, $j\in\mathcal P_i$.
An integral comparison bounds the cumulative contribution
of the loss for $\bx_{i'}$ to the updates of $\bk_j$ over
$T_{i'}^\circ\le r<T_i^\circ$.
These arguments give the additive $o(1)$ error in
\eqref{eq:outline-selection-growth} (Lemma~\ref{lem:s2-unhit-gd}).
For the second difficulty, we develop a continuous reference
flow and a perturbation argument to quantify how a small
change in $\bk_j^{(0)}$ is amplified in
$a(\bx_i-\bar\bx)^\top\widetilde\bk_j$.
This argument yields a Gaussian anti-concentration bound:
with high probability, when
$\max_{j\in\mathcal P_i}
a(\bx_i-\bar\bx)^\top\widetilde\bk_j$
first reaches $c_6\log d$, the maximum exceeds every other
value by at least $2\log d$
(Lemma~\ref{lem:s2-reference-winners}).
The $o(1)$ comparison error between the reference flow and GD
then gives \eqref{eq:outline-selection-gap}
(Lemma~\ref{lem:s2-gd-hit-transfer}).

We further prove $a\bx_i^\top(\bk_{j_i}-\bk_{j'})\gtrsim d$ for every $j'\ne j_i$.

\begin{lemma}\label{lem:outline-amplification}
Under Assumption~\ref{assumption:memorization}, for all sufficiently large $d$, with probability at least $1-c_8d^{-2}$, the times
$
T_i:=\inf\{r\in\mathbb Z_{\ge T_i^\circ}:a\bx_i^\top\widetilde\bk_{j_i}^{(r)}\ge d/c_8\},$ $T_{\rm margin}:=\max_iT_i
$
are finite. For each $i\in[n]$ and integer $T_i^\circ\le r<T_i$,
\begin{equation}\label{eq:outline-amplification}
a\bx_i^\top(\widetilde\bk_{j_i}^{(r+1)}-\widetilde\bk_{j_i}^{(r)})
\ge\frac{\eta}{c_8n}\E_{\bxi}\alpha_{j_i}(a\bx_i+\sigma\bxi)>0,
\end{equation}
where $\alpha_{j_i}$ is evaluated at $\bm\theta^{(r)}$. For $T_i\le r<T_{\rm margin}$,
\begin{gather}
\bk_{j_i}^{(r+1)}=\bk_{j_i}^{(r)}-\frac{2\eta\sigma^2}{dn}(\bk_{j_i}^{(r)}+a\lambda^{(r)}\bx_i)+o(\eta/d^3),\quad
\min_{j'\ne j_i}a\bx_i^\top(\bk_{j_i}^{(r)}-\bk_{j'}^{(r)})\ge\frac d{4c_8}.\label{eq:outline-margin}
\end{gather}
\end{lemma}
 The gaps of order $d$ and $\log m=o(d)$ gives $\E_{\bxi}\alpha_{j_i}(a\bx_i+\sigma\bxi)\approx1$. The updates then approximate GD on
$
(1+\sigma^2\lambda)^2+\frac{\sigma^2}{dn}\sum_i\|\bk_{j_i}+a\lambda\bx_i\|_2^2.
$
Its minimizer is $\lambda=-\sigma^{-2}$, $\bk_{j_i}=a\sigma^{-2}\bx_i$. Then we have the following lemma.
\begin{lemma}\label{lem:outline-emp}
Under Assumption~\ref{assumption:memorization}, for all sufficiently large $d$, with probability at least $1-c_9d^{-2}$, there is an integer $T_{\rm emp}$ with $T_{\rm emp}-T_{\rm pop}\le(m/\eta)d^{1+o(1)}$ such that, for every $T_{\rm emp}\le r\le T_{\rm emp}+\left\lfloor{\exp({c_{9}d}})/{2\eta}\right\rfloor$, every $i\in[n]$,
\begin{equation}\label{eq:outline-emp}
\|\bk_{j_i}^{(r)}-a\sigma^{-2}\bx_i\|_2\le e^{-d/c_{10}},\qquad
|\lambda^{(r)}+\sigma^{-2}|+\mathcal L_{\rm train}(\bm\theta^{(r)})\le e^{-d/c_{10}}.
\end{equation}
\end{lemma}

\section{Proof of Theorem \ref{thm:stage-I-population}}\label{app:stage-I-population-proof}
We write
\[
\bar\bk^{(r)}=\frac1m\sum_{j=1}^m\bk_j^{(r)},
\qquad
\widetilde\bk_j^{(r)}=\bk_j^{(r)}-\bar\bk^{(r)},
\]
and use throughout
\[
\bar\bx:=\frac1n\sum_{i=1}^n\bx_i,
\qquad
\widehat{\bm{\Sigma}}:=\frac1n\sum_{i=1}^n\bx_i\bx_i^\top.
\]

All constants $c_1,c_2,\ldots$ throughout the proof depend only on $a$ and $\sigma$ and standard constant absorption is used.
They do not absorb any dependence on
$m,n,d,\omega_0,\|\bmu\|_2,\tau$, or $\eta$.

\begin{lemma}
\label{lem:concentration}
Under Assumption~\ref{assumption}, for some constants $c_1,c_2,c_3>0$
and all sufficiently large $d$, with probability at least
$
1-c_1e^{-c_2d}-c_1d^{-2},
$
the following estimates hold simultaneously:
\begin{align}
\|\bar\bx-\bmu\|_2
&\le c_3\tau\sqrt{\frac dn},
\label{eq:conc-mean}\\
\left\|
\widehat{\bm{\Sigma}}-\bar\bx\bar\bx^\top-\tau^2\Ib_d
\right\|_{\op}
&\le c_3\tau^2\sqrt{\frac dn},
\label{eq:conc-centered-cov}\\
\left|
\frac1d\tr(\widehat{\bm{\Sigma}}-\bar\bx\bar\bx^\top)-\tau^2
\right|
&\le c_3\tau^2\sqrt{\frac{\log d}{dn}},
\label{eq:conc-centered-trace}\\
\max_{i\in[n]}\|\bx_i\|_2
&\le
\|\bmu\|_2+c_3\tau\left(\sqrt d+\sqrt{\log n}\right),
\label{eq:conc-max-x}\\
\|\bar\bk^{(0)}\|_2
&\le c_3\frac{\omega_0}{\sqrt m},
\label{eq:conc-kmean}\\
\max_{j\in[m]}\|\widetilde\bk_j^{(0)}\|_2
&\le
c_3\omega_0
\left(1+\sqrt{\frac{\log m}{d}}\right).
\label{eq:conc-centered-init}
\end{align}
\end{lemma}

\begin{proof}
Since
\begin{align}
\bar\bx-\bmu
&=\frac{\tau}{n}\sum_{i=1}^n\bz_i
\sim
\mathcal N\!\left(\bm{0},\frac{\tau^2}{n}\Ib_d\right).
\label{eq:conc-mean-distribution}
\end{align}
Moreover,
\begin{align}
\Pp\!\left(\|\bxi\|_2>\sqrt d+\sqrt{2t}\right)
&\le e^{-t},
\qquad t>0,
\label{eq:conc-gaussian-norm}
\end{align}
Applying \eqref{eq:conc-gaussian-norm} to
\eqref{eq:conc-mean-distribution} with $t=d$ gives
$
\|\bar\bx-\bmu\|_2
\le
\tau\sqrt{\frac dn}\left(1+\sqrt2\right)
\le c_3\tau\sqrt{\frac dn}
$
with probability at least $1-e^{-d}$.  This proves
\eqref{eq:conc-mean}.
Gaussian orthogonal invariance gives
\begin{align}
\frac1{\tau^2}\sum_{i=1}^n
(\bx_i-\bar\bx)(\bx_i-\bar\bx)^\top
&\sim W_d(n-1,\Ib_d).
\label{eq:conc-wishart}
\end{align}
Applying the Gaussian singular-value bounds to \eqref{eq:conc-wishart}
gives, with probability at least $1-2e^{-c_2d}$,
\begin{align}
&\left\|
\frac1n\sum_{i=1}^n
\frac{(\bx_i-\bar\bx)(\bx_i-\bar\bx)^\top}{\tau^2}
-\frac{n-1}{n}\Ib_d
\right\|_{\op}
\le
c_3\left(\sqrt{\frac dn}+\frac dn\right).
\label{eq:conc-wishart-op}
\end{align}
Applying \eqref{eq:conc-wishart-op} and
$\left|1-(n-1)/n\right|=1/n\le d/n$ gives
\begin{align}
\left\|
\widehat{\bm{\Sigma}}-\bar\bx\bar\bx^\top-\tau^2\Ib_d
\right\|_{\op}
&\le
c_3\tau^2\left(\sqrt{\frac dn}+\frac dn\right).
\label{eq:conc-centered-cov-unsimplified}
\end{align}
Apply \eqref{eq:conc-centered-cov-unsimplified} with $d/n\le\sqrt{d/n}$:
\begin{align*}
\left\|
\widehat{\bm{\Sigma}}-\bar\bx\bar\bx^\top-\tau^2\Ib_d
\right\|_{\op}
&\le c_3\tau^2\sqrt{\frac dn},
\end{align*}
which is \eqref{eq:conc-centered-cov} after increasing $c_3$ if necessary.
Moreover,
\begin{align}
\frac1{\tau^2}\sum_{i=1}^n\|\bx_i-\bar\bx\|_2^2
&\sim\chi^2_{d(n-1)}.
\label{eq:conc-centered-trace-law}
\end{align}
The chi-square tail bound gives, for every $t>0$,
\begin{align}
\Pp\!\left(
\left|
\frac1{\tau^2}\sum_{i=1}^n\|\bx_i-\bar\bx\|_2^2-d(n-1)
\right|
>2\sqrt{d(n-1)t}+2t
\right)
&\le2e^{-t}.
\label{eq:conc-chi-square}
\end{align}
Applying \eqref{eq:conc-chi-square} to
\eqref{eq:conc-centered-trace-law} with $t=3\log d$ gives, with probability at least $1-2d^{-3}$,
\begin{align}
\left|
\frac1{dn}\sum_{i=1}^n\|\bx_i-\bar\bx\|_2^2
-\tau^2\frac{n-1}{n}
\right|
&\le
c_3\tau^2
\left(
\sqrt{\frac{\log d}{dn}}+\frac{\log d}{dn}
\right).
\label{eq:conc-centered-trace-unsimplified}
\end{align}
Since $n>d$ and $d$ is sufficiently large,
\begin{align}
\frac1n+\frac{\log d}{dn}
&\le
2\sqrt{\frac{\log d}{dn}}.
\label{eq:conc-trace-domination}
\end{align}
Applying \eqref{eq:conc-centered-trace-unsimplified} and
\eqref{eq:conc-trace-domination} gives
\begin{align*}
\left|
\frac1d\tr(\widehat{\bm{\Sigma}}-\bar\bx\bar\bx^\top)-\tau^2
\right|
&\le
\left|
\frac1{dn}\sum_{i=1}^n\|\bx_i-\bar\bx\|_2^2
-\tau^2\frac{n-1}{n}
\right|+\frac{\tau^2}{n}
\notag\\
&\le
c_3\tau^2\left(
\sqrt{\frac{\log d}{dn}}+
\frac{\log d}{dn}+
\frac1n
\right)
\le
c_3\tau^2\sqrt{\frac{\log d}{dn}},
\end{align*}
which is \eqref{eq:conc-centered-trace} after increasing $c_3$ if necessary.
Applying \eqref{eq:conc-gaussian-norm} to each $\bz_i$ with
$t=3\log n$ gives
\begin{align}
\Pp\!\left(
\|\bz_i\|_2>\sqrt d+\sqrt{6\log n}
\right)&\le n^{-3}.
\label{eq:conc-single-sample-tail}
\end{align}
Applying a union bound to \eqref{eq:conc-single-sample-tail} over $i\in[n]$ and
$\bx_i=\bmu+\tau\bz_i$ give, with probability at least $1-n^{-2}$,
$
\max_{i\in[n]}\|\bx_i\|_2
\le
\|\bmu\|_2+c_3\tau\left(\sqrt d+\sqrt{\log n}\right),
$
which is \eqref{eq:conc-max-x}.
Since
\begin{align}
\bar\bk^{(0)}
&\sim
\mathcal N\!\left(\bm{0},\frac{\omega_0^2}{dm}\Ib_d\right).
\label{eq:conc-kmean-distribution}
\end{align}
Applying \eqref{eq:conc-gaussian-norm} to
\eqref{eq:conc-kmean-distribution} with $t=d$ gives, outside an event
of probability at most $e^{-d}$,
$
\|\bar\bk^{(0)}\|_2
\le c_3\frac{\omega_0}{\sqrt m},
$
which is \eqref{eq:conc-kmean}.  Applying
\eqref{eq:conc-gaussian-norm} to
$\sqrt d\,\bk_j^{(0)}/\omega_0$ with $t=3\log m$ and taking a union bound
over $j\in[m]$ gives, with probability at least $1-m^{-2}$,
\begin{align}
\max_{j\in[m]}\|\bk_j^{(0)}\|_2
&\le
c_3\omega_0\left(1+\sqrt{\frac{\log m}{d}}\right).
\label{eq:conc-kmax}
\end{align}
Applying \eqref{eq:conc-kmean} and \eqref{eq:conc-kmax} gives
$
\max_{j\in[m]}\|\widetilde\bk_j^{(0)}\|_2
\le
c_3\omega_0\left(1+\sqrt{\frac{\log m}{d}}\right),
$
which is \eqref{eq:conc-centered-init} after increasing $c_3$ if necessary. Applying \eqref{eq:conc-mean} and \eqref{eq:conc-centered-cov} gives, for
all sufficiently large $d$,
\begin{align}
\|\widehat{\bm{\Sigma}}\|_{\op}
&\le
\left\|\widehat{\bm{\Sigma}}-\bar\bx\bar\bx^\top-\tau^2\Ib_d\right\|_{\op}
+\tau^2+\|\bar\bx\|_2^2
\le
c_3\tau^2\sqrt{\frac dn}
+\tau^2+
\left(\|\bmu\|_2+c_3\tau\sqrt{\frac dn}\right)^2
\le c_3.
\label{eq:conc-op-bound}
\end{align}
Applying \eqref{eq:conc-max-x} and \eqref{eq:conc-centered-init}, followed
by $\|\bmu\|_2\le1$ and $\tau\le1$, gives
\begin{align}
&\max_{j\in[m]}\|\widetilde\bk_j^{(0)}\|_2
\left[a\max_{i\in[n]}\|\bx_i\|_2+\sigma\right]
\le
c_3\omega_0\sqrt d
\left(1+\sqrt{\frac{\log m}{d}}\right)
\left(1+\sqrt{\frac{\log n}{d}}\right).
\label{eq:conc-initial-logit}
\end{align}
By Assumption~\ref{assumption}, the right-hand side of
\eqref{eq:conc-initial-logit} converges to zero.  Decreasing $c_2$ if necessary
so that $c_2\le1$, and using $m>n>d$, gives
$
e^{-d}+2e^{-c_2d}+2d^{-3}+n^{-2}+e^{-d}+m^{-2}
\le c_1e^{-c_2d}+c_1d^{-2}
$
for all sufficiently large $d$.  This proves the lemma.
\end{proof}

\begin{lemma}\label{lem:loss-decomposition}
Under Assumption~\ref{assumption}, for every measurable vector field
$\bm s:\mathbb R^d\to\mathbb R^d$ with finite second moment under
$p_{\rm pop}$ and $p_{\rm emp}$,
\begin{align}
 \mathcal L_{\rm test}(\bm s)
 &=\mathcal L_{\rm test}^{\star}
  +\frac{\sigma^2}{d}\E_{\bx\sim P_0,\bxi}
   \|\bm s(a\bx+\sigma\bxi)
       -\nabla\log p_{\rm pop}(a\bx+\sigma\bxi)\|_2^2,
 \label{eq:test-dsm-identity}\\
 \mathcal L_{\rm train}(\bm s)
 &=\mathcal L_{\rm train}^{\star}
  +\frac{\sigma^2}{dn}\sum_{i=1}^n\E_{\bxi}
   \|\bm s(a\bx_i+\sigma\bxi)
       -\nabla\log p_{\rm emp}(a\bx_i+\sigma\bxi)\|_2^2,
 \label{eq:train-dsm-identity}
\end{align}
where
\[
\begin{aligned}
 \mathcal L_{\rm test}^{\star}
 &:=\frac1d\E_{\bx\sim P_0,\bxi}
       \|\sigma\nabla\log p_{\rm pop}(a\bx+\sigma\bxi)+\bxi\|_2^2,\\
 \mathcal L_{\rm train}^{\star}
 &:=\frac1{dn}\sum_{i=1}^n\E_{\bxi}
       \|\sigma\nabla\log p_{\rm emp}(a\bx_i+\sigma\bxi)+\bxi\|_2^2.
\end{aligned}
\]
The minimizers are $\nabla\log p_{\rm pop}$ and
$\nabla\log p_{\rm emp}$, uniquely up to equality almost everywhere
under $p_{\rm pop}$ and $p_{\rm emp}$, respectively. Moreover,
\begin{equation}\label{eq:test-optimal-loss}
 \mathcal L_{\rm test}^{\star}
 =\frac{a^2\tau^2}{\sigma^2+a^2\tau^2}.
\end{equation}
For all sufficiently large $d$, with probability at least
$1-c_1e^{-c_2d}$ over the samples,
\begin{equation}\label{eq:train-optimal-loss}
 0\le\mathcal L_{\rm train}^{\star}
 \le\frac{a^2\tau^2}{\sigma^2}
       \exp\!\left(-\frac{a^2\tau^2d}{16\sigma^2}\right)
 \le\frac{a^2}{\sigma^2}
       \exp\!\left(-\frac{a^2d}{16\sigma^2C_0^2}\right).
\end{equation}
\end{lemma}

\begin{proof}
Differentiating the Gaussian densities \begin{align*}
 p_{\rm pop}(\bm y)
 &=\frac{\exp\{-\|\bm y-a\bmu\|_2^2/[2(\sigma^2+a^2\tau^2)]\}}
         {[2\pi(\sigma^2+a^2\tau^2)]^{d/2}},\notag\\
 p_{\rm emp}(\bm y)
 &=\frac1n\sum_{i=1}^n
   \frac{\exp\{-\|\bm y-a\bx_i\|_2^2/(2\sigma^2)\}}
        {(2\pi\sigma^2)^{d/2}}.
\end{align*}
gives
\begin{align}
 \nabla\log p_{\rm pop}(a\bx+\sigma\bxi)
 &=-\frac1\sigma\E[\bxi\mid a\bx+\sigma\bxi],
 \label{eq:loss-conditional-score}\\
 \frac1n\sum_{i=1}^n
 \frac{e^{-\|\bm y-a\bx_i\|_2^2/(2\sigma^2)}}{(2\pi\sigma^2)^{d/2}}
 \left[\sigma\nabla\log p_{\rm emp}(\bm y)
              +\frac{\bm y-a\bx_i}\sigma\right]
 &=\bm0\qquad(\bm y\in\mathbb R^d).
 \label{eq:loss-empirical-orthogonality}
\end{align}
Conditioning on $a\bx+\sigma\bxi$ in
\eqref{eq:loss-conditional-score}, and integrating
\eqref{eq:loss-empirical-orthogonality} against
$\bm s(\bm y)-\nabla\log p_{\rm emp}(\bm y)$, yields
\begin{align}
 &\E_{\bx\sim P_0,\bxi}
 \left\langle\bm s(a\bx+\sigma\bxi)
                  -\nabla\log p_{\rm pop}(a\bx+\sigma\bxi),
          \sigma\nabla\log p_{\rm pop}(a\bx+\sigma\bxi)+\bxi\right\rangle=0,
 \notag\\
 &\frac1n\sum_i\E_{\bxi}
 \left\langle\bm s(a\bx_i+\sigma\bxi)
                  -\nabla\log p_{\rm emp}(a\bx_i+\sigma\bxi),
          \sigma\nabla\log p_{\rm emp}(a\bx_i+\sigma\bxi)+\bxi\right\rangle=0.
 \label{eq:loss-orthogonality}
\end{align}
Expanding the squares in the two losses and using
\eqref{eq:loss-orthogonality} proves
\eqref{eq:test-dsm-identity} and \eqref{eq:train-dsm-identity}.
Equations \eqref{eq:test-dsm-identity} and
\eqref{eq:train-dsm-identity} also give uniqueness up to equality
almost everywhere. Since
\[
 \operatorname{Cov}(\bxi\mid a\bx+\sigma\bxi)
 =\frac{a^2\tau^2}{\sigma^2+a^2\tau^2}\Ib_d,
\]
\eqref{eq:loss-conditional-score} also gives
\eqref{eq:test-optimal-loss}.
Expanding the definition of $\mathcal L_{\rm train}^{\star}$ using
\eqref{eq:loss-empirical-orthogonality} gives
\begin{equation}\label{eq:train-optimal-pairs}
\begin{aligned}
 \mathcal L_{\rm train}^{\star}
 &=\frac{a^2}{2\sigma^2dn}\sum_{i\ne l}\|\bx_i-\bx_l\|_2^2\int_{\mathbb R^d}
 \frac{\exp\!\left[-\{\|\bm y-a\bx_i\|_2^2
                       +\|\bm y-a\bx_l\|_2^2\}/(2\sigma^2)\right]}
 {(2\pi\sigma^2)^{d/2}
       \sum_h\exp[-\|\bm y-a\bx_h\|_2^2/(2\sigma^2)]}\,d\bm y.
\end{aligned}
\end{equation}
In the denominator of \eqref{eq:train-optimal-pairs}, the summands
indexed by $i$ and $l$ have sum at least twice their geometric mean.
Completing the square gives
\begin{equation}\label{eq:train-optimal-distance-bound}
 \mathcal L_{\rm train}^{\star}
 \le\frac{a^2}{4\sigma^2dn}\sum_{i\ne l}\|\bx_i-\bx_l\|_2^2
       \exp\!\left[-\frac{a^2\|\bx_i-\bx_l\|_2^2}{8\sigma^2}\right].
\end{equation}
For $i\ne l$, $\|\bx_i-\bx_l\|_2^2/(2\tau^2)\sim\chi_d^2$.
The upper and lower tails of $\chi_d^2$ and a union bound give
\begin{equation}\label{eq:loss-sample-separation}
 \Pp\!\left\{\tau^2d\le\|\bx_i-\bx_l\|_2^2\le4\tau^2d
                  \text{ for all }i\ne l\right\}
 \ge1-n(n-1)e^{-(\frac12\log2-\frac14)d}.
\end{equation}
On the event in \eqref{eq:loss-sample-separation},
\eqref{eq:train-optimal-distance-bound} implies
\[
 \mathcal L_{\rm train}^{\star}
 \le\frac{a^2\tau^2}{\sigma^2}(n-1)e^{-a^2\tau^2d/(8\sigma^2)}
 \le\frac{a^2\tau^2}{\sigma^2}e^{-a^2\tau^2d/(16\sigma^2)}.
\]
Here $\log n=O(\log d)=o(d)$ and $\tau\ge C_0^{-1}$ by
Assumption~\ref{assumption}. The failure probability in
\eqref{eq:loss-sample-separation} is therefore at most $c_1e^{-c_2d}$,
after decreasing $c_2$ if necessary.
\end{proof}

\begin{lemma}

For every $r\ge0$,
\begin{align}
\lambda^{(r+1)}
=
\lambda^{(r)}
-2\eta\sigma^2
\Bigg[
&\left(\sigma^2+\frac{a^2}{d}\tr\widehat{\bm{\Sigma}}\right)\lambda^{(r)}
+1
+\frac{a}{d}\bar\bx^\top\bar\bk^{(r)}
+
\frac1{dn}\sum_{i=1}^n\E_{\bxi}
\left[
(a\bx_i+\sigma\bxi)^\top
\sum_{h=1}^m\alpha_h(a\bx_i+\sigma\bxi)
\widetilde\bk_h^{(r)}
\right]
\Bigg],
\label{eq:exact-lambda-recursion}
\end{align}
\begin{align}
\bar\bk^{(r+1)}
=
\bar\bk^{(r)}
-
\frac{2\eta\sigma^2}{dm}
\Bigg[
\bar\bk^{(r)}
+a\lambda^{(r)}\bar\bx
+
\frac1n\sum_{i=1}^n\E_{\bxi}
\sum_{h=1}^m
\alpha_h(a\bx_i+\sigma\bxi)
\widetilde\bk_h^{(r)}
\Bigg],
\label{eq:exact-mean-recursion}
\end{align}
and
\begin{align}
&\widetilde\bk_j^{(r+1)}
=
\widetilde\bk_j^{(r)}
-
\frac{2\eta\sigma}{dn}
\sum_{i=1}^n\E_{\bxi}
\Bigg[
\left(\alpha_j(a\bx_i+\sigma\bxi)-\frac1m\right)
\Bigg\{
\sigma\Bigg[
\lambda^{(r)}(a\bx_i+\sigma\bxi)
+\bar\bk^{(r)}
+\sum_{g=1}^m\alpha_g(a\bx_i+\sigma\bxi)\widetilde\bk_g^{(r)}
\Bigg]
+\bxi
\Bigg\}
\notag\\
&+
\alpha_j(a\bx_i+\sigma\bxi)
(a\bx_i+\sigma\bxi)
\Bigg(
\widetilde\bk_j^{(r)}-
\sum_{g=1}^m\alpha_g(a\bx_i+\sigma\bxi)\widetilde\bk_g^{(r)}
\Bigg)^\top
\Bigg\{
\sigma\Bigg[
\lambda^{(r)}(a\bx_i+\sigma\bxi)
+\bar\bk^{(r)}
+\sum_{g=1}^m\alpha_g(a\bx_i+\sigma\bxi)\widetilde\bk_g^{(r)}
\Bigg]
+\bxi
\Bigg\}
\Bigg].
\label{eq:exact-centered-recursion}
\end{align}
\end{lemma}

\begin{proof}
For a perturbation $\bm v$ of $\bk_j$,
\begin{align}
D_{\bk_j}\alpha_h(a\bx_i+\sigma\bxi)[\bm v]
&=
\alpha_h(a\bx_i+\sigma\bxi)
\left(\bm1_{\{h=j\}}-\alpha_j(a\bx_i+\sigma\bxi)\right)
(a\bx_i+\sigma\bxi)^\top\bm v.
\label{eq:exact-softmax-derivative}
\end{align}
Applying \eqref{eq:exact-softmax-derivative} in the derivative of the softmax
average gives
\begin{align}
&D_{\bk_j}
\left(
\sum_{h=1}^m
\alpha_h(a\bx_i+\sigma\bxi)\bk_h
\right)[\bm v]=
\alpha_j(a\bx_i+\sigma\bxi)
\left[
\Ib_d+
\left(
\bk_j-
\sum_{h=1}^m\alpha_h(a\bx_i+\sigma\bxi)\bk_h
\right)
(a\bx_i+\sigma\bxi)^\top
\right]\bm v.
\label{eq:exact-softmax-average-derivative}
\end{align}
Applying \eqref{eq:exact-softmax-average-derivative} to
$\mathcal L_{\mathrm{train}}$ gives
\begin{align}
&\nabla_{\bk_j}\mathcal L_{\mathrm{train}}
=
\frac{2\sigma}{dn}
\sum_{i=1}^n\E_{\bxi}
\Bigg[
\alpha_j(a\bx_i+\sigma\bxi)
\Bigg\{
\sigma\left[
\lambda(a\bx_i+\sigma\bxi)
+\sum_{h=1}^m\alpha_h(a\bx_i+\sigma\bxi)\bk_h
\right]
+\bxi
\notag\\
&
+(a\bx_i+\sigma\bxi)
\left(
\bk_j-
\sum_{h=1}^m\alpha_h(a\bx_i+\sigma\bxi)\bk_h
\right)^\top
\left\{
\sigma\left[
\lambda(a\bx_i+\sigma\bxi)
+\sum_{h=1}^m\alpha_h(a\bx_i+\sigma\bxi)\bk_h
\right]
+\bxi
\right\}
\Bigg\}
\Bigg].
\label{eq:exact-k-gradient}
\end{align}
Direct differentiation with respect to $\lambda$ gives
\begin{align}
\partial_\lambda\mathcal L_{\mathrm{train}}
&=
\frac{2\sigma}{dn}
\sum_{i=1}^n\E_{\bxi}
\Bigg[
\left\{
\sigma\left[
\lambda(a\bx_i+\sigma\bxi)
+\sum_{h=1}^m\alpha_h(a\bx_i+\sigma\bxi)\bk_h
\right]
+\bxi
\right\}^\top
(a\bx_i+\sigma\bxi)
\Bigg].
\label{eq:exact-lambda-gradient}
\end{align}
Using
\begin{align}
\E_{\bxi}\|a\bx_i+\sigma\bxi\|_2^2
=a^2\|\bx_i\|_2^2+\sigma^2d,
\quad
\E_{\bxi}\bxi^\top(a\bx_i+\sigma\bxi)
=\sigma d,
\label{eq:exact-gaussian-moments}
\end{align}
and
\begin{align}
\sum_{h=1}^m\alpha_h(a\bx_i+\sigma\bxi)\bk_h
&=
\bar\bk+
\sum_{h=1}^m\alpha_h(a\bx_i+\sigma\bxi)\widetilde\bk_h,
\label{eq:exact-softmax-mean-decomposition}
\end{align}
in \eqref{eq:exact-lambda-gradient} gives
\begin{align}
\partial_\lambda\mathcal L_{\mathrm{train}}
=
2\sigma^2
\Bigg[
&\left(\sigma^2+\frac{a^2}{d}\tr\widehat{\bm{\Sigma}}\right)\lambda
+1
+\frac{a}{d}\bar\bx^\top\bar\bk+
\frac1{dn}\sum_{i=1}^n\E_{\bxi}
\left[
(a\bx_i+\sigma\bxi)^\top
\sum_{h=1}^m\alpha_h(a\bx_i+\sigma\bxi)\widetilde\bk_h
\right]
\Bigg].
\label{eq:exact-lambda-gradient-simplified}
\end{align}
Applying the GD update to
\eqref{eq:exact-lambda-gradient-simplified} at iteration $r$ gives
\begin{align*}
\lambda^{(r+1)}
=
\lambda^{(r)}
-2\eta\sigma^2
\Bigg[
&\left(\sigma^2+\frac{a^2}{d}\tr\widehat{\bm{\Sigma}}\right)\lambda^{(r)}
+1
+\frac{a}{d}\bar\bx^\top\bar\bk^{(r)}
+
\frac1{dn}\sum_{i=1}^n\E_{\bxi}
\left[
(a\bx_i+\sigma\bxi)^\top
\sum_{h=1}^m\alpha_h(a\bx_i+\sigma\bxi)
\widetilde\bk_h^{(r)}
\right]
\Bigg],
\end{align*}
which is \eqref{eq:exact-lambda-recursion}.
The softmax weights satisfy
\begin{align}
\sum_{j=1}^m
\alpha_j(a\bx_i+\sigma\bxi)
\left(
\bk_j-
\sum_{h=1}^m\alpha_h(a\bx_i+\sigma\bxi)\bk_h
\right)&=\bm{0}.
\label{eq:exact-softmax-centering-cancellation}
\end{align}
Summing \eqref{eq:exact-k-gradient} over $j$ and applying
\eqref{eq:exact-softmax-centering-cancellation} gives
\begin{align}
\sum_{j=1}^m\nabla_{\bk_j}\mathcal L_{\mathrm{train}}
&=
\frac{2\sigma}{dn}\sum_{i=1}^n\E_{\bxi}
\left\{
\sigma\left[
\lambda(a\bx_i+\sigma\bxi)
+\sum_{h=1}^m\alpha_h(a\bx_i+\sigma\bxi)\bk_h
\right]
+\bxi
\right\}.
\label{eq:exact-summed-feature-gradient}
\end{align}
Applying \eqref{eq:exact-gaussian-moments} and
\eqref{eq:exact-softmax-mean-decomposition} to
\eqref{eq:exact-summed-feature-gradient}, and dividing by $m$, gives
\begin{align}
\frac1m\sum_{j=1}^m\nabla_{\bk_j}\mathcal L_{\mathrm{train}}
&=
\frac{2\sigma^2}{dm}
\Bigg[
\bar\bk+a\lambda\bar\bx
+
\frac1n\sum_{i=1}^n\E_{\bxi}
\sum_{h=1}^m\alpha_h(a\bx_i+\sigma\bxi)\widetilde\bk_h
\Bigg].
\label{eq:exact-mean-gradient}
\end{align}
Applying GD to \eqref{eq:exact-mean-gradient} at iteration $r$
gives
\begin{align*}
\bar\bk^{(r+1)}
&=
\bar\bk^{(r)}
-
\frac{2\eta\sigma^2}{dm}
\Bigg[
\bar\bk^{(r)}+a\lambda^{(r)}\bar\bx
+
\frac1n\sum_{i=1}^n\E_{\bxi}
\sum_{h=1}^m\alpha_h(a\bx_i+\sigma\bxi)\widetilde\bk_h^{(r)}
\Bigg],
\end{align*}
which is \eqref{eq:exact-mean-recursion}.
The definition of $\widetilde\bk_j$ gives
\begin{align}
\bk_j-
\sum_{h=1}^m\alpha_h(a\bx_i+\sigma\bxi)\bk_h
&=
\widetilde\bk_j-
\sum_{h=1}^m\alpha_h(a\bx_i+\sigma\bxi)\widetilde\bk_h.
\label{eq:exact-centered-feature-difference}
\end{align}
Subtracting $m^{-1}$ times \eqref{eq:exact-summed-feature-gradient} from
\eqref{eq:exact-k-gradient}, and applying
\eqref{eq:exact-centered-feature-difference}, gives
\begin{align}
&\nabla_{\bk_j}\mathcal L_{\mathrm{train}}
-\frac1m\sum_{g=1}^m\nabla_{\bk_g}\mathcal L_{\mathrm{train}}
=
\frac{2\sigma}{dn}
\sum_{i=1}^n\E_{\bxi}
\Bigg[
\left(\alpha_j(a\bx_i+\sigma\bxi)-\frac1m\right)
\Bigg\{
\sigma\Bigg[
\lambda(a\bx_i+\sigma\bxi)
+\bar\bk
+\sum_{g=1}^m\alpha_g(a\bx_i+\sigma\bxi)\widetilde\bk_g
\Bigg]
+\bxi
\Bigg\}
\notag\\
&+
\alpha_j(a\bx_i+\sigma\bxi)(a\bx_i+\sigma\bxi)
\Bigg(
\widetilde\bk_j-
\sum_{g=1}^m\alpha_g(a\bx_i+\sigma\bxi)\widetilde\bk_g
\Bigg)^\top
\Bigg\{
\sigma\Bigg[
\lambda(a\bx_i+\sigma\bxi)
+\bar\bk
+\sum_{g=1}^m\alpha_g(a\bx_i+\sigma\bxi)\widetilde\bk_g
\Bigg]
+\bxi
\Bigg\}
\Bigg].
\label{eq:exact-centered-gradient}
\end{align}
Applying GD to \eqref{eq:exact-centered-gradient} at iteration
$r$ gives
\begin{align*}
&\widetilde\bk_j^{(r+1)}
=
\widetilde\bk_j^{(r)}
-
\frac{2\eta\sigma}{dn}
\sum_{i=1}^n\E_{\bxi}
\Bigg[
\left(\alpha_j(a\bx_i+\sigma\bxi)-\frac1m\right)
\Bigg\{
\sigma\Bigg[
\lambda^{(r)}(a\bx_i+\sigma\bxi)
+\bar\bk^{(r)}
+\sum_{g=1}^m\alpha_g(a\bx_i+\sigma\bxi)\widetilde\bk_g^{(r)}
\Bigg]
+\bxi
\Bigg\}
\notag\\
&+
\alpha_j(a\bx_i+\sigma\bxi)
(a\bx_i+\sigma\bxi)
\Bigg(
\widetilde\bk_j^{(r)}-
\sum_{g=1}^m\alpha_g(a\bx_i+\sigma\bxi)\widetilde\bk_g^{(r)}
\Bigg)^\top
\Bigg\{
\sigma\Bigg[
\lambda^{(r)}(a\bx_i+\sigma\bxi)
+\bar\bk^{(r)}
+\sum_{g=1}^m\alpha_g(a\bx_i+\sigma\bxi)\widetilde\bk_g^{(r)}
\Bigg]
+\bxi
\Bigg\}
\Bigg].
\end{align*}
This is \eqref{eq:exact-centered-recursion}.
\end{proof}

\begin{lemma}
\label{lem:softmax}
There exist constants $c_4,c_5>0$ such that, on the event of Lemma~\ref{lem:concentration}, for all sufficiently large $d$, the following holds.  Fix $r\ge0$ and suppose
\begin{align}
\max_{h\in[m]}\|\widetilde\bk_h^{(r)}\|_2
\left[a\max_{i\in[n]}\|\bx_i\|_2+\sigma\right]
&\le c_4.
\label{eq:softmax-small-logit-assumption}
\end{align}
Then
\begin{align}
&\left\|
\frac1n\sum_{i=1}^n\E_{\bxi}
\sum_{h=1}^m\alpha_h(a\bx_i+\sigma\bxi)
\widetilde\bk_h^{(r)}
\right\|_2
\le
c_5
\left(\max_{h\in[m]}\|\widetilde\bk_h^{(r)}\|_2\right)^2,
\label{eq:softmax-mean-force}
\end{align}
\begin{align}
0
&\le
\frac1{dn}\sum_{i=1}^n\E_{\bxi}
\left[
(a\bx_i+\sigma\bxi)^\top
\sum_{h=1}^m\alpha_h(a\bx_i+\sigma\bxi)
\widetilde\bk_h^{(r)}
\right]
\le
\frac{c_5}{d}
\left(\max_{h\in[m]}\|\widetilde\bk_h^{(r)}\|_2\right)^2.
\label{eq:softmax-lambda-force}
\end{align}
Moreover, for every $j\in[m]$,
\begin{align}
&\Bigg\|
\widetilde\bk_j^{(r+1)}
-
\Bigg\{
\Ib_d
-
\frac{4\eta\sigma^2}{dm}
\Bigg[
(1+\sigma^2\lambda^{(r)})\Ib_d
+a^2\lambda^{(r)}\widehat{\bm{\Sigma}}
+\frac a2
\left(
\bar\bk^{(r)}\bar\bx^\top
+\bar\bx\bar\bk^{(r)\top}
\right)
\Bigg]
\Bigg\}
\widetilde\bk_j^{(r)}
\Bigg\|_2
\notag\\
&\le
\frac{c_5\eta}{dm}
\left(\max_{h\in[m]}\|\widetilde\bk_h^{(r)}\|_2\right)^2
\left(1+\max_{i\in[n]}\|\bx_i\|_2\right)
\left(1+|\lambda^{(r)}|+\|\bar\bk^{(r)}\|_2\right).
\label{eq:centered-one-step-remainder}
\end{align}
\end{lemma}

\begin{proof}
For every $i\in[n]$,
\begin{align}
\sum_{h=1}^m
(\widetilde\bk_h^{(r)})^\top(a\bx_i+\sigma\bxi)&=0.
\label{eq:softmax-centered-logit-sum}
\end{align}
Since $\bk_h^{(r)}=\bar\bk^{(r)}+\widetilde\bk_h^{(r)}$, the common factor
$\exp\{(\bar\bk^{(r)})^\top(a\bx_i+\sigma\bxi)\}$ cancels from the
softmax numerator and denominator, so
\begin{align*}
\alpha_j(a\bx_i+\sigma\bxi)
&=
\frac{\exp\{(\widetilde\bk_j^{(r)})^\top(a\bx_i+\sigma\bxi)\}}
{\sum_{h=1}^m\exp\{(\widetilde\bk_h^{(r)})^\top(a\bx_i+\sigma\bxi)\}}.
\end{align*}
To make the Taylor expansion around $s=0$ explicit, direct differentiation gives
\begin{align}
\frac d{ds}
\frac{\exp\{s(\widetilde\bk_j^{(r)})^\top(a\bx_i+\sigma\bxi)\}}
{\sum_{h=1}^m\exp\{s(\widetilde\bk_h^{(r)})^\top(a\bx_i+\sigma\bxi)\}}
&=
\frac{\exp\{s(\widetilde\bk_j^{(r)})^\top(a\bx_i+\sigma\bxi)\}}
{\sum_{h=1}^m\exp\{s(\widetilde\bk_h^{(r)})^\top(a\bx_i+\sigma\bxi)\}}
\Bigg[
(\widetilde\bk_j^{(r)})^\top(a\bx_i+\sigma\bxi)
\notag\\&-
\sum_{h=1}^m
\frac{\exp\{s(\widetilde\bk_h^{(r)})^\top(a\bx_i+\sigma\bxi)\}}
{\sum_{g=1}^m\exp\{s(\widetilde\bk_g^{(r)})^\top(a\bx_i+\sigma\bxi)\}}
(\widetilde\bk_h^{(r)})^\top(a\bx_i+\sigma\bxi)
\Bigg].
\label{eq:softmax-alpha-first-derivative}
\end{align}
A second differentiation, after increasing $c_5$ if necessary, gives
\begin{align}
\left|
\frac{d^2}{ds^2}
\frac{\exp\{s(\widetilde\bk_j^{(r)})^\top(a\bx_i+\sigma\bxi)\}}
{\sum_{h=1}^m\exp\{s(\widetilde\bk_h^{(r)})^\top(a\bx_i+\sigma\bxi)\}}
\right|
&\le
c_5
\frac{\exp\{s(\widetilde\bk_j^{(r)})^\top(a\bx_i+\sigma\bxi)\}}
{\sum_{h=1}^m\exp\{s(\widetilde\bk_h^{(r)})^\top(a\bx_i+\sigma\bxi)\}}
\Bigg[
\left((\widetilde\bk_j^{(r)})^\top(a\bx_i+\sigma\bxi)\right)^2
\notag\\
&+
\sum_{h=1}^m
\frac{\exp\{s(\widetilde\bk_h^{(r)})^\top(a\bx_i+\sigma\bxi)\}}
{\sum_{g=1}^m\exp\{s(\widetilde\bk_g^{(r)})^\top(a\bx_i+\sigma\bxi)\}}
\left((\widetilde\bk_h^{(r)})^\top(a\bx_i+\sigma\bxi)\right)^2
\Bigg].
\label{eq:softmax-alpha-second-derivative-bound}
\end{align}
At $s=0$, the fraction in \eqref{eq:softmax-alpha-first-derivative} equals
$m^{-1}$ and its derivative equals
$m^{-1}(\widetilde\bk_j^{(r)})^\top(a\bx_i+\sigma\bxi)$.
To bound the expectations arising from \eqref{eq:softmax-alpha-first-derivative} and the integral remainder associated with \eqref{eq:softmax-alpha-second-derivative-bound},
we next establish the required exponential and polynomial moment estimates.
Applying Jensen's inequality to \eqref{eq:softmax-centered-logit-sum}, for every $s\in[0,1]$, gives
\begin{align}
0\le
\frac{\exp\{s(\widetilde\bk_j^{(r)})^\top(a\bx_i+\sigma\bxi)\}}
{\sum_{h=1}^m
\exp\{s(\widetilde\bk_h^{(r)})^\top(a\bx_i+\sigma\bxi)\}}
&\le
\frac1m
\exp\{s(\widetilde\bk_j^{(r)})^\top(a\bx_i+\sigma\bxi)\}.
\label{eq:softmax-alpha-upper}
\end{align}
Choosing $c_4\le\sigma$ in \eqref{eq:softmax-small-logit-assumption}
gives
\begin{align}
\max_{h\in[m]}\|\widetilde\bk_h^{(r)}\|_2&\le1.
\label{eq:softmax-radius-one}
\end{align}
For all $j,h,g\in[m]$ and all $s_1,s_2,s_3\in[0,1]$,
\begin{align}
&\left|
a\left(
 s_1\widetilde\bk_j^{(r)}
+s_2\widetilde\bk_h^{(r)}
+s_3\widetilde\bk_g^{(r)}
\right)^\top\bx_i
\right|
+
\sigma\left\|
 s_1\widetilde\bk_j^{(r)}
+s_2\widetilde\bk_h^{(r)}
+s_3\widetilde\bk_g^{(r)}
\right\|_2
\notag\\
&\le
3\max_{q\in[m]}\|\widetilde\bk_q^{(r)}\|_2
\left(a\|\bx_i\|_2+\sigma\right)
\le 3c_4.
\label{eq:softmax-three-logit-bound}
\end{align}
The Gaussian moment-generating function and
\eqref{eq:softmax-three-logit-bound} give
\begin{align}
&\E_{\bxi}
\exp\!\left\{
2\left(
 s_1\widetilde\bk_j^{(r)}
+s_2\widetilde\bk_h^{(r)}
+s_3\widetilde\bk_g^{(r)}
\right)^\top(a\bx_i+\sigma\bxi)
\right\}
\notag\\
&=
\exp\!\left\{
2a\left(
 s_1\widetilde\bk_j^{(r)}
+s_2\widetilde\bk_h^{(r)}
+s_3\widetilde\bk_g^{(r)}
\right)^\top\bx_i
+2\sigma^2\left\|
 s_1\widetilde\bk_j^{(r)}
+s_2\widetilde\bk_h^{(r)}
+s_3\widetilde\bk_g^{(r)}
\right\|_2^2
\right\}
\le c_5.
\label{eq:softmax-exp-moment}
\end{align}
For $q\in\{0,1,2,3,4\}$,
\begin{align}
&\left(
\E_{\bxi}
\left|
(\widetilde\bk_\ell^{(r)})^\top(a\bx_i+\sigma\bxi)
\right|^{2q}
\right)^{1/2}
\le
c_5
\left[
 a\left|(\widetilde\bk_\ell^{(r)})^\top\bx_i\right|
 +\sigma\|\widetilde\bk_\ell^{(r)}\|_2
\right]^q.
\label{eq:softmax-projection-gaussian-moment}
\end{align}
Applying Cauchy--Schwarz to
\eqref{eq:softmax-exp-moment} and
\eqref{eq:softmax-projection-gaussian-moment} gives
\begin{align}
&\E_{\bxi}\Bigg[
\exp\!\left\{
\left(
 s_1\widetilde\bk_j^{(r)}
+s_2\widetilde\bk_h^{(r)}
+s_3\widetilde\bk_g^{(r)}
\right)^\top(a\bx_i+\sigma\bxi)
\right\}
\left|
(\widetilde\bk_\ell^{(r)})^\top(a\bx_i+\sigma\bxi)
\right|^q
\Bigg]
\le
c_5
\left[
 a\left|(\widetilde\bk_\ell^{(r)})^\top\bx_i\right|
 +\sigma\|\widetilde\bk_\ell^{(r)}\|_2
\right]^q.
\label{eq:softmax-projection-moment}
\end{align}
Applying \eqref{eq:conc-op-bound} and Cauchy--Schwarz, for every $\bm v\in\R^d$,
\begin{align}
\frac1n\sum_{i=1}^n
\left[a|\bm v^\top\bx_i|+\sigma\|\bm v\|_2\right]^2
&\le
2\left(\sigma^2+a^2\|\widehat{\bm{\Sigma}}\|_{\op}\right)\|\bm v\|_2^2
\le c_5\|\bm v\|_2^2,
\label{eq:softmax-projection-average-two}\\
\frac1n\sum_{i=1}^n
\left[a|\bm v^\top\bx_i|+\sigma\|\bm v\|_2\right]
&\le c_5\|\bm v\|_2,
\label{eq:softmax-projection-average-one}
\end{align}
Applying \eqref{eq:softmax-alpha-first-derivative},
\eqref{eq:softmax-alpha-upper}, and
\eqref{eq:softmax-projection-moment} and integrating from $s=0$ to $s=1$
gives
\begin{align}
&\E_{\bxi}
\left|
\alpha_j(a\bx_i+\sigma\bxi)-\frac1m
\right|
\le
\frac{c_5}{m}
\left[
 a|\widetilde\bk_j^{(r)\top}\bx_i|
 +\sigma\|\widetilde\bk_j^{(r)}\|_2
\right]
+\frac{c_5}{m^2}\sum_{h=1}^m
\left[
 a|\widetilde\bk_h^{(r)\top}\bx_i|
 +\sigma\|\widetilde\bk_h^{(r)}\|_2
\right].
\label{eq:softmax-alpha-first-bound}
\end{align}
Taylor's formula with integral remainder, followed by
\eqref{eq:softmax-alpha-second-derivative-bound},
\eqref{eq:softmax-alpha-upper}, and
\eqref{eq:softmax-projection-moment}, therefore gives
\begin{align}
&\E_{\bxi}
\left|
\alpha_j(a\bx_i+\sigma\bxi)-\frac1m
-\frac1m(\widetilde\bk_j^{(r)})^\top(a\bx_i+\sigma\bxi)
\right|
\notag\\
&\le
\frac{c_5}{m}
\left[
 a|\widetilde\bk_j^{(r)\top}\bx_i|
 +\sigma\|\widetilde\bk_j^{(r)}\|_2
\right]^2
+\frac{c_5}{m^2}\sum_{h=1}^m
\left[
 a|\widetilde\bk_h^{(r)\top}\bx_i|
 +\sigma\|\widetilde\bk_h^{(r)}\|_2
\right]^2.
\label{eq:softmax-alpha-second-bound}
\end{align}
Since $\sum_h\widetilde\bk_h^{(r)}=\bm{0}$,
\begin{align}
\sum_{h=1}^m\alpha_h(a\bx_i+\sigma\bxi)\widetilde\bk_h^{(r)}
&=
\sum_{h=1}^m
\left(\alpha_h(a\bx_i+\sigma\bxi)-\frac1m\right)
\widetilde\bk_h^{(r)}.
\label{eq:softmax-centered-sum}
\end{align}
Applying \eqref{eq:softmax-alpha-first-bound} with $j=h$ in
\eqref{eq:softmax-centered-sum} gives
\begin{align}
&\frac1n\sum_{i=1}^n\E_{\bxi}
\left\|
\sum_{h=1}^m\alpha_h(a\bx_i+\sigma\bxi)\widetilde\bk_h^{(r)}
\right\|_2
\notag\\
&\le
\frac{c_5}{mn}\sum_{i=1}^n\sum_{h=1}^m
\|\widetilde\bk_h^{(r)}\|_2
\left[
 a|\widetilde\bk_h^{(r)\top}\bx_i|
 +\sigma\|\widetilde\bk_h^{(r)}\|_2
\right]
+
\frac{c_5}{m^2n}\sum_{i=1}^n
\left(\sum_{h=1}^m\|\widetilde\bk_h^{(r)}\|_2\right)
\sum_{g=1}^m
\left[
 a|\widetilde\bk_g^{(r)\top}\bx_i|
 +\sigma\|\widetilde\bk_g^{(r)}\|_2
\right].
\label{eq:softmax-mean-force-intermediate}
\end{align}
Applying \eqref{eq:softmax-projection-average-one} with
$\bm v=\widetilde\bk_h^{(r)}$ and with
$\bm v=\widetilde\bk_g^{(r)}$ to
\eqref{eq:softmax-mean-force-intermediate} gives
\begin{align}
&\left\|
\frac1n\sum_{i=1}^n\E_{\bxi}
\sum_{h=1}^m\alpha_h(a\bx_i+\sigma\bxi)\widetilde\bk_h^{(r)}
\right\|_2
\le
\frac1n\sum_{i=1}^n\E_{\bxi}
\left\|
\sum_{h=1}^m\alpha_h(a\bx_i+\sigma\bxi)\widetilde\bk_h^{(r)}
\right\|_2
\le
c_5\left(\max_{h\in[m]}\|\widetilde\bk_h^{(r)}\|_2\right)^2.
\end{align}
Thus \eqref{eq:softmax-mean-force} holds after increasing $c_5$ if necessary.
Furthermore,
\begin{align}
&(a\bx_i+\sigma\bxi)^\top
\sum_{h=1}^m\alpha_h(a\bx_i+\sigma\bxi)\widetilde\bk_h^{(r)}
=
\frac{
\sum_{h=1}^m
\exp\{(\widetilde\bk_h^{(r)})^\top(a\bx_i+\sigma\bxi)\}
(\widetilde\bk_h^{(r)})^\top(a\bx_i+\sigma\bxi)}
{\sum_{h=1}^m
\exp\{(\widetilde\bk_h^{(r)})^\top(a\bx_i+\sigma\bxi)\}}
\ge0.
\label{eq:softmax-positive-force}
\end{align}
Applying \eqref{eq:softmax-centered-logit-sum}, the numerator in
\eqref{eq:softmax-positive-force} equals
\begin{align}
&\frac1m\sum_{1\le g<h\le m}
\Big[
\exp\{(\widetilde\bk_h^{(r)})^\top(a\bx_i+\sigma\bxi)\}
-
\exp\{(\widetilde\bk_g^{(r)})^\top(a\bx_i+\sigma\bxi)\}
\Big]
\Big[
(\widetilde\bk_h^{(r)}-\widetilde\bk_g^{(r)})^\top
(a\bx_i+\sigma\bxi)
\Big].
\label{eq:softmax-positive-force-pairwise}
\end{align}
Every summand in \eqref{eq:softmax-positive-force-pairwise} is nonnegative.  Integrating
\eqref{eq:softmax-alpha-first-derivative} and using
\eqref{eq:softmax-alpha-upper} and
\eqref{eq:softmax-projection-moment} gives, for each $h$,
\begin{align}
&\E_{\bxi}\left[
\left|
\alpha_h(a\bx_i+\sigma\bxi)-\frac1m
\right|
\left|(\widetilde\bk_h^{(r)})^\top(a\bx_i+\sigma\bxi)\right|
\right]
\notag\\
&\le
\frac{c_5}{m}
\left[
 a|\widetilde\bk_h^{(r)\top}\bx_i|
 +\sigma\|\widetilde\bk_h^{(r)}\|_2
\right]^2
+\frac{c_5}{m^2}\sum_{g=1}^m
\left[
 a|\widetilde\bk_g^{(r)\top}\bx_i|
 +\sigma\|\widetilde\bk_g^{(r)}\|_2
\right]^2.
\label{eq:softmax-alpha-times-logit}
\end{align}
Since $\sum_h(\widetilde\bk_h^{(r)})^\top(a\bx_i+\sigma\bxi)=0$,
\eqref{eq:softmax-alpha-times-logit} gives
\begin{align}
&\frac1n\sum_{i=1}^n\E_{\bxi}
\left|
(a\bx_i+\sigma\bxi)^\top
\sum_{h=1}^m\alpha_h(a\bx_i+\sigma\bxi)\widetilde\bk_h^{(r)}
\right|
\notag\\
&\le
\frac{c_5}{mn}\sum_{i=1}^n\sum_{h=1}^m
\left[
 a|\widetilde\bk_h^{(r)\top}\bx_i|
 +\sigma\|\widetilde\bk_h^{(r)}\|_2
\right]^2
+
\frac{c_5}{m^2n}\sum_{i=1}^n\sum_{h=1}^m\sum_{g=1}^m
\left[
 a|\widetilde\bk_g^{(r)\top}\bx_i|
 +\sigma\|\widetilde\bk_g^{(r)}\|_2
\right]^2.
\label{eq:softmax-lambda-force-intermediate}
\end{align}
Applying \eqref{eq:softmax-projection-average-two} with
$\bm v=\widetilde\bk_h^{(r)}$ and with
$\bm v=\widetilde\bk_g^{(r)}$ to
\eqref{eq:softmax-lambda-force-intermediate}, and combining with
\eqref{eq:softmax-positive-force}, gives
\begin{align}
0
&\le
\frac1{dn}\sum_{i=1}^n\E_{\bxi}
\left[
(a\bx_i+\sigma\bxi)^\top
\sum_{h=1}^m\alpha_h(a\bx_i+\sigma\bxi)\widetilde\bk_h^{(r)}
\right]
\le
\frac{c_5}{d}
\left(\max_{h\in[m]}\|\widetilde\bk_h^{(r)}\|_2\right)^2.
\end{align}
Thus \eqref{eq:softmax-lambda-force} holds after increasing $c_5$ if necessary. We next expand \eqref{eq:exact-centered-recursion}.  Its terms linear in
$\widetilde\bk_j^{(r)}$ are
\begin{align}
&\frac1m
\left((\widetilde\bk_j^{(r)})^\top(a\bx_i+\sigma\bxi)\right)
\left[
\sigma\lambda^{(r)}(a\bx_i+\sigma\bxi)
+\sigma\bar\bk^{(r)}+\bxi
\right]
+
\frac1m(a\bx_i+\sigma\bxi)(\widetilde\bk_j^{(r)})^\top
\left[
\sigma\lambda^{(r)}(a\bx_i+\sigma\bxi)
+\sigma\bar\bk^{(r)}+\bxi
\right].
\label{eq:centered-linear-integrand}
\end{align}
Direct Gaussian integration gives
\begin{align}
\E_{\bxi}(a\bx_i+\sigma\bxi)(a\bx_i+\sigma\bxi)^\top
&=a^2\bx_i\bx_i^\top+\sigma^2\Ib_d,
\notag\\
\E_{\bxi}\bxi(a\bx_i+\sigma\bxi)^\top
&=
\E_{\bxi}(a\bx_i+\sigma\bxi)\bxi^\top
=\sigma\Ib_d.
\label{eq:centered-gaussian-matrix-moments}
\end{align}
Applying \eqref{eq:centered-gaussian-matrix-moments} to
\eqref{eq:centered-linear-integrand}, averaging over $i$, and multiplying by
$2\eta\sigma/d$ gives
\begin{align}
\frac{4\eta\sigma^2}{dm}
\Bigg[
(1+\sigma^2\lambda^{(r)})\Ib_d
+a^2\lambda^{(r)}\widehat{\bm{\Sigma}}
+\frac a2
\left(\bar\bk^{(r)}\bar\bx^\top+\bar\bx\bar\bk^{(r)\top}\right)
\Bigg]
\widetilde\bk_j^{(r)}.
\label{eq:centered-linear-matrix}
\end{align}
After subtracting \eqref{eq:centered-linear-integrand} from the exact
integrand in \eqref{eq:exact-centered-recursion}, the remaining terms are
\begin{align}
&\left[
\alpha_j(a\bx_i+\sigma\bxi)-\frac1m
-\frac1m(\widetilde\bk_j^{(r)})^\top(a\bx_i+\sigma\bxi)
\right]
\left[
\sigma\lambda^{(r)}(a\bx_i+\sigma\bxi)+\sigma\bar\bk^{(r)}+\bxi
\right],
\label{eq:centered-rem-1-integrand}
\end{align}
\begin{align}
&\sigma\left(\alpha_j(a\bx_i+\sigma\bxi)-\frac1m\right)
\sum_h\alpha_h(a\bx_i+\sigma\bxi)\widetilde\bk_h^{(r)},
\label{eq:centered-rem-2-integrand}
\end{align}
\begin{align}
&\left(\alpha_j(a\bx_i+\sigma\bxi)-\frac1m\right)
(a\bx_i+\sigma\bxi)(\widetilde\bk_j^{(r)})^\top
\left[
\sigma\lambda^{(r)}(a\bx_i+\sigma\bxi)+\sigma\bar\bk^{(r)}+\bxi
\right],
\label{eq:centered-rem-3-integrand}
\end{align}
\begin{align}
&-\alpha_j(a\bx_i+\sigma\bxi)(a\bx_i+\sigma\bxi)
\left(\sum_h\alpha_h(a\bx_i+\sigma\bxi)\widetilde\bk_h^{(r)}\right)^\top
\left[
\sigma\lambda^{(r)}(a\bx_i+\sigma\bxi)+\sigma\bar\bk^{(r)}+\bxi
\right].
\label{eq:centered-rem-4-integrand}
\end{align}
and
\begin{align}
&\sigma\alpha_j(a\bx_i+\sigma\bxi)(a\bx_i+\sigma\bxi)
\left(
\widetilde\bk_j^{(r)}-
\sum_h\alpha_h(a\bx_i+\sigma\bxi)\widetilde\bk_h^{(r)}
\right)^\top
\left(
\sum_h\alpha_h(a\bx_i+\sigma\bxi)\widetilde\bk_h^{(r)}
\right).
\label{eq:centered-rem-5-integrand}
\end{align}
For continuously differentiable $\phi:\R^d\to\R$ with polynomially bounded
$\phi,\nabla\phi$, Gaussian integration by parts gives
\begin{align}
\E_{\bxi}\left[
\bxi\,\phi(a\bx_i+\sigma\bxi)
\right]
&=
\sigma\E_{\bxi}
\nabla\phi(a\bx_i+\sigma\bxi),
\label{eq:softmax-stein-xi}\\
\E_{\bxi}\left[
(a\bx_i+\sigma\bxi)\phi(a\bx_i+\sigma\bxi)
\right]
&=
a\bx_i\E_{\bxi}\phi(a\bx_i+\sigma\bxi)
+\sigma^2\E_{\bxi}
\nabla\phi(a\bx_i+\sigma\bxi).
\label{eq:softmax-stein}
\end{align}
For every $h\in[m]$,
\begin{align}
&(\widetilde\bk_h^{(r)})^\top
\left[
\sigma\lambda^{(r)}(a\bx_i+\sigma\bxi)
+\sigma\bar\bk^{(r)}+\bxi
\right]
=
\left(\sigma\lambda^{(r)}+\frac1\sigma\right)
(\widetilde\bk_h^{(r)})^\top(a\bx_i+\sigma\bxi)
+\sigma(\widetilde\bk_h^{(r)})^\top\bar\bk^{(r)}
-\frac a\sigma(\widetilde\bk_h^{(r)})^\top\bx_i.
\label{eq:centered-residual-projection-identity}
\end{align}
Applying \eqref{eq:softmax-projection-moment} with $q=0,2$ to
\eqref{eq:centered-residual-projection-identity} gives, for all
$j,g,\ell,h\in[m]$ and $s_1,s_2,s_3\in[0,1]$,
\begin{align}
&\E_{\bxi}\Bigg[
\exp\!\left\{
\left(
 s_1\widetilde\bk_j^{(r)}
+s_2\widetilde\bk_g^{(r)}
+s_3\widetilde\bk_\ell^{(r)}
\right)^\top(a\bx_i+\sigma\bxi)
\right\}
\left|
(\widetilde\bk_h^{(r)})^\top
\left[
\sigma\lambda^{(r)}(a\bx_i+\sigma\bxi)
+\sigma\bar\bk^{(r)}+\bxi
\right]
\right|^2
\Bigg]
\notag\\
&\le
c_5
\left(1+|\lambda^{(r)}|+\|\bar\bk^{(r)}\|_2\right)^2
\left[
 a|\widetilde\bk_h^{(r)\top}\bx_i|
 +\sigma\|\widetilde\bk_h^{(r)}\|_2
\right]^2.
\label{eq:centered-residual-projection}
\end{align}
Applying the fundamental theorem of calculus to
\eqref{eq:softmax-alpha-first-derivative}, followed by
\eqref{eq:softmax-alpha-upper} and
\eqref{eq:softmax-projection-moment}, gives, for every $h$,
\begin{align}
&\E_{\bxi}\left[
\alpha_j(a\bx_i+\sigma\bxi)
\left|\alpha_h(a\bx_i+\sigma\bxi)-\frac1m\right|
\right]
\notag\\
&\le
\frac{c_5}{m^2}
\left[
 a|\widetilde\bk_h^{(r)\top}\bx_i|
 +\sigma\|\widetilde\bk_h^{(r)}\|_2
\right]
+\frac{c_5}{m^3}\sum_{g=1}^m
\left[
 a|\widetilde\bk_g^{(r)\top}\bx_i|
 +\sigma\|\widetilde\bk_g^{(r)}\|_2
\right].
\label{eq:centered-weighted-alpha-difference}
\end{align}
Since $\sum_h\widetilde\bk_h^{(r)}=\bm{0}$,
\begin{align}
\left\|
\sum_h\alpha_h(a\bx_i+\sigma\bxi)\widetilde\bk_h^{(r)}\right\|_2
&=
\left\|\sum_h
\left(\alpha_h(a\bx_i+\sigma\bxi)-\frac1m\right)
\widetilde\bk_h^{(r)}\right\|_2
\le
\sum_h
\left|\alpha_h(a\bx_i+\sigma\bxi)-\frac1m\right|
\|\widetilde\bk_h^{(r)}\|_2.
\label{eq:centered-weighted-difference-pointwise}
\end{align}
Applying \eqref{eq:centered-weighted-difference-pointwise}, then multiplying
\eqref{eq:centered-weighted-alpha-difference} by
$\|\widetilde\bk_h^{(r)}\|_2$, summing over $h$, averaging over $i$, and
applying \eqref{eq:softmax-projection-average-one} with
$\bm v=\widetilde\bk_h^{(r)}$ and
$\bm v=\widetilde\bk_g^{(r)}$ gives
\begin{align}
&\frac1n\sum_{i=1}^n\E_{\bxi}
\left[
\alpha_j(a\bx_i+\sigma\bxi)
\left\|
\sum_h\alpha_h(a\bx_i+\sigma\bxi)\widetilde\bk_h^{(r)}
\right\|_2
\right]
\le
\frac{c_5}{m}
\left(\max_h\|\widetilde\bk_h^{(r)}\|_2\right)^2.
\label{eq:centered-weighted-softmax-mean}
\end{align}
Applying the fundamental theorem of calculus to
\eqref{eq:softmax-alpha-first-derivative}, then applying Cauchy--Schwarz,
\eqref{eq:softmax-projection-moment}, and
\eqref{eq:centered-residual-projection}, gives, for every $h$,
\begin{align}
&\E_{\bxi}\Bigg[
\alpha_j(a\bx_i+\sigma\bxi)
\left|\alpha_h(a\bx_i+\sigma\bxi)-\frac1m\right|
\left|
(\widetilde\bk_h^{(r)})^\top
\left[
\sigma\lambda^{(r)}(a\bx_i+\sigma\bxi)
+\sigma\bar\bk^{(r)}+\bxi
\right]
\right|
\Bigg]
\notag\\
&\le
\frac{c_5}{m^2}
\left(1+|\lambda^{(r)}|+\|\bar\bk^{(r)}\|_2\right)
\left[
 a|\widetilde\bk_h^{(r)\top}\bx_i|
 +\sigma\|\widetilde\bk_h^{(r)}\|_2
\right]^2
\notag\\
&+
\frac{c_5}{m^3}
\left(1+|\lambda^{(r)}|+\|\bar\bk^{(r)}\|_2\right)
\sum_{g=1}^m
\Bigg[
\left(
 a|\widetilde\bk_g^{(r)\top}\bx_i|
 +\sigma\|\widetilde\bk_g^{(r)}\|_2
\right)^2
+
\left(
 a|\widetilde\bk_h^{(r)\top}\bx_i|
 +\sigma\|\widetilde\bk_h^{(r)}\|_2
\right)^2
\Bigg].
\label{eq:centered-weighted-alpha-residual-pointwise}
\end{align}
Since $\sum_h\widetilde\bk_h^{(r)}=\bm{0}$,
\begin{align}
&\left|
\left(
\sum_h\alpha_h(a\bx_i+\sigma\bxi)\widetilde\bk_h^{(r)}
\right)^\top
\left[
\sigma\lambda^{(r)}(a\bx_i+\sigma\bxi)
+\sigma\bar\bk^{(r)}+\bxi
\right]
\right|
\notag\\
&\le
\sum_h
\left|\alpha_h(a\bx_i+\sigma\bxi)-\frac1m\right|
\left|
(\widetilde\bk_h^{(r)})^\top
\left[
\sigma\lambda^{(r)}(a\bx_i+\sigma\bxi)
+\sigma\bar\bk^{(r)}+\bxi
\right]
\right|.
\label{eq:centered-residual-difference-pointwise}
\end{align}
Applying \eqref{eq:centered-residual-difference-pointwise} and summing
\eqref{eq:centered-weighted-alpha-residual-pointwise} over $h$,
averaging over $i$, and applying
\eqref{eq:softmax-projection-average-two} with
$\bm v=\widetilde\bk_g^{(r)}$ and
$\bm v=\widetilde\bk_h^{(r)}$ gives
\begin{align}
&\frac1n\sum_{i=1}^n\E_{\bxi}
\Bigg[
\alpha_j(a\bx_i+\sigma\bxi)
\left|
\left(
\sum_h\alpha_h(a\bx_i+\sigma\bxi)\widetilde\bk_h^{(r)}
\right)^\top
\right.\left.
\left[
\sigma\lambda^{(r)}(a\bx_i+\sigma\bxi)
+\sigma\bar\bk^{(r)}+\bxi
\right]
\right|
\Bigg]
\notag\\
&\le
\frac{c_5}{m}
\left(1+|\lambda^{(r)}|+\|\bar\bk^{(r)}\|_2\right)
\left(\max_h\|\widetilde\bk_h^{(r)}\|_2\right)^2.
\label{eq:centered-weighted-softmax-residual}
\end{align}
Direct differentiation in \eqref{eq:centered-rem-1-integrand} gives
\begin{align}
&\nabla_{a\bx_i+\sigma\bxi}
\left[
\alpha_j(a\bx_i+\sigma\bxi)-\frac1m
-\frac1m(\widetilde\bk_j^{(r)})^\top(a\bx_i+\sigma\bxi)
\right]
\notag\\
&=
\left(\alpha_j(a\bx_i+\sigma\bxi)-\frac1m\right)
\widetilde\bk_j^{(r)}
-
\alpha_j(a\bx_i+\sigma\bxi)
\sum_h\alpha_h(a\bx_i+\sigma\bxi)\widetilde\bk_h^{(r)}.
\label{eq:centered-rem-1-gradient-identity}
\end{align}
Applying \eqref{eq:softmax-alpha-first-bound},
\eqref{eq:centered-weighted-softmax-mean}, and
\eqref{eq:softmax-projection-average-one} to
\eqref{eq:centered-rem-1-gradient-identity} gives
\begin{align}
&\frac1n\sum_{i=1}^n\E_{\bxi}
\left\|
\nabla_{a\bx_i+\sigma\bxi}
\left[
\alpha_j(a\bx_i+\sigma\bxi)-\frac1m
-\frac1m(\widetilde\bk_j^{(r)})^\top(a\bx_i+\sigma\bxi)
\right]
\right\|_2
\le
\frac{c_5}{m}
\left(\max_h\|\widetilde\bk_h^{(r)}\|_2\right)^2.
\label{eq:centered-rem-1-gradient-bound}
\end{align}
Applying \eqref{eq:softmax-alpha-second-bound} and
\eqref{eq:softmax-projection-average-two} gives
\begin{align}
&\frac1n\sum_{i=1}^n\E_{\bxi}
\left|
\alpha_j(a\bx_i+\sigma\bxi)-\frac1m
-\frac1m(\widetilde\bk_j^{(r)})^\top(a\bx_i+\sigma\bxi)
\right|
\le
\frac{c_5}{m}
\left(\max_h\|\widetilde\bk_h^{(r)}\|_2\right)^2.
\label{eq:centered-rem-1-scalar-bound}
\end{align}
Applying \eqref{eq:softmax-stein-xi} and \eqref{eq:softmax-stein} to
\eqref{eq:centered-rem-1-integrand}, followed by
\eqref{eq:centered-rem-1-gradient-bound} and
\eqref{eq:centered-rem-1-scalar-bound}, gives
\begin{align}
&\frac1n\sum_{i=1}^n
\left\|
\E_{\bxi}\Bigg[
\left(
\alpha_j(a\bx_i+\sigma\bxi)-\frac1m
-\frac1m(\widetilde\bk_j^{(r)})^\top(a\bx_i+\sigma\bxi)
\right)
\left[
\sigma\lambda^{(r)}(a\bx_i+\sigma\bxi)
+\sigma\bar\bk^{(r)}+\bxi
\right]
\Bigg]
\right\|_2
\notag\\
&\le
\frac{c_5}{m}
\left(\max_h\|\widetilde\bk_h^{(r)}\|_2\right)^2
\left(1+\max_i\|\bx_i\|_2\right)
\left(1+|\lambda^{(r)}|+\|\bar\bk^{(r)}\|_2\right).
\label{eq:centered-rem-1-bound}
\end{align}
Applying \eqref{eq:softmax-alpha-first-bound},
\eqref{eq:softmax-projection-average-one}, and
$\|\sum_h\alpha_h(a\bx_i+\sigma\bxi)\widetilde\bk_h^{(r)}\|_2
\le\max_h\|\widetilde\bk_h^{(r)}\|_2$ to
\eqref{eq:centered-rem-2-integrand} gives
\begin{align}
&\frac1n\sum_{i=1}^n\E_{\bxi}
\left\|
\sigma\left(\alpha_j(a\bx_i+\sigma\bxi)-\frac1m\right)
\sum_h\alpha_h(a\bx_i+\sigma\bxi)\widetilde\bk_h^{(r)}
\right\|_2
\le
\frac{c_5}{m}
\left(\max_h\|\widetilde\bk_h^{(r)}\|_2\right)^2.
\label{eq:centered-rem-2-bound}
\end{align}
Applying the fundamental theorem of calculus to the softmax difference in
\eqref{eq:centered-rem-3-integrand} through
\eqref{eq:softmax-alpha-first-derivative}, followed by Cauchy--Schwarz,
\eqref{eq:softmax-alpha-upper}, \eqref{eq:softmax-projection-moment}, and
\eqref{eq:centered-residual-projection}, gives, for every $i\in[n]$,
\begin{align}
&\E_{\bxi}
\left|
\left(\alpha_j(a\bx_i+\sigma\bxi)-\frac1m\right)
(\widetilde\bk_j^{(r)})^\top
\left[
\sigma\lambda^{(r)}(a\bx_i+\sigma\bxi)
+\sigma\bar\bk^{(r)}+\bxi
\right]
\right|
\notag\\
&\le
\frac{c_5}{m}
\left(1+|\lambda^{(r)}|+\|\bar\bk^{(r)}\|_2\right)
\left[
 a|\widetilde\bk_j^{(r)\top}\bx_i|
 +\sigma\|\widetilde\bk_j^{(r)}\|_2
\right]^2
\notag\\
&+
\frac{c_5}{m^2}
\left(1+|\lambda^{(r)}|+\|\bar\bk^{(r)}\|_2\right)
\sum_{h=1}^m
\Bigg
\{
\left[
 a|\widetilde\bk_j^{(r)\top}\bx_i|
 +\sigma\|\widetilde\bk_j^{(r)}\|_2
\right]^2
+
\left[
 a|\widetilde\bk_h^{(r)\top}\bx_i|
 +\sigma\|\widetilde\bk_h^{(r)}\|_2
\right]^2
\Bigg\}.
\label{eq:centered-rem-3-scalar-pointwise}
\end{align}
Averaging \eqref{eq:centered-rem-3-scalar-pointwise} over $i$ and applying
\eqref{eq:softmax-projection-average-two} with
$\bm v=\widetilde\bk_j^{(r)}$ and
$\bm v=\widetilde\bk_h^{(r)}$ gives
\begin{align}
&\frac1n\sum_{i=1}^n\E_{\bxi}
\left|
\left(\alpha_j(a\bx_i+\sigma\bxi)-\frac1m\right)
(\widetilde\bk_j^{(r)})^\top
\left[
\sigma\lambda^{(r)}(a\bx_i+\sigma\bxi)
+\sigma\bar\bk^{(r)}+\bxi
\right]
\right|
\notag\\
&\le
\frac{c_5}{m}
\left(\max_h\|\widetilde\bk_h^{(r)}\|_2\right)^2
\left(1+|\lambda^{(r)}|+\|\bar\bk^{(r)}\|_2\right).
\label{eq:centered-rem-3-scalar-bound}
\end{align}
Direct differentiation gives
\begin{align}
&\nabla_{a\bx_i+\sigma\bxi}
\Bigg[
\left(\alpha_j(a\bx_i+\sigma\bxi)-\frac1m\right)
(\widetilde\bk_j^{(r)})^\top
\left[
\sigma\lambda^{(r)}(a\bx_i+\sigma\bxi)
+\sigma\bar\bk^{(r)}+\bxi
\right]
\Bigg]
\notag\\
&=
\alpha_j(a\bx_i+\sigma\bxi)
\left(
\widetilde\bk_j^{(r)}-
\sum_h\alpha_h(a\bx_i+\sigma\bxi)\widetilde\bk_h^{(r)}
\right)
(\widetilde\bk_j^{(r)})^\top
\left[
\sigma\lambda^{(r)}(a\bx_i+\sigma\bxi)
+\sigma\bar\bk^{(r)}+\bxi
\right]
\notag\\
&+
\left(\alpha_j(a\bx_i+\sigma\bxi)-\frac1m\right)
\left(\sigma\lambda^{(r)}+\frac1\sigma\right)
\widetilde\bk_j^{(r)}.
\label{eq:centered-rem-3-gradient-identity}
\end{align}
Applying \eqref{eq:softmax-alpha-upper}, Cauchy--Schwarz,
\eqref{eq:centered-residual-projection},
\eqref{eq:softmax-alpha-first-bound}, and
\eqref{eq:softmax-projection-average-one} to
\eqref{eq:centered-rem-3-gradient-identity} gives
\begin{align}
&\frac1n\sum_{i=1}^n\E_{\bxi}
\left\|
\nabla_{a\bx_i+\sigma\bxi}
\Bigg[
\left(\alpha_j(a\bx_i+\sigma\bxi)-\frac1m\right)
(\widetilde\bk_j^{(r)})^\top
\left[
\sigma\lambda^{(r)}(a\bx_i+\sigma\bxi)
+\sigma\bar\bk^{(r)}+\bxi
\right]
\Bigg]
\right\|_2
\notag\\
&\le
\frac{c_5}{m}
\left(\max_h\|\widetilde\bk_h^{(r)}\|_2\right)^2
\left(1+|\lambda^{(r)}|+\|\bar\bk^{(r)}\|_2\right).
\label{eq:centered-rem-3-gradient-bound}
\end{align}
Applying \eqref{eq:softmax-stein} to
\eqref{eq:centered-rem-3-integrand}, followed by
\eqref{eq:centered-rem-3-scalar-bound} and
\eqref{eq:centered-rem-3-gradient-bound}, gives
\begin{align}
&\frac1n\sum_{i=1}^n
\left\|
\E_{\bxi}\Bigg[
\left(\alpha_j(a\bx_i+\sigma\bxi)-\frac1m\right)
(a\bx_i+\sigma\bxi)(\widetilde\bk_j^{(r)})^\top
\left[
\sigma\lambda^{(r)}(a\bx_i+\sigma\bxi)
+\sigma\bar\bk^{(r)}+\bxi
\right]
\Bigg]
\right\|_2
\notag\\
&\le
\frac{c_5}{m}
\left(\max_h\|\widetilde\bk_h^{(r)}\|_2\right)^2
\left(1+\max_i\|\bx_i\|_2\right)
\left(1+|\lambda^{(r)}|+\|\bar\bk^{(r)}\|_2\right).
\label{eq:centered-rem-3-bound}
\end{align}
Direct differentiation gives
\begin{align}
&\nabla_{a\bx_i+\sigma\bxi}
\left(
\sum_h\alpha_h(a\bx_i+\sigma\bxi)\widetilde\bk_h^{(r)}
\right)
\notag\\
&=
\sum_h\alpha_h(a\bx_i+\sigma\bxi)
\widetilde\bk_h^{(r)}\widetilde\bk_h^{(r)\top}
-
\left(\sum_h\alpha_h(a\bx_i+\sigma\bxi)\widetilde\bk_h^{(r)}\right)
\left(\sum_g\alpha_g(a\bx_i+\sigma\bxi)\widetilde\bk_g^{(r)}\right)^\top.
\label{eq:centered-softmax-jacobian}
\end{align}
Applying \eqref{eq:softmax-alpha-upper} with $s=1$ twice gives
\begin{align}
\alpha_j(a\bx_i+\sigma\bxi)\alpha_h(a\bx_i+\sigma\bxi)
&\le
\frac1{m^2}
\exp\{(\widetilde\bk_j^{(r)}+\widetilde\bk_h^{(r)})^\top
(a\bx_i+\sigma\bxi)\}.
\label{eq:centered-alpha-product-bound}
\end{align}
Applying \eqref{eq:centered-alpha-product-bound}, Cauchy--Schwarz, \eqref{eq:centered-residual-projection},
\eqref{eq:centered-weighted-softmax-residual},
\eqref{eq:softmax-projection-average-one}, and
\eqref{eq:softmax-radius-one} in
\eqref{eq:centered-softmax-jacobian}, gives
\begin{align}
&\frac1n\sum_{i=1}^n\E_{\bxi}
\left[
\alpha_j(a\bx_i+\sigma\bxi)
\left\|
\left\{
\nabla_{a\bx_i+\sigma\bxi}
\left(
\sum_h\alpha_h(a\bx_i+\sigma\bxi)\widetilde\bk_h^{(r)}
\right)
\right\}^\top
\right.
\right.\left.\left.
\left[
\sigma\lambda^{(r)}(a\bx_i+\sigma\bxi)
+\sigma\bar\bk^{(r)}+\bxi
\right]
\right\|_2
\right]
\notag\\
&\le
\frac{c_5}{m}
\left(1+|\lambda^{(r)}|+\|\bar\bk^{(r)}\|_2\right)
\left(\max_h\|\widetilde\bk_h^{(r)}\|_2\right)^2.
\label{eq:centered-softmax-jacobian-residual}
\end{align}
Applying \eqref{eq:centered-weighted-softmax-residual} to
\eqref{eq:centered-rem-4-integrand} gives
\begin{align}
&\frac1n\sum_{i=1}^n\E_{\bxi}
\left|
\alpha_j(a\bx_i+\sigma\bxi)
\left(
\sum_h\alpha_h(a\bx_i+\sigma\bxi)\widetilde\bk_h^{(r)}
\right)^\top
\left[
\sigma\lambda^{(r)}(a\bx_i+\sigma\bxi)
+\sigma\bar\bk^{(r)}+\bxi
\right]
\right|
\notag\\
&\le
\frac{c_5}{m}
\left(1+|\lambda^{(r)}|+\|\bar\bk^{(r)}\|_2\right)
\left(\max_h\|\widetilde\bk_h^{(r)}\|_2\right)^2.
\label{eq:centered-rem-4-scalar-bound}
\end{align}
Direct differentiation gives
\begin{align}
&\nabla_{a\bx_i+\sigma\bxi}\Bigg[
\alpha_j(a\bx_i+\sigma\bxi)
\left(
\sum_h\alpha_h(a\bx_i+\sigma\bxi)\widetilde\bk_h^{(r)}
\right)^\top
\left[
\sigma\lambda^{(r)}(a\bx_i+\sigma\bxi)
+\sigma\bar\bk^{(r)}+\bxi
\right]
\Bigg]
\notag\\
&=
\alpha_j(a\bx_i+\sigma\bxi)
\left(
\widetilde\bk_j^{(r)}-
\sum_h\alpha_h(a\bx_i+\sigma\bxi)\widetilde\bk_h^{(r)}
\right)
\left(
\sum_h\alpha_h(a\bx_i+\sigma\bxi)\widetilde\bk_h^{(r)}
\right)^\top
\left[
\sigma\lambda^{(r)}(a\bx_i+\sigma\bxi)
+\sigma\bar\bk^{(r)}+\bxi
\right]
\notag\\
&+
\alpha_j(a\bx_i+\sigma\bxi)
\left\{
\nabla_{a\bx_i+\sigma\bxi}
\left(
\sum_h\alpha_h(a\bx_i+\sigma\bxi)\widetilde\bk_h^{(r)}
\right)
\right\}^\top
\left[
\sigma\lambda^{(r)}(a\bx_i+\sigma\bxi)
+\sigma\bar\bk^{(r)}+\bxi
\right]
\notag\\
&+
\alpha_j(a\bx_i+\sigma\bxi)
\left(\sigma\lambda^{(r)}+\frac1\sigma\right)
\sum_h\alpha_h(a\bx_i+\sigma\bxi)\widetilde\bk_h^{(r)}.
\label{eq:centered-rem-4-gradient-identity}
\end{align}
Applying \eqref{eq:centered-weighted-softmax-residual},
\eqref{eq:centered-softmax-jacobian-residual},
\eqref{eq:centered-weighted-softmax-mean}, and
\eqref{eq:softmax-radius-one} to
\eqref{eq:centered-rem-4-gradient-identity} gives
\begin{align}
&\frac1n\sum_{i=1}^n\E_{\bxi}
\left\|
\nabla_{a\bx_i+\sigma\bxi}\Bigg[
\alpha_j(a\bx_i+\sigma\bxi)
\left(
\sum_h\alpha_h(a\bx_i+\sigma\bxi)\widetilde\bk_h^{(r)}
\right)^\top
\left[
\sigma\lambda^{(r)}(a\bx_i+\sigma\bxi)
+\sigma\bar\bk^{(r)}+\bxi
\right]
\Bigg]
\right\|_2
\notag\\
&\le
\frac{c_5}{m}
\left(1+|\lambda^{(r)}|+\|\bar\bk^{(r)}\|_2\right)
\left(\max_h\|\widetilde\bk_h^{(r)}\|_2\right)^2.
\label{eq:centered-rem-4-gradient-bound}
\end{align}
Applying \eqref{eq:softmax-stein} to
\eqref{eq:centered-rem-4-integrand}, followed by
\eqref{eq:centered-rem-4-scalar-bound} and
\eqref{eq:centered-rem-4-gradient-bound}, gives
\begin{align}
&\frac1n\sum_{i=1}^n
\left\|
\E_{\bxi}\Bigg[
\alpha_j(a\bx_i+\sigma\bxi)(a\bx_i+\sigma\bxi)
\left(
\sum_h\alpha_h(a\bx_i+\sigma\bxi)\widetilde\bk_h^{(r)}
\right)^\top
\left[
\sigma\lambda^{(r)}(a\bx_i+\sigma\bxi)
+\sigma\bar\bk^{(r)}+\bxi
\right]
\Bigg]
\right\|_2
\notag\\
&\le
\frac{c_5}{m}
\left(\max_h\|\widetilde\bk_h^{(r)}\|_2\right)^2
\left(1+\max_i\|\bx_i\|_2\right)
\left(1+|\lambda^{(r)}|+\|\bar\bk^{(r)}\|_2\right).
\label{eq:centered-rem-4-bound}
\end{align}
Applying \eqref{eq:softmax-alpha-upper}, Cauchy--Schwarz, and
\eqref{eq:softmax-exp-moment} with $s_1=1$ and $s_2=s_3=0$ gives
\begin{align}
\E_{\bxi}\alpha_j(a\bx_i+\sigma\bxi)
&\le\frac{c_5}{m}.
\label{eq:centered-alpha-average}
\end{align}
Since
\begin{align}
\left\|
\sum_h\alpha_h(a\bx_i+\sigma\bxi)\widetilde\bk_h^{(r)}
\right\|_2
&\le\max_h\|\widetilde\bk_h^{(r)}\|_2,
\label{eq:centered-softmax-radius}
\end{align}
applying \eqref{eq:centered-alpha-average} and
\eqref{eq:centered-softmax-radius} to
\eqref{eq:centered-rem-5-integrand} gives
\begin{align}
&\frac1n\sum_{i=1}^n\E_{\bxi}
\left|
\sigma\alpha_j(a\bx_i+\sigma\bxi)
\left(
\widetilde\bk_j^{(r)}-
\sum_h\alpha_h(a\bx_i+\sigma\bxi)\widetilde\bk_h^{(r)}
\right)^\top
\left(
\sum_h\alpha_h(a\bx_i+\sigma\bxi)\widetilde\bk_h^{(r)}
\right)
\right|
\notag\\
&\le
\frac{c_5}{m}
\left(\max_h\|\widetilde\bk_h^{(r)}\|_2\right)^2.
\label{eq:centered-rem-5-scalar-bound}
\end{align}
Equation \eqref{eq:centered-softmax-jacobian} gives
\begin{align}
\left\|
\nabla_{a\bx_i+\sigma\bxi}
\left(
\sum_h\alpha_h(a\bx_i+\sigma\bxi)\widetilde\bk_h^{(r)}
\right)
\right\|_{\op}
&\le
2\left(\max_h\|\widetilde\bk_h^{(r)}\|_2\right)^2.
\label{eq:centered-softmax-jacobian-op}
\end{align}
Direct differentiation gives
\begin{align}
&\nabla_{a\bx_i+\sigma\bxi}\Bigg[
\sigma\alpha_j(a\bx_i+\sigma\bxi)
\left(
\widetilde\bk_j^{(r)}-
\sum_h\alpha_h(a\bx_i+\sigma\bxi)\widetilde\bk_h^{(r)}
\right)^\top
\left(
\sum_h\alpha_h(a\bx_i+\sigma\bxi)\widetilde\bk_h^{(r)}
\right)
\Bigg]
\notag\\
&=
\sigma\alpha_j(a\bx_i+\sigma\bxi)
\left(
\widetilde\bk_j^{(r)}-
\sum_h\alpha_h(a\bx_i+\sigma\bxi)\widetilde\bk_h^{(r)}
\right)
\left(
\widetilde\bk_j^{(r)}-
\sum_h\alpha_h(a\bx_i+\sigma\bxi)\widetilde\bk_h^{(r)}
\right)^\top
\left(
\sum_h\alpha_h(a\bx_i+\sigma\bxi)\widetilde\bk_h^{(r)}
\right)
\notag\\
&+
\sigma\alpha_j(a\bx_i+\sigma\bxi)
\left\{
\nabla_{a\bx_i+\sigma\bxi}
\left(
\sum_h\alpha_h(a\bx_i+\sigma\bxi)\widetilde\bk_h^{(r)}
\right)
\right\}^\top
\left(
\widetilde\bk_j^{(r)}-
2\sum_h\alpha_h(a\bx_i+\sigma\bxi)\widetilde\bk_h^{(r)}
\right).
\label{eq:centered-rem-5-gradient-identity}
\end{align}
Applying \eqref{eq:centered-alpha-average},
\eqref{eq:centered-softmax-radius},
\eqref{eq:centered-softmax-jacobian-op}, and
\eqref{eq:softmax-radius-one} to
\eqref{eq:centered-rem-5-gradient-identity} gives
\begin{align}
&\frac1n\sum_{i=1}^n\E_{\bxi}
\left\|
\nabla_{a\bx_i+\sigma\bxi}\Bigg[
\sigma\alpha_j(a\bx_i+\sigma\bxi)
\left(
\widetilde\bk_j^{(r)}-
\sum_h\alpha_h(a\bx_i+\sigma\bxi)\widetilde\bk_h^{(r)}
\right)^\top
\left(
\sum_h\alpha_h(a\bx_i+\sigma\bxi)\widetilde\bk_h^{(r)}
\right)
\Bigg]
\right\|_2
\notag\\
&\le
\frac{c_5}{m}
\left(\max_h\|\widetilde\bk_h^{(r)}\|_2\right)^2.
\label{eq:centered-rem-5-gradient-bound}
\end{align}
Applying \eqref{eq:softmax-stein} to
\eqref{eq:centered-rem-5-integrand}, followed by
\eqref{eq:centered-rem-5-scalar-bound} and
\eqref{eq:centered-rem-5-gradient-bound}, gives
\begin{align}
&\frac1n\sum_{i=1}^n
\left\|
\E_{\bxi}\Bigg[
\sigma\alpha_j(a\bx_i+\sigma\bxi)(a\bx_i+\sigma\bxi)
\left(
\widetilde\bk_j^{(r)}-
\sum_h\alpha_h(a\bx_i+\sigma\bxi)\widetilde\bk_h^{(r)}
\right)^\top
\left(
\sum_h\alpha_h(a\bx_i+\sigma\bxi)\widetilde\bk_h^{(r)}
\right)
\Bigg]
\right\|_2
\notag\\
&\le
\frac{c_5}{m}
\left(\max_h\|\widetilde\bk_h^{(r)}\|_2\right)^2
\left(1+\max_i\|\bx_i\|_2\right).
\label{eq:centered-rem-5-bound}
\end{align}
Combining \eqref{eq:centered-rem-1-bound},
\eqref{eq:centered-rem-2-bound},
\eqref{eq:centered-rem-3-bound},
\eqref{eq:centered-rem-4-bound}, and
\eqref{eq:centered-rem-5-bound} with \eqref{eq:exact-centered-recursion},
and then applying \eqref{eq:centered-linear-matrix}, gives
\begin{align}
&\Bigg\|
\widetilde\bk_j^{(r+1)}
-
\Bigg\{
\Ib_d
-
\frac{4\eta\sigma^2}{dm}
\Bigg[
(1+\sigma^2\lambda^{(r)})\Ib_d
+a^2\lambda^{(r)}\widehat{\bm{\Sigma}}
+\frac a2
\left(
\bar\bk^{(r)}\bar\bx^\top
+\bar\bx\bar\bk^{(r)\top}
\right)
\Bigg]
\Bigg\}
\widetilde\bk_j^{(r)}
\Bigg\|_2
\notag\\
&\le
\frac{c_5\eta}{dm}
\left(\max_{h\in[m]}\|\widetilde\bk_h^{(r)}\|_2\right)^2
\left(1+\max_{i\in[n]}\|\bx_i\|_2\right)
\left(1+|\lambda^{(r)}|+\|\bar\bk^{(r)}\|_2\right),
\end{align}
which is \eqref{eq:centered-one-step-remainder}.
\end{proof}

\begin{lemma}
\label{lem:fast-lambda}
Under Assumption~\ref{assumption}, there exists a constant $c_6>0$ such that,
for all sufficiently large $d$, with probability at least
$
1-c_1e^{-c_2d}-c_1d^{-2},
$
there exists an integer
$
T_\lambda\le \frac{c_6\log d}{\eta}
$
such that, simultaneously for every $0\le r\le T_\lambda$,
\begin{align}
\left\|\bar\bk^{(r)}-\bar\bk^{(0)}\right\|_2
&\le \frac{c_6\log d}{dm},
\label{eq:fast-mean-movement}
\\
\max_{j\in[m]}
\left\|\widetilde\bk_j^{(r)}-\widetilde\bk_j^{(0)}\right\|_2
&\le
\frac{c_6\omega_0\log d}{dm}
\left(1+\sqrt{\frac{\log m}{d}}\right).
\label{eq:fast-centered-movement}
\end{align}
Moreover,
\begin{align}
\left|
1+
\left(\sigma^2+\frac{a^2}{d}\tr\widehat{\bm{\Sigma}}\right)
\lambda^{(T_\lambda)}
\right|
&\le \frac{c_6}{d}.
\label{eq:fast-lambda-terminal}
\end{align}
\end{lemma}

\begin{proof}
Work on the event of Lemma~\ref{lem:concentration}.  By
\eqref{eq:conc-mean} and $\|\bmu\|_2\le1$,
\begin{align}
\|\bar\bx\|_2
&\le1+c_3\tau\sqrt{\frac dn}
\le c_6.
\label{eq:fast-barx-bound}
\end{align}
Using
$\widehat{\bm{\Sigma}}=(\widehat{\bm{\Sigma}}-\bar\bx\bar\bx^\top)+
\bar\bx\bar\bx^\top$, \eqref{eq:conc-centered-cov},
\eqref{eq:fast-barx-bound}, and $\tau\le1$ gives
\begin{align}
\|\widehat{\bm{\Sigma}}\|_{\op}
&\le
\left\|\widehat{\bm{\Sigma}}-\bar\bx\bar\bx^\top-\tau^2\Ib_d\right\|_{\op}
+\tau^2+\|\bar\bx\|_2^2
\le c_6.
\label{eq:fast-sigma-op-bound}
\end{align}
Since $\widehat{\bm{\Sigma}}$ is positive semidefinite,
$d^{-1}\tr\widehat{\bm{\Sigma}}\le\|\widehat{\bm{\Sigma}}\|_{\op}$, so
\begin{align}
\sigma^2
\le
\sigma^2+\frac{a^2}{d}\tr\widehat{\bm{\Sigma}}
\le c_6.
\label{eq:fast-second-moment-bound}
\end{align}
Moreover, \eqref{eq:conc-max-x} gives
\begin{align}
1+\max_{i\in[n]}\|\bx_i\|_2
&\le
c_6\sqrt d\left(1+\sqrt{\frac{\log n}{d}}\right).
\label{eq:fast-max-x}
\end{align}
By Assumption~\ref{assumption}, \eqref{eq:fast-max-x} gives
\begin{align}
&c_3\omega_0\left(1+\sqrt{\frac{\log m}{d}}\right)
\left[a\max_i\|\bx_i\|_2+\sigma\right]
\longrightarrow0,
\label{eq:fast-initial-smallness}\\
&c_3\omega_0\left(1+\sqrt{\frac{\log m}{d}}\right)
\left(1+\max_i\|\bx_i\|_2\right)
\longrightarrow0.
\label{eq:fast-remainder-smallness}
\end{align}
Increasing $C_0$ in Assumption~\ref{assumption} if necessary,
\eqref{eq:fast-second-moment-bound} and $\eta\le C_0^{-1}$ give
\begin{align}
0<
2\eta\sigma^2
\left(\sigma^2+\frac{a^2}{d}\tr\widehat{\bm{\Sigma}}\right)
\le\frac12.
\label{eq:fast-step-size}
\end{align}
Choose the integer
\begin{align}
T_\lambda
=
\left\lceil
\frac{\log d}{
2\eta\sigma^2
\left(\sigma^2+\frac{a^2}{d}\tr\widehat{\bm{\Sigma}}\right)}
\right\rceil.
\label{eq:fast-time-definition}
\end{align}
Since the denominator in \eqref{eq:fast-time-definition} is at least
$2\eta\sigma^4$, for all sufficiently large $d$,
\begin{align}
T_\lambda+1
&\le
\frac{\log d}{2\eta\sigma^4}+2
\le
\frac{c_6\log d}{\eta}.
\label{eq:fast-time-bound}
\end{align}
By \eqref{eq:conc-kmean} and \eqref{eq:conc-centered-init}, for all
sufficiently large $d$,
\begin{align}
\|\bar\bk^{(0)}\|_2
&\le c_3\frac{\omega_0}{\sqrt m}<1,
&
\max_j\|\widetilde\bk_j^{(0)}\|_2
&\le
c_3\omega_0\left(1+\sqrt{\frac{\log m}{d}}\right).
\label{eq:fast-initial-bounds}
\end{align}
Since $\lambda^{(0)}=0$, let $R$ be the largest integer in
$[0,T_\lambda]$ such that, for every $0\le r\le R$,
\begin{align}
|\lambda^{(r)}|&\le\frac{2}{\sigma^2},
&
\|\bar\bk^{(r)}\|_2&\le1,
\notag\\
\max_j\|\widetilde\bk_j^{(r)}\|_2
&\le
2c_3\omega_0\left(1+\sqrt{\frac{\log m}{d}}\right).
\label{eq:fast-stopping}
\end{align}
Equation \eqref{eq:fast-initial-bounds} shows that $R\ge0$.
For $0\le r\le R$, \eqref{eq:fast-initial-smallness} and
\eqref{eq:fast-stopping} imply the hypothesis
\eqref{eq:softmax-small-logit-assumption} for all sufficiently large $d$.
Applying \eqref{eq:softmax-lambda-force} and
\eqref{eq:softmax-mean-force} under \eqref{eq:fast-stopping} gives
\begin{align}
0
&\le
\frac1{dn}\sum_{i=1}^n\E_{\bxi}
\left[
(a\bx_i+\sigma\bxi)^\top
\sum_h\alpha_h(a\bx_i+\sigma\bxi)\widetilde\bk_h^{(r)}
\right]
\le
\frac{4c_5c_3^2\omega_0^2}{d}
\left(1+\sqrt{\frac{\log m}{d}}\right)^2,
\label{eq:fast-scalar-force}
\end{align}
and
\begin{align}
&\left\|
\frac1n\sum_{i=1}^n\E_{\bxi}
\sum_h\alpha_h(a\bx_i+\sigma\bxi)\widetilde\bk_h^{(r)}
\right\|_2
\le
4c_5c_3^2\omega_0^2
\left(1+\sqrt{\frac{\log m}{d}}\right)^2.
\label{eq:fast-vector-force}
\end{align}
Using \eqref{eq:exact-lambda-recursion}, \eqref{eq:fast-step-size},
\eqref{eq:fast-barx-bound}, \eqref{eq:fast-stopping}, and
\eqref{eq:fast-scalar-force},
\begin{align}
|\lambda^{(r+1)}|
&\le
\left[
1-2\eta\sigma^2
\left(\sigma^2+\frac{a^2}{d}\tr\widehat{\bm{\Sigma}}\right)
\right]|\lambda^{(r)}|
+
2\eta\sigma^2
\left[
1+\frac{c_6}{d}
+\frac{4c_5c_3^2\omega_0^2}{d}
\left(1+\sqrt{\frac{\log m}{d}}\right)^2
\right].
\label{eq:fast-lambda-absolute-recursion}
\end{align}
Iterating \eqref{eq:fast-lambda-absolute-recursion} from
$\lambda^{(0)}=0$ and summing the geometric series yields, for every
$0\le r\le R+1$,
\begin{align}
|\lambda^{(r)}|
&\le
\frac{
1+\frac{c_6}{d}
+\frac{4c_5c_3^2\omega_0^2}{d}
\left(1+\sqrt{\frac{\log m}{d}}\right)^2
}{
\sigma^2+\frac{a^2}{d}\tr\widehat{\bm{\Sigma}}}.
\label{eq:fast-lambda-uniform}
\end{align}
By Assumption~\ref{assumption}, applying the lower bound in
\eqref{eq:fast-second-moment-bound} to \eqref{eq:fast-lambda-uniform} gives,
for all sufficiently large $d$,
\begin{align}
\sup_{0\le r\le R+1}|\lambda^{(r)}|
&\le\frac{3}{2\sigma^2}
<\frac{2}{\sigma^2}.
\label{eq:fast-lambda-strict}
\end{align}
Next, \eqref{eq:exact-mean-recursion}, \eqref{eq:fast-vector-force},
\eqref{eq:fast-barx-bound}, \eqref{eq:fast-stopping}, and
\eqref{eq:fast-lambda-strict} give
\begin{align}
\|\bar\bk^{(r+1)}-\bar\bk^{(r)}\|_2
&\le
\frac{2\eta\sigma^2}{dm}
\Bigg[
1+
\frac{3a c_6}{2\sigma^2}
+4c_5c_3^2\omega_0^2
\left(1+\sqrt{\frac{\log m}{d}}\right)^2
\Bigg]
\le\frac{c_6\eta}{dm}.
\label{eq:fast-mean-one-step}
\end{align}
Applying \eqref{eq:fast-mean-one-step} and \eqref{eq:fast-time-bound},
for every $0\le r\le R+1$, gives
\begin{align}
\|\bar\bk^{(r)}-\bar\bk^{(0)}\|_2
&\le
\frac{c_6\eta r}{dm}
\le
\frac{c_6\eta(T_\lambda+1)}{dm}
\le
\frac{c_6\log d}{dm}.
\label{eq:fast-mean-before-closure}
\end{align}
Applying \eqref{eq:conc-kmean} to \eqref{eq:fast-mean-before-closure} gives
\begin{align}
\sup_{0\le r\le R+1}\|\bar\bk^{(r)}\|_2
&\le
c_3\frac{\omega_0}{\sqrt m}
+\frac{c_6\log d}{dm}<1
\label{eq:fast-mean-strict}
\end{align}
for all sufficiently large $d$. For the centered variables, \eqref{eq:fast-barx-bound},
\eqref{eq:fast-sigma-op-bound}, \eqref{eq:fast-stopping}, and
\eqref{eq:fast-lambda-strict} give
\begin{align}
&\left\|
(1+\sigma^2\lambda^{(r)})\Ib_d
+a^2\lambda^{(r)}\widehat{\bm{\Sigma}}
+\frac a2\left(
\bar\bk^{(r)}\bar\bx^\top+\bar\bx\bar\bk^{(r)\top}
\right)
\right\|_{\op}
\le c_6.
\label{eq:fast-centered-linear-bound}
\end{align}
Subtracting $\widetilde\bk_j^{(r)}$ from both sides of
\eqref{eq:centered-one-step-remainder}, and applying
\eqref{eq:fast-centered-linear-bound} and \eqref{eq:fast-stopping}, gives
\begin{align}
&\|\widetilde\bk_j^{(r+1)}-\widetilde\bk_j^{(r)}\|_2
\le
\frac{c_6\eta}{dm}
\omega_0\left(1+\sqrt{\frac{\log m}{d}}\right)
+
\frac{c_6\eta}{dm}
\omega_0^2\left(1+\sqrt{\frac{\log m}{d}}\right)^2
\left(1+\max_i\|\bx_i\|_2\right).
\label{eq:fast-centered-one-step-unsimplified}
\end{align}
By \eqref{eq:fast-remainder-smallness}, for all sufficiently large $d$,
\begin{align}
\omega_0^2
\left(1+\sqrt{\frac{\log m}{d}}\right)^2
\left(1+\max_i\|\bx_i\|_2\right)
&\le
c_6\omega_0
\left(1+\sqrt{\frac{\log m}{d}}\right).
\label{eq:fast-centered-remainder-absorption}
\end{align}
Applying \eqref{eq:fast-centered-one-step-unsimplified} and
\eqref{eq:fast-centered-remainder-absorption} gives
\begin{align}
\max_j\|\widetilde\bk_j^{(r+1)}-\widetilde\bk_j^{(r)}\|_2
&\le
\frac{c_6\eta\omega_0}{dm}
\left(1+\sqrt{\frac{\log m}{d}}\right).
\label{eq:fast-centered-one-step}
\end{align}
Summing \eqref{eq:fast-centered-one-step} and using
\eqref{eq:fast-time-bound}, for every $0\le r\le R+1$,
\begin{align}
\max_j
\|\widetilde\bk_j^{(r)}-\widetilde\bk_j^{(0)}\|_2
&\le
\frac{c_6\omega_0\log d}{dm}
\left(1+\sqrt{\frac{\log m}{d}}\right).
\label{eq:fast-centered-before-closure}
\end{align}
Since $m>d$, $\log d/(dm)\to0$.  Equations
\eqref{eq:fast-initial-bounds} and \eqref{eq:fast-centered-before-closure}
therefore imply
\begin{align}
\sup_{0\le r\le R+1}\max_j\|\widetilde\bk_j^{(r)}\|_2
&\le
\frac32c_3\omega_0
\left(1+\sqrt{\frac{\log m}{d}}\right)
<
2c_3\omega_0
\left(1+\sqrt{\frac{\log m}{d}}\right).
\label{eq:fast-centered-strict}
\end{align}
If $R<T_\lambda$, equations \eqref{eq:fast-lambda-strict},
\eqref{eq:fast-mean-strict}, and \eqref{eq:fast-centered-strict} show that
all three inequalities in \eqref{eq:fast-stopping} hold strictly at
$r=R+1$, contradicting the maximality of $R$.  Hence $R=T_\lambda$.
Equations \eqref{eq:fast-mean-before-closure} and
\eqref{eq:fast-centered-before-closure} prove
\eqref{eq:fast-mean-movement} and \eqref{eq:fast-centered-movement}.
Finally, rearranging \eqref{eq:exact-lambda-recursion}, for
$0\le r<T_\lambda$,
\begin{align}
&\lambda^{(r+1)}+
\frac1{\sigma^2+\frac{a^2}{d}\tr\widehat{\bm{\Sigma}}}
=
\left[
1-2\eta\sigma^2
\left(\sigma^2+\frac{a^2}{d}\tr\widehat{\bm{\Sigma}}\right)
\right]
\left[
\lambda^{(r)}+
\frac1{\sigma^2+\frac{a^2}{d}\tr\widehat{\bm{\Sigma}}}
\right]
\notag\\
&-
2\eta\sigma^2
\Bigg[
\frac a d\bar\bx^\top\bar\bk^{(r)}
+
\frac1{dn}\sum_{i=1}^n\E_{\bxi}
\left[
(a\bx_i+\sigma\bxi)^\top
\sum_h\alpha_h(a\bx_i+\sigma\bxi)\widetilde\bk_h^{(r)}
\right]
\Bigg].
\label{eq:fast-tracking-recursion}
\end{align}
By \eqref{eq:conc-kmean}, \eqref{eq:fast-mean-movement},
\eqref{eq:fast-barx-bound}, \eqref{eq:fast-scalar-force},
Assumption~\ref{assumption}, and $m>d$, for all
$0\le r<T_\lambda$ and all sufficiently large $d$,
\begin{align}
&\left|
\frac a d\bar\bx^\top\bar\bk^{(r)}
+
\frac1{dn}\sum_{i=1}^n\E_{\bxi}
\left[
(a\bx_i+\sigma\bxi)^\top
\sum_h\alpha_h(a\bx_i+\sigma\bxi)\widetilde\bk_h^{(r)}
\right]
\right|
\notag\\
&\le
\frac{c_6}{d}
\left[
\frac{\omega_0}{\sqrt m}
+\frac{\log d}{dm}
+\omega_0^2
\left(1+\sqrt{\frac{\log m}{d}}\right)^2
\right]
\le\frac{c_6}{d}.
\label{eq:fast-tracking-force}
\end{align}
Iterating \eqref{eq:fast-tracking-recursion} from $\lambda^{(0)}=0$,
using \eqref{eq:fast-step-size} and \eqref{eq:fast-tracking-force}, gives
\begin{align}
&\left|
1+
\left(\sigma^2+\frac{a^2}{d}\tr\widehat{\bm{\Sigma}}\right)
\lambda^{(T_\lambda)}
\right|
\le
\left[
1-2\eta\sigma^2
\left(\sigma^2+\frac{a^2}{d}\tr\widehat{\bm{\Sigma}}\right)
\right]^{T_\lambda}
\notag\\
&+
\left(\sigma^2+\frac{a^2}{d}\tr\widehat{\bm{\Sigma}}\right)
(2\eta\sigma^2)\frac{c_6}{d}
\sum_{s=0}^{T_\lambda-1}
\left[
1-2\eta\sigma^2
\left(\sigma^2+\frac{a^2}{d}\tr\widehat{\bm{\Sigma}}\right)
\right]^s
\le
\left[
1-2\eta\sigma^2
\left(\sigma^2+\frac{a^2}{d}\tr\widehat{\bm{\Sigma}}\right)
\right]^{T_\lambda}
+\frac{c_6}{d}.
\label{eq:fast-terminal-before-geometric}
\end{align}
By $1-x\le e^{-x}$ and \eqref{eq:fast-time-definition},
\begin{align}
\left[
1-2\eta\sigma^2
\left(\sigma^2+\frac{a^2}{d}\tr\widehat{\bm{\Sigma}}\right)
\right]^{T_\lambda}
&\le\frac1d.
\label{eq:fast-terminal-geometric}
\end{align}
Combining \eqref{eq:fast-terminal-before-geometric} and
\eqref{eq:fast-terminal-geometric}, and enlarging $c_6$ if necessary, gives
\begin{align}
\left|
1+
\left(\sigma^2+\frac{a^2}{d}\tr\widehat{\bm{\Sigma}}\right)
\lambda^{(T_\lambda)}
\right|
&\le\frac{c_6}{d},
\end{align}
which is \eqref{eq:fast-lambda-terminal}.
\end{proof}

\begin{lemma}
\label{lem:population-dynamics}
Under Assumption~\ref{assumption}, there exist constants
$c_7,c_8>0$ such that, for all sufficiently large $d$, with probability
at least
$
1-c_1e^{-c_2d}-c_1d^{-2},
$
the following holds.  Let $T_\lambda$ be given by Lemma~\ref{lem:fast-lambda}.
For every integer $R\ge T_\lambda$ such that
\begin{align}
\left(
\sup_{T_\lambda\le s\le R}
\max_{j\in[m]}
\|\widetilde\bk_j^{(s)}\|_2
\right)
\left[
a\max_{i\in[n]}\|\bx_i\|_2+\sigma
\right]
\le c_4,
\label{eq:population-dynamics-small-logit}
\end{align}
simultaneously for every $T_\lambda\le r\le R+1$,
\begin{align}
\left\|
\bar\bk^{(r)}-
\frac{a\bmu}{\sigma^2+a^2\tau^2}
\right\|_2
&\le
c_7\exp\left\{-\frac{c_8\eta(r-T_\lambda)}{dm}\right\}
+
c_7
\left(
\sup_{T_\lambda\le s\le R}
\max_{j\in[m]}
\|\widetilde\bk_j^{(s)}\|_2
\right)^2
+
c_7\sqrt{\frac dn}
+c_7\sqrt{\frac{\log d}{dn}},
\label{eq:population-dynamics-mean}
\end{align}
and
\begin{align}
\left|
\lambda^{(r)}+
\frac1{\sigma^2+a^2\tau^2}
\right|
&\le
\frac{c_7}{d}
\left[
1+
\left(
\sup_{T_\lambda\le s\le R}
\max_{j\in[m]}
\|\widetilde\bk_j^{(s)}\|_2
\right)^2
\right]
+c_7\sqrt{\frac{\log d}{dn}}.
\label{eq:population-dynamics-lambda}
\end{align}
\end{lemma}

\begin{proof}
Work on the event of Lemma~\ref{lem:concentration}.  Equations
\eqref{eq:conc-mean} and \eqref{eq:conc-centered-cov} give, for all
sufficiently large $d$,
\begin{align}
\|\bar\bx\|_2&\le c_7,
&
\|\widehat{\bm{\Sigma}}\|_{\op}&\le c_7,
\label{eq:mean-basic-bounds}\\
\sigma^2
&\le
\sigma^2+\frac{a^2}{d}\tr(\widehat{\bm{\Sigma}}-\bar\bx\bar\bx^\top)
\le c_7.
\label{eq:mean-denominator-bounds}
\end{align}
For every $T_\lambda\le s\le R$, applying
\eqref{eq:softmax-mean-force} and \eqref{eq:softmax-lambda-force} under
\eqref{eq:population-dynamics-small-logit} gives
\begin{align}
&\left\|
\frac1n\sum_{i=1}^n\E_{\bxi}
\sum_{h=1}^m\alpha_h(a\bx_i+\sigma\bxi)
\widetilde\bk_h^{(s)}
\right\|_2
\le
c_5
\left(
\sup_{T_\lambda\le q\le R}\max_{j\in[m]}
\|\widetilde\bk_j^{(q)}\|_2
\right)^2,
\label{eq:mean-vector-force}\\
0
&\le
\frac1{dn}\sum_{i=1}^n\E_{\bxi}
\left[
(a\bx_i+\sigma\bxi)^\top
\sum_{h=1}^m\alpha_h(a\bx_i+\sigma\bxi)
\widetilde\bk_h^{(s)}
\right]
\le
\frac{c_5}{d}
\left(
\sup_{T_\lambda\le q\le R}\max_{j\in[m]}
\|\widetilde\bk_j^{(q)}\|_2
\right)^2.
\label{eq:mean-scalar-force}
\end{align}
Direct calculation gives
\begin{align}
&\frac{a\bar\bx}{
\sigma^2+\frac{a^2}{d}\tr(\widehat{\bm{\Sigma}}-\bar\bx\bar\bx^\top)}
+a\left[
-\frac1{
\sigma^2+\frac{a^2}{d}\tr(\widehat{\bm{\Sigma}}-\bar\bx\bar\bx^\top)}
\right]\bar\bx=\bm{0},
\label{eq:mean-stationary-mean}\\
&\left(\sigma^2+\frac{a^2}{d}\tr\widehat{\bm{\Sigma}}\right)
\left[
-\frac1{
\sigma^2+\frac{a^2}{d}\tr(\widehat{\bm{\Sigma}}-\bar\bx\bar\bx^\top)}
\right]
+1
+\frac{a}{d}\bar\bx^\top
\frac{a\bar\bx}{
\sigma^2+\frac{a^2}{d}\tr(\widehat{\bm{\Sigma}}-\bar\bx\bar\bx^\top)}
=0.
\label{eq:mean-stationary-lambda}
\end{align}
Subtracting \eqref{eq:mean-stationary-lambda} and
\eqref{eq:mean-stationary-mean} from
\eqref{eq:exact-lambda-recursion} and \eqref{eq:exact-mean-recursion}
gives
\begin{align}
&\begin{pmatrix}
\displaystyle
\lambda^{(s+1)}+
\frac1{
\sigma^2+\frac{a^2}{d}\tr(\widehat{\bm{\Sigma}}-\bar\bx\bar\bx^\top)}
\\[3mm]
\displaystyle
\sqrt m\left(
\bar\bk^{(s+1)}-
\frac{a\bar\bx}{
\sigma^2+\frac{a^2}{d}\tr(\widehat{\bm{\Sigma}}-\bar\bx\bar\bx^\top)}
\right)
\end{pmatrix}
\notag\\
&=\left[
\Ib_{d+1}-2\eta\sigma^2
\begin{pmatrix}
\displaystyle \sigma^2+\frac{a^2}{d}\tr\widehat{\bm{\Sigma}}
&\displaystyle \frac{a\bar\bx^\top}{d\sqrt m}
\\[2mm]
\displaystyle \frac{a\bar\bx}{d\sqrt m}
&\displaystyle \frac1{dm}\Ib_d
\end{pmatrix}
\right]
\begin{pmatrix}
\displaystyle
\lambda^{(s)}+
\frac1{
\sigma^2+\frac{a^2}{d}\tr(\widehat{\bm{\Sigma}}-\bar\bx\bar\bx^\top)}
\\[3mm]
\displaystyle
\sqrt m\left(
\bar\bk^{(s)}-
\frac{a\bar\bx}{
\sigma^2+\frac{a^2}{d}\tr(\widehat{\bm{\Sigma}}-\bar\bx\bar\bx^\top)}
\right)
\end{pmatrix}
\notag\\
&-2\eta\sigma^2
\begin{pmatrix}
\displaystyle
\frac1{dn}\sum_{i=1}^n\E_{\bxi}
\left[
(a\bx_i+\sigma\bxi)^\top
\sum_{h=1}^m\alpha_h(a\bx_i+\sigma\bxi)
\widetilde\bk_h^{(s)}
\right]
\\[4mm]
\displaystyle
\frac1{d\sqrt m}\frac1n\sum_{i=1}^n\E_{\bxi}
\sum_{h=1}^m\alpha_h(a\bx_i+\sigma\bxi)
\widetilde\bk_h^{(s)}
\end{pmatrix}.
\label{eq:mean-block-recursion}
\end{align}
If $\bar\bx=\bm{0}$, the symmetric matrix in
\eqref{eq:mean-block-recursion} equals
\begin{align}
\begin{pmatrix}
\displaystyle \sigma^2+\frac{a^2}{d}\tr\widehat{\bm{\Sigma}}&\bm{0}\\[1mm]
\bm{0}&\displaystyle\frac1{dm}\Ib_d
\end{pmatrix}.
\label{eq:mean-zero-block}
\end{align}
If $\bar\bx\ne\bm{0}$ and $\bm v\in\R^d$ satisfies
$\bar\bx^\top\bm v=0$, direct multiplication gives
\begin{align}
\begin{pmatrix}
\displaystyle \sigma^2+\frac{a^2}{d}\tr\widehat{\bm{\Sigma}}
&\displaystyle \frac{a\bar\bx^\top}{d\sqrt m}
\\[2mm]
\displaystyle \frac{a\bar\bx}{d\sqrt m}
&\displaystyle \frac1{dm}\Ib_d
\end{pmatrix}
\begin{pmatrix}0\\ \bm v\end{pmatrix}
&=
\frac1{dm}
\begin{pmatrix}0\\ \bm v\end{pmatrix}.
\label{eq:mean-orthogonal-eigenvalue}
\end{align}
On $\operatorname{span}\{(1,\bm{0}),(0,\bar\bx)\}$, direct multiplication in
$\{(1,\bm{0}),(0,\bar\bx/\|\bar\bx\|_2)\}$ gives the two-dimensional matrix
whose trace and determinant satisfy
\begin{align}
&\tr
\begin{pmatrix}
\displaystyle \sigma^2+\frac{a^2}{d}\tr\widehat{\bm{\Sigma}}
&\displaystyle \frac{a\|\bar\bx\|_2}{d\sqrt m}
\\[2mm]
\displaystyle \frac{a\|\bar\bx\|_2}{d\sqrt m}
&\displaystyle \frac1{dm}
\end{pmatrix}
=
\sigma^2+\frac{a^2}{d}\tr\widehat{\bm{\Sigma}}+\frac1{dm},
\label{eq:mean-two-dimensional-trace}\\
&\det
\begin{pmatrix}
\displaystyle \sigma^2+\frac{a^2}{d}\tr\widehat{\bm{\Sigma}}
&\displaystyle \frac{a\|\bar\bx\|_2}{d\sqrt m}
\\[2mm]
\displaystyle \frac{a\|\bar\bx\|_2}{d\sqrt m}
&\displaystyle \frac1{dm}
\end{pmatrix}
=
\frac1{dm}
\left[
\sigma^2+\frac{a^2}{d}\tr(\widehat{\bm{\Sigma}}-\bar\bx\bar\bx^\top)
\right].
\label{eq:mean-two-dimensional-determinant}
\end{align}
Applying \eqref{eq:mean-two-dimensional-trace},
\eqref{eq:mean-two-dimensional-determinant},
\eqref{eq:mean-basic-bounds}, and
\eqref{eq:mean-denominator-bounds} gives
\begin{align}
&\lambda_{\max}\!\left(
\begin{pmatrix}
\displaystyle \sigma^2+\frac{a^2}{d}\tr\widehat{\bm{\Sigma}}
&\displaystyle \frac{a\|\bar\bx\|_2}{d\sqrt m}
\\[2mm]
\displaystyle \frac{a\|\bar\bx\|_2}{d\sqrt m}
&\displaystyle \frac1{dm}
\end{pmatrix}
\right)
\le c_7,
\notag\\
&\lambda_{\min}\!\left(
\begin{pmatrix}
\displaystyle \sigma^2+\frac{a^2}{d}\tr\widehat{\bm{\Sigma}}
&\displaystyle \frac{a\|\bar\bx\|_2}{d\sqrt m}
\\[2mm]
\displaystyle \frac{a\|\bar\bx\|_2}{d\sqrt m}
&\displaystyle \frac1{dm}
\end{pmatrix}
\right)
=
\frac{
\det\!\left(
\begin{pmatrix}
\displaystyle \sigma^2+\frac{a^2}{d}\tr\widehat{\bm{\Sigma}}
&\displaystyle \frac{a\|\bar\bx\|_2}{d\sqrt m}
\\[2mm]
\displaystyle \frac{a\|\bar\bx\|_2}{d\sqrt m}
&\displaystyle \frac1{dm}
\end{pmatrix}
\right)
}{
\lambda_{\max}\!\left(
\begin{pmatrix}
\displaystyle \sigma^2+\frac{a^2}{d}\tr\widehat{\bm{\Sigma}}
&\displaystyle \frac{a\|\bar\bx\|_2}{d\sqrt m}
\\[2mm]
\displaystyle \frac{a\|\bar\bx\|_2}{d\sqrt m}
&\displaystyle \frac1{dm}
\end{pmatrix}
\right)
}
\ge \frac{c_7^{-1}}{dm}.
\label{eq:mean-two-dimensional-spectrum}
\end{align}
Applying \eqref{eq:mean-zero-block} when $\bar\bx=\bm{0}$, and applying
\eqref{eq:mean-two-dimensional-spectrum} together with
\eqref{eq:mean-orthogonal-eigenvalue} when $\bar\bx\ne\bm{0}$, gives
\begin{align}
\frac{c_7^{-1}}{dm}\Ib_{d+1}
&\preceq
\begin{pmatrix}
\displaystyle \sigma^2+\frac{a^2}{d}\tr\widehat{\bm{\Sigma}}
&\displaystyle \frac{a\bar\bx^\top}{d\sqrt m}
\\[2mm]
\displaystyle \frac{a\bar\bx}{d\sqrt m}
&\displaystyle \frac1{dm}\Ib_d
\end{pmatrix}
\preceq c_7\Ib_{d+1}.
\label{eq:mean-spectrum}
\end{align}
Increasing $C_0$ in Assumption~\ref{assumption} if necessary gives
$2\eta\sigma^2c_7\le1/2$, and therefore
\begin{align}
&\left\|
\Ib_{d+1}-2\eta\sigma^2
\begin{pmatrix}
\displaystyle \sigma^2+\frac{a^2}{d}\tr\widehat{\bm{\Sigma}}
&\displaystyle \frac{a\bar\bx^\top}{d\sqrt m}
\\[2mm]
\displaystyle \frac{a\bar\bx}{d\sqrt m}
&\displaystyle \frac1{dm}\Ib_d
\end{pmatrix}
\right\|_{\op}
\le
1-\frac{c_8\eta}{dm}.
\label{eq:mean-linear-contraction}
\end{align}
Apply block elimination to the attention forcing in \eqref{eq:mean-block-recursion}:
\begin{align}
&\left[
\begin{pmatrix}
\displaystyle \sigma^2+\frac{a^2}{d}\tr\widehat{\bm{\Sigma}}
&\displaystyle \frac{a\bar\bx^\top}{d\sqrt m}
\\[2mm]
\displaystyle \frac{a\bar\bx}{d\sqrt m}
&\displaystyle \frac1{dm}\Ib_d
\end{pmatrix}^{-1}
\begin{pmatrix}
\displaystyle
\frac1{dn}\sum_{i=1}^n\E_{\bxi}
\left[
(a\bx_i+\sigma\bxi)^\top
\sum_{h=1}^m\alpha_h(a\bx_i+\sigma\bxi)
\widetilde\bk_h^{(s)}
\right]
\\[4mm]
\displaystyle
\frac1{d\sqrt m}\frac1n\sum_{i=1}^n\E_{\bxi}
\sum_{h=1}^m\alpha_h(a\bx_i+\sigma\bxi)
\widetilde\bk_h^{(s)}
\end{pmatrix}
\right]_1
\notag\\
&=
\frac{
\displaystyle
\frac1{dn}\sum_{i=1}^n\E_{\bxi}
\left[
(a\bx_i+\sigma\bxi)^\top
\sum_{h=1}^m\alpha_h(a\bx_i+\sigma\bxi)
\widetilde\bk_h^{(s)}
\right]
-
\displaystyle
\frac a d\bar\bx^\top
\frac1n\sum_{i=1}^n\E_{\bxi}
\sum_{h=1}^m\alpha_h(a\bx_i+\sigma\bxi)
\widetilde\bk_h^{(s)}
}{
\displaystyle
\sigma^2+\frac{a^2}{d}\tr(\widehat{\bm{\Sigma}}-\bar\bx\bar\bx^\top)
},
\label{eq:mean-forcing-inverse-first-coordinate}
\end{align}
and
\begin{align}
&\frac1{\sqrt m}
\left[
\begin{pmatrix}
\displaystyle \sigma^2+\frac{a^2}{d}\tr\widehat{\bm{\Sigma}}
&\displaystyle \frac{a\bar\bx^\top}{d\sqrt m}
\\[2mm]
\displaystyle \frac{a\bar\bx}{d\sqrt m}
&\displaystyle \frac1{dm}\Ib_d
\end{pmatrix}^{-1}
\begin{pmatrix}
\displaystyle
\frac1{dn}\sum_{i=1}^n\E_{\bxi}
\left[
(a\bx_i+\sigma\bxi)^\top
\sum_{h=1}^m\alpha_h(a\bx_i+\sigma\bxi)
\widetilde\bk_h^{(s)}
\right]
\\[4mm]
\displaystyle
\frac1{d\sqrt m}\frac1n\sum_{i=1}^n\E_{\bxi}
\sum_{h=1}^m\alpha_h(a\bx_i+\sigma\bxi)
\widetilde\bk_h^{(s)}
\end{pmatrix}
\right]_{2:d+1}
\notag\\
&=
\frac1n\sum_{i=1}^n\E_{\bxi}
\sum_{h=1}^m\alpha_h(a\bx_i+\sigma\bxi)
\widetilde\bk_h^{(s)}
-
\frac{a\bar\bx}{
\sigma^2+\frac{a^2}{d}\tr(\widehat{\bm{\Sigma}}-\bar\bx\bar\bx^\top)}
\Bigg\{
\frac1{dn}\sum_{i=1}^n\E_{\bxi}
\left[
(a\bx_i+\sigma\bxi)^\top
\sum_{h=1}^m\alpha_h(a\bx_i+\sigma\bxi)
\widetilde\bk_h^{(s)}
\right]
\notag\\
&\hspace{52mm}-
\frac a d\bar\bx^\top
\frac1n\sum_{i=1}^n\E_{\bxi}
\sum_{h=1}^m\alpha_h(a\bx_i+\sigma\bxi)
\widetilde\bk_h^{(s)}
\Bigg\}.
\label{eq:mean-forcing-inverse-lower-coordinate}
\end{align}
Applying \eqref{eq:mean-vector-force}, \eqref{eq:mean-scalar-force},
\eqref{eq:mean-basic-bounds}, and \eqref{eq:mean-denominator-bounds} to
\eqref{eq:mean-forcing-inverse-first-coordinate} and
\eqref{eq:mean-forcing-inverse-lower-coordinate} gives
\begin{align}
&\frac1{\sqrt m}
\left\|
\begin{pmatrix}
\displaystyle \sigma^2+\frac{a^2}{d}\tr\widehat{\bm{\Sigma}}
&\displaystyle \frac{a\bar\bx^\top}{d\sqrt m}
\\[2mm]
\displaystyle \frac{a\bar\bx}{d\sqrt m}
&\displaystyle \frac1{dm}\Ib_d
\end{pmatrix}^{-1}
\begin{pmatrix}
\displaystyle
\frac1{dn}\sum_{i=1}^n\E_{\bxi}
\left[
(a\bx_i+\sigma\bxi)^\top
\sum_{h=1}^m\alpha_h(a\bx_i+\sigma\bxi)
\widetilde\bk_h^{(s)}
\right]
\\[4mm]
\displaystyle
\frac1{d\sqrt m}\frac1n\sum_{i=1}^n\E_{\bxi}
\sum_{h=1}^m\alpha_h(a\bx_i+\sigma\bxi)
\widetilde\bk_h^{(s)}
\end{pmatrix}
\right\|_2
\notag\\
&\le
c_7
\left(
\sup_{T_\lambda\le q\le R}\max_{j\in[m]}
\|\widetilde\bk_j^{(q)}\|_2
\right)^2.
\label{eq:mean-forcing-inverse-bound}
\end{align}

Iterating \eqref{eq:mean-block-recursion} from $T_\lambda$ to $r$ gives
\begin{align}
&\begin{pmatrix}
\displaystyle
\lambda^{(r)}+
\frac1{
\sigma^2+\frac{a^2}{d}\tr(\widehat{\bm{\Sigma}}-\bar\bx\bar\bx^\top)}
\\[3mm]
\displaystyle
\sqrt m\left(
\bar\bk^{(r)}-
\frac{a\bar\bx}{
\sigma^2+\frac{a^2}{d}\tr(\widehat{\bm{\Sigma}}-\bar\bx\bar\bx^\top)}
\right)
\end{pmatrix}
\notag\\
&=\left[
\Ib_{d+1}-2\eta\sigma^2
\begin{pmatrix}
\displaystyle \sigma^2+\frac{a^2}{d}\tr\widehat{\bm{\Sigma}}
&\displaystyle \frac{a\bar\bx^\top}{d\sqrt m}
\\[2mm]
\displaystyle \frac{a\bar\bx}{d\sqrt m}
&\displaystyle \frac1{dm}\Ib_d
\end{pmatrix}
\right]^{r-T_\lambda}
\begin{pmatrix}
\displaystyle
\lambda^{(T_\lambda)}+
\frac1{
\sigma^2+\frac{a^2}{d}\tr(\widehat{\bm{\Sigma}}-\bar\bx\bar\bx^\top)}
\\[3mm]
\displaystyle
\sqrt m\left(
\bar\bk^{(T_\lambda)}-
\frac{a\bar\bx}{
\sigma^2+\frac{a^2}{d}\tr(\widehat{\bm{\Sigma}}-\bar\bx\bar\bx^\top)}
\right)
\end{pmatrix}
\notag\\
&-2\eta\sigma^2
\sum_{s=T_\lambda}^{r-1}
\left[
\Ib_{d+1}-2\eta\sigma^2
\begin{pmatrix}
\displaystyle \sigma^2+\frac{a^2}{d}\tr\widehat{\bm{\Sigma}}
&\displaystyle \frac{a\bar\bx^\top}{d\sqrt m}
\\[2mm]
\displaystyle \frac{a\bar\bx}{d\sqrt m}
&\displaystyle \frac1{dm}\Ib_d
\end{pmatrix}
\right]^{r-1-s}
\begin{pmatrix}
\displaystyle
\frac1{dn}\sum_{i=1}^n\E_{\bxi}
\left[
(a\bx_i+\sigma\bxi)^\top
\sum_{h=1}^m\alpha_h(a\bx_i+\sigma\bxi)
\widetilde\bk_h^{(s)}
\right]
\\[4mm]
\displaystyle
\frac1{d\sqrt m}\frac1n\sum_{i=1}^n\E_{\bxi}
\sum_{h=1}^m\alpha_h(a\bx_i+\sigma\bxi)
\widetilde\bk_h^{(s)}
\end{pmatrix}.
\label{eq:mean-variation-of-constants}
\end{align}
The symmetric matrix in \eqref{eq:mean-block-recursion} has at most
three distinct eigenspaces.  For every eigenvalue $\nu$, equations
\eqref{eq:mean-spectrum} and \eqref{eq:mean-linear-contraction} give
\begin{align}
0
&\le 1-2\eta\sigma^2\nu<1,
&
\sum_{k=0}^{\infty}
2\eta\sigma^2\nu(1-2\eta\sigma^2\nu)^k
&=1.
\label{eq:mean-geometric-sum}
\end{align}
For every $T_\lambda\le r\le R+1$, applying the spectral theorem,
\eqref{eq:mean-geometric-sum}, and \eqref{eq:mean-forcing-inverse-bound} to the sum in \eqref{eq:mean-variation-of-constants} gives
\begin{align}
&\frac{2\eta\sigma^2}{\sqrt m}
\Bigg\|
\sum_{s=T_\lambda}^{r-1}
\left[
\Ib_{d+1}-2\eta\sigma^2
\begin{pmatrix}
\displaystyle \sigma^2+\frac{a^2}{d}\tr\widehat{\bm{\Sigma}}
&\displaystyle \frac{a\bar\bx^\top}{d\sqrt m}
\\[2mm]
\displaystyle \frac{a\bar\bx}{d\sqrt m}
&\displaystyle \frac1{dm}\Ib_d
\end{pmatrix}
\right]^{r-1-s}
\begin{pmatrix}
\displaystyle \sigma^2+\frac{a^2}{d}\tr\widehat{\bm{\Sigma}}
&\displaystyle \frac{a\bar\bx^\top}{d\sqrt m}
\\[2mm]
\displaystyle \frac{a\bar\bx}{d\sqrt m}
&\displaystyle \frac1{dm}\Ib_d
\end{pmatrix}
\notag\\[-1mm]
&\hspace{9mm}\times
\begin{pmatrix}
\displaystyle \sigma^2+\frac{a^2}{d}\tr\widehat{\bm{\Sigma}}
&\displaystyle \frac{a\bar\bx^\top}{d\sqrt m}
\\[2mm]
\displaystyle \frac{a\bar\bx}{d\sqrt m}
&\displaystyle \frac1{dm}\Ib_d
\end{pmatrix}^{-1}
\begin{pmatrix}
\displaystyle
\frac1{dn}\sum_{i=1}^n\E_{\bxi}
\left[
(a\bx_i+\sigma\bxi)^\top
\sum_{h=1}^m\alpha_h(a\bx_i+\sigma\bxi)
\widetilde\bk_h^{(s)}
\right]
\\[4mm]
\displaystyle
\frac1{d\sqrt m}\frac1n\sum_{i=1}^n\E_{\bxi}
\sum_{h=1}^m\alpha_h(a\bx_i+\sigma\bxi)
\widetilde\bk_h^{(s)}
\end{pmatrix}
\Bigg\|_2
\notag\\
&\le
3\sup_{T_\lambda\le s\le R}
\frac1{\sqrt m}
\Bigg\|
\begin{pmatrix}
\displaystyle \sigma^2+\frac{a^2}{d}\tr\widehat{\bm{\Sigma}}
&\displaystyle \frac{a\bar\bx^\top}{d\sqrt m}
\\[2mm]
\displaystyle \frac{a\bar\bx}{d\sqrt m}
&\displaystyle \frac1{dm}\Ib_d
\end{pmatrix}^{-1}
\begin{pmatrix}
\displaystyle
\frac1{dn}\sum_{i=1}^n\E_{\bxi}
\left[
(a\bx_i+\sigma\bxi)^\top
\sum_{h=1}^m\alpha_h(a\bx_i+\sigma\bxi)
\widetilde\bk_h^{(s)}
\right]
\\[4mm]
\displaystyle
\frac1{d\sqrt m}\frac1n\sum_{i=1}^n\E_{\bxi}
\sum_{h=1}^m\alpha_h(a\bx_i+\sigma\bxi)
\widetilde\bk_h^{(s)}
\end{pmatrix}
\Bigg\|_2
\notag\\
&\le
3c_7
\left(
\sup_{T_\lambda\le q\le R}\max_{j\in[m]}
\|\widetilde\bk_j^{(q)}\|_2
\right)^2.
\label{eq:mean-forcing-sum}
\end{align}
Apply \eqref{eq:mean-linear-contraction} to the initial vector propagated
for $r-T_\lambda$ steps in \eqref{eq:mean-variation-of-constants}:
\begin{align}
&\frac1{\sqrt m}
\left\|
\left[
\Ib_{d+1}-2\eta\sigma^2
\begin{pmatrix}
\displaystyle \sigma^2+\frac{a^2}{d}\tr\widehat{\bm{\Sigma}}
&\displaystyle \frac{a\bar\bx^\top}{d\sqrt m}
\\[2mm]
\displaystyle \frac{a\bar\bx}{d\sqrt m}
&\displaystyle \frac1{dm}\Ib_d
\end{pmatrix}
\right]^{r-T_\lambda}
\begin{pmatrix}
\displaystyle
\lambda^{(T_\lambda)}+
\frac1{\sigma^2+\frac{a^2}{d}\tr(\widehat{\bm{\Sigma}}-\bar\bx\bar\bx^\top)}
\\[3mm]
\displaystyle
\sqrt m\left(
\bar\bk^{(T_\lambda)}-
\frac{a\bar\bx}{\sigma^2+\frac{a^2}{d}\tr(\widehat{\bm{\Sigma}}-\bar\bx\bar\bx^\top)}
\right)
\end{pmatrix}
\right\|_2
\notag\\
&\le
\exp\left\{-\frac{c_8\eta(r-T_\lambda)}{dm}\right\}
\left[
\frac1{\sqrt m}
\left|
\lambda^{(T_\lambda)}+
\frac1{\sigma^2+\frac{a^2}{d}\tr(\widehat{\bm{\Sigma}}-\bar\bx\bar\bx^\top)}
\right|
\right.\left.
+\left\|
\bar\bk^{(T_\lambda)}-
\frac{a\bar\bx}{\sigma^2+\frac{a^2}{d}\tr(\widehat{\bm{\Sigma}}-\bar\bx\bar\bx^\top)}
\right\|_2
\right].
\label{eq:mean-homogeneous-contraction}
\end{align}
Applying \eqref{eq:mean-forcing-sum} and
\eqref{eq:mean-homogeneous-contraction} to
\eqref{eq:mean-variation-of-constants} gives, for every
$T_\lambda\le r\le R+1$,
\begin{align}
&\frac1{\sqrt m}
\left\|
\begin{pmatrix}
\displaystyle
\lambda^{(r)}+
\frac1{
\sigma^2+\frac{a^2}{d}\tr(\widehat{\bm{\Sigma}}-\bar\bx\bar\bx^\top)}
\\[3mm]
\displaystyle
\sqrt m\left(
\bar\bk^{(r)}-
\frac{a\bar\bx}{
\sigma^2+\frac{a^2}{d}\tr(\widehat{\bm{\Sigma}}-\bar\bx\bar\bx^\top)}
\right)
\end{pmatrix}
\right\|_2
\le
\exp\left\{-\frac{c_8\eta(r-T_\lambda)}{dm}\right\}
\left[
\frac1{\sqrt m}
\left|
\lambda^{(T_\lambda)}+
\frac1{
\sigma^2+\frac{a^2}{d}\tr(\widehat{\bm{\Sigma}}-\bar\bx\bar\bx^\top)}
\right|
\right.
\notag\\[-1mm]
&\left.
+\left\|
\bar\bk^{(T_\lambda)}-
\frac{a\bar\bx}{
\sigma^2+\frac{a^2}{d}\tr(\widehat{\bm{\Sigma}}-\bar\bx\bar\bx^\top)}
\right\|_2
\right]
+
c_7
\left(
\sup_{T_\lambda\le q\le R}\max_{j\in[m]}
\|\widetilde\bk_j^{(q)}\|_2
\right)^2.
\label{eq:mean-coupled-contraction}
\end{align}
Applying \eqref{eq:conc-kmean}, \eqref{eq:fast-mean-movement},
\eqref{eq:mean-basic-bounds}, and \eqref{eq:mean-denominator-bounds} gives
\begin{align}
\left\|
\bar\bk^{(T_\lambda)}-
\frac{a\bar\bx}{
\sigma^2+\frac{a^2}{d}\tr(\widehat{\bm{\Sigma}}-\bar\bx\bar\bx^\top)}
\right\|_2
&\le
\|\bar\bk^{(0)}\|_2
+\frac{c_6\log d}{dm}
+\frac{a\|\bar\bx\|_2}{
\sigma^2+\frac{a^2}{d}\tr(\widehat{\bm{\Sigma}}-\bar\bx\bar\bx^\top)}
\le c_7.
\label{eq:mean-initial-mean-bound}
\end{align}
Applying \eqref{eq:fast-lambda-terminal},
\eqref{eq:mean-basic-bounds}, and \eqref{eq:mean-denominator-bounds} gives
\begin{align}
&\frac1{\sqrt m}
\left|
\lambda^{(T_\lambda)}+
\frac1{
\sigma^2+\frac{a^2}{d}\tr(\widehat{\bm{\Sigma}}-\bar\bx\bar\bx^\top)}
\right|
\notag\\
&\le
\frac1{\sqrt m}
\left[
\frac{
\left|1+(\sigma^2+a^2\tr(\widehat{\bm{\Sigma}})/d)
\lambda^{(T_\lambda)}\right|
}{\sigma^2+a^2\tr(\widehat{\bm{\Sigma}})/d}
+
\frac{a^2\|\bar\bx\|_2^2/d}{
(\sigma^2+a^2\tr(\widehat{\bm{\Sigma}})/d)
[\sigma^2+a^2\tr(\widehat{\bm{\Sigma}}-\bar\bx\bar\bx^\top)/d]}
\right]
\le c_7.
\label{eq:mean-initial-scaled-lambda-bound}
\end{align}
Applying \eqref{eq:mean-initial-mean-bound} and
\eqref{eq:mean-initial-scaled-lambda-bound} to
\eqref{eq:mean-coupled-contraction} gives

\begin{align}
&\left\|
\bar\bk^{(r)}-
\frac{a\bar\bx}{
\sigma^2+\frac{a^2}{d}\tr(\widehat{\bm{\Sigma}}-\bar\bx\bar\bx^\top)}
\right\|_2
\le
c_7\exp\left\{-\frac{c_8\eta(r-T_\lambda)}{dm}\right\}
+c_7
\left(
\sup_{T_\lambda\le q\le R}\max_{j\in[m]}
\|\widetilde\bk_j^{(q)}\|_2
\right)^2.
\label{eq:mean-empirical-bound}
\end{align}
At $r=T_\lambda$, \eqref{eq:fast-lambda-terminal} gives
\begin{align}
&\left|
\lambda^{(T_\lambda)}+
\frac1{
\sigma^2+\frac{a^2}{d}\tr(\widehat{\bm{\Sigma}}-\bar\bx\bar\bx^\top)}
\right|
\notag\\
&\le
\frac1{
\sigma^2+\frac{a^2}{d}\tr\widehat{\bm{\Sigma}}}
\left|
1+
\left(\sigma^2+\frac{a^2}{d}\tr\widehat{\bm{\Sigma}}\right)
\lambda^{(T_\lambda)}
\right|
+
\frac{\frac{a^2}{d}\|\bar\bx\|_2^2}{
\left(\sigma^2+\frac{a^2}{d}\tr\widehat{\bm{\Sigma}}\right)
\left(\sigma^2+\frac{a^2}{d}\tr(\widehat{\bm{\Sigma}}-\bar\bx\bar\bx^\top)\right)}
\le\frac{c_7}{d}.
\label{eq:mean-initial-lambda-bound}
\end{align}
Subtracting $-[\sigma^2+a^2\tr(\widehat{\bm{\Sigma}}-\bar\bx\bar\bx^\top)/d]^{-1}$ from \eqref{eq:exact-lambda-recursion} gives, for $T_\lambda\le s\le R$,
\begin{align}
&\lambda^{(s+1)}+
\frac1{
\sigma^2+\frac{a^2}{d}\tr(\widehat{\bm{\Sigma}}-\bar\bx\bar\bx^\top)}
=\left[
1-2\eta\sigma^2
\left(\sigma^2+\frac{a^2}{d}\tr\widehat{\bm{\Sigma}}\right)
\right]
\left[
\lambda^{(s)}+
\frac1{
\sigma^2+\frac{a^2}{d}\tr(\widehat{\bm{\Sigma}}-\bar\bx\bar\bx^\top)}
\right]
\notag\\
&-
\frac{2\eta\sigma^2a}{d}\bar\bx^\top
\left[
\bar\bk^{(s)}-
\frac{a\bar\bx}{
\sigma^2+\frac{a^2}{d}\tr(\widehat{\bm{\Sigma}}-\bar\bx\bar\bx^\top)}
\right]
-
2\eta\sigma^2
\frac1{dn}\sum_{i=1}^n\E_{\bxi}
\left[
(a\bx_i+\sigma\bxi)^\top
\sum_{h=1}^m\alpha_h(a\bx_i+\sigma\bxi)
\widetilde\bk_h^{(s)}
\right].
\label{eq:mean-lambda-recursion}
\end{align}
For $r=T_\lambda$, use \eqref{eq:mean-initial-lambda-bound}.  By
\eqref{eq:fast-step-size},
\begin{align}
0
&\le
1-2\eta\sigma^2
\left(\sigma^2+\frac{a^2}{d}\tr\widehat{\bm{\Sigma}}\right)
<1.
\label{eq:mean-lambda-geometric-factor}
\end{align}
For $T_\lambda<r\le R+1$, iterating
\eqref{eq:mean-lambda-recursion}, applying
\eqref{eq:mean-lambda-geometric-factor}, and summing the geometric series,
then applying \eqref{eq:mean-empirical-bound} and
\eqref{eq:mean-scalar-force}, gives
\begin{align}
&\left|
\lambda^{(r)}+
\frac1{
\sigma^2+\frac{a^2}{d}\tr(\widehat{\bm{\Sigma}}-\bar\bx\bar\bx^\top)}
\right|
\le
\frac{c_7}{d}
+
\frac{a\|\bar\bx\|_2}{
d\left(\sigma^2+\frac{a^2}{d}\tr\widehat{\bm{\Sigma}}\right)}
\sup_{T_\lambda\le s\le r}
\left\|
\bar\bk^{(s)}-
\frac{a\bar\bx}{
\sigma^2+\frac{a^2}{d}\tr(\widehat{\bm{\Sigma}}-\bar\bx\bar\bx^\top)}
\right\|_2
\notag\\
&+
\frac{c_5}{
d\left(\sigma^2+\frac{a^2}{d}\tr\widehat{\bm{\Sigma}}\right)}
\left(
\sup_{T_\lambda\le q\le R}\max_{j\in[m]}
\|\widetilde\bk_j^{(q)}\|_2
\right)^2
\le
\frac{c_7}{d}
\left[
1+
\left(
\sup_{T_\lambda\le q\le R}\max_{j\in[m]}
\|\widetilde\bk_j^{(q)}\|_2
\right)^2
\right].
\label{eq:mean-lambda-empirical-bound}
\end{align}
Finally, \eqref{eq:conc-centered-trace} gives
\begin{align}
&\left|
\frac1{
\sigma^2+\frac{a^2}{d}\tr(\widehat{\bm{\Sigma}}-\bar\bx\bar\bx^\top)}
-
\frac1{\sigma^2+a^2\tau^2}
\right|
\le
c_7\sqrt{\frac{\log d}{dn}},
\label{eq:mean-population-lambda}\\
&\left\|
\frac{a\bar\bx}{
\sigma^2+\frac{a^2}{d}\tr(\widehat{\bm{\Sigma}}-\bar\bx\bar\bx^\top)}
-
\frac{a\bmu}{\sigma^2+a^2\tau^2}
\right\|_2
\notag\\
&\le
\frac{a}{
\sigma^2+\frac{a^2}{d}\tr(\widehat{\bm{\Sigma}}-\bar\bx\bar\bx^\top)}
\|\bar\bx-\bmu\|_2
+a\|\bmu\|_2
\left|
\frac1{
\sigma^2+\frac{a^2}{d}\tr(\widehat{\bm{\Sigma}}-\bar\bx\bar\bx^\top)}
-
\frac1{\sigma^2+a^2\tau^2}
\right|
\le
c_7\sqrt{\frac dn}
+c_7\sqrt{\frac{\log d}{dn}}.
\label{eq:mean-population-mean}
\end{align}
Applying \eqref{eq:mean-empirical-bound} and
\eqref{eq:mean-population-mean} gives
\begin{align}
\left\|
\bar\bk^{(r)}-
\frac{a\bmu}{\sigma^2+a^2\tau^2}
\right\|_2
&\le
c_7\exp\left\{-\frac{c_8\eta(r-T_\lambda)}{dm}\right\}
+c_7
\left(
\sup_{T_\lambda\le q\le R}\max_{j\in[m]}
\|\widetilde\bk_j^{(q)}\|_2
\right)^2
\notag\\
&+c_7\sqrt{\frac dn}
+c_7\sqrt{\frac{\log d}{dn}}.
\end{align}
Applying \eqref{eq:mean-lambda-empirical-bound} and
\eqref{eq:mean-population-lambda} gives
\begin{align}
\left|
\lambda^{(r)}+
\frac1{\sigma^2+a^2\tau^2}
\right|
&\le
\frac{c_7}{d}
\left[
1+
\left(
\sup_{T_\lambda\le q\le R}\max_{j\in[m]}
\|\widetilde\bk_j^{(q)}\|_2
\right)^2
\right]
+c_7\sqrt{\frac{\log d}{dn}}.
\end{align}
\end{proof}

\begin{lemma}
\label{lem:population-time}

Under Assumption~\ref{assumption}, there exists a constant $c_9>0$
such that, for all sufficiently large $d$, with probability at least
$
1-c_1e^{-c_2d}-c_1d^{-2},
$
there exists an integer $T_{\rm pop}>T_\lambda$ satisfying
\[
T_{\mathrm{pop}}-T_\lambda
\le
\frac{c_9dm}{\eta}
\left[
\sqrt{\frac dn}
+
\omega_0\sqrt d
\left(1+\sqrt{\frac{\log m}{d}}\right)
\left(1+\sqrt{\frac{\log n}{d}}\right)
\right]^{-1/2}
\]
and
\begin{align}
\sup_{0\le r\le T_{\mathrm{pop}}}
\max_{j\in[m]}
\|\widetilde\bk_j^{(r)}\|_2
&\le
c_9\omega_0
\left(1+\sqrt{\frac{\log m}{d}}\right).
\end{align}
In addition,
\begin{align}
 \left|\lambda^{(T_{\rm pop})}
          +\frac1{\sigma^2+a^2\tau^2}\right|
 &\le\frac{c_9}d,\notag\\
 \max_{j\in[m]}
 \left\|\bk_j^{(T_{\rm pop})}
          -\frac{a\bmu}{\sigma^2+a^2\tau^2}\right\|_2
 &\le c_9\sqrt{\frac dn},\label{eq:population-key-values}\\
 0\le\mathcal L_{\rm test}(\bm\theta^{(T_{\rm pop})})
        -\mathcal L_{\rm test}^{\star}
 &\le\frac{c_9}n.
 \label{eq:population-test-excess}
\end{align}
\end{lemma}

\begin{proof}
Work on the event of Lemma~\ref{lem:concentration}.  Increase $c_7$ in
Lemma~\ref{lem:population-dynamics}, if necessary, so that
$c_7\ge8+2c_3+(1+a)/\sigma^2$; equations
\eqref{eq:population-dynamics-mean} and
\eqref{eq:population-dynamics-lambda} remain valid.  Equations
\eqref{eq:conc-mean}, \eqref{eq:conc-centered-cov}, and
\eqref{eq:conc-max-x} give, for all sufficiently large $d$,
\begin{align}
\|\bar\bx\|_2
&\le c_7,
&
\|\widehat{\bm{\Sigma}}\|_{\op}
&\le c_7,
\label{eq:pop-basic-sample-bounds}\\
1+\max_{i\in[n]}\|\bx_i\|_2
&\le
c_7\sqrt d
\left(1+\sqrt{\frac{\log n}{d}}\right).
\label{eq:pop-max-sample-bound}
\end{align}
Applying \eqref{eq:conc-centered-cov} and
\eqref{eq:conc-centered-trace} gives
\begin{align}
\left\|
\widehat{\bm{\Sigma}}-\bar\bx\bar\bx^\top
-\frac1d\tr(\widehat{\bm{\Sigma}}-\bar\bx\bar\bx^\top)\Ib_d
\right\|_{\op}
&\le
\left\|\widehat{\bm{\Sigma}}-\bar\bx\bar\bx^\top-\tau^2\Ib_d\right\|_{\op}
+
\left|\frac1d\tr(\widehat{\bm{\Sigma}}-\bar\bx\bar\bx^\top)-\tau^2\right|
\notag\\
&\le
c_3\tau^2\sqrt{\frac dn}
\left(1+\frac{\sqrt{\log d}}{d}\right)
\le
c_7\sqrt{\frac dn},
\label{eq:pop-anisotropy-bound}
\end{align}
for all sufficiently large $d$, using $\tau\le1$.
Choose
\begin{align}
T_{\mathrm{pop}}
=
T_\lambda+
\left\lceil
\frac{dm}{\eta}
\left[
\sqrt{\frac dn}
+
\omega_0\sqrt d
\left(1+\sqrt{\frac{\log m}{d}}\right)
\left(1+\sqrt{\frac{\log n}{d}}\right)
\right]^{-1/2}
\right\rceil.
\label{eq:pop-time-choice}
\end{align}
By Assumption~\ref{assumption},
\begin{align}
\sqrt{\frac dn}
+
\omega_0\sqrt d
\left(1+\sqrt{\frac{\log m}{d}}\right)
\left(1+\sqrt{\frac{\log n}{d}}\right)
&\longrightarrow0.
\label{eq:pop-small-quantity}
\end{align}
By \eqref{eq:pop-time-choice} and \eqref{eq:pop-small-quantity}, for all
sufficiently large $d$,
\begin{align}
\frac{\eta(T_{\mathrm{pop}}-T_\lambda+1)}{dm}
&\le
\left[
\sqrt{\frac dn}
+
\omega_0\sqrt d
\left(1+\sqrt{\frac{\log m}{d}}\right)
\left(1+\sqrt{\frac{\log n}{d}}\right)
\right]^{-1/2}
+\frac{2\eta}{dm}
\notag\\
&\le
\left[
\sqrt{\frac dn}
+
\omega_0\sqrt d
\left(1+\sqrt{\frac{\log m}{d}}\right)
\left(1+\sqrt{\frac{\log n}{d}}\right)
\right]^{-1/2}+1
\notag\\
&\le
2\left[
\sqrt{\frac dn}
+
\omega_0\sqrt d
\left(1+\sqrt{\frac{\log m}{d}}\right)
\left(1+\sqrt{\frac{\log n}{d}}\right)
\right]^{-1/2}.
\label{eq:pop-normalized-time-upper}
\end{align}
Hence, after increasing $c_9$ if necessary,
\begin{align}
T_{\mathrm{pop}}
&\le
T_\lambda+\frac{c_9dm}{\eta}
\left[
\sqrt{\frac dn}
+
\omega_0\sqrt d
\left(1+\sqrt{\frac{\log m}{d}}\right)
\left(1+\sqrt{\frac{\log n}{d}}\right)
\right]^{-1/2}.
\label{eq:pop-time-upper}
\end{align}
By \eqref{eq:conc-centered-init} and
\eqref{eq:fast-centered-movement}, for every $0\le r\le T_\lambda$,
\begin{align}
\max_{j\in[m]}\|\widetilde\bk_j^{(r)}\|_2
&\le
c_3\omega_0\left(1+\sqrt{\frac{\log m}{d}}\right)
+
\frac{c_6\omega_0\log d}{dm}
\left(1+\sqrt{\frac{\log m}{d}}\right)
\le
2c_3\omega_0\left(1+\sqrt{\frac{\log m}{d}}\right)
\label{eq:pop-fast-centered-bound}
\end{align}
for all sufficiently large $d$.
Let $R$ be the largest integer in
$[T_\lambda,T_{\mathrm{pop}}]$ such that, for every
$T_\lambda\le r\le R$,
\begin{align}
\max_{j\in[m]}\|\widetilde\bk_j^{(r)}\|_2
&\le
8c_3\exp\{4+40ac_7^2\}\omega_0
\left(1+\sqrt{\frac{\log m}{d}}\right).
\label{eq:pop-stopping}
\end{align}
Equation \eqref{eq:pop-fast-centered-bound} gives $R\ge T_\lambda$.
Moreover, \eqref{eq:pop-max-sample-bound} and
Assumption~\ref{assumption} give
\begin{align}
&8c_3\exp\{4+40ac_7^2\}\omega_0
\left(1+\sqrt{\frac{\log m}{d}}\right)
\left[a\max_{i\in[n]}\|\bx_i\|_2+\sigma\right]
\le
c_9\omega_0\sqrt d
\left(1+\sqrt{\frac{\log m}{d}}\right)
\left(1+\sqrt{\frac{\log n}{d}}\right)
\longrightarrow0.
\label{eq:pop-small-logit}
\end{align}
By \eqref{eq:pop-small-logit}, for all sufficiently large $d$,
\begin{align}
&\left(
\sup_{T_\lambda\le s\le R}
\max_{j\in[m]}\|\widetilde\bk_j^{(s)}\|_2
\right)
\left[a\max_{i\in[n]}\|\bx_i\|_2+\sigma\right]
\le c_4.
\label{eq:pop-bootstrap-small-logit}
\end{align}
Equation \eqref{eq:pop-bootstrap-small-logit} implies
\eqref{eq:softmax-small-logit-assumption} for every
$T_\lambda\le r\le R$ and is the hypothesis
\eqref{eq:population-dynamics-small-logit}.  Hence
Lemma~\ref{lem:softmax} and Lemma~\ref{lem:population-dynamics} apply on
$T_\lambda\le r\le R$.  Moreover,
\begin{align}
\omega_0^2\left(1+\frac{\log m}{d}\right)
&\le
\omega_0^2\left(1+\sqrt{\frac{\log m}{d}}\right)^2
\le
\frac1d
\left[
\sqrt{\frac dn}
+
\omega_0\sqrt d
\left(1+\sqrt{\frac{\log m}{d}}\right)
\left(1+\sqrt{\frac{\log n}{d}}\right)
\right]^2
\longrightarrow0.
\label{eq:pop-radius-square-small}
\end{align}
Applying \eqref{eq:population-dynamics-mean} and
\eqref{eq:population-dynamics-lambda} with
\eqref{eq:pop-stopping}, \eqref{eq:pop-radius-square-small}, and
\eqref{eq:pop-small-quantity} gives, for all sufficiently large $d$,
\begin{align}
&\sup_{T_\lambda\le r\le R+1}\|\bar\bk^{(r)}\|_2
\le
\frac{a}{\sigma^2}
+c_7
+c_7\left(8c_3\exp\{4+40ac_7^2\}\right)^2
\omega_0^2\left(1+\sqrt{\frac{\log m}{d}}\right)^2
+
c_7\sqrt{\frac dn}
+c_7\sqrt{\frac{\log d}{dn}}
\le5c_7,
\notag\\
&\sup_{T_\lambda\le r\le R+1}|\lambda^{(r)}|
\le
\frac1{\sigma^2}
+\frac{c_7}{d}
\left[
1+
\left(8c_3\exp\{4+40ac_7^2\}\right)^2
\omega_0^2\left(1+\sqrt{\frac{\log m}{d}}\right)^2
\right]
+
c_7\sqrt{\frac{\log d}{dn}}
\le3c_7,
\notag\\
&\sup_{T_\lambda\le r\le R+1}
\left(|\lambda^{(r)}|+\|\bar\bk^{(r)}\|_2\right)
\le8c_7.
\label{eq:pop-parameter-bound}
\end{align}
Applying \eqref{eq:softmax-mean-force} and
\eqref{eq:softmax-lambda-force} under
\eqref{eq:pop-bootstrap-small-logit}, followed by \eqref{eq:pop-stopping}, gives,
for every $T_\lambda\le r\le R$,
\begin{align}
&\left\|
\frac1n\sum_{i=1}^n\E_{\bxi}
\sum_{h=1}^m
\alpha_h(a\bx_i+\sigma\bxi)\widetilde\bk_h^{(r)}
\right\|_2
\le
128c_5c_3^2\exp\{8+80ac_7^2\}
\omega_0^2
\left(1+\frac{\log m}{d}\right),
\label{eq:pop-vector-force}\\
0
&\le
\frac1{dn}\sum_{i=1}^n\E_{\bxi}
\left[
(a\bx_i+\sigma\bxi)^\top
\sum_{h=1}^m
\alpha_h(a\bx_i+\sigma\bxi)\widetilde\bk_h^{(r)}
\right]
\le
\frac{128c_5c_3^2}{d}\exp\{8+80ac_7^2\}
\omega_0^2
\left(1+\frac{\log m}{d}\right).
\label{eq:pop-scalar-force}
\end{align}
Applying \eqref{eq:pop-normalized-time-upper} and
\eqref{eq:pop-radius-square-small}, for every
$T_\lambda\le s<r\le R+1$ and all sufficiently large $d$,
\begin{align}
&\frac{\eta(r-s)}{dm}
\omega_0^2\left(1+\frac{\log m}{d}\right)
\le
2
\left[
\sqrt{\frac dn}
+
\omega_0\sqrt d
\left(1+\sqrt{\frac{\log m}{d}}\right)
\left(1+\sqrt{\frac{\log n}{d}}\right)
\right]^{-1/2}
\omega_0^2\left(1+\frac{\log m}{d}\right)
\notag\\
&\le
\frac{2}{d}
\left[
\sqrt{\frac dn}
+
\omega_0\sqrt d
\left(1+\sqrt{\frac{\log m}{d}}\right)
\left(1+\sqrt{\frac{\log n}{d}}\right)
\right]^{3/2}
\longrightarrow0.
\label{eq:pop-reference-force-sum}
\end{align}
Applying \eqref{eq:pop-normalized-time-upper} gives
\begin{align}
&\frac{\eta(T_{\mathrm{pop}}-T_\lambda+1)}{dm}
\sqrt{\frac dn}
\le
2
\left[
\sqrt{\frac dn}
+
\omega_0\sqrt d
\left(1+\sqrt{\frac{\log m}{d}}\right)
\left(1+\sqrt{\frac{\log n}{d}}\right)
\right]^{1/2}
\longrightarrow0,
\label{eq:pop-anisotropy-accumulation}
\end{align}
Since $m>d$,
\begin{align}
\frac{\omega_0}{\sqrt m}
&\le
\frac{\omega_0}{\sqrt d}
\le
\frac1d
\left[
\sqrt{\frac dn}
+
\omega_0\sqrt d
\left(1+\sqrt{\frac{\log m}{d}}\right)
\left(1+\sqrt{\frac{\log n}{d}}\right)
\right].
\label{eq:pop-initial-mean-domination}
\end{align}
Applying \eqref{eq:pop-normalized-time-upper} and
\eqref{eq:pop-initial-mean-domination} gives
\begin{align}
&\frac{\eta(T_{\mathrm{pop}}-T_\lambda+1)}{dm}
\frac{\omega_0}{\sqrt m}
\le
\frac{2}{d}
\left[
\sqrt{\frac dn}
+
\omega_0\sqrt d
\left(1+\sqrt{\frac{\log m}{d}}\right)
\left(1+\sqrt{\frac{\log n}{d}}\right)
\right]^{1/2}
\longrightarrow0.
\label{eq:pop-initial-mean-accumulation}
\end{align}
Since $m>n$ and
\eqref{eq:pop-small-quantity} contains $\sqrt{d/n}$,
\begin{align}
\frac1{dm}
&\le\frac1{dn}
=\frac1{d^2}\frac dn
\le
\frac1{d^2}
\left[
\sqrt{\frac dn}
+
\omega_0\sqrt d
\left(1+\sqrt{\frac{\log m}{d}}\right)
\left(1+\sqrt{\frac{\log n}{d}}\right)
\right]^2.
\label{eq:pop-dm-domination}
\end{align}
Applying \eqref{eq:pop-normalized-time-upper} and
\eqref{eq:pop-dm-domination} gives
\begin{align}
&\frac{\eta(T_{\mathrm{pop}}-T_\lambda+1)}{dm}
\frac{\log d}{dm}
\le
2\frac{\log d}{d^2}
\left[
\sqrt{\frac dn}
+
\omega_0\sqrt d
\left(1+\sqrt{\frac{\log m}{d}}\right)
\left(1+\sqrt{\frac{\log n}{d}}\right)
\right]^{3/2}
\longrightarrow0.
\label{eq:pop-log-accumulation}
\end{align}
Applying \eqref{eq:pop-normalized-time-upper} and
\eqref{eq:pop-radius-square-small} gives
\begin{align}
&\left[
\frac{\eta(T_{\mathrm{pop}}-T_\lambda+1)}{dm}
\right]^2
\omega_0^2\left(1+\frac{\log m}{d}\right)
\le
\frac{4}{d}
\left[
\sqrt{\frac dn}
+
\omega_0\sqrt d
\left(1+\sqrt{\frac{\log m}{d}}\right)
\left(1+\sqrt{\frac{\log n}{d}}\right)
\right]
\longrightarrow0,
\label{eq:pop-mean-force-accumulation}
\end{align}
and
\begin{align}
&\frac{\eta(T_{\mathrm{pop}}-T_\lambda+1)}{dm}
\omega_0
\left(1+\sqrt{\frac{\log m}{d}}\right)
\sqrt d
\left(1+\sqrt{\frac{\log n}{d}}\right)
\le
2
\left[
\sqrt{\frac dn}
+
\omega_0\sqrt d
\left(1+\sqrt{\frac{\log m}{d}}\right)
\left(1+\sqrt{\frac{\log n}{d}}\right)
\right]^{1/2}
\longrightarrow0.
\label{eq:pop-nonlinear-accumulation}
\end{align}
Applying \eqref{eq:centered-one-step-remainder} under
\eqref{eq:pop-bootstrap-small-logit}, followed by \eqref{eq:pop-stopping},
\eqref{eq:pop-max-sample-bound}, and \eqref{eq:pop-parameter-bound}, gives
\begin{align}
&\max_{j\in[m]}
\Bigg\|
\widetilde\bk_j^{(r+1)}
-
\Bigg\{
\Ib_d-
\frac{4\eta\sigma^2}{dm}
\Bigg[
(1+\sigma^2\lambda^{(r)})\Ib_d
+a^2\lambda^{(r)}\widehat{\bm{\Sigma}}
+\frac a2
\left(
\bar\bk^{(r)}\bar\bx^\top
+\bar\bx\bar\bk^{(r)\top}
\right)
\Bigg]
\Bigg\}
\widetilde\bk_j^{(r)}
\Bigg\|_2
\notag\\
&\le
\frac{1152c_5c_3^2c_7^2\eta}{dm}
\exp\{8+80ac_7^2\}
\omega_0^2
\left(1+\frac{\log m}{d}\right)
\sqrt d
\left(1+\sqrt{\frac{\log n}{d}}\right).
\label{eq:pop-nonlinear-remainder}
\end{align}
Increase $c_9$ if necessary so that it exceeds
\begin{align}
&\exp\{4+40ac_7^2\}
\max\Big\{
32\sigma^2a^2c_7^2,
4\sigma^2ac_7c_3,
4\sigma^2ac_7c_6,
1024\sigma^4ac_7c_5c_3^2\exp\{8+80ac_7^2\},
1152c_5c_3^2c_7^2\exp\{8+80ac_7^2\}
\Big\},
\notag\\
&8c_3\exp\{4+40ac_7^2\},
\qquad
8c_3c_7(a+\sigma)\exp\{4+40ac_7^2\},
\qquad
128c_3^2c_7\exp\{8+80ac_7^2\},
\qquad c_7,
\qquad c_8^{-1}.
\end{align}
Also require $c_9\ge\max\{2c_7,8\sigma^2(2+a^2)c_7^2\}$.
Suppose $\bar\bx\ne\bm{0}$.  Applying
$\Ib_d-\bar\bx\bar\bx^\top/\|\bar\bx\|_2^2$ to
\eqref{eq:exact-mean-recursion} gives
\begin{align}
&\left(\Ib_d-\frac{\bar\bx\bar\bx^\top}{\|\bar\bx\|_2^2}\right)
\bar\bk^{(r+1)}
=
\left(1-\frac{2\eta\sigma^2}{dm}\right)
\left(\Ib_d-\frac{\bar\bx\bar\bx^\top}{\|\bar\bx\|_2^2}\right)
\bar\bk^{(r)}
\notag\\
&-
\frac{2\eta\sigma^2}{dm}
\left(\Ib_d-\frac{\bar\bx\bar\bx^\top}{\|\bar\bx\|_2^2}\right)
\frac1n\sum_{i=1}^n\E_{\bxi}
\sum_{h=1}^m
\alpha_h(a\bx_i+\sigma\bxi)\widetilde\bk_h^{(r)}.
\label{eq:pop-orthogonal-mean-recursion}
\end{align}
For all sufficiently large $d$,
\begin{align}
0\le1-\frac{2\eta\sigma^2}{dm}\le1.
\label{eq:pop-orthogonal-mean-factor}
\end{align}
Iterating \eqref{eq:pop-orthogonal-mean-recursion} from $T_\lambda$ gives
\begin{align}
&\left(\Ib_d-\frac{\bar\bx\bar\bx^\top}{\|\bar\bx\|_2^2}\right)
\bar\bk^{(r)}
=
\left(1-\frac{2\eta\sigma^2}{dm}\right)^{r-T_\lambda}
\left(\Ib_d-\frac{\bar\bx\bar\bx^\top}{\|\bar\bx\|_2^2}\right)
\bar\bk^{(T_\lambda)}
\notag\\
&-
\frac{2\eta\sigma^2}{dm}
\sum_{s=T_\lambda}^{r-1}
\left(1-\frac{2\eta\sigma^2}{dm}\right)^{r-1-s}
\left(\Ib_d-\frac{\bar\bx\bar\bx^\top}{\|\bar\bx\|_2^2}\right)
\frac1n\sum_{i=1}^n\E_{\bxi}
\sum_{h=1}^m
\alpha_h(a\bx_i+\sigma\bxi)\widetilde\bk_h^{(s)}.
\label{eq:pop-orthogonal-mean-iteration}
\end{align}
Applying \eqref{eq:pop-orthogonal-mean-factor},
\eqref{eq:conc-kmean}, \eqref{eq:fast-mean-movement}, and
\eqref{eq:pop-vector-force} to
\eqref{eq:pop-orthogonal-mean-iteration} gives, for
$T_\lambda\le r\le R+1$,
\begin{align}
&\left\|
\left(\Ib_d-\frac{\bar\bx\bar\bx^\top}{\|\bar\bx\|_2^2}\right)
\bar\bk^{(r)}
\right\|_2
\le
\|\bar\bk^{(T_\lambda)}\|_2
+
\frac{2\eta\sigma^2}{dm}
\sum_{s=T_\lambda}^{r-1}
\left\|
\frac1n\sum_{i=1}^n\E_{\bxi}
\sum_{h=1}^m
\alpha_h(a\bx_i+\sigma\bxi)\widetilde\bk_h^{(s)}
\right\|_2
\notag\\
&\le
c_3\frac{\omega_0}{\sqrt m}
+c_6\frac{\log d}{dm}
+256\sigma^2c_5c_3^2\exp\{8+80ac_7^2\}
\frac{\eta(r-T_\lambda)}{dm}
\omega_0^2\left(1+\frac{\log m}{d}\right).
\label{eq:pop-orthogonal-mean-bound}
\end{align}

For $T_\lambda\le r\le R$, decompose the linear matrix in
\eqref{eq:centered-one-step-remainder} exactly as
\begin{align}
&\Ib_d-
\frac{4\eta\sigma^2}{dm}
\left[
(1+\sigma^2\lambda^{(r)})\Ib_d
+a^2\lambda^{(r)}\widehat{\bm{\Sigma}}
+\frac a2
\left(
\bar\bk^{(r)}\bar\bx^\top
+\bar\bx\bar\bk^{(r)\top}
\right)
\right]
\notag\\
&=
\left[
1-
\frac{4\eta\sigma^2}{dm}
\left(
1+
\left[
\sigma^2+\frac{a^2}{d}\tr(\widehat{\bm{\Sigma}}-\bar\bx\bar\bx^\top)
\right]\lambda^{(r)}
\right)
\right]\Ib_d
\notag\\
&-
\frac{4\eta\sigma^2a}{dm}
\frac{
\bar\bx^\top\bar\bk^{(r)}
+a\lambda^{(r)}\|\bar\bx\|_2^2
}{\|\bar\bx\|_2^2}
\bar\bx\bar\bx^\top
-
\frac{4\eta\sigma^2a^2\lambda^{(r)}}{dm}
\left[
\widehat{\bm{\Sigma}}-\bar\bx\bar\bx^\top
-\frac1d\tr(\widehat{\bm{\Sigma}}-\bar\bx\bar\bx^\top)\Ib_d
\right]
\notag\\
&-
\frac{2\eta\sigma^2a}{dm}
\Bigg[
\left(\Ib_d-\frac{\bar\bx\bar\bx^\top}{\|\bar\bx\|_2^2}\right)
\bar\bk^{(r)}\bar\bx^\top
+
\bar\bx\bar\bk^{(r)\top}
\left(\Ib_d-\frac{\bar\bx\bar\bx^\top}{\|\bar\bx\|_2^2}\right)
\Bigg].
\label{eq:pop-linear-decomposition}
\end{align}
For every $\bm v\in\R^d$ satisfying $\bar\bx^\top\bm v=0$,
\begin{align}
&\Bigg\{
\left[
1-
\frac{4\eta\sigma^2}{dm}
\left(
1+
\left[
\sigma^2+\frac{a^2}{d}\tr(\widehat{\bm{\Sigma}}-\bar\bx\bar\bx^\top)
\right]\lambda^{(r)}
\right)
\right]\Ib_d
\notag-
\frac{4\eta\sigma^2a}{dm}
\frac{
\bar\bx^\top\bar\bk^{(r)}
+a\lambda^{(r)}\|\bar\bx\|_2^2
}{\|\bar\bx\|_2^2}
\bar\bx\bar\bx^\top
\Bigg\}\bm v
\notag\\
&=
\left[
1-
\frac{4\eta\sigma^2}{dm}
\left(
1+
\left[
\sigma^2+\frac{a^2}{d}\tr(\widehat{\bm{\Sigma}}-\bar\bx\bar\bx^\top)
\right]\lambda^{(r)}
\right)
\right]\bm v.
\label{eq:pop-orthogonal-action}
\end{align}
Multiplying the matrix in
\eqref{eq:pop-orthogonal-action} by $\bar\bx$ gives
\begin{align}
&\Bigg\{
\left[
1-
\frac{4\eta\sigma^2}{dm}
\left(
1+
\left[
\sigma^2+\frac{a^2}{d}\tr(\widehat{\bm{\Sigma}}-\bar\bx\bar\bx^\top)
\right]\lambda^{(r)}
\right)
\right]\Ib_d
-
\frac{4\eta\sigma^2a}{dm}
\frac{
\bar\bx^\top\bar\bk^{(r)}
+a\lambda^{(r)}\|\bar\bx\|_2^2
}{\|\bar\bx\|_2^2}
\bar\bx\bar\bx^\top
\Bigg\}\bar\bx
\notag\\
&=
\left[
1-
\frac{4\eta\sigma^2}{dm}
\left(
1+
\left[
\sigma^2+\frac{a^2}{d}\tr(\widehat{\bm{\Sigma}}-\bar\bx\bar\bx^\top)
\right]\lambda^{(r)}
+a\bar\bx^\top\bar\bk^{(r)}
+a^2\lambda^{(r)}\|\bar\bx\|_2^2
\right)
\right]\bar\bx.
\label{eq:pop-parallel-action}
\end{align}
Applying \eqref{eq:pop-parameter-bound} and
\eqref{eq:pop-basic-sample-bounds} to
\eqref{eq:pop-orthogonal-action} and \eqref{eq:pop-parallel-action} gives,
for all sufficiently large $d$,
\begin{align}
\frac12
&\le
1-
\frac{4\eta\sigma^2}{dm}
\left(
1+
\left[
\sigma^2+\frac{a^2}{d}\tr(\widehat{\bm{\Sigma}}-\bar\bx\bar\bx^\top)
\right]\lambda^{(r)}
\right)
\le\frac32,
\label{eq:pop-orthogonal-multiplier-range}\\
\frac12
&\le
1-
\frac{4\eta\sigma^2}{dm}
\left[
1+
\left(
\sigma^2+\frac{a^2}{d}\tr(\widehat{\bm{\Sigma}}-\bar\bx\bar\bx^\top)
\right)\lambda^{(r)}
+a\bar\bx^\top\bar\bk^{(r)}
+a^2\lambda^{(r)}\|\bar\bx\|_2^2
\right]
\le\frac32.
\label{eq:pop-parallel-multiplier-range}
\end{align}
Substituting \eqref{eq:exact-lambda-recursion} and
\eqref{eq:exact-mean-recursion} gives the exact identity
\begin{align}
&-\frac{4\eta\sigma^2}{dm}
\left(
1+
\left[
\sigma^2+\frac{a^2}{d}\tr(\widehat{\bm{\Sigma}}-\bar\bx\bar\bx^\top)
\right]\lambda^{(r)}
\right)
=
\frac{2}{dm}\left(\lambda^{(r+1)}-\lambda^{(r)}\right)
-\frac{2a}{d}\bar\bx^\top
\left(\bar\bk^{(r+1)}-\bar\bk^{(r)}\right)
\notag\\
&+
\frac{4\eta\sigma^2}{dm}
\Bigg\{
\frac1{dn}\sum_{i=1}^n\E_{\bxi}
\left[
(a\bx_i+\sigma\bxi)^\top
\sum_{h=1}^m\alpha_h(a\bx_i+\sigma\bxi)
\widetilde\bk_h^{(r)}
\right]
-
\frac a d\bar\bx^\top
\frac1n\sum_{i=1}^n\E_{\bxi}
\sum_{h=1}^m\alpha_h(a\bx_i+\sigma\bxi)
\widetilde\bk_h^{(r)}
\Bigg\}.
\label{eq:pop-orthogonal-multiplier-increment}
\end{align}
Combining \eqref{eq:exact-lambda-recursion},
\eqref{eq:exact-mean-recursion}, and
\eqref{eq:pop-parallel-action} gives
\begin{align}
&-\frac{4\eta\sigma^2}{dm}
\left[
1+
\left(
\sigma^2+\frac{a^2}{d}\tr(\widehat{\bm{\Sigma}}-\bar\bx\bar\bx^\top)
\right)\lambda^{(r)}
+a\bar\bx^\top\bar\bk^{(r)}
+a^2\lambda^{(r)}\|\bar\bx\|_2^2
\right]
\notag\\
&=
\frac{2}{dm}\left(\lambda^{(r+1)}-\lambda^{(r)}\right)
+2a\left(1-\frac1d\right)
\bar\bx^\top\left(\bar\bk^{(r+1)}-\bar\bk^{(r)}\right)
\notag\\
&+
\frac{4\eta\sigma^2}{dm}
\Bigg\{
\frac1{dn}\sum_{i=1}^n\E_{\bxi}
\left[
(a\bx_i+\sigma\bxi)^\top
\sum_{h=1}^m\alpha_h(a\bx_i+\sigma\bxi)
\widetilde\bk_h^{(r)}
\right]
+
a\left(1-\frac1d\right)\bar\bx^\top
\frac1n\sum_{i=1}^n\E_{\bxi}
\sum_{h=1}^m\alpha_h(a\bx_i+\sigma\bxi)
\widetilde\bk_h^{(r)}
\Bigg\}.
\label{eq:pop-parallel-multiplier-increment}
\end{align}
Summing \eqref{eq:pop-orthogonal-multiplier-increment} over
$\ell=s,\ldots,r-1$, and then applying
\eqref{eq:pop-basic-sample-bounds}, \eqref{eq:pop-vector-force},
\eqref{eq:pop-scalar-force}, \eqref{eq:pop-parameter-bound}, and
\eqref{eq:pop-reference-force-sum}, gives
\begin{align}
&\sum_{\ell=s}^{r-1}
\left\{
-\frac{4\eta\sigma^2}{dm}
\left(
1+
\left[
\sigma^2+\frac{a^2}{d}\tr(\widehat{\bm{\Sigma}}-\bar\bx\bar\bx^\top)
\right]\lambda^{(\ell)}
\right)
\right\}
=
\frac{2}{dm}\left(\lambda^{(r)}-\lambda^{(s)}\right)
-\frac{2a}{d}\bar\bx^\top
\left(\bar\bk^{(r)}-\bar\bk^{(s)}\right)
\notag\\
&+
\frac{4\eta\sigma^2}{dm}
\sum_{\ell=s}^{r-1}
\Bigg\{
\frac1{dn}\sum_{i=1}^n\E_{\bxi}
\left[
(a\bx_i+\sigma\bxi)^\top
\sum_{h=1}^m\alpha_h(a\bx_i+\sigma\bxi)
\widetilde\bk_h^{(\ell)}
\right]
-
\frac a d\bar\bx^\top
\frac1n\sum_{i=1}^n\E_{\bxi}
\sum_{h=1}^m\alpha_h(a\bx_i+\sigma\bxi)
\widetilde\bk_h^{(\ell)}
\Bigg\}
\notag\\
&\le
\frac{4}{dm}
\sup_{T_\lambda\le q\le R+1}|\lambda^{(q)}|
+\frac{4a}{d}\|\bar\bx\|_2
\sup_{T_\lambda\le q\le R+1}\|\bar\bk^{(q)}\|_2
\notag\\
&+
\frac{4\eta\sigma^2(r-s)}{dm}
\left[
\frac{128c_5c_3^2}{d}\exp\{8+80ac_7^2\}
\omega_0^2\left(1+\frac{\log m}{d}\right)
\right.
\left.
+\frac{128ac_7c_5c_3^2}{d}\exp\{8+80ac_7^2\}
\omega_0^2\left(1+\frac{\log m}{d}\right)
\right]
\notag\\
&\le4+40ac_7^2.
\label{eq:pop-orthogonal-multiplier-sum}
\end{align}
Summing \eqref{eq:pop-parallel-multiplier-increment} over
$\ell=s,\ldots,r-1$, and then applying
\eqref{eq:pop-basic-sample-bounds}, \eqref{eq:pop-vector-force},
\eqref{eq:pop-scalar-force}, \eqref{eq:pop-parameter-bound}, and
\eqref{eq:pop-reference-force-sum}, gives
\begin{align}
&\sum_{\ell=s}^{r-1}
\left\{
-\frac{4\eta\sigma^2}{dm}
\left[
1+
\left(
\sigma^2+\frac{a^2}{d}\tr(\widehat{\bm{\Sigma}}-\bar\bx\bar\bx^\top)
\right)\lambda^{(\ell)}
+a\bar\bx^\top\bar\bk^{(\ell)}
+a^2\lambda^{(\ell)}\|\bar\bx\|_2^2
\right]
\right\}
\notag\\
&=
\frac{2}{dm}\left(\lambda^{(r)}-\lambda^{(s)}\right)
+2a\left(1-\frac1d\right)
\bar\bx^\top\left(\bar\bk^{(r)}-\bar\bk^{(s)}\right)
\notag\\
&+
\frac{4\eta\sigma^2}{dm}
\sum_{\ell=s}^{r-1}
\Bigg\{
\frac1{dn}\sum_{i=1}^n\E_{\bxi}
\left[
(a\bx_i+\sigma\bxi)^\top
\sum_{h=1}^m\alpha_h(a\bx_i+\sigma\bxi)
\widetilde\bk_h^{(\ell)}
\right]
+
 a\left(1-\frac1d\right)\bar\bx^\top
\frac1n\sum_{i=1}^n\E_{\bxi}
\sum_{h=1}^m\alpha_h(a\bx_i+\sigma\bxi)
\widetilde\bk_h^{(\ell)}
\Bigg\}
\notag\\
&\le
\frac{4}{dm}
\sup_{T_\lambda\le q\le R+1}|\lambda^{(q)}|
+4a\|\bar\bx\|_2
\sup_{T_\lambda\le q\le R+1}\|\bar\bk^{(q)}\|_2
\notag\\
&+
\frac{4\eta\sigma^2(r-s)}{dm}
\left[
\frac{128c_5c_3^2}{d}\exp\{8+80ac_7^2\}
\omega_0^2\left(1+\frac{\log m}{d}\right)
\right.
\left.
+128ac_7c_5c_3^2\exp\{8+80ac_7^2\}
\omega_0^2\left(1+\frac{\log m}{d}\right)
\right]
\notag\\
&\le4+40ac_7^2.
\label{eq:pop-parallel-multiplier-sum}
\end{align}
For each $\ell$, the matrix in
\eqref{eq:pop-orthogonal-action} and \eqref{eq:pop-parallel-action} is a
linear combination of $\Ib_d$ and $\bar\bx\bar\bx^\top$.  Hence these
matrices commute for different values of $\ell$.  Equations
\eqref{eq:pop-orthogonal-multiplier-range} and
\eqref{eq:pop-parallel-multiplier-range} give positive eigenvalues.
Applying $\log x\le x-1$ to
\eqref{eq:pop-orthogonal-multiplier-sum} and
\eqref{eq:pop-parallel-multiplier-sum} gives, for every
$T_\lambda\le s<r\le R+1$,
\begin{align}
&\left\|
\prod_{\ell=s}^{r-1}
\left\{
\begin{aligned}
&\left[
1-
\frac{4\eta\sigma^2}{dm}
\left(
1+
\left[
\sigma^2+\frac{a^2}{d}\tr(\widehat{\bm{\Sigma}}-\bar\bx\bar\bx^\top)
\right]\lambda^{(\ell)}
\right)
\right]\Ib_d
\\[-1mm]
&-
\frac{4\eta\sigma^2a}{dm}
\frac{
\bar\bx^\top\bar\bk^{(\ell)}
+a\lambda^{(\ell)}\|\bar\bx\|_2^2
}{\|\bar\bx\|_2^2}
\bar\bx\bar\bx^\top
\end{aligned}
\right\}
\right\|_{\op}
\le \exp\{4+40ac_7^2\}.
\label{eq:pop-reference-product}
\end{align}
Combining \eqref{eq:pop-linear-decomposition},
\eqref{eq:pop-anisotropy-bound}, \eqref{eq:pop-parameter-bound}, and
\eqref{eq:pop-orthogonal-mean-bound} gives, for
$T_\lambda\le r\le R$,
\begin{align}
&\Bigg\|
\frac{4\eta\sigma^2a^2\lambda^{(r)}}{dm}
\left[
\widehat{\bm{\Sigma}}-\bar\bx\bar\bx^\top
-\frac1d\tr(\widehat{\bm{\Sigma}}-\bar\bx\bar\bx^\top)\Ib_d
\right]
+
\frac{2\eta\sigma^2a}{dm}
\Bigg[
\left(\Ib_d-\frac{\bar\bx\bar\bx^\top}{\|\bar\bx\|_2^2}\right)
\bar\bk^{(r)}\bar\bx^\top
+
\bar\bx\bar\bk^{(r)\top}
\left(\Ib_d-\frac{\bar\bx\bar\bx^\top}{\|\bar\bx\|_2^2}\right)
\Bigg]
\Bigg\|_{\op}
\notag\\
&\le
\frac{\eta}{dm}
\Bigg[
32\sigma^2a^2c_7^2\sqrt{\frac dn}
+4\sigma^2ac_7c_3\frac{\omega_0}{\sqrt m}
+4\sigma^2ac_7c_6\frac{\log d}{dm}
+1024\sigma^4ac_7c_5c_3^2\exp\{8+80ac_7^2\}
\frac{\eta(r-T_\lambda)}{dm}
\omega_0^2\left(1+\frac{\log m}{d}\right)
\Bigg].
\label{eq:pop-linear-perturbation}
\end{align}
For
$T_\lambda\le r\le R+1$, iteration of
\eqref{eq:pop-linear-decomposition} in the centered recursion gives the exact
identity
\begin{align}
\widetilde\bk_j^{(r)}
&=
\prod_{\ell=T_\lambda}^{r-1}
\Bigg\{
\left[
1-
\frac{4\eta\sigma^2}{dm}
\left(
1+
\left[
\sigma^2+\frac{a^2}{d}\tr(\widehat{\bm{\Sigma}}-\bar\bx\bar\bx^\top)
\right]\lambda^{(\ell)}
\right)
\right]\Ib_d
-
\frac{4\eta\sigma^2a}{dm}
\frac{
\bar\bx^\top\bar\bk^{(\ell)}
+a\lambda^{(\ell)}\|\bar\bx\|_2^2
}{\|\bar\bx\|_2^2}
\bar\bx\bar\bx^\top
\Bigg\}
\widetilde\bk_j^{(T_\lambda)}
\notag\\
&-
\sum_{s=T_\lambda}^{r-1}
\prod_{\ell=s+1}^{r-1}
\Bigg\{
\left[
1-
\frac{4\eta\sigma^2}{dm}
\left(
1+
\left[
\sigma^2+\frac{a^2}{d}\tr(\widehat{\bm{\Sigma}}-\bar\bx\bar\bx^\top)
\right]\lambda^{(\ell)}
\right)
\right]\Ib_d
-
\frac{4\eta\sigma^2a}{dm}
\frac{
\bar\bx^\top\bar\bk^{(\ell)}
+a\lambda^{(\ell)}\|\bar\bx\|_2^2
}{\|\bar\bx\|_2^2}
\bar\bx\bar\bx^\top
\Bigg\}
\notag\\[-1mm]
&\times
\Bigg\{
\frac{4\eta\sigma^2a^2\lambda^{(s)}}{dm}
\left[
\widehat{\bm{\Sigma}}-\bar\bx\bar\bx^\top
-\frac1d\tr(\widehat{\bm{\Sigma}}-\bar\bx\bar\bx^\top)\Ib_d
\right]+
\frac{2\eta\sigma^2a}{dm}
\Bigg[
\left(\Ib_d-\frac{\bar\bx\bar\bx^\top}{\|\bar\bx\|_2^2}\right)
\bar\bk^{(s)}\bar\bx^\top
+
\bar\bx\bar\bk^{(s)\top}
\left(\Ib_d-\frac{\bar\bx\bar\bx^\top}{\|\bar\bx\|_2^2}\right)
\Bigg]
\Bigg\}
\widetilde\bk_j^{(s)}
\notag\\
&+
\sum_{s=T_\lambda}^{r-1}
\prod_{\ell=s+1}^{r-1}
\Bigg\{
\left[
1-
\frac{4\eta\sigma^2}{dm}
\left(
1+
\left[
\sigma^2+\frac{a^2}{d}\tr(\widehat{\bm{\Sigma}}-\bar\bx\bar\bx^\top)
\right]\lambda^{(\ell)}
\right)
\right]\Ib_d
-
\frac{4\eta\sigma^2a}{dm}
\frac{
\bar\bx^\top\bar\bk^{(\ell)}
+a\lambda^{(\ell)}\|\bar\bx\|_2^2
}{\|\bar\bx\|_2^2}
\bar\bx\bar\bx^\top
\Bigg\}
\notag\\[-1mm]
&\times
\Bigg[
\widetilde\bk_j^{(s+1)}
-
\Bigg\{
\Ib_d-
\frac{4\eta\sigma^2}{dm}
\Bigg[
(1+\sigma^2\lambda^{(s)})\Ib_d
+a^2\lambda^{(s)}\widehat{\bm{\Sigma}}
+
\frac a2
\left(
\bar\bk^{(s)}\bar\bx^\top
+\bar\bx\bar\bk^{(s)\top}
\right)
\Bigg]
\Bigg\}
\widetilde\bk_j^{(s)}
\Bigg].
\label{eq:pop-duhamel-exact}
\end{align}
In \eqref{eq:pop-duhamel-exact}, each product is ordered with the larger
index on the left, and an empty product equals $\Ib_d$.
Applying \eqref{eq:pop-reference-product},
\eqref{eq:pop-linear-perturbation}, and
\eqref{eq:pop-nonlinear-remainder} to
\eqref{eq:pop-duhamel-exact} gives, for
$T_\lambda\le r\le R+1$,
\begin{align}
\max_{j\in[m]}\|\widetilde\bk_j^{(r)}\|_2
&\le
\exp\{4+40ac_7^2\}
\max_{j\in[m]}\|\widetilde\bk_j^{(T_\lambda)}\|_2
\notag\\
&+
c_9
\sum_{s=T_\lambda}^{r-1}
\frac{\eta}{dm}
\Bigg[
\sqrt{\frac dn}
+\frac{\omega_0}{\sqrt m}
+\frac{\log d}{dm}
+\frac{\eta(s-T_\lambda)}{dm}
\omega_0^2\left(1+\frac{\log m}{d}\right)
\Bigg]
\max_{j\in[m]}\|\widetilde\bk_j^{(s)}\|_2
\notag\\
&+
c_9
\sum_{s=T_\lambda}^{r-1}
\frac{\eta}{dm}
\omega_0^2
\left(1+\frac{\log m}{d}\right)
\sqrt d
\left(1+\sqrt{\frac{\log n}{d}}\right).
\label{eq:pop-duhamel-bound}
\end{align}
Applying \eqref{eq:pop-stopping},
\eqref{eq:pop-anisotropy-accumulation},
\eqref{eq:pop-initial-mean-accumulation},
\eqref{eq:pop-log-accumulation}, and
\eqref{eq:pop-mean-force-accumulation}, for all sufficiently large $d$,
\begin{align}
&c_9
\sum_{s=T_\lambda}^{R}
\frac{\eta}{dm}
\Bigg[
\sqrt{\frac dn}
+\frac{\omega_0}{\sqrt m}
+\frac{\log d}{dm}
+\frac{\eta(s-T_\lambda)}{dm}
\omega_0^2\left(1+\frac{\log m}{d}\right)
\Bigg]
\max_{j\in[m]}\|\widetilde\bk_j^{(s)}\|_2
\notag\\
&\le
2c_3\exp\{4+40ac_7^2\}\omega_0
\left(1+\sqrt{\frac{\log m}{d}}\right).
\label{eq:pop-linear-duhamel-small}
\end{align}
Using
$1+\log m/d\le(1+\sqrt{\log m/d})^2$ and
\eqref{eq:pop-nonlinear-accumulation}, for all sufficiently large $d$,
\begin{align}
&c_9
\sum_{s=T_\lambda}^{R}
\frac{\eta}{dm}
\omega_0^2
\left(1+\frac{\log m}{d}\right)
\sqrt d
\left(1+\sqrt{\frac{\log n}{d}}\right)
\notag\\
&\le
c_9\omega_0
\left(1+\sqrt{\frac{\log m}{d}}\right)
\frac{\eta(T_{\mathrm{pop}}-T_\lambda+1)}{dm}
\omega_0
\left(1+\sqrt{\frac{\log m}{d}}\right)
\sqrt d
\left(1+\sqrt{\frac{\log n}{d}}\right)
\notag\\
&\le
2c_3\exp\{4+40ac_7^2\}\omega_0
\left(1+\sqrt{\frac{\log m}{d}}\right).
\label{eq:pop-nonlinear-duhamel-small}
\end{align}
Applying \eqref{eq:pop-fast-centered-bound},
\eqref{eq:pop-linear-duhamel-small}, and
\eqref{eq:pop-nonlinear-duhamel-small} in
\eqref{eq:pop-duhamel-bound} gives
\begin{align}
\sup_{T_\lambda\le r\le R+1}
\max_{j\in[m]}\|\widetilde\bk_j^{(r)}\|_2
&\le
6c_3\exp\{4+40ac_7^2\}\omega_0
\left(1+\sqrt{\frac{\log m}{d}}\right).
\label{eq:pop-strict-improvement}
\end{align}
If $R<T_{\mathrm{pop}}$, equation \eqref{eq:pop-strict-improvement}
contradicts the maximality of $R$ in \eqref{eq:pop-stopping}.  Hence
$R=T_{\mathrm{pop}}$.  Combining
\eqref{eq:pop-fast-centered-bound} and
\eqref{eq:pop-strict-improvement} proves
\begin{align}
\sup_{0\le r\le T_{\mathrm{pop}}}
\max_{j\in[m]}\|\widetilde\bk_j^{(r)}\|_2
&\le
8c_3\exp\{4+40ac_7^2\}\omega_0
\left(1+\sqrt{\frac{\log m}{d}}\right).
\label{eq:pop-centered-conclusion}
\end{align}
Suppose now that $\bar\bx=\bm{0}$.  The linear matrix in
\eqref{eq:centered-one-step-remainder} becomes
\begin{align}
&\Ib_d-
\frac{4\eta\sigma^2}{dm}
\left[
(1+\sigma^2\lambda^{(r)})\Ib_d
+a^2\lambda^{(r)}\widehat{\bm{\Sigma}}
\right]=
\left[
1-
\frac{4\eta\sigma^2}{dm}
\left(
1+
\left[
\sigma^2+\frac{a^2}{d}\tr\widehat{\bm{\Sigma}}
\right]\lambda^{(r)}
\right)
\right]\Ib_d
-
\frac{4\eta\sigma^2a^2\lambda^{(r)}}{dm}
\left[
\widehat{\bm{\Sigma}}-
\frac{\tr\widehat{\bm{\Sigma}}}{d}\Ib_d
\right].
\label{eq:pop-zero-linear-decomposition}
\end{align}
Substituting \eqref{eq:exact-lambda-recursion} with $\bar\bx=\bm{0}$ gives
\begin{align}
&-\frac{4\eta\sigma^2}{dm}
\left(
1+
\left[
\sigma^2+\frac{a^2}{d}\tr\widehat{\bm{\Sigma}}
\right]\lambda^{(r)}
\right)
=
\frac{2}{dm}
\left(\lambda^{(r+1)}-\lambda^{(r)}\right)
+
\frac{4\eta\sigma^2}{dm}
\frac1{dn}\sum_{i=1}^n\E_{\bxi}
\left[
(a\bx_i+\sigma\bxi)^\top
\sum_{h=1}^m\alpha_h(a\bx_i+\sigma\bxi)
\widetilde\bk_h^{(r)}
\right].
\label{eq:pop-zero-multiplier-increment}
\end{align}
Applying \eqref{eq:pop-parameter-bound},
\eqref{eq:pop-scalar-force}, and
\eqref{eq:pop-reference-force-sum} to
\eqref{eq:pop-zero-multiplier-increment} gives, for every
$T_\lambda\le s<r\le R+1$ and all sufficiently large $d$,
\begin{align}
&\sum_{\ell=s}^{r-1}
\left\{
-\frac{4\eta\sigma^2}{dm}
\left(
1+
\left[
\sigma^2+\frac{a^2}{d}\tr\widehat{\bm{\Sigma}}
\right]\lambda^{(\ell)}
\right)
\right\}
\notag\\
&\le
\frac{4}{dm}
\sup_{T_\lambda\le q\le R+1}|\lambda^{(q)}|
+
512\sigma^2c_5c_3^2\exp\{8+80ac_7^2\}
\frac{\eta(r-s)}{dm}
\frac{\omega_0^2}{d}
\left(1+\frac{\log m}{d}\right)
\le2.
\label{eq:pop-zero-multiplier-sum}
\end{align}
Equations \eqref{eq:pop-parameter-bound} and
\eqref{eq:pop-basic-sample-bounds} give, for all sufficiently large $d$,
\begin{align}
\frac12
&\le
1-
\frac{4\eta\sigma^2}{dm}
\left(
1+
\left[
\sigma^2+\frac{a^2}{d}\tr\widehat{\bm{\Sigma}}
\right]\lambda^{(r)}
\right)
\le\frac32.
\label{eq:pop-zero-multiplier-range}
\end{align}
Applying $\log x\le x-1$ to
\eqref{eq:pop-zero-multiplier-range} and
\eqref{eq:pop-zero-multiplier-sum} gives
\begin{align}
&\left|
\prod_{\ell=s}^{r-1}
\left[
1-
\frac{4\eta\sigma^2}{dm}
\left(
1+
\left[
\sigma^2+\frac{a^2}{d}\tr\widehat{\bm{\Sigma}}
\right]\lambda^{(\ell)}
\right)
\right]
\right|
\le e^2
\le\exp\{4+40ac_7^2\}.
\label{eq:pop-zero-product}
\end{align}
Equations \eqref{eq:pop-anisotropy-bound} and
\eqref{eq:pop-parameter-bound} give
\begin{align}
&\left\|
\frac{4\eta\sigma^2a^2\lambda^{(r)}}{dm}
\left[
\widehat{\bm{\Sigma}}-
\frac{\tr\widehat{\bm{\Sigma}}}{d}\Ib_d
\right]
\right\|_{\op}
\le
\frac{32\sigma^2a^2c_7^2\eta}{dm}
\sqrt{\frac dn}.
\label{eq:pop-zero-linear-perturbation}
\end{align}
For $T_\lambda\le r\le R+1$, iteration of
\eqref{eq:pop-zero-linear-decomposition} in the centered recursion gives
\begin{align}
\widetilde\bk_j^{(r)}
&=
\prod_{\ell=T_\lambda}^{r-1}
\left[
1-
\frac{4\eta\sigma^2}{dm}
\left(
1+
\left[
\sigma^2+\frac{a^2}{d}\tr\widehat{\bm{\Sigma}}
\right]\lambda^{(\ell)}
\right)
\right]
\widetilde\bk_j^{(T_\lambda)}
\notag\\
&-
\sum_{s=T_\lambda}^{r-1}
\prod_{\ell=s+1}^{r-1}
\left[
1-
\frac{4\eta\sigma^2}{dm}
\left(
1+
\left[
\sigma^2+\frac{a^2}{d}\tr\widehat{\bm{\Sigma}}
\right]\lambda^{(\ell)}
\right)
\right]
\frac{4\eta\sigma^2a^2\lambda^{(s)}}{dm}
\left[
\widehat{\bm{\Sigma}}-
\frac{\tr\widehat{\bm{\Sigma}}}{d}\Ib_d
\right]
\widetilde\bk_j^{(s)}
\notag\\
&+
\sum_{s=T_\lambda}^{r-1}
\prod_{\ell=s+1}^{r-1}
\left[
1-
\frac{4\eta\sigma^2}{dm}
\left(
1+
\left[
\sigma^2+\frac{a^2}{d}\tr\widehat{\bm{\Sigma}}
\right]\lambda^{(\ell)}
\right)
\right]
\Bigg[
\widetilde\bk_j^{(s+1)}-
\Bigg\{
\Ib_d-
\frac{4\eta\sigma^2}{dm}
\left[
(1+\sigma^2\lambda^{(s)})\Ib_d
+a^2\lambda^{(s)}\widehat{\bm{\Sigma}}
\right]
\Bigg\}
\widetilde\bk_j^{(s)}
\Bigg].
\label{eq:pop-zero-duhamel-exact}
\end{align}
In \eqref{eq:pop-zero-duhamel-exact}, each product is ordered with the larger
index on the left, and an empty product equals $\Ib_d$.  Applying
\eqref{eq:pop-zero-product}, \eqref{eq:pop-zero-linear-perturbation},
\eqref{eq:pop-stopping}, and \eqref{eq:pop-anisotropy-accumulation} gives,
for all sufficiently large $d$,
\begin{align}
&\sup_{T_\lambda\le r\le R+1}\max_j
\left\|
\sum_{s=T_\lambda}^{r-1}
\prod_{\ell=s+1}^{r-1}
\left[
1-
\frac{4\eta\sigma^2}{dm}
\left(
1+
\left[
\sigma^2+\frac{a^2}{d}\tr\widehat{\bm{\Sigma}}
\right]\lambda^{(\ell)}
\right)
\right]
\frac{4\eta\sigma^2a^2\lambda^{(s)}}{dm}
\left[
\widehat{\bm{\Sigma}}-
\frac{\tr\widehat{\bm{\Sigma}}}{d}\Ib_d
\right]
\widetilde\bk_j^{(s)}
\right\|_2
\notag\\
&\le
2c_3\exp\{4+40ac_7^2\}
\omega_0\left(1+\sqrt{\frac{\log m}{d}}\right).
\label{eq:pop-zero-linear-duhamel-small}
\end{align}
Applying \eqref{eq:pop-zero-product},
\eqref{eq:pop-nonlinear-remainder}, and
\eqref{eq:pop-nonlinear-accumulation} gives, for all sufficiently large $d$,
\begin{align}
&\sup_{T_\lambda\le r\le R+1}\max_{j\in[m]}
\Bigg\|
\sum_{s=T_\lambda}^{r-1}
\prod_{\ell=s+1}^{r-1}
\left[
1-
\frac{4\eta\sigma^2}{dm}
\left(
1+
\left[
\sigma^2+\frac{a^2}{d}\tr\widehat{\bm{\Sigma}}
\right]\lambda^{(\ell)}
\right)
\right]
\notag\\[-1mm]
&\hspace{18mm}\times
\Bigg[
\widetilde\bk_j^{(s+1)}-
\Bigg\{
\Ib_d-
\frac{4\eta\sigma^2}{dm}
\left[
(1+\sigma^2\lambda^{(s)})\Ib_d
+a^2\lambda^{(s)}\widehat{\bm{\Sigma}}
\right]
\Bigg\}
\widetilde\bk_j^{(s)}
\Bigg]
\Bigg\|_2
\notag\\
&\le
2c_3\exp\{4+40ac_7^2\}
\omega_0\left(1+\sqrt{\frac{\log m}{d}}\right).
\label{eq:pop-zero-nonlinear-duhamel-small}
\end{align}
Applying \eqref{eq:pop-fast-centered-bound},
\eqref{eq:pop-zero-linear-duhamel-small}, and
\eqref{eq:pop-zero-nonlinear-duhamel-small} in
\eqref{eq:pop-zero-duhamel-exact} gives
\begin{align}
\sup_{T_\lambda\le r\le R+1}
\max_{j\in[m]}\|\widetilde\bk_j^{(r)}\|_2
&\le
6c_3\exp\{4+40ac_7^2\}\omega_0
\left(1+\sqrt{\frac{\log m}{d}}\right).
\label{eq:pop-zero-strict-improvement}
\end{align}
If $R<T_{\mathrm{pop}}$, \eqref{eq:pop-zero-strict-improvement} contradicts
\eqref{eq:pop-stopping}.  Hence $R=T_{\mathrm{pop}}$, and
\eqref{eq:pop-fast-centered-bound} and
\eqref{eq:pop-zero-strict-improvement} give
\begin{align}
\sup_{0\le r\le T_{\mathrm{pop}}}
\max_{j\in[m]}\|\widetilde\bk_j^{(r)}\|_2
&\le
8c_3\exp\{4+40ac_7^2\}\omega_0
\left(1+\sqrt{\frac{\log m}{d}}\right).
\label{eq:pop-zero-centered-conclusion}
\end{align}
Equations \eqref{eq:pop-centered-conclusion} and
\eqref{eq:pop-zero-centered-conclusion} give, in both cases,
\begin{align}
\sup_{0\le r\le T_{\mathrm{pop}}}
\max_{j\in[m]}\|\widetilde\bk_j^{(r)}\|_2
&\le
8c_3\exp\{4+40ac_7^2\}\omega_0
\left(1+\sqrt{\frac{\log m}{d}}\right).
\label{eq:pop-centered-bound-all}
\end{align}
Applying \eqref{eq:pop-small-logit} and
\eqref{eq:pop-centered-bound-all}, for all sufficiently large $d$,
\begin{align}
&\left(
\sup_{T_\lambda\le s\le T_{\mathrm{pop}}}
\max_{j\in[m]}\|\widetilde\bk_j^{(s)}\|_2
\right)
\left[
a\max_{i\in[n]}\|\bx_i\|_2+\sigma
\right]
\le c_4.
\label{eq:pop-final-population-dynamics-hypothesis}
\end{align}
Applying \eqref{eq:pop-centered-bound-all} and
$(1+\sqrt{x})^2\le2(1+x)$ gives
\begin{align}
\left(
\sup_{T_\lambda\le s\le T_{\mathrm{pop}}}
\max_{j\in[m]}\|\widetilde\bk_j^{(s)}\|_2
\right)^2
&\le
128c_3^2\exp\{8+80ac_7^2\}\omega_0^2
\left(1+\frac{\log m}{d}\right).
\label{eq:pop-centered-square}
\end{align}
By \eqref{eq:pop-time-choice},
\begin{align}
\exp\left\{
-\frac{c_8\eta(T_{\mathrm{pop}}-T_\lambda)}{dm}
\right\}
&\le
\exp\left\{
-c_8
\left[
\sqrt{\frac dn}
+
\omega_0\sqrt d
\left(1+\sqrt{\frac{\log m}{d}}\right)
\left(1+\sqrt{\frac{\log n}{d}}\right)
\right]^{-1/2}
\right\}
\notag\\
&\le
\exp\left\{
-\frac1{c_9}
\left[
\sqrt{\frac dn}
+
\omega_0\sqrt d
\left(1+\sqrt{\frac{\log m}{d}}\right)
\left(1+\sqrt{\frac{\log n}{d}}\right)
\right]^{-1/2}
\right\}.
\label{eq:pop-terminal-contraction}
\end{align}
Applying \eqref{eq:pop-final-population-dynamics-hypothesis},
\eqref{eq:pop-centered-square}, and
\eqref{eq:pop-terminal-contraction} to
\eqref{eq:population-dynamics-mean} with
$R=T_{\mathrm{pop}}$ and $r=T_{\mathrm{pop}}$ gives
\begin{align}
\left\|
\bar\bk^{(T_{\mathrm{pop}})}
-
\frac{a\bmu}{\sigma^2+a^2\tau^2}
\right\|_2
&\le
c_9
\exp\left\{
-\frac1{c_9}
\left[
\sqrt{\frac dn}
+
\omega_0\sqrt d
\left(1+\sqrt{\frac{\log m}{d}}\right)
\left(1+\sqrt{\frac{\log n}{d}}\right)
\right]^{-1/2}
\right\}
\notag\\
&+
c_9\omega_0^2
\left(1+\frac{\log m}{d}\right)
+c_9\sqrt{\frac dn}
+c_9\sqrt{\frac{\log d}{dn}},
\label{eq:pop-terminal-mean}
\end{align}
Applying \eqref{eq:pop-final-population-dynamics-hypothesis} and
\eqref{eq:pop-centered-square} to
\eqref{eq:population-dynamics-lambda} with
$R=T_{\mathrm{pop}}$ and $r=T_{\mathrm{pop}}$ gives
\begin{align}
\left|
\lambda^{(T_{\mathrm{pop}})}
+
\frac1{\sigma^2+a^2\tau^2}
\right|
&\le
\frac{c_9}{d}
\left[
1+
\omega_0^2
\left(1+\frac{\log m}{d}\right)
\right]
+c_9\sqrt{\frac{\log d}{dn}}.
\label{eq:pop-terminal-lambda}
\end{align}

By Assumption~\ref{assumption},
\[
 \omega_0\sqrt d=o(\sqrt{d/n}),\qquad
 \sqrt{\frac{\log d}{dn}}=o(d^{-1}),\qquad
 n=o(d^2).
\]
By \eqref{eq:pop-time-choice} and Assumption~\ref{assumption},
$\exp\{-c_8\eta(T_{\rm pop}-T_\lambda)/(dm)\}=o(\sqrt{d/n})$.
Apply \eqref{eq:population-dynamics-mean},
\eqref{eq:population-dynamics-lambda}, and
\eqref{eq:pop-centered-bound-all}, using
$\bk_j=\bar\bk+\widetilde\bk_j$ and $\log m=o(d)$:
\begin{equation}\label{eq:population-parameters-simplified}
 \max_j\left\|\bk_j^{(T_{\rm pop})}
         -\frac{a\bmu}{\sigma^2+a^2\tau^2}\right\|_2
 \le2c_7\sqrt{\frac dn},\qquad
 \left|\lambda^{(T_{\rm pop})}
         +\frac1{\sigma^2+a^2\tau^2}\right|\le\frac{2c_7}d.
\end{equation}
For every $\bm y$,
\[
 \left\|\sum_j\alpha_j(\bm y)\bk_j
          -\frac{a\bmu}{\sigma^2+a^2\tau^2}\right\|_2
 \le\max_j\left\|\bk_j
          -\frac{a\bmu}{\sigma^2+a^2\tau^2}\right\|_2.
\]
Apply \eqref{eq:test-dsm-identity},
\eqref{eq:population-parameters-simplified}, and
$\E\|a\bx+\sigma\bxi\|_2^2
=d(\sigma^2+a^2\tau^2)+a^2\|\bmu\|_2^2$:
\begin{align}
 &\mathcal L_{\rm test}(\bm\theta^{(T_{\rm pop})})
        -\mathcal L_{\rm test}^{\star}\le
 2\sigma^2\left(\sigma^2+a^2\tau^2+\frac{a^2\|\bmu\|_2^2}{d}\right)
       \left|\lambda^{(T_{\rm pop})}
             +\frac1{\sigma^2+a^2\tau^2}\right|^2\notag\\
 &\qquad+\frac{2\sigma^2}{d}
       \max_j\left\|\bk_j^{(T_{\rm pop})}
             -\frac{a\bmu}{\sigma^2+a^2\tau^2}\right\|_2^2
 \le\frac{8\sigma^2(2+a^2)c_7^2}{n}\le\frac{c_9}{n}.
 \label{eq:population-test-proof}
\end{align}
\end{proof}

\section{Proof of Theorem \ref{thm:stage-II-empirical}}\label{app:stage-II-empirical-proof}

Define $(\bar\bk_*^{(r)},\lambda_*^{(r)})$ by $(\bar\bk_*^{(0)},\lambda_*^{(0)})=(\bm{0},0)$ and the recursion
\begin{equation}\label{eq:s2-affine-reference}
\begin{aligned}
\bar\bk_*^{(r+1)}-\bar\bk_*^{(r)}
 &=-\frac{2\eta\sigma^2}{dm}
     (\bar\bk_*^{(r)}+a\lambda_*^{(r)}\bar\bx),\\
\lambda_*^{(r+1)}-\lambda_*^{(r)}
 &=-2\eta\sigma^2\left[
 \left(\sigma^2+\frac{a^2\tr\widehat{\bm{\Sigma}}}{d}\right)\lambda_*^{(r)}
 +1+\frac{a\bar\bx^\top\bar\bk_*^{(r)}}d\right].
\end{aligned}
\end{equation}
For integers $0\le l\le r$, define
\begin{equation}\label{eq:s2-linear-product}
\bm{P}_{r:l}=\prod_{k=l}^{r-1}
 \left[\Ib_d-\frac{4\eta\sigma^2}{dm}
  \left((1+\sigma^2\lambda_*^{(k)})\Ib_d
        +a^2\lambda_*^{(k)}\widehat{\bm{\Sigma}}
        +a\bar\bk_*^{(k)}\bar\bx^\top\right)\right],
 \qquad \bm{P}_{r:r}=\Ib_d,
\end{equation}
The factor with the larger index $k$ is placed on the left. For integers $k\ge0$ and $0\le\theta\le1$, set
$\bm{P}_{k+\theta:0}=[\Ib_d+\theta(\bm{P}_{k+1:k}-\Ib_d)]\bm{P}_{k:0}$. Define
\begin{equation}\label{eq:s2-linear-scale}
s_r=\frac{\sqrt{1-1/m}\,\omega_0}{\sqrt d}\|\bm{P}_{r:0}\|_F.
\end{equation}
For fixed $c_{10}>0$, set
\begin{align}
T_0=\inf\biggl\{r\in\mathbb Z_{\ge0}:\ 
&\left[\frac{2a^2(1-1/m)\omega_0^2\log m}{d}
 \tr\!\left(\bm{P}_{r:0}^\top(\widehat{\bm{\Sigma}}-\bar\bx\bar\bx^\top)\bm{P}_{r:0}\right)
 \right]^{1/2}\ge \frac12\log(n/d)-c_{10}\sqrt{\log d}\biggr\}.
\label{eq:s2-checkpoint-threshold}
\end{align}
Here $\inf\varnothing=\infty$.

\begin{lemma}\label{lem:s2-linear-scale}
Under Assumption~\ref{assumption:memorization}, for all sufficiently
large $d$, with probability at least $1-(2c_1+1)(e^{-c_2d}+d^{-2})$ over
the samples and initialization, $T_{\rm pop}<T_0<\infty$ and
\begin{equation}\label{eq:s2-checkpoint}
\begin{aligned}
s_{T_0}&\asymp \frac{\log(n/d)}{\sqrt{\log m}}=d^{-\beta/2+o(1)},
 & \frac{2\eta\sigma^2}{dm}T_0
 &\asymp
 \frac{1+\log\!\dfrac{\{\log(n/d)\}^2}{\omega_0^2\log m}}
      {\tau^2\sqrt{d/n}}, \\
c_{11}^{-1}\omega_0&\le s_r\le (1+c_{11}\sqrt{d/n})s_{T_0}
 & & (0\le r\le T_0).
\end{aligned}
\end{equation}
On the same event, for all integers $0\le l\le r\le T_0$,
\begin{equation}\label{eq:s2-propagator}
\|\bm{P}_{r:l}\|_{\op}\le(\log d)^{c_{12}}\,\frac{s_r}{s_l}.
\end{equation}
\end{lemma}

\begin{proof}
Work on the intersection of the events in Lemmas~\ref{lem:concentration} and~\ref{lem:population-time}.
By Assumption \ref{assumption:memorization}, for every fixed $b>0$,
\begin{equation}\label{eq:s2-scale}
\begin{gathered}
\sqrt{\log d}\ll\log(n/d)\ll\log d,\qquad n=d^{1+o(1)},\\
1+\log\frac{\{\log(n/d)\}^2}{\omega_0^2\log m}
  =(1+2\gamma-\beta)\log d+O(\log\log d),\\
\frac{\log(n/d)}{\sqrt{\log m}}=d^{-\beta/2+o(1)},\qquad
\sqrt d\left(\frac{\log(n/d)}{\sqrt{\log m}}\right)^2=o(1),\qquad
\sqrt d(\log d)^b\ll\log m\ll d .
\end{gathered}
\end{equation}
To bound $\|\bm{P}_{r:0}\|_F$ from below, we first show that many eigenvalues of $\widehat{\bm{\Sigma}}-\bar\bx\bar\bx^\top$ lie close to its largest eigenvalue, as quantified in \eqref{eq:s2-spectral-edge}.
For $d<n-1<d^2$, \eqref{eq:conc-wishart} Theorem 2.10 and Remark 2.11 in \citet{alex2014isotropic}
imply that, except with probability $d^{-4}$, the largest $\lfloor d/2\rfloor$ eigenvalues of
\[
 \frac{n}{\tau^2\sqrt{d(n-1)}}(\widehat{\bm{\Sigma}}-\bar\bx\bar\bx^\top)
\]
differ by at most $d^{-1/2}$ from the corresponding Marchenko--Pastur quantiles.
Writing an eigenvalue location as $\sqrt{(n-1)/d}+\sqrt{d/(n-1)}+2-x$, with $0<x\le1$, the Marchenko--Pastur density equals
\[
\frac{\sqrt{(n-1)/d}\sqrt{x(4-x)}}{
 2\pi\bigl(\sqrt{(n-1)/d}+\sqrt{d/(n-1)}+2-x\bigr)}
 \asymp\sqrt{x}.
\]
Since this density is comparable to $\sqrt{x}$ for $0<x\le1$, the required eigenvalue counts follow from
\[
\begin{aligned}
 d\int_0^{[1+\log(\{\log(n/d)\}^2/(\omega_0^2\log m))]^{-1}}\sqrt{x}\,dx
 &=\frac{2d}{3[1+\log(\{\log(n/d)\}^2/(\omega_0^2\log m))]^{3/2}},\\
 d\int_0^{d^{-2/3}}\sqrt{x}\,dx&=\frac23.
\end{aligned}
\]
Let $\bm{D}=\widehat{\bm{\Sigma}}-\bar\bx\bar\bx^\top-d^{-1}\tr(\widehat{\bm{\Sigma}}-\bar\bx\bar\bx^\top)\Ib_d$.
Allow for the $d^{-1/2}$ error in the eigenvalue locations, rescale by $\tau^2\sqrt{d(n-1)}/n$, and subtract $d^{-1}\tr(\widehat{\bm{\Sigma}}-\bar\bx\bar\bx^\top)$.
By \eqref{eq:conc-centered-trace}, \eqref{eq:conc-centered-cov}, and \eqref{eq:s2-scale},
\begin{equation}\label{eq:s2-spectral-edge}
\begin{gathered}
 c_{13}\tau^2\sqrt{d/n}\le\lambda_{\max}(\bm{D})
  =(2+o(1))\tau^2\sqrt{d/n}\le\|\bm{D}\|_{\op}\le c_{12}\tau^2\sqrt{d/n},\\
\#\left\{k:\lambda_{\max}(\bm{D})-\lambda_k(\bm{D})\le
 \frac{c_{12}\tau^2\sqrt{d/n}}{1+\log\!\dfrac{\{\log(n/d)\}^2}{\omega_0^2\log m}}\right\}
 \ge\frac{c_{13}d}{\left[1+\log\!\dfrac{\{\log(n/d)\}^2}
                                  {\omega_0^2\log m}\right]^{3/2}}.
\end{gathered}
\end{equation}

The fixed point of \eqref{eq:s2-affine-reference} is
\begin{equation}\label{eq:s2-affine-equilibrium}
(-a\lambda_\infty\bar\bx,\lambda_\infty),\qquad
\lambda_\infty=-\left(\sigma^2+
       \frac{a^2\tr(\widehat{\bm{\Sigma}}-\bar\bx\bar\bx^\top)}{d}\right)^{-1}.
\end{equation}
By \eqref{eq:conc-centered-trace} and \eqref{eq:conc-mean},
$1-2\eta\sigma^2/(dm)\ge0$ and
$1-2\eta\sigma^2(\sigma^2+a^2\tr\widehat{\bm{\Sigma}}/d)\ge0$.
Starting from $(\bm{0},0)$, \eqref{eq:s2-affine-reference} therefore gives
$\bar\bk_*^{(r)}\in\R_+\bar\bx$ and $\lambda_*^{(r)}\le0$ by induction.
Subtract \eqref{eq:s2-affine-equilibrium} from \eqref{eq:s2-affine-reference}. Weight $|\lambda_*^{(r)}-\lambda_\infty|$ by $2+2a\|\bar\bx\|_2$ to obtain a common contraction. By \eqref{eq:conc-mean},
\begin{align*}
1-\frac{2\eta\sigma^2}{dm}
     \left(1-\frac{a\|\bar\bx\|_2}{2+2a\|\bar\bx\|_2}\right)
 &\le 1-\frac{\eta\sigma^2}{dm},\\
1-2\eta\sigma^2\left(\sigma^2+\frac{a^2\tr\widehat{\bm{\Sigma}}}{d}
 -\frac{(2+2a\|\bar\bx\|_2)a\|\bar\bx\|_2}{d}\right)
 &\le 1-\frac{\eta\sigma^2}{dm}.
\end{align*}
\[
\begin{aligned}
&\max\left\{\|\bar\bk_*^{(r+1)}+a\lambda_\infty\bar\bx\|_2,\,
       (2+2a\|\bar\bx\|_2)|\lambda_*^{(r+1)}-\lambda_\infty|\right\}\\&\le \left(1-\frac{\eta\sigma^2}{dm}\right)
 \max\left\{\|\bar\bk_*^{(r)}+a\lambda_\infty\bar\bx\|_2,\,
       (2+2a\|\bar\bx\|_2)|\lambda_*^{(r)}-\lambda_\infty|\right\}.
\end{aligned}
\]
Iterating the displayed contraction and summing over $k\ge l$ gives
\begin{equation}\label{eq:s2-affine-tail}
\begin{aligned}
\|\bar\bk_*^{(r)}+a\lambda_*^{(r)}\bar\bx\|_2+
 |1-\lambda_*^{(r)}/\lambda_\infty|
 &\le c_{12}e^{-\eta\sigma^2r/(dm)},\\
\frac{2\eta\sigma^2}{dm}\sum_{k\ge l}
 \left(\|\bar\bk_*^{(k)}+a\lambda_*^{(k)}\bar\bx\|_2+
       |1-\lambda_*^{(k)}/\lambda_\infty|\right)
 &\le c_{11}e^{-\eta\sigma^2l/(dm)}.
\end{aligned}
\end{equation}
To compare $\bm{P}_{r:0}$ with an exponential of $\bm{D}$, set
$\nu_r=-\frac{4\eta\sigma^2a^2}{dm}\sum_{k=0}^{r-1}\lambda_*^{(k)}$. By \eqref{eq:s2-affine-tail},
\begin{equation}\label{eq:s2-affine-clock}
\begin{gathered}
\left|\nu_r+\frac{4\eta\sigma^2a^2}{dm}r\lambda_\infty\right|\le c_{12},
 \quad 0\le\nu_l\le\nu_r\le c_{11}\frac{2\eta\sigma^2r}{dm}
 \quad(l\le r),\quad
\nu_r\ge c_{13}\frac{2\eta\sigma^2r}{dm}
\quad\left(\frac{2\eta\sigma^2r}{dm}\ge c_{11}\right).
\end{gathered}
\end{equation}
Substituting $\bm{D}$ and \eqref{eq:s2-affine-equilibrium} in
\eqref{eq:s2-linear-product} gives
\begin{align*}
\bm{P}_{k+1:k}-\Ib_d-(\nu_{k+1}-\nu_k)\bm{D}
 =-\frac{4\eta\sigma^2}{dm}\left[
 (1-\lambda_*^{(k)}/\lambda_\infty)\Ib_d
 +a(\bar\bk_*^{(k)}+a\lambda_*^{(k)}\bar\bx)\bar\bx^\top\right].
\end{align*}
By \eqref{eq:s2-affine-tail},
\begin{equation}\label{eq:s2-product-increment}
\|\bm{P}_{k+1:k}-\Ib_d\|_{\op}\le c_{11}\frac{2\eta\sigma^2}{dm}<1.
\end{equation}
For integers $0\le b\le k$, apply Taylor's formula, \eqref{eq:s2-affine-tail},
\eqref{eq:s2-spectral-edge} and \eqref{eq:s2-affine-clock}:
\begin{align}
&\|e^{-(\nu_{k+1}-\nu_b)\bm{D}}\bm{P}_{k+1:k}e^{(\nu_k-\nu_b)\bm{D}}-\Ib_d\|_{\op}\notag\\
&\quad\le
 \|e^{-(\nu_{k+1}-\nu_k)\bm{D}}[\Ib_d+(\nu_{k+1}-\nu_k)\bm{D}]-\Ib_d\|_{\op}
 +O\!\left(\frac{2\eta\sigma^2}{dm}
  e^{-\eta\sigma^2k/(dm)+(\nu_{k+1}+\nu_k-2\nu_b)\|\bm{D}\|_{\op}}\right)\notag\\
&\quad\lesssim\left(\frac{2\eta\sigma^2}{dm}\right)^2+
       \frac{2\eta\sigma^2}{dm}e^{-\eta\sigma^2k/(2dm)}.
 \label{eq:s2-affine-product-step}
\end{align}
For $b\in\{0,l\}$, multiply the matrices in \eqref{eq:s2-affine-product-step} over $k=l,\ldots,r-1$, with larger $k$ on the left.
Adjacent exponential factors cancel, leaving $e^{-(\nu_r-\nu_b)\bm{D}}\bm{P}_{r:l}e^{(\nu_l-\nu_b)\bm{D}}$.
For $2\eta\sigma^2r/(dm)\le d^{1/4}$, bound the product and its inverse using $1+x\le e^x$ and
$\|\bm{A}^{-1}-\Ib_d\|_{\op}\le2\|\bm{A}-\Ib_d\|_{\op}$ when $\|\bm{A}-\Ib_d\|_{\op}\le1/2$.
\begin{equation}\label{eq:s2-affine-factor}
\begin{aligned}
\max_{\substack{b\in\{0,l\}\\\epsilon\in\{-1,1\}}}
 \|(e^{-(\nu_r-\nu_b)\bm{D}}\bm{P}_{r:l}e^{(\nu_l-\nu_b)\bm{D}})^\epsilon\|_{\op}
 &\le c_{11}/2,\\
\|e^{-(\nu_r-\nu_b)\bm{D}}\bm{P}_{r:l}e^{(\nu_l-\nu_b)\bm{D}}-\Ib_d\|_{\op}
 &\le c_{11}\left[(r-l)\left(\frac{2\eta\sigma^2}{dm}\right)^2
                   +e^{-\eta\sigma^2l/(2dm)}\right]\qquad(b=0,l).
\end{aligned}
\end{equation}
For fixed $J_0>0$, \eqref{eq:s2-affine-factor} bounds
$\|e^{-(\nu_r-\nu_b)\bm{D}}\bm{P}_{r:l}e^{(\nu_l-\nu_b)\bm{D}}-\Ib_d\|_{\op}$ by $O(d^{-J_0})$ whenever $2\eta\sigma^2l/(dm)\ge4(J_0+1)\log d$.
Taking $b=l$ in \eqref{eq:s2-affine-factor} gives
\begin{equation}\label{eq:s2-product-top}
\bm{P}_{r:l}=e^{(\nu_r-\nu_l)\bm{D}}\bigl[e^{-(\nu_r-\nu_l)\bm{D}}\bm{P}_{r:l}\bigr],
\qquad
 \|\bm{P}_{r:l}\|_{\op}\le c_{11}e^{(\nu_r-\nu_l)\lambda_{\max}(\bm{D})}.
\end{equation}
To bound $s_r$, take $l=0$ in \eqref{eq:s2-affine-factor} and use $\tr \bm{D}=0$.
\begin{equation}\label{eq:s2-scale-floor}
\begin{gathered}
\|\bm{P}_{r:0}^{-1}e^{\nu_r\bm{D}}\|_{\op}^{-2}\tr e^{2\nu_r\bm{D}}
\le\|\bm{P}_{r:0}\|_F^2\le\|e^{-\nu_r\bm{D}}\bm{P}_{r:0}\|_{\op}^2\tr e^{2\nu_r\bm{D}},\\
\tr e^{2\nu_r\bm{D}}\ge d,\qquad s_r\ge c_{11}^{-1}\omega_0.
\end{gathered}
\end{equation}
Fix $c_{14}>4c_{13}^{-2}$ and restrict $r$ to
\begin{equation}\label{eq:s2-propagator-range}
\frac{2\eta\sigma^2r}{dm}
 \le \frac{c_{14}[1+\log(\{\log(n/d)\}^2/(\omega_0^2\log m))]}
           {\tau^2\sqrt{d/n}}=d^{o(1)}.
\end{equation}
Retaining only the eigenvalues counted in \eqref{eq:s2-spectral-edge}, and using \eqref{eq:s2-affine-clock}, gives
\[
\sum_k e^{2\nu_r\lambda_k(\bm{D})}
\ge
\frac{c_{13}d\,e^{2\nu_r\lambda_{\max}(\bm{D})-2c_{12}c_{11}c_{14}}}
 {[1+\log\!\dfrac{\{\log(n/d)\}^2}{\omega_0^2\log m}]^{3/2}} .
\]
Apply \eqref{eq:s2-scale-floor} and \eqref{eq:s2-product-top} at $l=0$:
\begin{equation}\label{eq:s2-product-trace-bounds}
\frac{\sqrt d\,e^{\nu_r\lambda_{\max}(\bm{D})}}{
  c_{15}[1+\log\!\dfrac{\{\log(n/d)\}^2}{\omega_0^2\log m}]^{3/4}}
 \le \|\bm{P}_{r:0}\|_F\le c_{11}\sqrt d\,e^{\nu_r\lambda_{\max}(\bm{D})}.
\end{equation}
Use \eqref{eq:s2-product-top} and \eqref{eq:s2-product-trace-bounds} to bound
$\|\bm{P}_{r:l}\|_{\op}\|\bm{P}_{l:0}\|_F/\|\bm{P}_{r:0}\|_F$.
By \eqref{eq:s2-linear-scale} and \eqref{eq:s2-scale},
\begin{equation}\label{eq:s2-propagator-extended}
\|\bm{P}_{r:l}\|_{\op}\frac{s_l}{s_r}
 \le c_{11}^2c_{15}\left[1+\log\frac{\{\log(n/d)\}^2}
                                     {\omega_0^2\log m}\right]^{3/4}
 \le(\log d)^{c_{12}}.
\end{equation}
Since $\tr \bm{D}=0$,
\[
\frac{d}{d\nu}\sum_k e^{2\nu\lambda_k(\bm{D})}
 =2\sum_k\lambda_k(\bm{D})(e^{2\nu\lambda_k(\bm{D})}-1)\ge0\qquad(\nu\ge0).
\]
Apply $\nu_l\le\nu_r$ from \eqref{eq:s2-affine-clock} and
\eqref{eq:s2-scale-floor} in the range \eqref{eq:s2-propagator-range}:
\begin{equation}\label{eq:s2-scale-comparison}
\|\bm{P}_{l:0}\|_F^2
 \le c_{11}^2\sum_k e^{2\nu_l\lambda_k(\bm{D})}
 \le c_{11}^2\sum_k e^{2\nu_r\lambda_k(\bm{D})}
 \le c_{11}^4\|\bm{P}_{r:0}\|_F^2 .
\end{equation}

Conditionally on $(\bx_i)_{i=1}^n$, the initialization is Gaussian. Thus, for $j\in[m]$ and $r\ge0$, \eqref{eq:conc-centered-cov} gives
\begin{align}
\operatorname{Cov}\!\left(\bm{P}_{r:0}\widetilde\bk_j^{(0)}
                       \mid(\bx_i)_{i=1}^n\right)
 &=\frac{(1-1/m)\omega_0^2}{d}\bm{P}_{r:0}\bm{P}_{r:0}^{\top},
 \label{eq:s2-linear-covariance}\\
\frac{2\log m}{n}\sum_i\operatorname{Var}\!\left(
 a(\bx_i-\bar\bx)^\top \bm{P}_{r:0}\widetilde\bk_j^{(0)}
 \,\middle|\,(\bx_i)_{i=1}^n\right)
 &=\frac{2a^2(1-1/m)\omega_0^2\log m}{d}
   \tr\!\left(\bm{P}_{r:0}^\top(\widehat{\bm{\Sigma}}-\bar\bx\bar\bx^\top)\bm{P}_{r:0}\right)
 \label{eq:s2-linear-profile}\\
 &=2a^2\tau^2s_r^2\log m\,[1+O(\sqrt{d/n})].
 \label{eq:s2-linear-variance-scale}
\end{align}
Use \eqref{eq:s2-product-trace-bounds}, \eqref{eq:s2-affine-clock} and
\eqref{eq:s2-spectral-edge} in \eqref{eq:s2-linear-scale}. For
\[
\frac{2\eta\sigma^2r}{dm}\tau^2\sqrt{d/n}
 \le\frac{1}{4c_{12}c_{11}}\log\frac{\{\log(n/d)\}^2}{\omega_0^2\log m},
\]
\begin{equation*}
\frac{s_r\sqrt{\log m}}{\log(n/d)}
\le c_{11}\left(\frac{\omega_0\sqrt{\log m}}{\log(n/d)}\right)^{1/2}=o(1).
\end{equation*}
At the first integer $r$ with
\[
\frac{2\eta\sigma^2r}{dm}\tau^2\sqrt{d/n}
 \ge \frac{c_{14}}2\left[1+\log\frac{\{\log(n/d)\}^2}{\omega_0^2\log m}\right]
\]
this integer still satisfies \eqref{eq:s2-propagator-range}. Applying \eqref{eq:s2-affine-clock} and the lower bound in \eqref{eq:s2-product-trace-bounds} yields
\[
\frac{s_r\sqrt{\log m}}{\log(n/d)}
\ge
\frac{\bigl[\{\log(n/d)\}^2/(\omega_0^2\log m)\bigr]^{c_{13}^2c_{14}/2-1/2}}
{2c_{15}[1+\log\!\dfrac{\{\log(n/d)\}^2}{\omega_0^2\log m}]^{3/4}}
\to\infty .
\]
By \eqref{eq:s2-checkpoint-threshold} and \eqref{eq:s2-linear-variance-scale},
\begin{equation}\label{eq:s2-checkpoint-time}
\frac{2\eta\sigma^2T_0}{dm}\tau^2\sqrt{d/n}
\asymp 1+\log\frac{\{\log(n/d)\}^2}{\omega_0^2\log m}.
\end{equation}
Equation \eqref{eq:s2-propagator-extended} gives \eqref{eq:s2-propagator}.
To bound how far the quantity in \eqref{eq:s2-checkpoint-threshold} exceeds its threshold at $T_0$, apply \eqref{eq:s2-product-increment} and \eqref{eq:conc-centered-cov} at $r=T_0-1$.
\[
\|(\widehat{\bm{\Sigma}}-\bar\bx\bar\bx^\top)^{1/2}(\bm{P}_{r+1:0}-\bm{P}_{r:0})\|_F
 \le c_{11}\frac{2\eta\sigma^2}{dm}
       \|(\widehat{\bm{\Sigma}}-\bar\bx\bar\bx^\top)^{1/2}\bm{P}_{r:0}\|_F .
\]
By \eqref{eq:s2-checkpoint-threshold} and \eqref{eq:s2-linear-profile},
\begin{align}
0 &\le
\left[\frac{2\log m}{n}\sum_i\operatorname{Var}\!\left(
 a(\bx_i-\bar\bx)^\top \bm{P}_{T_0:0}\widetilde\bk_j^{(0)}
 \,\middle|\,(\bx_i)_{i=1}^n\right)\right]^{1/2}
 -\frac12\log(n/d)+c_{10}\sqrt{\log d}\notag\\
 &\le c_{11}\frac{2\eta\sigma^2}{dm}\log(n/d)
 =O(m^{-1+o(1)}).
 \label{eq:s2-checkpoint-overshoot}
\end{align}
Use \eqref{eq:s2-checkpoint-overshoot} in \eqref{eq:s2-linear-variance-scale}
at $T_0$. For integers $r<T_0$, use \eqref{eq:s2-checkpoint-threshold}:
\[
\frac{s_r}{s_{T_0}}\le
 \left(\frac{1+c_{12}\sqrt{d/n}}{1-c_{12}\sqrt{d/n}}\right)^{1/2}
 \le 1+c_{11}\sqrt{d/n}.
\]
For integers $0\le k<T_0$ and $0\le\theta\le1$, convexity and \eqref{eq:s2-product-increment} give
\[
 (1-O(2\eta\sigma^2/(dm)))s_k\le s_{k+\theta}\le\max(s_k,s_{k+1}).
\]
Use \eqref{eq:s2-affine-factor} at $l=0$ in \eqref{eq:s2-scale-floor} for the
lower bound in \eqref{eq:s2-checkpoint}.
By \eqref{eq:pop-time-upper}, \eqref{eq:fast-time-bound} and
\eqref{eq:s2-checkpoint-time},
\begin{equation}\label{eq:s2-population-before-checkpoint}
\frac{2\eta\sigma^2}{dm}T_{\rm pop}
 \le\frac{2c_6\sigma^2\log d}{dm}+2c_9\sigma^2(d/n)^{-1/4}
 =o\!\left(\frac{2\eta\sigma^2}{dm}T_0\right).
\end{equation}
The total failure probability is at most $2c_1(e^{-c_2d}+d^{-2})+d^{-4}$.
\end{proof}

Fix $c_{16}>2$ and take $c_{10}>4c_{16}$ in \eqref{eq:s2-checkpoint-threshold}. On $\{T_0<\infty\}$, for $i\in[n]$, set
\begin{equation}\label{eq:s2-pools}
\begin{gathered}
\mathcal P_i=\left\{j\in[m]:
 a(\bx_i-\bar\bx)^\top \bm{P}_{T_0:0}\bk_j^{(0)}
 \ge \tfrac12\log(n/d)-\sqrt{\sqrt{\log d}\log(n/d)}\right\},\qquad
\mathcal P=\bigcup_{i\in[n]}\mathcal P_i .
\end{gathered}
\end{equation}
\begin{lemma}\label{lem:s2-tracking}
Under Assumption~\ref{assumption:memorization}, for all sufficiently large $d$,
with probability at least $1-(2c_1+1)(e^{-c_2d}+d^{-2})$ over the samples and
initialization, $T_0<\infty$ and, uniformly over integers $0\le r\le T_0$,
\begin{align}
\max_{j\in[m]}\|\widetilde\bk_j^{(r)}-\bm{P}_{r:0}\widetilde\bk_j^{(0)}\|_2
 &=o\!\left(\frac{s_r}{s_{T_0}\sqrt d}\right),\label{eq:s2-tracking-uniform}\\
\|\bar\bk^{(r)}-\bar\bk_*^{(r)}\|_2+d|\lambda^{(r)}-\lambda_*^{(r)}|
 &\le d^{(\beta-1/2)/200+o(1)}s_r^2+m^{-1/2+o(1)}.
 \label{eq:s2-tracking-mean-scalar}
\end{align}
At $T_0$,
\begin{equation}\label{eq:s2-checkpoint-state}
\begin{gathered}
\mathcal P_i\ne\varnothing\ (i\in[n]),\qquad
\mathcal P_i\cap\mathcal P_l=\varnothing\ (i\ne l),\qquad |\mathcal P|=m^{o(1)},\\
\max_{j\in[m]}\|\widetilde\bk_j^{(T_0)}\|_2\le d^{-\beta/2+o(1)},\\
\max_{j\in\mathcal P_i}a(\bx_i-\bar\bx)^\top\widetilde\bk_j^{(T_0)}
 =\tfrac12\log(n/d)-c_{10}\sqrt{\log d}+o(1)\qquad(i\in[n]),\\
\max_{\substack{i\ne l\\ j\in\mathcal P_i}}
 |a(\bx_l-\bar\bx)^\top\widetilde\bk_j^{(T_0)}|=o(\log(n/d)).
\end{gathered}
\end{equation}
\end{lemma}

\begin{proof}
Work on the intersection of the events from Lemmas~\ref{lem:concentration} and~\ref{lem:population-time} and the eigenvalue event used in \eqref{eq:s2-spectral-edge}.
By \eqref{eq:conc-mean}--\eqref{eq:conc-max-x} and Gaussian norm and inner-product bounds, except with probability $O(ne^{-c_{17}d}+n^2e^{-c_{17}(\log d)^4})$ for $0<c_{17}<1$,
\begin{equation}\label{eq:s2-data}
\begin{gathered}
\|[\bx_i]_{i\in[n]}\|_{\op}+\|[\bx_i-\bar\bx]_{i\in[n]}\|_{\op}
 \le c_{18}\sqrt n,\qquad \|\bar\bx\|_2\le c_{18},\\
c_{17}\sqrt d\le\|\bx_i\|_2,\|\bx_i-\bar\bx\|_2\le c_{18}\sqrt d
 \qquad(i\in[n]),\\
\max_{i\ne l}\bigl(|\bx_i^\top\bx_l|+
 |(\bx_i-\bar\bx)^\top(\bx_l-\bar\bx)|\bigr)\le\sqrt d(\log d)^2 .
\end{gathered}
\end{equation}

Let $r_{\rm exit}$ be the first integer $r\in[0,T_0]$ at which one of the following inequalities fails:
\begin{equation}\label{eq:s2-initial-stops}
\begin{gathered}
 \max_j\|\widetilde\bk_j^{(r)}-\bm{P}_{r:0}\widetilde\bk_j^{(0)}\|_2\le\frac{s_r}{s_{T_0}\sqrt d},\\
 \max_i\frac1m\sum_g(a(\bx_i-\bar\bx)^\top\widetilde\bk_g^{(r)})^2
   \le d^{(\beta-1/2)/200}(\log d)^{c_{11}}s_r^2,\\
 \max_{i,j}a(\bx_i-\bar\bx)^\top\widetilde\bk_j^{(r)}
 \le\frac{s_r}{s_{T_0}}\left(\tfrac12\log(n/d)-c_{16}\sqrt{\log d}\right),\\
 \max_j\|\widetilde\bk_j^{(r)}\|_2\le2(\log d)^{c_{11}}s_r,\qquad
 |\lambda^{(r)}|+\|\bar\bk^{(r)}\|_2\le c_{18},\\
 \max_{i,j}|a(\bx_i-\bar\bx)^\top\widetilde\bk_j^{(r)}|
 \le2c_{11}(s_r/s_{T_0})\log(n/d).
\end{gathered}
\end{equation}
If all inequalities in \eqref{eq:s2-initial-stops} hold for $0\le r\le T_0$, set $r_{\rm exit}=T_0+1$.

We first bound $\max_j a(\bx_i-\bar\bx)^\top \bm{P}_{r:0}\bk_j^{(0)}$.
Choose $c_{19}$ sufficiently large and $c_{20}>\max\{c_{19},2\}+2$. Consider the integers
\begin{equation}\label{eq:s2-selected-integers}
\left\lfloor\frac{dm}{2\eta\sigma^2}\,p\omega_0d^{-c_{20}}\right\rfloor,
\qquad p\in\mathbb Z_{\ge0},
\end{equation}
that satisfy \eqref{eq:s2-propagator-range}. If $l$ is the largest such integer with $l\le r$, \eqref{eq:s2-product-increment} gives
\begin{equation}\label{eq:s2-linear-mesh}
\begin{gathered}
\|\bm{P}_{r:l}-\Ib_d\|_{\op}
 \le \exp\!\left(c_{11}\frac{2\eta\sigma^2(r-l)}{dm}\right)-1
 \le 2c_{11}\omega_0d^{-c_{20}},\\
\left|\frac{s_r}{s_l}-1\right|\le\|\bm{P}_{r:l}-\Ib_d\|_{\op}.
\end{gathered}
\end{equation}
Conditionally on $(\bar\bx,\widehat{\bm{\Sigma}}-\bar\bx\bar\bx^\top)$, right multiplication of $[\bx_i-\bar\bx]_{i\in[n]}$ by an orthogonal matrix fixing $\mathbf1$ preserves its distribution. Thus,
\[
 \bm{U}=n^{-1/2}(\widehat{\bm{\Sigma}}-\bar\bx\bar\bx^\top)^{-1/2}[\bx_i-\bar\bx]_{i\in[n]}
\]
is uniformly distributed over matrices satisfying $\bm{U}\bm{U}^\top=\Ib_d$ and $\bm{U}\mathbf1=\bm{0}$.
For a fixed symmetric matrix $\bm{M}$, $\bm{0}\ne \bm{v}\in\mathbf1^\perp$, and $\bm{Z}\sim\mathcal N(\bm{0},\Ib_{n-1})$,
\[
\begin{gathered}
\frac{\bm{v}^\top \bm{U}^\top \bm{M}\bm{U}\bm{v}}{\|\bm{v}\|_2^2}
 \stackrel{\rm law}{=}\frac{\sum_{k=1}^d\lambda_k(\bm{M})Z_k^2}{\sum_{k=1}^{n-1}Z_k^2},\\
\log\E\exp\!\left(t\sum_{k=1}^d\lambda_k(\bm{M})(Z_k^2-1)\right)
 \le 2t^2\|\bm{M}\|_F^2\quad\left(4|t|\|\bm{M}\|_{\op}\le1\right).
\end{gathered}
\]
Apply the exponential form of Markov's inequality and \eqref{eq:conc-chi-square} with exponent $(\log d)^4$.
Apply the resulting quadratic-form bound at $\bm{e}_i-\mathbf1/n$ and $\bm{e}_i\pm \bm{e}_l-(1\pm1)\mathbf1/n$, then subtract to recover the off-diagonal entries. Except with probability $O(n^2e^{-(\log d)^4})$,
\begin{equation}\label{eq:s2-haar-quadratic}
 n(\bm{U}^\top \bm{M}\bm{U})_{il}
 =\frac{n}{n-1}(\mathbf1_{\{i=l\}}-1/n)\tr \bm{M}
   +O\!\left((\log d)^2\|\bm{M}\|_F+(\log d)^4\|\bm{M}\|_{\op}\right).
\end{equation}
For each integer $r$ in \eqref{eq:s2-selected-integers}, apply \eqref{eq:s2-haar-quadratic} with
\[
\bm{M}=(\widehat{\bm{\Sigma}}-\bar\bx\bar\bx^\top)^{1/2}\bm{P}_{r:0}\bm{P}_{r:0}^\top
   (\widehat{\bm{\Sigma}}-\bar\bx\bar\bx^\top)^{1/2}.
\]
By \eqref{eq:conc-centered-cov} and \eqref{eq:s2-product-trace-bounds},
\[
 \|\bm{M}\|_{\op}\le d^{-1}(\log d)^{c_{12}}\tr \bm{M},\qquad
 \|\bm{M}\|_F\le d^{-1/2}(\log d)^{c_{12}}\tr \bm{M} .
\]
Let $k$ be the largest integer in \eqref{eq:s2-selected-integers} with $k\le r$. By \eqref{eq:s2-linear-mesh},
\[
n\|\bm{P}_{r:0}\bm{P}_{r:0}^\top-\bm{P}_{k:0}\bm{P}_{k:0}^\top\|_{\op}
 \lesssim n\omega_0d^{-c_{20}}\|\bm{P}_{k:0}\|_{\op}^2
 =o(d^{-1/2})\|\bm{P}_{k:0}\|_F^2 .
\]
Using $\|\bm{U}\|_{\op}=1$ and \eqref{eq:conc-centered-cov}, the displayed bound extends \eqref{eq:s2-haar-quadratic} from $k$ to $r$. Hence \eqref{eq:s2-linear-covariance} gives
\begin{align}
&\operatorname{Cov}\!\left(
 a(\bx_i-\bar\bx)^\top \bm{P}_{r:0}\widetilde\bk_j^{(0)},
 a(\bx_l-\bar\bx)^\top \bm{P}_{r:0}\widetilde\bk_j^{(0)}
 \,\middle|\,(\bx_k)_{k=1}^n\right)\notag\\
&\quad=\frac{a^2(1-1/m)\omega_0^2}{d}
 \tr\!\left(\bm{P}_{r:0}^\top(\widehat{\bm{\Sigma}}-\bar\bx\bar\bx^\top)\bm{P}_{r:0}\right)
 \left[\frac{n}{n-1}(\mathbf1_{\{i=l\}}-1/n)
       +O\!\left(\frac{(\log d)^{c_{12}}}{\sqrt d}\right)\right].
 \label{eq:s2-row-variance-linear}
\end{align}

For independent standard normals $Z_j$, the union bound and Mills' inequality give
\begin{equation}\label{eq:s2-gaussian-maximum}
\begin{aligned}
&\Pp\!\left\{\max_{j\le m}Z_j>
           \sqrt{2\log m}+\frac{(\log d)^2}{\sqrt{\log m}}\right\}
 \le e^{-c_{21}(\log d)^2},\\
&\Pp\!\left\{\#\left\{j:Z_j>\sqrt{2\log m}-\frac{(\log d)^2}{\sqrt{\log m}}\right\}
 \le1\right\}\le \exp(-\exp(c_{21}(\log d)^2)).
\end{aligned}
\end{equation}
To verify the lower-tail bound in \eqref{eq:s2-gaussian-maximum}, set $t=\sqrt{2\log m}-(\log d)^2/\sqrt{\log m}$ and use
\begin{align*}
m\Pp(Z_1>t)&\ge \frac{c_{21}m}{1+t}e^{-t^2/2}\ge e^{2c_{21}(\log d)^2},\\
\Pp(\#\{j:Z_j>t\}\le1)&\le(1+m\Pp(Z_1>t))e^{-(m-1)\Pp(Z_1>t)}.
\end{align*}
Conditionally on $(\bx_i)_{i=1}^n$, the variables
$a(\bx_i-\bar\bx)^\top \bm{P}_{r:0}\bk_j^{(0)}$, $j\in[m]$, are independent for each fixed $i$.
Their common variance is $(1-1/m)^{-1}$ times \eqref{eq:s2-row-variance-linear} with $l=i$.
By \eqref{eq:conc-kmean} and \eqref{eq:s2-propagator-extended},
\begin{equation}\label{eq:s2-initial-centering}
\max_i |a(\bx_i-\bar\bx)^\top \bm{P}_{r:0}\bar\bk^{(0)}|\le m^{-1/2+o(1)}.
\end{equation}
Applying Gaussian norm concentration with failure probability $m^{-3}$, and using \eqref{eq:s2-linear-covariance} and \eqref{eq:s2-product-trace-bounds}, yields
\[
\|\bm{P}_{r:0}\widetilde\bk_j^{(0)}\|_2
 \le s_r+\sqrt{6\log m}\,(\log d)^{c_{12}/2}s_r/\sqrt d\le 2s_r.
\]
Apply \eqref{eq:s2-gaussian-maximum} to the scores and their negatives. Equation \eqref{eq:s2-linear-mesh} changes each score by at most $O(\sqrt d\,\omega_0d^{-c_{20}}s_r)$ between $r$ and the largest integer in \eqref{eq:s2-selected-integers} not exceeding $r$.
After division by $s_r/s_{T_0}$, the errors from \eqref{eq:s2-row-variance-linear} and \eqref{eq:s2-gaussian-maximum} are bounded by
\[
(\log d)^{c_{11}}\frac{\log(n/d)}{\sqrt d}
 +\frac{c_{11}\log(n/d)(\log d)^2}{\log m}=o(1).
\]
At least one of the two indices with $Z_j>\sqrt{2\log m}-(\log d)^2/\sqrt{\log m}$ remains after deleting any single $g$. Thus, for $J=[m]$ or $J=[m]\setminus\{g\}$,
\begin{align}
\max_{j\in J}a(\bx_i-\bar\bx)^\top \bm{P}_{r:0}\bk_j^{(0)}
 &=\left[\frac{2\log m}{n}\sum_{l=1}^n\operatorname{Var}\!\left(
 a(\bx_l-\bar\bx)^\top \bm{P}_{r:0}\widetilde\bk_1^{(0)}
 \,\middle|\,(\bx_k)_{k=1}^n\right)\right]^{1/2}
 +o(s_r/s_{T_0}).
 \label{eq:s2-linear-maxima}
\end{align}
For $r\le T_0$, use \eqref{eq:s2-linear-variance-scale},
\eqref{eq:s2-checkpoint-overshoot} and \eqref{eq:s2-initial-centering}:
\begin{equation}\label{eq:s2-linear-bounds}
\begin{gathered}
\max_j\|\bm{P}_{r:0}\widetilde\bk_j^{(0)}\|_2\le(\log d)^{c_{11}}s_r,\qquad
\max_{i,j}|a(\bx_i-\bar\bx)^\top \bm{P}_{r:0}\widetilde\bk_j^{(0)}|
 \le \frac{s_r}{s_{T_0}}\log(n/d),\\
\max_{i,j}a(\bx_i-\bar\bx)^\top \bm{P}_{r:0}\widetilde\bk_j^{(0)}
 \le\frac{s_r}{s_{T_0}}\left(\tfrac12\log(n/d)-2c_{16}\sqrt{\log d}\right).
\end{gathered}
\end{equation}
Taking a union bound over the $d^{O(1)}$ integers in \eqref{eq:s2-selected-integers} gives total failure probability
\[
d^{O(1)}\bigl(n^2e^{-(\log d)^4}+ne^{-c_{21}(\log d)^2}+m^{-2}\bigr)
=d^{-\omega(1)}.
\]

Given $(\bar\bx,\widehat{\bm{\Sigma}}-\bar\bx\bar\bx^\top,\widetilde\bk_j^{(0)})$,
\[
(a(\bx_i-\bar\bx)^\top \bm{P}_{r:0}\widetilde\bk_j^{(0)})_{i=1}^n
 \stackrel{\rm law}{=}
 a\sqrt n\|(\widehat{\bm{\Sigma}}-\bar\bx\bar\bx^\top)^{1/2}\bm{P}_{r:0}\widetilde\bk_j^{(0)}\|_2
 \frac{(G_i-n^{-1}\sum_lG_l)_i}{\|(G_i-n^{-1}\sum_lG_l)_i\|_2},
 \quad G_i\stackrel{\rm iid}{\sim}\mathcal N(0,1).
\]
Conditionally on $(\bar\bx,\widehat{\bm{\Sigma}}-\bar\bx\bar\bx^\top)$, Gaussian norm concentration bounds
$\|(\widehat{\bm{\Sigma}}-\bar\bx\bar\bx^\top)^{1/2}\bm{P}_{r:0}\widetilde\bk_j^{(0)}\|_2$.
After also conditioning on $\widetilde\bk_j^{(0)}$, apply \eqref{eq:conc-chi-square} to $\sum_i(G_i-n^{-1}\sum_lG_l)^2$. Each bound fails with probability $O(m^{-3})$.
\[
\|(\widehat{\bm{\Sigma}}-\bar\bx\bar\bx^\top)^{1/2}\bm{P}_{r:0}\widetilde\bk_j^{(0)}\|_2
 \le c_{11}s_r,\qquad
\sum_i(G_i-n^{-1}\sum_lG_l)^2\ge n/2 .
\]
Using $e^x-1\le xe^x$ for $x\ge0$,
\[
\log\E\exp\!\left(
 \frac{\min\{(c_{11}s_rG_1)^4,d^{-(\beta-1/2)/2}(c_{11}s_rG_1)^2\}}
      {4d^{-(\beta-1/2)/2}c_{11}^2s_r^2}\right)
 \le \frac{c_{11}^2s_r^2}{4d^{-(\beta-1/2)/2}}\E[G_1^4e^{G_1^2/4}].
\]
Apply the exponential form of Markov's inequality and \eqref{eq:conc-chi-square} with failure probability $O(m^{-3})$:
\[
\begin{gathered}
\frac1n\sum_i\min\{(c_{11}s_rG_i)^4,
                   d^{-(\beta-1/2)/2}(c_{11}s_rG_i)^2\}
 \le c_{11}^5s_r^4+12c_{11}^2d^{-(\beta-1/2)/2}s_r^2\frac{\log m}{n},\\
\left|n^{-1}\sum_iG_i\right|\le\sqrt{6\log m/n},\qquad
\sum_{i\in I}G_i^2\le |I|+2\sqrt{3|I|\log m}+6\log m
 \quad(|I|\le\sqrt d/(\log d)^3).
\end{gathered}
\]
Take a union bound over all $I\subseteq[n]$ with $|I|\le\sqrt d/(\log d)^3$, all integers in \eqref{eq:s2-selected-integers}, and all $j\in[m]$.
There are $m^{o(1)}$, $d^{O(1)}$, and $m$ choices, respectively. To replace $G_i$ by $G_i-n^{-1}\sum_lG_l$, use
\[
 \min\{(u-v)^4,b(u-v)^2\}
 \le16\bigl[\min\{u^4,bu^2\}+\min\{v^4,bv^2\}\bigr].
\]
Apply the displayed inequality to $c_{11}s_r(G_i-n^{-1}\sum_lG_l)$, and extend from the integers in \eqref{eq:s2-selected-integers} using \eqref{eq:s2-linear-mesh}; the change in each score is $o(d^{-1}s_r)$.
By \eqref{eq:s2-checkpoint}, for every $j\in[m]$ and integer $r$ satisfying \eqref{eq:s2-propagator-range},
\begin{equation}\label{eq:s2-trunc}
\begin{aligned}
&\frac1n\sum_i\min\!\left\{
 |a(\bx_i-\bar\bx)^\top \bm{P}_{r:0}\widetilde\bk_j^{(0)}|^4,\,
 d^{-(\beta-1/2)/2}|a(\bx_i-\bar\bx)^\top \bm{P}_{r:0}\widetilde\bk_j^{(0)}|^2
 \right\}\\
&\quad\le(\log d)^{c_{11}}\left(s_r^4+
 \frac{d^{-(\beta-1/2)/2}}{n}(s_r/s_{T_0})^2\log^2(n/d)\right),\\
&\max_{|I|\le\sqrt d/(\log d)^3}
 \sum_{i\in I}|a(\bx_i-\bar\bx)^\top \bm{P}_{r:0}\widetilde\bk_j^{(0)}|^2
 \le(\log d)^{c_{11}}(s_r/s_{T_0})^2\log^2(n/d).
\end{aligned}
\end{equation}

We next bound $\bar\bk^{(r)}-\bar\bk_*^{(r)}$ and $\lambda^{(r)}-\lambda_*^{(r)}$ by estimating the terms involving $\sum_g\alpha_g(\bx)\widetilde\bk_g$ in \eqref{eq:exact-mean-recursion} and \eqref{eq:exact-lambda-recursion}.
Write $\bx=a\bx_i+\sigma\bxi$, and let $+$ denote the value at the next GD iteration.
\begin{equation}\label{eq:s2-full-field}
\begin{aligned}
Z_i^{[m]} &=\frac1m\sum_g e^{\bx^\top\widetilde\bk_g},
 &m\alpha_j(\bx)&=\frac{e^{\bx^\top\widetilde\bk_j}}{Z_i^{[m]}},\\
\bm{H}_i &=\sum_g\alpha_g(\bx)\widetilde\bk_g,
 &\bm{R}_i^{[m]}&=\sigma(\lambda\bx+\bar\bk+\bm{H}_i)+\bxi .
\end{aligned}
\end{equation}
Completing the square in the Gaussian density gives
\begin{equation}\label{eq:s2-gaussian-shift}
\E_{\bxi}[e^{\bx^\top \bm{v}}F(\bxi)]
 = e^{a\bx_i^\top \bm{v}+\sigma^2\|\bm{v}\|_2^2/2}\E_{\bxi}F(\bxi+\sigma \bm{v}).
\end{equation}
Write $q_{ig}=a(\bx_i-\bar\bx)^\top\widetilde\bk_g$. Assume
\[
\begin{gathered}
|\lambda|+\|\bar\bk\|_2\le c_{18},\qquad
\max_g\|\widetilde\bk_g\|_2\le S_0\le1,\\
\max_{i,g}|q_{ig}|=O(\log d),\qquad
\max_i\#\{g:|q_{ig}|>c_{18}\log(n/d)\}\le m^{o(1)} .
\end{gathered}
\]
\begin{equation}\label{eq:s2-exponential-remainder}
|e^x-1|\le |x|e^{x_+},\qquad
0\le e^x-1-x\le x^2e^{x_+}/2\qquad(x\in\R).
\end{equation}
Jensen and $\sum_g\widetilde\bk_g=\bm{0}$ give
\begin{equation}\label{eq:s2-denom-identities}
\begin{aligned}
Z_i^{[m]} &\ge e^{m^{-1}\sum_g\bx^\top\widetilde\bk_g}=1,\qquad
                  m\alpha_g(\bx)\le e^{\bx^\top\widetilde\bk_g},\\
Z_i^{[m]}-1
 &=\frac1m\sum_g(e^{\bx^\top\widetilde\bk_g}-1-\bx^\top\widetilde\bk_g),\\
Z_i^{[m]}\bm{H}_i
 &=\frac1m\sum_g(e^{\bx^\top\widetilde\bk_g}-1)\widetilde\bk_g,\\
Z_i^{[m]}\bx^\top \bm{H}_i
 &=\frac1m\sum_g(\bx^\top\widetilde\bk_g)(e^{\bx^\top\widetilde\bk_g}-1)\ge0 .
\end{aligned}
\end{equation}
Use $\bm{v}=p\bm{z}$ in \eqref{eq:s2-gaussian-shift} for fixed $p\ge1$,
$\|\bm{z}\|_2\le c_{18}S_0$ and $0\le b_1,b_2\le2p$.
\[
\begin{aligned}
(a\bx_i+\sigma(\bxi+\sigma p\bm{z}))^\top\widetilde\bk_g-q_{ig}
 &=a\bar\bx^\top\widetilde\bk_g+\sigma^2p \bm{z}^\top\widetilde\bk_g
       +\sigma\bxi^\top\widetilde\bk_g,\\
|a\bar\bx^\top\widetilde\bk_g+\sigma^2p \bm{z}^\top\widetilde\bk_g|
 &\le c_{22}(p)S_0,\qquad
 \operatorname{Var}_{\bxi}(\sigma\bxi^\top\widetilde\bk_g)
 \le \sigma^2 S_0^2 .
\end{aligned}
\]
Apply Cauchy--Schwarz and $\E e^{t|Z|}\le2e^{t^2/2}$ for $Z\sim\mathcal N(0,1)$:
\begin{equation}\label{eq:s2-tilted-moments}
\left(\E_{\bxi}\!\left[e^{p\sigma\bxi^\top \bm{z}}
        |\bx^\top\widetilde\bk_g|^{b_1}
        e^{b_2(\bx^\top\widetilde\bk_g)_+}\right]\right)^{1/p}
 \le c_{22}(p)e^{(b_2/p)(q_{ig})_++c_{22}(p)S_0}
          (|q_{ig}|+c_{22}(p)S_0)^{b_1/p}.
\end{equation}
In \eqref{eq:s2-denom-identities}, apply \eqref{eq:s2-exponential-remainder} and \eqref{eq:s2-tilted-moments} with $(b_1,b_2)=(2p,p)$ to $Z_i^{[m]}-1$ and $\bx^\top \bm{H}_i$, and with $(b_1,b_2)=(p,p)$ to $\bm{H}_i$.
\begin{equation}\label{eq:s2-denom-mom}
\begin{aligned}
&\|e^{\sigma\bxi^\top \bm{z}}(Z_i^{[m]}-1)\|_{L^p(\bxi)}
   +\|e^{\sigma\bxi^\top \bm{z}}\bx^\top \bm{H}_i\|_{L^p(\bxi)}
 \le \frac{c_{22}(p)}m\sum_g e^{(q_{ig})_+}(|q_{ig}|+S_0)^2\\
 &\hspace{3em}\le c_{22}(p)e^{c_{18}\log(n/d)}
          \left(\frac1m\sum_g q_{ig}^2+S_0^2\right)+m^{-1+o(1)},\\
&\|e^{\sigma\bxi^\top \bm{z}}\bm{H}_i\|_{L^p(\bxi)}
 \le \frac{c_{22}(p)S_0}m\sum_g e^{(q_{ig})_+}(|q_{ig}|+S_0)\\
 &\hspace{3em}\le c_{22}(p)e^{c_{18}\log(n/d)}S_0
         \left(\left(\frac1m\sum_g q_{ig}^2\right)^{1/2}+S_0\right)+m^{-1+o(1)}.
\end{aligned}
\end{equation}
Here $m^{-1}\sum_{g:|q_{ig}|>c_{18}\log(n/d)}e^{(q_{ig})_+}(1+|q_{ig}|)^2
\le m^{-1+o(1)}$.

Before $r_{\rm exit}$, \eqref{eq:s2-initial-stops} and \eqref{eq:s2-checkpoint} imply
$\max_{i,g}|q_{ig}|\le c_{18}\log(n/d)$ for $c_{18}\ge3c_{11}$.
Apply \eqref{eq:s2-denom-mom} at $p=1,\bm{z}=\bm{0}$.
\begin{equation}\label{eq:s2-initial-moments}
\max_i\left(\|\E_{\bxi} \bm{H}_i\|_2+|\E_{\bxi}(a\bx_i+\sigma\bxi)^\top \bm{H}_i|\right)
 \le d^{(\beta-1/2)/200+o(1)}s_r^2+m^{-1+o(1)}.
\end{equation}
Subtract \eqref{eq:s2-affine-reference} from the GD recursions
\eqref{eq:exact-mean-recursion} and \eqref{eq:exact-lambda-recursion}.
Sum using \eqref{eq:s2-initial-moments}, \eqref{eq:conc-kmean} and \eqref{eq:s2-scale-comparison}.
\begin{align*}
\sup_{l\le r}\|\bar\bk^{(l)}-\bar\bk_*^{(l)}\|_2
 &\le \frac{a\|\bar\bx\|_2}{d}\sup_{l\le r}d|\lambda^{(l)}-\lambda_*^{(l)}|
      +d^{(\beta-1/2)/200+o(1)}s_r^2+m^{-1/2+o(1)},\\
\sup_{l\le r}d|\lambda^{(l)}-\lambda_*^{(l)}|
 &\le\frac{a\|\bar\bx\|_2}{\sigma^2+a^2\tr\widehat{\bm{\Sigma}}/d}
       \sup_{l\le r}\|\bar\bk^{(l)}-\bar\bk_*^{(l)}\|_2
       +d^{(\beta-1/2)/200+o(1)}s_r^2+m^{-1+o(1)} .
\end{align*}
Substitute the bound for $\sup_{l\le r}d|\lambda^{(l)}-\lambda_*^{(l)}|$ into the bound for $\sup_{l\le r}\|\bar\bk^{(l)}-\bar\bk_*^{(l)}\|_2$.
By \eqref{eq:s2-data}, the resulting coefficient is
$a^2\|\bar\bx\|_2^2/[d(\sigma^2+a^2\tr\widehat{\bm{\Sigma}}/d)]=O(d^{-1})$, so the resulting multiple of $\sup_{l\le r}\|\bar\bk^{(l)}-\bar\bk_*^{(l)}\|_2$ can be moved to the left-hand side.
\begin{equation}\label{eq:s2-common-affine}
\begin{aligned}
&\sup_{l\le r}\|\bar\bk^{(l)}-\bar\bk_*^{(l)}\|_2+
 \sup_{l\le r}d|\lambda^{(l)}-\lambda_*^{(l)}|\\
&\quad\le d^{(\beta-1/2)/200+o(1)}s_r^2+m^{-1/2+o(1)}
\qquad(r\le\min\{r_{\rm exit},T_0\}).
\end{aligned}
\end{equation}

We now bound $\|\widetilde\bk_j^{(r+1)}-\bm{P}_{r+1:r}\widetilde\bk_j^{(r)}\|_2$.
By \eqref{eq:exact-k-gradient} and \eqref{eq:s2-full-field},
\begin{equation}\label{eq:s2-gradient}
\begin{aligned}
\frac{1}{2\sigma}\nabla_{\bk_j}\|\bm{R}_i^{[m]}\|_2^2
 &=\alpha_j(\bx)\bigl[\bm{R}_i^{[m]}+\bx(\widetilde\bk_j-\bm{H}_i)^\top \bm{R}_i^{[m]}\bigr].
\end{aligned}
\end{equation}
Use \eqref{eq:exact-k-gradient} and \eqref{eq:exact-summed-feature-gradient} in the GD update.
\begin{align}
\bk_j^+-\bk_j
 &=-\frac{2\eta\sigma}{dn}\sum_i\E_{\bxi}
       \left[\frac{1}{2\sigma}\nabla_{\bk_j}\|\bm{R}_i^{[m]}\|_2^2\right],
 \label{eq:s2-raw}\\
\widetilde\bk_j^+-\widetilde\bk_j
 &=-\frac{2\eta\sigma}{dmn}\sum_i\E_{\bxi}
       \left[\frac{m}{2\sigma}\nabla_{\bk_j}\|\bm{R}_i^{[m]}\|_2^2-\bm{R}_i^{[m]}\right].
 \label{eq:s2-centered}
\end{align}
By \eqref{eq:s2-data},
\begin{equation}\label{eq:s2-sample-matrix-bounds}
\frac1n\sum_i q_{ij}^2\le c_{18}S_0^2,\qquad
\frac1n\left\|\sum_{i\in I}a(\bx_i-\bar\bx)v_i\right\|_2
   \le c_{18}\left(\frac1n\sum_{i\in I}|v_i|^2\right)^{1/2}.
\end{equation}
Suppose
\begin{equation}\label{eq:s2-sparse-hypotheses}
S_0\le d^{-\beta/2+o(1)},\qquad
\max_i\frac1m\sum_g q_{ig}^2\le d^{-\beta+(\beta-1/2)/200+o(1)} .
\end{equation}
Set $I_j=\{i:|q_{ij}|>d^{-(\beta-1/2)/4}\}$, so $|q_{ij}|\le d^{-(\beta-1/2)/4}$ for $i\notin I_j$.
By \eqref{eq:s2-sample-matrix-bounds} and \eqref{eq:s2-data},
\begin{equation}\label{eq:s2-sparse-data}
\begin{aligned}
|I_j|d^{-(\beta-1/2)/2}
 &\le c_{18}nS_0^2,\qquad
 |I_j|\le d^{3/4-\beta/2+o(1)}\le\frac{\sqrt d}{(\log d)^3},\\
\|[\bx_i]_{i\in I_j}\|_{\op}^2+\|[\bx_i-\bar\bx]_{i\in I_j}\|_{\op}^2
 &\le c_{18}\bigl(d+|I_j|\sqrt d(\log d)^2\bigr)\le 2c_{18}d,\\
\frac1m\#\{l:I_l\cap I_j\ne\varnothing\}
 &\le |I_j|d^{(\beta-1/2)/2}\max_i\frac1m\sum_gq_{ig}^2
   \le d^{-\beta+1/2+(\beta-1/2)/200+o(1)} .
\end{aligned}
\end{equation}
If $I_j\ne\varnothing$, bound the operator norms in \eqref{eq:s2-sparse-data} using
$\|[\bx_i]_{i\in I_j}\|_{\op}^2\le\max_{i\in I_j}\sum_{l\in I_j}|\bx_i^\top\bx_l|$, and the same inequality with $\bx_i-\bar\bx$ in place of $\bx_i$.
If $I_j=\varnothing$, both operator norms are zero.

Under \eqref{eq:s2-sparse-hypotheses}, for $I=[n]$ or $I=I_j$ and for $r$ satisfying \eqref{eq:s2-propagator-range},
\[
\left\|\bigl(q_{ij}-a(\bx_i-\bar\bx)^\top
 \bm{P}_{r:0}\widetilde\bk_j^{(0)}\bigr)_{i\in I}\right\|_2
 \le a\|[\bx_i-\bar\bx]_{i\in I}\|_{\op}
       \|\widetilde\bk_j^{(r)}-\bm{P}_{r:0}\widetilde\bk_j^{(0)}\|_2,
\]
Use \eqref{eq:s2-data}, \eqref{eq:s2-sparse-data} and
\[
\begin{gathered}
\bigl|\min\{u^2,d^{-(\beta-1/2)/2}\}
          -\min\{v^2,d^{-(\beta-1/2)/2}\}\bigr|
  \le 2d^{-(\beta-1/2)/4}|u-v|,\\
\min\{u^2,d^{-(\beta-1/2)/2}\}^2
  \le\min\{u^4,d^{-(\beta-1/2)/2}u^2\}.
\end{gathered}
\]
Apply \eqref{eq:s2-trunc}.
\begin{equation}\label{eq:s2-row-energy}
\begin{aligned}
n^{-1/2}\|(q_{ij}^2)_{i\notin I_j}\|_2
 &\le(\log d)^{c_{11}}\!\left(s_r^2+
   d^{-(\beta-1/2)/4}\frac{s_r\log(n/d)}{s_{T_0}\sqrt n}\right)
   +c_{11}d^{-(\beta-1/2)/4}\|\widetilde\bk_j^{(r)}-\bm{P}_{r:0}\widetilde\bk_j^{(0)}\|_2,\\
\|(q_{ij})_{i\in I_j}\|_2
 &\le(\log d)^{c_{11}}\frac{s_r}{s_{T_0}}\log(n/d)+c_{11}\sqrt d\,\|\widetilde\bk_j^{(r)}-\bm{P}_{r:0}\widetilde\bk_j^{(0)}\|_2.
\end{aligned}
\end{equation}
Apply \eqref{eq:s2-gaussian-shift} at $\bm{v}=\bm{u}$ and use $\E_{\bxi}\bxi\bxi^\top=\Ib_d$.
\begin{align}
&\E_{\bxi}\!\left[\bigl[e^{\bx^\top \bm{u}}(\Ib_d+\bx \bm{u}^\top)-\Ib_d\bigr]
                      (\lambda\bx+\bar\bk+\sigma^{-1}\bxi)\right]=\bigl(e^{a\bx_i^\top \bm{u}+\sigma^2\|\bm{u}\|_2^2/2}-1\bigr)(\lambda a\bx_i+\bar\bk)\notag\\
 &\qquad+ e^{a\bx_i^\top \bm{u}+\sigma^2\|\bm{u}\|_2^2/2}
 \Bigl[2(1+\sigma^2\lambda)\bm{u}+(a\bx_i+\sigma^2\bm{u})
 ((\lambda a\bx_i+\bar\bk)^\top \bm{u}+(1+\sigma^2\lambda)\|\bm{u}\|_2^2)\Bigr].
 \label{eq:s2-tilt}
\end{align}
Differentiate the right-hand side of \eqref{eq:s2-tilt} at $\bm{u}=\bm{0}$ and multiply by $-1$:
\begin{equation}\label{eq:s2-linear-drift-row}
-2(1+\sigma^2\lambda)\Ib_d-2a^2\lambda\bx_i\bx_i^\top
                       -a\bar\bk\bx_i^\top-a\bx_i\bar\bk^\top .
\end{equation}
Averaging \eqref{eq:s2-linear-drift-row} over $i\in[n]$ gives
\begin{equation}\label{eq:s2-linear-drift}
-2\left[(1+\sigma^2\lambda)\Ib_d+a^2\lambda\widehat{\bm{\Sigma}}
    +\frac a2(\bar\bk\bar\bx^\top+\bar\bx\bar\bk^\top)\right].
\end{equation}

Apply \eqref{eq:s2-exponential-remainder} with $\bm{u}=\widetilde\bk_j$:
\begin{align*}
&\left|e^{a\bx_i^\top \bm{u}+\sigma^2\|\bm{u}\|_2^2/2}-1-a\bx_i^\top \bm{u}\right|
 \le c_{18} e^{(q_{ij})_+}(q_{ij}^2+S_0|q_{ij}|+S_0^2),\\
&\left|(1+q_{ij})\left(e^{a\bx_i^\top \bm{u}+\sigma^2\|\bm{u}\|_2^2/2}
                           -e^{q_{ij}}\right)-a\bar\bx^\top \bm{u}\right|\\
&\quad\le |(1+q_{ij})e^{q_{ij}}-1|\,
              \left|e^{a\bar\bx^\top \bm{u}+\sigma^2\|\bm{u}\|_2^2/2}-1\right|
       +\left|e^{a\bar\bx^\top \bm{u}+\sigma^2\|\bm{u}\|_2^2/2}-1-a\bar\bx^\top \bm{u}\right|\\
&\quad\le c_{18}(1+|q_{ij}|)e^{(q_{ij})_+}(S_0|q_{ij}|+S_0^2).
\end{align*}
Subtract the terms linear in $\bm{u}$ from \eqref{eq:s2-tilt}, set $\bm{u}=\widetilde\bk_j$, and write $\bx_i=(\bx_i-\bar\bx)+\bar\bx$. The remainder for fixed $i$ is
\begin{align*}
&a(\bx_i-\bar\bx)\Big[\lambda\big((1+q_{ij})e^{q_{ij}}-1-2q_{ij}\big)
   +O\big((1+|q_{ij}|)e^{(q_{ij})_+}(S_0|q_{ij}|+S_0^2)\big)\Big]\\
&\qquad+O\big(e^{(q_{ij})_+}(q_{ij}^2+S_0|q_{ij}|+S_0^2)\big).
\end{align*}
For $I\subseteq[n]$ with $\max_{i\in I}|q_{ij}|\le c_{18}\log(n/d)$, sum this expression over $i\in I$ and multiply by $-1/n$.
By \eqref{eq:s2-sample-matrix-bounds}, its contribution to $\frac{dm}{2\eta\sigma^2}(\widetilde\bk_j^+-\widetilde\bk_j)$ equals
\begin{align}
 &-\frac{\lambda}{n}\sum_{i\in I}a(\bx_i-\bar\bx)
                      \bigl((1+q_{ij})e^{q_{ij}}-1-2q_{ij}\bigr)+O\bigl(e^{c_{18}\log(n/d)}(\log d)^{c_{18}}S_0^2\bigr).
 \label{eq:s2-nonlinear-sum}
\end{align}

By \eqref{eq:s2-gradient} and \eqref{eq:s2-full-field}, at $\bm{u}=\widetilde\bk_j$,
\begin{equation}\label{eq:s2-denominator-remainder}
\begin{aligned}
&\frac{m}{2\sigma}\nabla_{\bk_j}\|\bm{R}_i^{[m]}\|_2^2-\bm{R}_i^{[m]}-\bigl[e^{\bx^\top \bm{u}}(\Ib_d+\bx \bm{u}^\top)-\Ib_d\bigr](\sigma\lambda\bx+\sigma\bar\bk+\bxi)\\
&=e^{\bx^\top \bm{u}}\bigl((Z_i^{[m]})^{-1}-1\bigr)
       (\Ib_d+\bx \bm{u}^\top)(\sigma\lambda\bx+\sigma\bar\bk+\bxi)
   +\sigma(m\alpha_j(\bx)-1)\bm{H}_i\\
&\quad+m\alpha_j(\bx)\bx\bigl[\sigma(\bm{u}-\bm{H}_i)^\top \bm{H}_i-
                                      \bm{H}_i^\top(\sigma\lambda\bx+\sigma\bar\bk+\bxi)\bigr].
\end{aligned}
\end{equation}
Differentiate \eqref{eq:s2-full-field} and apply \eqref{eq:exact-softmax-centering-cancellation}:
\begin{equation}\label{eq:s2-gaussian-deriv}
\begin{aligned}
\nabla_{\bxi}\alpha_g(\bx)
 &=\sigma\alpha_g(\bx)(\widetilde\bk_g-\bm{H}_i),\qquad
 \nabla_{\bxi}\log Z_i^{[m]}=\sigma \bm{H}_i,\\
D_{\bxi}\bm{H}_i
 &=\sigma\sum_g\alpha_g(\bx)(\widetilde\bk_g-\bm{H}_i)
                              (\widetilde\bk_g-\bm{H}_i)^\top,\\
D_{\bxi}\!\left(\sum_g\alpha_g(\bx)(\widetilde\bk_g-\bm{H}_i)
                              (\widetilde\bk_g-\bm{H}_i)^\top\right)
 &=\sigma\sum_g\alpha_g(\bx)(\widetilde\bk_g-\bm{H}_i)^{\otimes3}.
\end{aligned}
\end{equation}
Apply \eqref{eq:softmax-stein-xi} to $F$ and $\xi_gF$:
\begin{equation}\label{eq:s2-matrix-ibp}
\begin{aligned}
\E_{\bxi}[\bx F] &= a\bx_i\E_{\bxi}F+\sigma\E_{\bxi}\nabla_{\bxi}F,\\
\E_{\bxi}[\bx\bx^\top F]
 &= a^2\bx_i\bx_i^\top \E_{\bxi}F
   +a\sigma\left[\bx_i(\E_{\bxi}\nabla_{\bxi}F)^\top+
                (\E_{\bxi}\nabla_{\bxi}F)\bx_i^\top\right]+\sigma^2\bigl(\Ib_d\E_{\bxi}F+\E_{\bxi}D_{\bxi}^2F\bigr).
\end{aligned}
\end{equation}
For the functions $F$ used below, \eqref{eq:s2-denom-identities} and \eqref{eq:s2-gaussian-deriv} give the integrability required in \eqref{eq:s2-matrix-ibp}.
To bound $e^{\sigma\bxi^\top \bm{z}}\bxi^\top \bm{H}_i$, apply \eqref{eq:s2-denom-identities} and H\"older's inequality:
\begin{equation}\label{eq:s2-projected-noise}
\begin{aligned}
\|e^{\sigma\bxi^\top \bm{z}}\bxi^\top \bm{H}_i\|_{L^p(\bxi)}
&\le\frac1m\sum_g\|\bxi^\top\widetilde\bk_g\|_{L^{2p}(\bxi)}
  \left\|e^{\sigma\bxi^\top \bm{z}}|\bx^\top\widetilde\bk_g|
                               e^{(\bx^\top\widetilde\bk_g)_+}\right\|_{L^{2p}(\bxi)}
 \\
&\le\frac{c_{22}(p)S_0}{m}
  \sum_g e^{(q_{ig})_++c_{22}(p)S_0}(|q_{ig}|+c_{22}(p)S_0),
\end{aligned}
\end{equation}
Use \eqref{eq:s2-tilted-moments} with moment parameter $2p$ and $b_1=b_2=2p$ in \eqref{eq:s2-projected-noise}.
By \eqref{eq:s2-gaussian-deriv},
\[
\|(D_{\bxi}\bm{H}_i)^\top \bm{v}\|_2
 \le \sigma\sum_g\alpha_g(\bx)\|\widetilde\bk_g-\bm{H}_i\|_2
                                    |\bm{v}^\top\widetilde\bk_g|
 \le 2\sigma S_0\sum_g\alpha_g(\bx)|\bm{v}^\top\widetilde\bk_g|.
\]
To bound $(D_{\bxi}\bm{H}_i)^\top\bxi$, apply \eqref{eq:s2-gaussian-shift} with $\bm{v}=p(\bm{z}+\widetilde\bk_g)$.
To bound $(D_{\bxi}\bm{H}_i)^\top\bx$, apply \eqref{eq:s2-tilted-moments} with moment parameter $p$ and $b_1=b_2=p$.
\begin{align*}
\|e^{\sigma\bxi^\top \bm{z}}(D_{\bxi}\bm{H}_i)^\top\bxi\|_{L^p(\bxi)}
 &\le \frac{c_{22}(p)S_0^2}{m}\sum_g e^{(q_{ig})_+},\\
\|e^{\sigma\bxi^\top \bm{z}}(D_{\bxi}\bm{H}_i)^\top\bx\|_{L^p(\bxi)}
 &\le \frac{c_{22}(p)S_0}{m}\sum_g e^{(q_{ig})_+}(|q_{ig}|+S_0).
\end{align*}
For $F=e^{\bx^\top \bm{u}}((Z_i^{[m]})^{-1}-1)$, \eqref{eq:s2-gaussian-deriv} gives
\begin{align*}
|F|+\|\nabla_{\bxi} F\|_2+\|D_{\bxi}^2F\|_{\op}
 &\le c_{18} e^{\bx^\top \bm{u}}(Z_i^{[m]}-1+\|\bm{H}_i\|_2+S_0^2).
\end{align*}
Apply \eqref{eq:s2-matrix-ibp} to this choice of $F$, using $\bm{R}_i^{[m]}/\sigma-\bm{H}_i=\lambda\bx+\bar\bk+\sigma^{-1}\bxi$:
\begin{align*}
&\E_{\bxi}[F(\Ib_d+\bx \bm{u}^\top)(\lambda\bx+\bar\bk+\sigma^{-1}\bxi)] = a\bx_i\left[(\lambda+\bm{u}^\top(\lambda a\bx_i+\bar\bk))\E_{\bxi}F
               +\sigma(\lambda+\sigma^{-2})\bm{u}^\top\E_{\bxi}\nabla_{\bxi} F\right]\\
&+\bar\bk\,\E_{\bxi}F+
     \sigma(\lambda+\sigma^{-2}+\bm{u}^\top(\lambda a\bx_i+\bar\bk))\E_{\bxi}\nabla_{\bxi} F+\sigma^2(\lambda+\sigma^{-2})
               \bigl(\bm{u}\,\E_{\bxi}F+(\E_{\bxi}D_{\bxi}^2 F)\bm{u}\bigr).
\end{align*}
For
$F=m\alpha_j(\bx)[(\bm{u}-\bm{H}_i)^\top \bm{H}_i-\lambda\bx^\top \bm{H}_i-\bar\bk^\top \bm{H}_i-\sigma^{-1}\bxi^\top \bm{H}_i]$,
apply \eqref{eq:s2-matrix-ibp} to $\E_{\bxi}[\bx F]$.
Using \eqref{eq:s2-gaussian-deriv}, write the expectation of the left-hand side of \eqref{eq:s2-denominator-remainder}, divided by $\sigma$, as $a\bx_i A_{ij}+\bm{E}'_{ij}$.
Apply \eqref{eq:s2-denom-mom}, \eqref{eq:s2-projected-noise} with $\bm{z}=\bm{u},\bm{0}$, and $2S_0|q_{ig}|\le S_0^2+q_{ig}^2$:
\begin{equation}\label{eq:s2-weighted-moments-mean}
\begin{aligned}
&|A_{ij}|+\|\bm{E}'_{ij}\|_2
 \le c_{18}(1+|q_{ij}|)e^{(q_{ij})_+}
   \left[e^{c_{18}\log(n/d)}(\log d)^{c_{18}}
          \left(\frac1m\sum_g q_{ig}^2+S_0^2\right)+m^{-1+o(1)}\right].
\end{aligned}
\end{equation}
For $r<\min\{r_{\rm exit},T_0\}$ use $S_0=2(\log d)^{c_{11}}s_r$.
In \eqref{eq:s2-nonlinear-sum}, apply Taylor's bound
$|(1+q)e^q-1-2q|\le c_{11}(1+|q|)e^{q_+}q^2$ with
\eqref{eq:s2-initial-stops} and \eqref{eq:s2-row-energy}:
\begin{equation}\label{eq:s2-nonlinear-row-sums}
\begin{gathered}
\frac1n\left\|\sum_{i\notin I_j}a(\bx_i-\bar\bx)
 ((1+q_{ij})e^{q_{ij}}-1-2q_{ij})\right\|_2
 \le \frac{c_{11}}{\sqrt n}\|(q_{ij}^2)_{i\notin I_j}\|_2,\\
\begin{aligned}
\frac1n\left\|\sum_{i\in I_j}a(\bx_i-\bar\bx)
 ((1+q_{ij})e^{q_{ij}}-1-2q_{ij})\right\|_2\le(\log d)^{c_{11}}\frac{\sqrt d}{n}(s_r/s_{T_0})^2
 \exp\!\left[\frac{s_r}{s_{T_0}}\left(\tfrac12\log(n/d)-c_{16}\sqrt{\log d}\right)\right].
\end{aligned}
\end{gathered}
\end{equation}
At $(\bar\bk,\lambda)=(\bar\bk_*^{(r)},\lambda_*^{(r)})$, the matrix in \eqref{eq:s2-linear-drift} equals
$(\bm{P}_{r+1:r}-\Ib_d)/(2\eta\sigma^2/(dm))$, by \eqref{eq:s2-linear-product} and $\bar\bk_*^{(r)}\parallel\bar\bx$.
By \eqref{eq:s2-data} and \eqref{eq:conc-centered-cov}, replacing $(\bar\bk_*^{(r)},\lambda_*^{(r)})$ by $(\bar\bk^{(r)},\lambda^{(r)})$ changes this matrix in operator norm by at most
$c_{11}(\|\bar\bk^{(r)}-\bar\bk_*^{(r)}\|_2+|\lambda^{(r)}-\lambda_*^{(r)}|)$.
\begin{equation}\label{eq:s2-linear-drift-difference}
\begin{aligned}
 &\left\|-2\left[(1+\sigma^2\lambda^{(r)})\Ib_d+a^2\lambda^{(r)}\widehat{\bm{\Sigma}}
        +\tfrac a2(\bar\bk^{(r)}\bar\bx^\top+\bar\bx(\bar\bk^{(r)})^\top)\right]
        -\frac{dm}{2\eta\sigma^2}(\bm{P}_{r+1:r}-\Ib_d)\right\|_{\op}\\
 &\qquad\le c_{11}(\|\bar\bk^{(r)}-\bar\bk_*^{(r)}\|_2+|\lambda^{(r)}-\lambda_*^{(r)}|).
\end{aligned}
\end{equation}
Apply \eqref{eq:s2-data} to \eqref{eq:s2-weighted-moments-mean}:
\begin{align*}
\frac1n\left\|\sum_i(a\bx_i A_{ij}+\bm{E}'_{ij})\right\|_2
 &\le c_{18}\left(\frac1n\sum_i |A_{ij}|^2\right)^{1/2}
      +\frac1n\sum_i\|\bm{E}'_{ij}\|_2
 \le d^{(\beta-1/2)/200+o(1)}s_r^2+m^{-1+o(1)}.
\end{align*}
Use \eqref{eq:s2-nonlinear-row-sums}, \eqref{eq:s2-row-energy},
\eqref{eq:s2-common-affine} and \eqref{eq:s2-initial-stops} in \eqref{eq:s2-centered}.
\[
\begin{aligned}
&\frac{dm}{2\eta\sigma^2}\frac{s_{T_0}\sqrt d}{s_r\tau^2\sqrt{d/n}}
 \|\widetilde\bk_j^{(r+1)}-\bm{P}_{r+1:r}\widetilde\bk_j^{(r)}\|_2\le (\log d)^{c_{11}}\Bigg[
 \frac{\sqrt d\,d^{(\beta-1/2)/200+o(1)}s_{T_0}^2}{\tau^2\sqrt{d/n}}
 +\frac{d^{-(\beta-1/2)/4}}{\tau^2\sqrt{d/n}}\\
&\hspace{9em}
 +\frac{s_r}{\tau^2s_{T_0}}
 \exp\!\left[-\tfrac12\log(n/d)+
       \frac{s_r}{s_{T_0}}\left(\tfrac12\log(n/d)-c_{16}\sqrt{\log d}\right)\right]
 \Bigg]+m^{-1/2+o(1)}\\
&\quad\le(\log d)^{c_{11}}\!
 \left[d^{-(\beta-1/2)(1-1/200)+o(1)}
       +d^{-(\beta-1/2)/4+o(1)}
       +e^{-c_{16}\sqrt{\log d}/2}\right]+m^{-1/2+o(1)} .
\end{aligned}
\]
By \eqref{eq:s2-checkpoint} and $\sqrt{d/n}\log(n/d)=o(1)$,
\[
-\tfrac12\log(n/d)+\frac{s_r}{s_{T_0}}\bigl(\tfrac12\log(n/d)-c_{16}\sqrt{\log d}\bigr)
\le-\tfrac12c_{16}\sqrt{\log d}.
\]
Consequently, for every fixed $J_0>0$,
\begin{equation}\label{eq:s2-forces}
\frac{dm}{2\eta\sigma^2}\|\widetilde\bk_j^{(r+1)}-\bm{P}_{r+1:r}\widetilde\bk_j^{(r)}\|_2
 \le \tau^2\sqrt{d/n}\frac{s_r}{s_{T_0}\sqrt d}\,o((\log d)^{-J_0}).
\end{equation}
To bound $m^{-1}\sum_g(a(\bx_i-\bar\bx)^\top\widetilde\bk_g^{(r)})^2$, use
\begin{equation}\label{eq:s2-pair-variance}
\begin{aligned}
&\frac1m\sum_g\bigl(a(\bx_i-\bar\bx)^\top\widetilde\bk_g^{(r)}\bigr)^2=\frac1{2m^2}\sum_{j,l}
 \bigl(a(\bx_i-\bar\bx)^\top(\widetilde\bk_j^{(r)}-\widetilde\bk_l^{(r)})\bigr)^2 .
\end{aligned}
\end{equation}
If $I=[m]\setminus\{j,l\}$, the GD iterates using only the initial vectors $(\bk_g^{(0)})_{g\in I}$ are independent of $(\bk_j^{(0)},\bk_l^{(0)})$ conditionally on the samples.
For any nonempty $I\subseteq[m]$, use GD with the indices in $I$, initialize $\lambda_I^{(0)}=0$, and set
\begin{equation}\label{eq:s2-variables}
\begin{aligned}
\bar\bk_I&=\frac1{|I|}\sum_{g\in I}\bk_g,\qquad
\widetilde\bk_{g,I}=\bk_g-\bar\bk_I,\qquad
Z_i^I=\frac1{|I|}\sum_{g\in I}e^{\bx^\top\widetilde\bk_{g,I}},\\
\bm{H}_i^I&=\frac{\sum_{g\in I}e^{\bx^\top\widetilde\bk_{g,I}}\widetilde\bk_{g,I}}{|I|Z_i^I},
\qquad \bm{R}_i^I=\sigma(\lambda_I\bx+\bar\bk_I+\bm{H}_i^I)+\bxi .
\end{aligned}
\end{equation}
For $p\notin I$, set $\widetilde\bk_{p,I}^{(0)}=\bk_p^{(0)}-\bar\bk_I^{(0)}$
and use
\begin{align}
\widetilde\bk_{p,I}^{+}-\widetilde\bk_{p,I}
&=-\frac{2\eta\sigma}{dmn}\sum_i\E_{\bxi}\left[
 \frac{e^{\bx^\top\widetilde\bk_{p,I}}}{Z_i^I}
 \left(\bm{R}_i^I+\bx(\widetilde\bk_{p,I}-\bm{H}_i^I)^\top \bm{R}_i^I\right)-\bm{R}_i^I\right].
\label{eq:s2-two-label-update}
\end{align}
By \eqref{eq:conc-centered-init},
\begin{equation}\label{eq:s2-retained-mean-difference}
\|\bar\bk_I^{(0)}-\bar\bk^{(0)}\|
 =\left\||I|^{-1}\sum_{g\notin I}\widetilde\bk_g^{(0)}\right\|
 \le c_{11}\frac{m-|I|}{|I|}\omega_0(1+\sqrt{\log m/d}).
\end{equation}

To compare GD using $I$ with GD using $[m]$, differentiate along a variation $t\mapsto(\widetilde\bk_l(t))_l$ with $\sum_l\dot{\widetilde\bk}_l=\bm{0}$, keeping $\bar\bk$ and $\lambda$ fixed.
\begin{equation}\label{eq:s2-dotted-weighted-keys}
\begin{aligned}
 &m\dot\alpha_j(\bx)
= m\alpha_j(\bx)\bx^\top
      \left[\dot{\widetilde\bk}_j-
       \sum_l(\alpha_l(\bx)-m^{-1})\dot{\widetilde\bk}_l\right],\\
&\dot{\bm{H}}_i
 =\sum_l\left[(\alpha_l(\bx)-m^{-1})\Ib_d
          +\alpha_l(\bx)(\widetilde\bk_l-\bm{H}_i)\bx^\top\right]\dot{\widetilde\bk}_l,\\
&\frac{d}{dt}\left(\frac{m}{2\sigma}\nabla_{\bk_j}\|\bm{R}_i^{[m]}\|_2^2-\bm{R}_i^{[m]}\right)=m\dot\alpha_j(\bx)\left[\bm{R}_i^{[m]}+\bx(\widetilde\bk_j-\bm{H}_i)^\top \bm{R}_i^{[m]}\right]\\
 &+m\alpha_j(\bx)\bx(\bm{R}_i^{[m]})^\top\dot{\widetilde\bk}_j+\bigl[\sigma(m\alpha_j(\bx)-1)\Ib_d-m\alpha_j(\bx)\bx(\bm{R}_i^{[m]})^\top+\sigma m\alpha_j(\bx)\bx(\widetilde\bk_j-\bm{H}_i)^\top\bigr]\dot{\bm{H}}_i .
\end{aligned}
\end{equation}
Let $\bm{A}_{ij}^{\rm diag}$ be the difference between the matrix multiplying $\dot{\widetilde\bk}_j$ when $Z_i^{[m]}$ and $\bm{H}_i$ are held fixed in the display below, and the matrix in \eqref{eq:s2-linear-drift-row}.
\begin{equation}\label{eq:s2-jacobian-split}
\begin{aligned}
&-\frac1{\sigma}\frac{d}{dt}\E_{\bxi}
       \left[\frac{m}{2\sigma}\nabla_{\bk_j}\|\bm{R}_i^{[m]}\|_2^2-\bm{R}_i^{[m]}\right]\\
&\qquad=-\frac1{\sigma}\E_{\bxi}\!\left[
 m\alpha_j(\bx)\left(\bm{R}_i^{[m]}\bx^\top+\bx(\bm{R}_i^{[m]})^\top
 +\bigl((\widetilde\bk_j-\bm{H}_i)^\top \bm{R}_i^{[m]}\bigr)\bx\bx^\top\right)\right]
 \dot{\widetilde\bk}_j+\sum_l \bm{A}_{ijl}^{\rm off}\dot{\widetilde\bk}_l .
\end{aligned}
\end{equation}
To use $\|[\bx_i]_{i\in I}\|_{\op}$ after summing over $i$, define
\begin{equation}\label{eq:s2-matrix-decomposition}
\|\bm{A}\|_{i,*}=\inf_{\bm{A}=s'a^2\bx_i\bx_i^\top+a\bx_i \bm{v}^\top+\bm{z}a\bx_i^\top+\bm{U}}
 (|s'|+\|\bm{v}\|_2+\|\bm{z}\|_2+\|\bm{U}\|_{\op}).
\end{equation}
Expand $\bx=a\bx_i+\sigma\bxi$ and use $\|\bxi^\top \bm{v}\|_{L^4}=3^{1/4}\|\bm{v}\|_2$.
\begin{align*}
\|\E_{\bxi}[s\bx\bx^\top]\|_{i,*}
 &\le |\E_{\bxi}s|+2\sigma\|\E_{\bxi}[s\bxi]\|_2
                +\sigma^2\|\E_{\bxi}[s\bxi\bxi^\top]\|_{\op}
 \le c_{18}\|s\|_{L^2},\\
\|\E_{\bxi}[\bx \bm{V}^\top]\|_{i,*}+\|\E_{\bxi}[\bm{V}\bx^\top]\|_{i,*}
 &\le 2\|\E_{\bxi}\bm{V}\|_2+2\sigma\|\E_{\bxi}[\bxi \bm{V}^\top]\|_{\op}
 \le c_{18}\sup_{\|\bm{v}\|_2=1}\|\bm{v}^\top \bm{V}\|_{L^2}.
\end{align*}

By \eqref{eq:s2-denom-identities} and \eqref{eq:s2-full-field},
\begin{equation}\label{eq:s2-residual-projection}
\begin{aligned}
|m\alpha_j(\bx)-1|
 &\le |\bx^\top\widetilde\bk_j|e^{(\bx^\top\widetilde\bk_j)_+}
       +e^{\bx^\top\widetilde\bk_j}(Z_i^{[m]}-1),\\
|(\widetilde\bk_g-\bm{H}_i)^\top \bm{R}_i^{[m]}|/\sigma
 &\le c_{18}\bigl(|q_{ig}|+S_0+|\bxi^\top\widetilde\bk_g|
                         +|\bxi^\top \bm{H}_i|+|\bx^\top \bm{H}_i|\bigr).
\end{aligned}
\end{equation}
In \eqref{eq:s2-jacobian-split}, subtract \eqref{eq:s2-linear-drift-row} using
$\bm{R}_i^{[m]}-\sigma \bm{H}_i=\sigma\lambda\bx+\sigma\bar\bk+\bxi$.
Apply \eqref{eq:s2-residual-projection}, \eqref{eq:s2-tilted-moments},
\eqref{eq:s2-denom-mom} and \eqref{eq:s2-projected-noise} at
$\bm{z}=\widetilde\bk_j$, $p=4$. For $(q_{ij})_+\le c_{18}\log(n/d)$,
\begin{align}
\|\bm{A}_{ij}^{\rm diag}\|_{i,*}
 &\le c_{18}(1+|q_{ij}|)^{c_{18}}e^{(q_{ij})_+}|q_{ij}|\notag\\
 &\quad+e^{(q_{ij})_++c_{18}\log(n/d)}(\log d)^{c_{18}}
       \left(S_0+\frac1m\sum_g q_{ig}^2\right)+m^{-1+o(1)}.
 \label{eq:s2-diag}
\end{align}
Use \eqref{eq:s2-denom-identities}, \eqref{eq:s2-tilted-moments} with
$(p,b_1,b_2)=(1,1,1)$ and \eqref{eq:s2-denom-mom} with
$\bm{z}=\widetilde\bk_j$, $p=1$:
\begin{equation}\label{eq:s2-attn-variation}
\begin{aligned}
m(\alpha_l(\bx)-m^{-1})
 &=\frac{e^{\bx^\top\widetilde\bk_l}-1-(Z_i^{[m]}-1)}{Z_i^{[m]}},\\
\E_{\bxi}[m\alpha_j(\bx)|\alpha_l(\bx)-m^{-1}|]
 &\le \frac{c_{18}}m e^{(q_{ij})_++(q_{il})_+}(|q_{il}|+S_0)\\
 &\quad+\frac{c_{18}}m e^{(q_{ij})_++(q_{il})_++c_{18}\log(n/d)}
   (\log d)^{c_{18}}\!\left(\frac1m\sum_g q_{ig}^2+S_0^2\right)+m^{-2+o(1)} .
\end{aligned}
\end{equation}
To bound $\bm{A}_{ijl}^{\rm off}$, apply \eqref{eq:s2-attn-variation} to the changes of $Z_i^{[m]},\bm{H}_i$ induced by $\dot{\widetilde\bk}_l$, and use $\|\widetilde\bk_l-\bm{H}_i\|_2\le2S_0$.
Apply \eqref{eq:s2-residual-projection}, \eqref{eq:s2-tilted-moments}, \eqref{eq:s2-denom-mom}, and \eqref{eq:s2-projected-noise} with $\bm{z}=\widetilde\bk_j+\widetilde\bk_l$, $p=4$. If $e^{c_{18}\log(n/d)}(\log d)^{c_{18}}S_0^2\le S_0$,
\begin{align}
\|\bm{A}_{ijl}^{\rm off}\|_{i,*}
 &\le\frac{c_{18}}m e^{(q_{ij})_++(q_{il})_+}
         (1+|q_{ij}|+|q_{il}|)^{c_{18}}\notag\\
 &\quad\cdot\left[|q_{il}|+S_0+
     e^{c_{18}\log(n/d)}(\log d)^{c_{18}}\frac1m\sum_g q_{ig}^2\right]+m^{-2+o(1)} .
 \label{eq:s2-cross}
\end{align}
For $I\subseteq[n]$, sum the decomposition in \eqref{eq:s2-matrix-decomposition} over $i\in I$, apply Cauchy--Schwarz and the triangle inequality, and take the infimum over the decompositions:
\begin{equation}\label{eq:s2-row-matrix-average}
\left\|n^{-1}\sum_{i\in I} \bm{A}_i\right\|_{\op}
 \le \frac{c_{18}}n\max_{i\in I}\|\bm{A}_i\|_{i,*}
        \left(\|[\bx_i]_{i\in I}\|_{\op}^2+
              \sqrt{|I|}\|[\bx_i]_{i\in I}\|_{\op}+|I|\right).
\end{equation}

Under \eqref{eq:s2-sparse-hypotheses} and
$\max_{i,j}q_{ij}\le\frac12\log(n/d)-c_{17}\sqrt{\log d}$,
apply \eqref{eq:s2-row-matrix-average} to \eqref{eq:s2-cross} using \eqref{eq:s2-sparse-data}.
\begin{align*}
\sum_l\left\|\frac1n\sum_{i\in I_j^c\cap I_l^c}\bm{A}_{ijl}^{\rm off}\right\|_{\op}
 &\le(\log d)^{c_{18}}d^{-(\beta-1/2)/4+o(1)},\\
\sum_l\left(\left\|\frac1n\sum_{i\in I_j^c\cap I_l}\bm{A}_{ijl}^{\rm off}\right\|_{\op}
 +\left\|\frac1n\sum_{i\in I_j\cap I_l^c}\bm{A}_{ijl}^{\rm off}\right\|_{\op}\right)
 &\le(\log d)^{c_{18}}\sqrt{d/n}\,e^{-c_{17}\sqrt{\log d}},\\
\sum_l\left\|\frac1n\sum_{i\in I_j\cap I_l}\bm{A}_{ijl}^{\rm off}\right\|_{\op}
 &\le(\log d)^{c_{18}}e^{-2c_{17}\sqrt{\log d}}\,
   d^{-\beta+1/2+(\beta-1/2)/200+o(1)} .
\end{align*}
For the sums over $I_j^c$ and $I_j$, \eqref{eq:s2-diag} and \eqref{eq:s2-row-matrix-average} give
\[
\left\|\frac1n\sum_{i\in I_j^c}\bm{A}_{ij}^{\rm diag}\right\|_{\op}
+\left\|\frac1n\sum_{i\in I_j}\bm{A}_{ij}^{\rm diag}\right\|_{\op}
\le(\log d)^{c_{18}}\!\left[
 d^{-(\beta-1/2)/4+o(1)}+\sqrt{d/n}\,e^{-c_{17}\sqrt{\log d}}\right].
\]
Since $\sqrt{d/n}=d^{-o(1)}$, for fixed $J_0>0$,
\begin{equation}\label{eq:s2-diag-average}
\max_j\left[\left\|\frac1n\sum_i \bm{A}_{ij}^{\rm diag}\right\|_{\op}
 +\sum_l\left\|\frac1n\sum_i \bm{A}_{ijl}^{\rm off}\right\|_{\op}\right]
 \le\tau^2\sqrt{d/n}\,o((\log d)^{-J_0}).
\end{equation}
For $\max_i(|q_{ij}|+|q_{il}|)=O(\log d)$, \eqref{eq:s2-cross} and
\eqref{eq:s2-row-matrix-average} at $I=[n]$ give
$\|n^{-1}\sum_i \bm{A}_{ijl}^{\rm off}\|_{\op}\le m^{-1+o(1)}$.

For $\max_i|q_{il}|\le c_{18}\log(n/d)$, use \eqref{eq:s2-attn-variation} in
\eqref{eq:s2-dotted-weighted-keys} with \eqref{eq:s2-denom-mom} and \eqref{eq:s2-tilted-moments} at $p=2,\bm{z}=\bm{0}$.
\begin{align*}
&\|\alpha_l(\bx)-m^{-1}
             +\alpha_l(\bx)\bx^\top(\widetilde\bk_l-\bm{H}_i)\|_{L^2}
 +\|\alpha_l(\bx)-m^{-1}\|_{L^2}
 +2S_0\|\alpha_l(\bx)\|_{L^2}\\
&\qquad\le \frac{e^{c_{18}\log(n/d)}(\log d)^{c_{18}}}{m}
       \left(|q_{il}|+S_0+\frac1m\sum_g q_{ig}^2\right)+m^{-2+o(1)} .
\end{align*}
For $\max_i|q_{il}|>c_{18}\log(n/d)$, use $\alpha_l(\bx)\le e^{\bx^\top\widetilde\bk_l}/m$ and $\max_i|q_{il}|=O(\log d)$.
Apply \eqref{eq:s2-sample-matrix-bounds} and Cauchy--Schwarz first to the expectation in $\bxi$ and then to the sum over $i\in[n]$:
\begin{equation}\label{eq:s2-scalar-derivative}
\begin{aligned}
\frac1n\sum_i\E_{\bxi}|\bx^\top\dot{\widetilde\bk}_l|^2
 &\le c_{18}\|\dot{\widetilde\bk}_l\|_2^2,\qquad
 \frac1n\sum_i(|q_{il}|+S_0)^2\lesssim S_0^2,\\
\left(\frac1n\sum_i\left(\frac1m\sum_gq_{ig}^2\right)^2\right)^{1/2}
 &\le c_{18} S_0\left(\max_i\frac1m\sum_gq_{ig}^2\right)^{1/2},\\
\left\|\frac1n\sum_i\E_{\bxi}\dot{\bm{H}}_i\right\|_2+
 \left|\frac1n\sum_i\E_{\bxi}\bx^\top\dot{\bm{H}}_i\right|
 &\le\frac{S_0e^{c_{18}\log(n/d)}(\log d)^{c_{18}}}{m}
     \sum_{\max_i|q_{il}|\le c_{18}\log(n/d)}\|\dot{\widetilde\bk}_l\|_2\\
 &\quad+m^{-1+o(1)}\!\sum_{\max_i|q_{il}|>c_{18}\log(n/d)}
                                             \|\dot{\widetilde\bk}_l\|_2 .
\end{aligned}
\end{equation}

For $m-|I|=m^{o(1)}$, first compare the updates obtained from the same iterate by using $[m]$ or $I$ in the sums, while keeping $\lambda$ fixed.
By \eqref{eq:s2-full-field} and \eqref{eq:s2-variables},
\begin{align*}
Z_i^I
 &=\frac{m}{|I|}e^{\bx^\top(\bar\bk-\bar\bk_I)}
      Z_i^{[m]}\left(1-\sum_{g\notin I}\alpha_g(\bx)\right),\\
\|\bar\bk_I-\bar\bk\|
 &\le \frac{m-|I|}{|I|}\max_g\|\widetilde\bk_g\|,\\
\|\bar\bk_I+\bm{H}_i^I-\bar\bk-\bm{H}_i\|
 &\le 2\max_g\|\widetilde\bk_g\|\sum_{g\notin I}\alpha_g(\bx).
\end{align*}
For the same vector $\bar\bk+\bm{u}=\bar\bk_I+(\bm{u}+\bar\bk-\bar\bk_I)$, \eqref{eq:s2-denom-identities} gives
\begin{align*}
\left|\frac{e^{\bx^\top(\bm{u}+\bar\bk-\bar\bk_I)}}{Z_i^I}
         -\frac{e^{\bx^\top \bm{u}}}{Z_i^{[m]}}\right|
 &\le e^{\bx^\top \bm{u}}\left[
 \frac{m-|I|}{m}+\frac1m\sum_{g\notin I}
 e^{\bx^\top(\widetilde\bk_g+\bar\bk-\bar\bk_I)}\right].
\end{align*}
Use \eqref{eq:s2-gaussian-shift} for each exponential, with $a\bx_i^\top \bm{v}=O(\log d)$, $\|\bm{v}\|_2=O(1)$ and $m-|I|=m^{o(1)}$.
\begin{align}
&\left\|\frac{e^{\bx^\top(\bm{u}+\bar\bk-\bar\bk_I)}}{Z_i^I}
         -\frac{e^{\bx^\top \bm{u}}}{Z_i^{[m]}}\right\|_{L^b(\bxi)}
 +\|\bar\bk_I+\bm{H}_i^I-\bar\bk-\bm{H}_i\|_{L^b(\bxi)}
 \le m^{-1+o(1)} .
\label{eq:s2-deletion-field}
\end{align}
By H\"older's inequality, \eqref{eq:s2-deletion-field}, and $m/|I|=1+O((m-|I|)/m)$, replacing $[m]$ by $I$ changes the increments by $m^{-1+o(1)}$ after division by $2\eta\sigma^2/(dm)$ for $\widetilde\bk_j,\bar\bk$, and by $2\eta\sigma^2$ for $\lambda$.

Impose \eqref{eq:s2-initial-stops} on $(\widetilde\bk_{g,I})_{g\in I},\bar\bk_I,\lambda_I$, replacing averages over $[m]$ by averages over $I$ and keeping $\bm{P}_{r:0}$ unchanged. Increase the bounds for $a(\bx_i-\bar\bx)^\top\widetilde\bk_{g,I}$ and $|a(\bx_i-\bar\bx)^\top\widetilde\bk_{g,I}|$ by $1$; multiply the remaining bounds by $2$.
When $\max_i|a(\bx_i-\bar\bx)^\top\widetilde\bk_{g,I}|=O(\log(n/d))$ for the indices $g\in I$ and $g=p\notin I$ under comparison, \eqref{eq:s2-diag}, \eqref{eq:s2-cross}, and \eqref{eq:s2-row-matrix-average} give
\[
\max_j\left(\left\|\frac1n\sum_i \bm{A}_{ij}^{\rm diag}\right\|_{\op}
 +\sum_l\left\|\frac1n\sum_i \bm{A}_{ijl}^{\rm off}\right\|_{\op}\right)
 \le d^{o(1)} .
\]
For variations $\delta\bar\bk,\delta\lambda$, use \eqref{eq:s2-data} and the Gaussian moment bound
\[
\frac1n\sum_i\|\bm{v}^\top(a\bx_i+\sigma\bxi)\|_{L^b(\bxi)}^2
 \le \frac{c_{22}(b)}n\sum_i\big((\bm{v}^\top\bx_i)^2+\|\bm{v}\|^2\big)
 \le c_{22}(b)\|\bm{v}\|^2\qquad(b\ge2).
\]
Apply H\"older's inequality with \eqref{eq:s2-tilted-moments} and \eqref{eq:s2-denom-mom}, then Cauchy--Schwarz to the sum over $i\in[n]$.
\[
\begin{aligned}
&\left\|\frac1n\sum_i \E_{\bxi}\left[
 (m\alpha_j(\bx)-1)(\delta\bar\bk+\delta\lambda\bx)
 +m\alpha_j(\bx)\bx(\widetilde\bk_j-\bm{H}_i)^\top
                 (\delta\bar\bk+\delta\lambda\bx)\right]\right\|_2\le d^{o(1)}(\|\delta\bar\bk\|_2+|\delta\lambda|).
\end{aligned}
\]
Set
\[
\mathcal E_{r,I}=\max_{0\le k\le r}\max\left\{
 \|\bar\bk_I^{(k)}-\bar\bk^{(k)}\|,
 \max_{g\in I}\|\widetilde\bk_{g,I}^{(k)}-\widetilde\bk_g^{(k)}\|\right\}.
\]
Use \eqref{eq:s2-deletion-field} and \eqref{eq:s2-scalar-derivative} in the differences
of \eqref{eq:s2-centered}, \eqref{eq:exact-mean-recursion} and \eqref{eq:exact-lambda-recursion}.
\begin{align*}
|\lambda_I^+-\lambda^+|
 &\le (1-2\eta\sigma^4)|\lambda_I-\lambda|
       +\eta\bigl(d^{o(1)}\mathcal E_{r,I}+m^{-1+o(1)}\bigr),\\
\mathcal E_{r+1,I}
 &\le\mathcal E_{r,I}+\frac{2\eta\sigma^2}{dm}
    \bigl[d^{o(1)}(\mathcal E_{r,I}+|\lambda_I-\lambda|)+m^{-1+o(1)}\bigr].
\end{align*}
Use $\lambda_I^{(0)}=\lambda^{(0)}=0$ to sum the scalar recursion, substitute the result into the recursion for $\mathcal E_{r,I}$, and apply \eqref{eq:s2-retained-mean-difference}.
\begin{equation}\label{eq:s2-retained-prefix}
\begin{aligned}
|\lambda_I^{(r)}-\lambda^{(r)}|
 &\le \eta\sum_{k<r}(1-2\eta\sigma^4)^{r-1-k}
       \bigl(d^{o(1)}\mathcal E_{k,I}+m^{-1+o(1)}\bigr)
 \le d^{o(1)}\mathcal E_{r,I}+m^{-1+o(1)},\\
\mathcal E_{r+1,I}
 &\le\left(1+\frac{2\eta\sigma^2}{dm}d^{o(1)}\right)\mathcal E_{r,I}
       +\frac{2\eta\sigma^2}{dm}m^{-1+o(1)},\\
\mathcal E_{r,I}+|\lambda_I^{(r)}-\lambda^{(r)}|
 &\le m^{-1+o(1)}\exp\!\left(\frac{2\eta\sigma^2r}{dm}d^{o(1)}\right)
  =m^{-1+o(1)}\qquad\left(\frac{2\eta\sigma^2r}{dm}=d^{o(1)}\right).
\end{aligned}
\end{equation}
In \eqref{eq:s2-two-label-update}, apply \eqref{eq:s2-diag} to changes of $\widetilde\bk_{p,I}$ with $Z_i^I,\bm{H}_i^I$ fixed. Use \eqref{eq:s2-deletion-field} and \eqref{eq:s2-retained-prefix} to replace the coefficients by those in \eqref{eq:s2-centered}.
Iterating from the initial difference in \eqref{eq:s2-retained-mean-difference} gives
\begin{equation}\label{eq:s2-copy-prefix}
\begin{aligned}
\|\widetilde\bk_{p,I}^{+}-\widetilde\bk_p^{+}\|
 &\le\left(1+\frac{2\eta\sigma^2}{dm}d^{o(1)}\right)
       \|\widetilde\bk_{p,I}-\widetilde\bk_p\|
       +\frac{2\eta\sigma^2}{dm}m^{-1+o(1)},\\
 \|\widetilde\bk_{p,I}^{(r)}-\widetilde\bk_p^{(r)}\|
 &\le m^{-1+o(1)} .
\end{aligned}
\end{equation}
On \eqref{eq:s2-initial-stops}, apply \eqref{eq:s2-retained-prefix} and \eqref{eq:s2-data}.
\begin{align*}
&\left(\frac1{|I|}\sum_{g\in I}
       (a(\bx_i-\bar\bx)^\top\widetilde\bk_{g,I}^{(r)})^2\right)^{1/2}\le\sqrt{\frac m{|I|}}\!
 \left(\frac1m\sum_g (a(\bx_i-\bar\bx)^\top\widetilde\bk_g^{(r)})^2\right)^{1/2}+c_{18}\sqrt d\max_{g\in I}
                       \|\widetilde\bk_{g,I}^{(r)}-\widetilde\bk_g^{(r)}\|_2,\\
&\|\bar\bk_I^{(r)}-\bar\bk^{(r)}\|_2+d|\lambda_I^{(r)}-\lambda^{(r)}|+c_{18}\sqrt d\max_{g\in I}
                \|\widetilde\bk_{g,I}^{(r)}-\widetilde\bk_g^{(r)}\|_2
   \le m^{-1+o(1)}=o(s_r).
\end{align*}
For $\widetilde\bk_{g,I}^{(r)}-\bm{P}_{r:0}\widetilde\bk_{g,I}^{(0)}$, the triangle inequality gives
\[
\begin{aligned}
&\max_{g\in I}\|\widetilde\bk_{g,I}^{(r)}-\bm{P}_{r:0}\widetilde\bk_{g,I}^{(0)}\|_2\le \max_j\|\widetilde\bk_j^{(r)}-\bm{P}_{r:0}\widetilde\bk_j^{(0)}\|_2
     +\max_{g\in I}\|\widetilde\bk_{g,I}^{(r)}-\widetilde\bk_g^{(r)}\|_2+\|\bm{P}_{r:0}\|_{\op}\|\bar\bk_I^{(0)}-\bar\bk^{(0)}\|_2.
\end{aligned}
\]
For each $k<r_{\rm exit}$, \eqref{eq:s2-propagator} and \eqref{eq:s2-scale-floor} show that the errors in \eqref{eq:s2-retained-prefix} preserve the enlarged inequalities imposed on $(\widetilde\bk_{g,I})_{g\in I},\bar\bk_I,\lambda_I$.
By \eqref{eq:s2-copy-prefix} and \eqref{eq:s2-data}, the difference between $a(\bx_i-\bar\bx)^\top\widetilde\bk_{p,I}^{(k)}$ and $a(\bx_i-\bar\bx)^\top\widetilde\bk_p^{(k)}$ is $o(1)$, smaller than the added $1$.
Starting from \eqref{eq:s2-retained-mean-difference}, induction therefore extends \eqref{eq:s2-retained-prefix} and \eqref{eq:s2-copy-prefix} through $\min\{r_{\rm exit},T_0\}$.

To apply Gaussian concentration without restricting the initial vector, extend \eqref{eq:s2-two-label-update} to every $\bm{u}\in\mathbb R^d$.
Let $\bm{v}$ be the Euclidean projection of $\bm{u}$ onto the closed convex set defined by
\begin{equation}\label{eq:s2-test-domain}
\begin{gathered}
 \|\bm{v}\|_2\le4(\log d)^{c_{11}}s_r,\qquad
 |a(\bx_i-\bar\bx)^\top \bm{v}|\le4c_{11}(s_r/s_{T_0})\log(n/d)+1,\\
 a(\bx_i-\bar\bx)^\top \bm{v}\le
 (s_r/s_{T_0})(\tfrac12\log(n/d)-c_{16}\sqrt{\log d})+1
 \qquad(i\in[n]).
\end{gathered}
\end{equation}
Define the next value at $\bm{u}$ by computing $\widetilde\bk_{p,I}^{+}$ from \eqref{eq:s2-two-label-update} with $\widetilde\bk_{p,I}=\bm{v}$, and adding $\bm{P}_{r+1:r}(\bm{u}-\bm{v})$.
Use $\bm{P}_{r+1:r}\bm{u}$ instead if $m-|I|>\sqrt m$, if $\|\bar\bk_I^{(0)}\|>(c_3+2)\omega_0/\sqrt m$, or if the inequalities in \eqref{eq:s2-initial-stops}, with the two pointwise score bounds increased by $1$ and the remaining bounds doubled, have failed at some integer time $0\le k\le r$ for $(\widetilde\bk_{g,I}^{(k)})_{g\in I},\bar\bk_I^{(k)},\lambda_I^{(k)}$.
These conditions depend only on the samples and $(\bk_g^{(0)})_{g\in I}$. For $I=\varnothing$, set $\widetilde\bk_{p,I}^{(r)}=\bm{P}_{r:0}\bk_p^{(0)}$.

For $I=[m]\setminus\{j,l\}$ and $p\in\{j,l\}$, \eqref{eq:conc-kmean}, \eqref{eq:s2-retained-mean-difference}, and \eqref{eq:s2-copy-prefix} show that the extension equals the iterates defined by \eqref{eq:s2-two-label-update} for $0\le r\le\min\{r_{\rm exit},T_0\}$.

Subtracting the recursion for $\bar\bk_*^{(r)}$ from that for $\bar\bk_I^{(r)}$ introduces
$\frac{2\eta\sigma^2}{d|I|}(\frac{|I|}{m}-1)(\bar\bk_*^{(r)}+a\lambda_*^{(r)}\bar\bx)$
because their step sizes differ. Sum the two error recursions as in \eqref{eq:s2-common-affine}.
\[
\|\bar\bk_I-\bar\bk_*\|+d|\lambda_I-\lambda_*|
 \le c_{11}\bigl(d^{-\beta+(\beta-1/2)/200+o(1)}
          +(m-|I|)/m+\omega_0/\sqrt m\bigr).
\]
By \eqref{eq:s2-checkpoint} and $\sqrt{d/n}\log(n/d)=o(1)$,
\[
\frac{s_r}{s_{T_0}}\left(\tfrac12\log(n/d)-c_{16}\sqrt{\log d}\right)+1
 \le \tfrac12\log(n/d)-c_{17}\sqrt{\log d}.
\]
With $Z_i^I,\bm{H}_i^I$ fixed, compare the derivative of the next iterate in \eqref{eq:s2-two-label-update} with $\bm{P}_{r+1:r}$.
Apply \eqref{eq:s2-linear-drift}, the bound for $n^{-1}\sum_i\bm{A}_{ij}^{\rm diag}$ in \eqref{eq:s2-diag-average}, and \eqref{eq:s2-sparse-data} using the norm bound in \eqref{eq:s2-test-domain}.
Since Euclidean projection onto the set in \eqref{eq:s2-test-domain} is $1$-Lipschitz, any two inputs $\bm{u},\bm{v}$ satisfy
\begin{equation}\label{eq:s2-extended-key-difference}
\|\bm{u}^+-\bm{v}^+-\bm{P}_{r+1:r}(\bm{u}-\bm{v})\|_2
 \le \frac{2\eta\sigma^2}{dm}\tau^2\sqrt{d/n}\,
         o((\log d)^{-J_0})\|\bm{u}-\bm{v}\|_2\qquad(J_0>0).
\end{equation}
For $r\le T_0$, \eqref{eq:s2-propagator}, \eqref{eq:s2-checkpoint-time},
and $s_k/s_{k+1}=1+O(2\eta\sigma^2/(dm))$ by \eqref{eq:s2-product-increment} give
\begin{equation}\label{eq:s2-propagator-sum}
\frac{2\eta\sigma^2}{dm}\tau^2\sqrt{d/n}
\sum_{k<r}\frac{\|\bm{P}_{r:k+1}\|_{\op}s_k}{s_r}
\lesssim (\log d)^{c_{12}+1}.
\end{equation}
Condition on the samples and $(\bk_g^{(0)})_{g\in I}$, and regard $\widetilde\bk_{p,I}^{(r)}$ as a function of $\sqrt d\,\bk_p^{(0)}/\omega_0$.
Iterate \eqref{eq:s2-extended-key-difference} and apply \eqref{eq:s2-propagator-sum} with $J_0>c_{12}+1$.
\[
\sup_{k\le r}\frac{\operatorname{Lip}(\widetilde\bk_{p,I}^{(k)})}{s_k}
 \le \sup_{k\le r}\frac{\omega_0\|\bm{P}_{k:0}\|_{\op}}{\sqrt d\,s_k}
       +o(1)\sup_{k\le r}\frac{\operatorname{Lip}(\widetilde\bk_{p,I}^{(k)})}{s_k}.
\]
Move $o(1)\sup_{k\le r}\operatorname{Lip}(\widetilde\bk_{p,I}^{(k)})/s_k$ to the left-hand side, then apply \eqref{eq:s2-propagator}, \eqref{eq:s2-linear-scale}, and \eqref{eq:s2-data} with $c_{11}>c_{12}+2$:
\[
\operatorname{Lip}(\widetilde\bk_{p,I}^{(r)})\le
 \frac{(\log d)^{c_{11}-1}s_r}{\sqrt d},\qquad
\operatorname{Lip}(a(\bx_i-\bar\bx)^\top\widetilde\bk_{p,I}^{(r)})
 \le(\log d)^{c_{11}}s_r.
\]
Fix samples satisfying \eqref{eq:s2-data}, \eqref{eq:s2-checkpoint}, and \eqref{eq:s2-propagator}.
For distinct $j,l\notin I$, conditionally on $(\bk_g^{(0)})_{g\in I}$,

\[
a(\bx_i-\bar\bx)^\top(\widetilde\bk_{j,I}^{(r)}-\widetilde\bk_{l,I}^{(r)})
\]
has mean zero by exchangeability and is $\sqrt2(\log d)^{c_{11}}s_r$-Lipschitz in
$(\sqrt d\,\bk_j^{(0)}/\omega_0,\sqrt d\,\bk_l^{(0)}/\omega_0)$.
\begin{align}
&\E\!\left[\exp\!\left(
  \frac{\big(a(\bx_i-\bar\bx)^\top(\widetilde\bk_{j,I}^{(r)}
                                -\widetilde\bk_{l,I}^{(r)})\big)^2}
       {16(\log d)^{2c_{11}}s_r^2}\right)
   \,\middle|\,(\bx_i)_{i=1}^n,(\bk_g^{(0)})_{g\in I}\right]\le 1+2\int_0^\infty e^{u-4u}\,du<2 .
\label{eq:s2-variance-squares}
\end{align}
For each $j\ne l$ take $I=[m]\setminus\{j,l\}$. On \eqref{eq:conc-kmean},
\eqref{eq:conc-centered-init} and $r\le\min\{r_{\rm exit},T_0\}$, combine
\eqref{eq:s2-copy-prefix} and \eqref{eq:s2-pair-variance}.
\[
\begin{aligned}
\frac1m\sum_g(a(\bx_i-\bar\bx)^\top\widetilde\bk_g^{(r)})^2
 &\le \frac1{m^2}\sum_{j\ne l}
   \bigl(a(\bx_i-\bar\bx)^\top(\widetilde\bk_{j,I}^{(r)}
                            -\widetilde\bk_{l,I}^{(r)})\bigr)^2
   +m^{-2+o(1)} .
\end{aligned}
\]
After division by $16(\log d)^{2c_{11}}s_r^2$, the additive error $m^{-2+o(1)}$ is $o(1)$ by \eqref{eq:s2-scale-floor}.
Set the terms with $j=l$ equal to zero, then apply Jensen's inequality, \eqref{eq:s2-variance-squares}, and Markov's inequality.
\begin{align}
&\Pp\!\Big\{\frac1m\sum_g\big(a(\bx_i-\bar\bx)^\top
                  \widetilde\bk_g^{(r)}\big)^2>8(\log d)^{2c_{11}+3}s_r^2,
      \quad r\le\min\{r_{\rm exit},T_0\},\eqref{eq:conc-kmean},\,\eqref{eq:conc-centered-init}
 \,\Big|\,(\bx_i)_{i=1}^n\Big\}\le 2e^{-(\log d)^3/3}.
\label{eq:s2-variance-probability}
\end{align}
Apply \eqref{eq:s2-denom-identities} and \eqref{eq:s2-tilted-moments}
in \eqref{eq:s2-centered} at $k<r_{\rm exit}$:
\[
\big|a(\bx_i-\bar\bx)^\top
  (\widetilde\bk_g^{(k+1)}-\widetilde\bk_g^{(k)})\big|
 \le d^{c_{19}}\,\frac{2\eta\sigma^2}{dm}.
\]
Take a union bound in \eqref{eq:s2-variance-probability} over $i\in[n]$ and the integers in \eqref{eq:s2-selected-integers}.
For $r\le\min\{r_{\rm exit},T_0\}$, let $k$ be the largest selected integer with $k\le r$. Sum the displayed one-step score bound from $k$ to $r-1$, and apply \eqref{eq:s2-linear-mesh} and \eqref{eq:s2-scale-floor}.
\begin{align}
\left(\frac1m\sum_g(a(\bx_i-\bar\bx)^\top\widetilde\bk_g^{(r)})^2\right)^{1/2}
 &\le \left(\frac1m\sum_g(a(\bx_i-\bar\bx)^\top
                  \widetilde\bk_g^{(k)})^2\right)^{1/2}
      +d^{c_{19}}\frac{2\eta\sigma^2(r-k)}{dm}\notag\\
 &\le \sqrt8(\log d)^{c_{11}+3/2}s_k+o(s_r)
  <d^{(\beta-1/2)/400}(\log d)^{c_{11}/2}s_r .
 \label{eq:s2-uniform-row-moment}
\end{align}

We now prove $r_{\rm exit}=T_0+1$.
For $r\le\min\{r_{\rm exit},T_0\}$, sum $\widetilde\bk_j^{(l+1)}-\bm{P}_{l+1:l}\widetilde\bk_j^{(l)}$ with the factors $\bm{P}_{r:l+1}$ and apply \eqref{eq:s2-forces} and \eqref{eq:s2-propagator-sum}:
\begin{align*}
\widetilde\bk_j^{(r)}-\bm{P}_{r:0}\widetilde\bk_j^{(0)}
 &=\sum_{l<r}\bm{P}_{r:l+1}
   (\widetilde\bk_j^{(l+1)}-\bm{P}_{l+1:l}\widetilde\bk_j^{(l)}),\\
\max_j\|\widetilde\bk_j^{(r)}-\bm{P}_{r:0}\widetilde\bk_j^{(0)}\|_2&\lesssim\frac{s_r}{s_{T_0}\sqrt d}\,
 (\log d)^{c_{12}+1}o((\log d)^{-J_0})
 =o\!\left(\frac{s_r}{s_{T_0}\sqrt d}\right).
\end{align*}
By \eqref{eq:s2-checkpoint}, the displayed bound for $\|\widetilde\bk_j^{(r)}-\bm{P}_{r:0}\widetilde\bk_j^{(0)}\|_2$ is $o(s_r)$.
Multiplying the difference by $a(\bx_i-\bar\bx)^\top$ gives $o(s_r/s_{T_0})$ by \eqref{eq:s2-data}.
Together with \eqref{eq:s2-linear-bounds}, \eqref{eq:s2-common-affine}, \eqref{eq:s2-affine-tail}, and \eqref{eq:s2-uniform-row-moment}, these estimates make all inequalities in \eqref{eq:s2-initial-stops} strict for $r\le\min\{r_{\rm exit},T_0\}$. Hence $r_{\rm exit}=T_0+1$.
It remains to prove \eqref{eq:s2-checkpoint-state}.
By \eqref{eq:s2-tracking-uniform}, \eqref{eq:s2-data}, and \eqref{eq:s2-initial-centering}, uniformly in $i,j$,
\begin{align}
&a(\bx_i-\bar\bx)^\top
  (\widetilde\bk_j^{(T_0)}-\bm{P}_{T_0:0}\bk_j^{(0)})=a(\bx_i-\bar\bx)^\top
  (\widetilde\bk_j^{(T_0)}-\bm{P}_{T_0:0}\widetilde\bk_j^{(0)})
   -a(\bx_i-\bar\bx)^\top \bm{P}_{T_0:0}\bar\bk^{(0)}=o(1).
 \label{eq:s2-checkpoint-score-comparison}
\end{align}
By \eqref{eq:s2-linear-maxima} and \eqref{eq:s2-checkpoint-overshoot},
$\max_j a(\bx_i-\bar\bx)^\top \bm{P}_{T_0:0}\bk_j^{(0)}$
exceeds the threshold in \eqref{eq:s2-pools} by
$\sqrt{\sqrt{\log d}\log(n/d)}-c_{10}\sqrt{\log d}+o(1)>0$.
Its maximizing index therefore belongs to $\mathcal P_i$. Apply \eqref{eq:s2-checkpoint-score-comparison} to obtain
\[
\begin{aligned}
\max_{j\in\mathcal P_i}a(\bx_i-\bar\bx)^\top\widetilde\bk_j^{(T_0)}
 &=\max_j a(\bx_i-\bar\bx)^\top \bm{P}_{T_0:0}\bk_j^{(0)}+o(1)=\tfrac12\log(n/d)-c_{10}\sqrt{\log d}+o(1).
\end{aligned}
\]
For $\max_j\|\widetilde\bk_j^{(T_0)}\|_2$, combine \eqref{eq:s2-linear-bounds}, \eqref{eq:s2-tracking-uniform}, and \eqref{eq:s2-checkpoint}.
To show $\mathcal P_i\cap\mathcal P_l=\varnothing$ for $i\ne l$, condition on $(\bx_k)_{k=1}^n$. For a fixed $j$, set
\[
Z_h=\frac{a(\bx_h-\bar\bx)^\top \bm{P}_{T_0:0}\bk_j^{(0)}}
{\operatorname{Var}(a(\bx_h-\bar\bx)^\top \bm{P}_{T_0:0}\bk_j^{(0)}\mid(\bx_k)_{k=1}^n)^{1/2}}
\quad(h\in[n]),
\]
and
\[
t=\frac{\tfrac12\log(n/d)-\tfrac54\sqrt{\sqrt{\log d}\log(n/d)}}
{\max_{h\in[n]}\operatorname{Var}(a(\bx_h-\bar\bx)^\top \bm{P}_{T_0:0}\bk_j^{(0)}\mid(\bx_k)_{k=1}^n)^{1/2}}.
\]
By \eqref{eq:s2-row-variance-linear} and \eqref{eq:s2-checkpoint-overshoot},
\[
\begin{gathered}
|\operatorname{Corr}(Z_i,Z_l)|\le(\log d)^{c_{11}}/\sqrt d \quad(i\ne l),\\
t\ge\sqrt{2\log m}
 \left[1-c_{23}\left(\frac{\sqrt{\log d}}{\log(n/d)}\right)^{1/2}\right]
 .
\end{gathered}
\]
Apply the exponential form of Markov's inequality to $(Z_i,Z_l)$:
\begin{align*}
\Pp(Z_i\ge t,\ Z_l\ge t\mid(\bx_k)_{k=1}^n)
 &\le \exp\!\left[-\frac{t^2}{1+|\operatorname{Corr}(Z_i,Z_l)|}\right]
 =m^{-2+o(1)},\\
\Pp(Z_i\ge t,\ |Z_l|\ge u\mid(\bx_k)_{k=1}^n)
 &\le2\exp\!\left[-\tfrac12(t^2+u^2)+tu|\operatorname{Corr}(Z_i,Z_l)|\right].
\end{align*}
For $u=c_{23}\sqrt{\log m}(\sqrt{\log d}/\log(n/d))^{1/6}$, take a union bound over $i\ne l$ and $j\in[m]$. The total failure probability is at most
\[
m^{-1+o(1)}+
 2n^2\exp\!\left[-c_{21}\log m
       \left(\frac{\sqrt{\log d}}{\log(n/d)}\right)^{1/3}\right].
\]
The conditional expected number of pairs $(i,j)$ whose standardized score $Z_i$ is at least $t$ is bounded by
\[
nm\Pp(Z_i\ge t\mid(\bx_k)_{k=1}^n)
 \le nm e^{-t^2/2}\le n m^{O((\sqrt{\log d}/\log(n/d))^{1/2})}.
\]
Since $j\in\mathcal P_i$ implies $Z_i\ge t$, apply Markov's inequality to this count.
Use \eqref{eq:s2-row-variance-linear} to convert $|Z_l|\le u$ to a bound for $|a(\bx_l-\bar\bx)^\top \bm{P}_{T_0:0}\bk_j^{(0)}|$.
Except with probability $d^{-\omega(1)}$, this gives
\begin{equation}\label{eq:s2-pool-cross}
\begin{gathered}
\mathcal P_i\cap\mathcal P_l=\varnothing\ (i\ne l),\qquad
|\mathcal P|\le m^{c_{23}(\sqrt{\log d}/\log(n/d))^{1/2}},\\
\max_{\substack{i\ne l\\j\in\mathcal P_i}}
|a(\bx_l-\bar\bx)^\top \bm{P}_{T_0:0}\bk_j^{(0)}|
 \le c_{23}\log(n/d)\left(\frac{\sqrt{\log d}}{\log(n/d)}\right)^{1/6}.
\end{gathered}
\end{equation}
Apply \eqref{eq:s2-checkpoint-score-comparison} to replace $a(\bx_l-\bar\bx)^\top \bm{P}_{T_0:0}\bk_j^{(0)}$ by $a(\bx_l-\bar\bx)^\top\widetilde\bk_j^{(T_0)}$. The additional failure probability is $d^{-\omega(1)}$.
\end{proof}
Take $c_{24}>5$ and $c_{25}>\max\{4c_{24},c_{26}+1\}$. Define
\begin{equation}\label{eq:s2-high-hit-times}
T_i^\circ=\inf\left\{r\in\mathbb Z_{\ge0}:r\ge T_0,\
 \max_{j\in\mathcal P_i}a(\bx_i-\bar\bx)^\top\widetilde\bk_j^{(r)}
 \ge c_{25}\log d\right\},\qquad T_*^\circ=\min_i T_i^\circ.
\end{equation}
For integers $r\ge T_0$ and $0\le\theta\le1$, define
\[
 \widetilde\bk_j\!\left(\frac{2\eta\sigma^2}{dm}(r+\theta)\right)
 =(1-\theta)\widetilde\bk_j^{(r)}+\theta\widetilde\bk_j^{(r+1)}.
\]
Set
\[
 r_* = \inf\left\{u\ge T_0:
 \max_{i\in[n]}\max_{j\in\mathcal P_i}
 a(\bx_i-\bar\bx)^\top
 \widetilde\bk_j\!\left(\frac{2\eta\sigma^2u}{dm}\right)
 \ge c_{25}\log d\right\}.
\]

\begin{lemma}\label{lem:s2-before-first-hit}
Under Assumption~\ref{assumption:memorization}, for all sufficiently large
$d$, with probability at least $1-(2c_1+1)(e^{-c_2d}+d^{-2})$ over the
samples and initialization,
\begin{equation}\label{eq:s2-first-crossing-time}
0<\frac{2\eta\sigma^2}{dm}(T_*^\circ-T_0)
\le\frac{c_{23}\sqrt{\log d}}{2\tau^2\sqrt{d/n}\log(n/d)}.
\end{equation}
Uniformly over integers $T_0\le r\le T_*^\circ$,
\begin{equation}\label{eq:s2-pool-growth}
\begin{aligned}
\widetilde\bk_j^{(r)}
 &=\bm{P}_{r:0}\widetilde\bk_j^{(0)}
 +\frac{2a\eta\sigma^2}{dmn}\sum_{k=T_0}^{r-1}(-\lambda^{(k)})
    \bm{P}_{r:k+1}(\bx_i-\bar\bx)\\
 &\quad\cdot
 (1+a(\bx_i-\bar\bx)^\top\widetilde\bk_j^{(k)})
    e^{a(\bx_i-\bar\bx)^\top\widetilde\bk_j^{(k)}}+o(d^{-1/2})
 \qquad (i\in[n],\ j\in\mathcal P_i),\\
\widetilde\bk_j^{(r)}&=\bm{P}_{r:0}\widetilde\bk_j^{(0)}+o(d^{-1/2})
 \qquad (j\notin\mathcal P),
\end{aligned}
\end{equation}
and
\begin{equation}\label{eq:s2-common-after-T0}
\|\bar\bk^{(r)}-\bar\bk_*^{(r)}\|_2+
 d|\lambda^{(r)}-\lambda_*^{(r)}|
 \le d^{-\beta+(\beta-1/2)/200+o(1)},\qquad -\lambda^{(r)}\ge c_{21}.
\end{equation}
\end{lemma}

\begin{proof}
Work on the event in the proof of Lemma~\ref{lem:s2-tracking}.
Stop at $T_*^\circ$, when

\[
\frac{2\eta\sigma^2}{dm}(r-T_0)\ge
c_{23}\sqrt{\log d}/(\tau^2\sqrt{d/n}\log(n/d)),
\]

or when one of the following inequalities fails.
By \eqref{eq:s2-checkpoint-time}, this time interval is contained in
\eqref{eq:s2-propagator-range}.
\begin{subequations}\label{eq:s2-pool-stops}
\begin{equation}\label{eq:s2-pool-state-stops}
\begin{gathered}
\begin{aligned}
 -2c_{11}\log(n/d)\le a(\bx_l-\bar\bx)^\top\widetilde\bk_j^{(r)}
 &\le\tfrac12\log(n/d)-\tfrac12\sqrt{\sqrt{\log d}\log(n/d)}
 \quad(j\notin\mathcal P),\\
 |a(\bx_l-\bar\bx)^\top\widetilde\bk_j^{(r)}|
 &\le 2c_{23}\log(n/d)
 \left(\frac{\sqrt{\log d}}{\log(n/d)}\right)^{1/6}
 \quad(j\in\mathcal P_i,\ l\ne i),\\
 \tfrac13\log(n/d)\le a(\bx_i-\bar\bx)^\top\widetilde\bk_j^{(r)}
 &\le c_{25}\log d+1\quad(j\in\mathcal P_i),
\end{aligned}\\
 \max_j\|\widetilde\bk_j^{(r)}\|_2\le(\log d)^{c_{23}}s_{T_0},\\
 \max_i \frac1m\sum_j\big(a(\bx_i-\bar\bx)^\top\widetilde\bk_j^{(r)}\big)^2
 \le d^{(\beta-1/2)/200}(\log d)^{c_{23}}s_{T_0}^2,\\
\end{gathered}
\end{equation}
\begin{equation}\label{eq:s2-pool-force-stop}
\begin{aligned}
 &\frac{2\eta\sigma^2 a^2\|\bx_i-\bar\bx\|_2^2}{dmn}
   \sum_{k=T_0}^{r-1}(-\lambda^{(k)})
    \big(1+a(\bx_i-\bar\bx)^\top\widetilde\bk_j^{(k)}\big)
     e^{a(\bx_i-\bar\bx)^\top\widetilde\bk_j^{(k)}}\le(4c_{25}+10)\log d\qquad(j\in\mathcal P_i).
\end{aligned}
\end{equation}
\end{subequations}
Stop also if the norm of either error in \eqref{eq:s2-pool-growth} exceeds
$d^{-1/2}$. At $r=T_0$, all these inequalities follow from
\eqref{eq:s2-pools}, \eqref{eq:s2-checkpoint-score-comparison},
\eqref{eq:s2-pool-cross}, \eqref{eq:s2-linear-bounds},
\eqref{eq:s2-tracking-uniform}, and \eqref{eq:s2-uniform-row-moment},
provided $c_{23}>2c_{11}+4$.

By \eqref{eq:s2-pool-stops},
$|a(\bx_i-\bar\bx)^\top\widetilde\bk_j^{(r)}|>c_{18}\log(n/d)$
can hold only for $j\in\mathcal P$, and $|\mathcal P|=m^{o(1)}$.
Apply \eqref{eq:s2-denom-mom} with $p=1$ and $\bm{z}=\bm{0}$.
\begin{equation}\label{eq:s2-pool-moments}
 \max_i\left(\|\E_{\bxi}\bm{H}_i\|_2+
              |\E_{\bxi}[(a\bx_i+\sigma\bxi)^\top \bm{H}_i]|\right)
 \le d^{-\beta+(\beta-1/2)/200+o(1)}.
\end{equation}
Starting at $T_0$, sum \eqref{eq:exact-mean-recursion} and
\eqref{eq:exact-lambda-recursion} as in \eqref{eq:s2-common-affine}.
Use \eqref{eq:s2-tracking-mean-scalar} for the initial error and
\eqref{eq:s2-pool-moments} for the summands. Then
\eqref{eq:s2-affine-equilibrium} and \eqref{eq:s2-affine-tail} give
\eqref{eq:s2-common-after-T0} up to and including the stopping iterate.

For $j\in\mathcal P_i$, first estimate the $i$-th summand in
\eqref{eq:s2-centered}. Substituting the norm bound from
\eqref{eq:s2-pool-state-stops} into \eqref{eq:s2-tilt} gives
\[
\begin{aligned}
 \exp\!\left(a\bx_i^\top\widetilde\bk_j^{(r)}
              +\tfrac12\sigma^2\|\widetilde\bk_j^{(r)}\|_2^2\right)
 &=e^{a(\bx_i-\bar\bx)^\top\widetilde\bk_j^{(r)}}
      \left[1+O\!\left((\log d)^{c_{23}}s_{T_0}\right)\right],\\
 (\lambda a\bx_i+\bar\bk)^\top\widetilde\bk_j^{(r)}
 &=\lambda a(\bx_i-\bar\bx)^\top\widetilde\bk_j^{(r)}
       +O\!\left((\log d)^{c_{23}}s_{T_0}\right).
\end{aligned}
\]
Subtract \eqref{eq:s2-linear-drift-row} and apply
\eqref{eq:s2-weighted-moments-mean}.
In $\frac{dm}{2\eta\sigma^2}
(\widetilde\bk_j^{(r+1)}-\bm{P}_{r+1:r}\widetilde\bk_j^{(r)})$,
the coefficient of $a(\bx_i-\bar\bx)$ has relative error at most
\begin{equation}\label{eq:s2-radial-small}
\begin{aligned}
 &c_{23}\big[d^{-1/2}+(\log d)^{c_{23}}s_{T_0}
     +e^{-a(\bx_i-\bar\bx)^\top\widetilde\bk_j^{(r)}}
     +d^{-\beta+(\beta-1/2)/200+o(1)}\big]
 \le d^{-c_{21}}+e^{-c_{21}\log(n/d)} .
\end{aligned}
\end{equation}
For $l\in[n]$ with $j\notin\mathcal P_l$, the error condition for
\eqref{eq:s2-pool-growth} and the bounds in \eqref{eq:s2-pool-stops} give
\[
 \|\widetilde\bk_j^{(r)}-\bm{P}_{r:0}\widetilde\bk_j^{(0)}\|_2
 \lesssim\log d/\sqrt d .
\]
Split the sum over $\{l:j\notin\mathcal P_l\}$ into $l\notin I_j$
and $l\in I_j$, with $I_j$ as in \eqref{eq:s2-sparse-data}.
Apply \eqref{eq:s2-nonlinear-sum} and \eqref{eq:s2-row-energy} to obtain
\[
\begin{aligned}
 &\frac{c_{11}}{\sqrt n}\|( (a(\bx_l-\bar\bx)^\top\widetilde\bk_j^{(r)})^2 )_{l\notin I_j}\|_2
   \lesssim d^{-\beta+o(1)}+d^{-1/2-(\beta-1/2)/4+o(1)},\\
 &\frac1n\left\|\sum_{\substack{l\in I_j\\j\notin\mathcal P_l}}
 a(\bx_l-\bar\bx)\big((1+q_{lj})e^{q_{lj}}-1-2q_{lj}\big)\right\|_2\lesssim(\log d)^{c_{23}}\frac{\sqrt d}{n}
 \exp\!\left(\max_{l:\,j\notin\mathcal P_l}(q_{lj})_+\right)
   \quad\text{by }\eqref{eq:s2-sparse-data}.
\end{aligned}
\]
Combining these estimates with \eqref{eq:s2-pool-stops},
\eqref{eq:s2-weighted-moments-mean}, and \eqref{eq:s2-common-after-T0}
bounds the error in
$\frac{dm}{2\eta\sigma^2}
(\widetilde\bk_j^{(r+1)}-\bm{P}_{r+1:r}\widetilde\bk_j^{(r)})$,
apart from the coefficient error in \eqref{eq:s2-radial-small}, by
\begin{equation}\label{eq:s2-bulk-sparse-int}
\begin{aligned}
 &d^{-\beta+(\beta-1/2)/200+o(1)}
   +d^{-1/2-(\beta-1/2)/4+o(1)}+(\log d)^{c_{23}}\frac{\sqrt d}{n}
    \exp\!\left(\tfrac12\log(n/d)-\tfrac12\sqrt{\sqrt{\log d}\log(n/d)}\right)\\
 &=\frac{\tau^2\sqrt{d/n}}{\sqrt d}\,o((\log d)^{-J_0})
 \qquad(J_0>0\text{ fixed}).
\end{aligned}
\end{equation}
Substitute \eqref{eq:s2-radial-small} and
\eqref{eq:s2-bulk-sparse-int} into \eqref{eq:s2-centered}:
\begin{equation}\label{eq:s2-before-hit-step}
\begin{aligned}
 &\frac{dm}{2\eta\sigma^2}
    \bigl(\widetilde\bk_j^{(r+1)}-\bm{P}_{r+1:r}\widetilde\bk_j^{(r)}\bigr)\\
 &=\begin{cases}
 \begin{aligned}
 &\frac{-\lambda^{(r)}}n(1+a(\bx_i-\bar\bx)^\top\widetilde\bk_j^{(r)})
           e^{a(\bx_i-\bar\bx)^\top\widetilde\bk_j^{(r)}}\\
 &\quad\cdot\left[a(\bx_i-\bar\bx)+
      O\!\left(\sqrt d(d^{-c_{21}}+e^{-c_{21}\log(n/d)})\right)\right]
 \end{aligned}&j\in\mathcal P_i,\\
 0&j\notin\mathcal P,
 \end{cases}+\frac{\tau^2\sqrt{d/n}}{\sqrt d}\,o((\log d)^{-J_0})
 \qquad(J_0>0).
\end{aligned}
\end{equation}
For \eqref{eq:s2-row-product}--\eqref{eq:s2-short-linear-scores}, take
$
 T_0\le l\le r,$ $
 \frac{2\eta\sigma^2(r-T_0)}{dm}\le\frac{2c_{23}\sqrt{\log d}}{\tau^2\sqrt{d/n}\log(n/d)}.
$
Equations \eqref{eq:s2-linear-product} and \eqref{eq:s2-affine-tail} give
\[
 \|\bm{P}_{k+1:k}-\Ib_d\|_{\op}
 \lesssim \frac{2\eta\sigma^2}{dm}\tau^2\sqrt{d/n}
 \qquad(k\ge T_0).
\]
For values of $\nu_r-\nu_l$ spaced by $d^{-3}$, apply
\eqref{eq:s2-haar-quadratic} to
\begin{equation}\label{eq:s2-projected-propagator-matrix}
 (\widehat{\bm{\Sigma}}-\bar\bx\bar\bx^\top)^{1/2}
 e^{(\nu_r-\nu_l)\bm{D}}(\widehat{\bm{\Sigma}}-\bar\bx\bar\bx^\top)^{1/2}.
\end{equation}
The matrix in \eqref{eq:s2-projected-propagator-matrix} has
Frobenius norm $O(\sqrt d)$. The bound on $\|\bm{D}\|_{\op}$ extends the
estimate between consecutive values of $\nu_r-\nu_l$.
Use \eqref{eq:s2-affine-factor} with $b=l$ to replace
$e^{(\nu_r-\nu_l)\bm{D}}$ by $\bm{P}_{r:l}$.
The additional failure probability is $d^{-\omega(1)}$.
\begin{equation}\label{eq:s2-row-product}
\begin{aligned}
 \|\bm{P}_{r:l}-\Ib_d\|_{\op}&\lesssim\tau^2\sqrt{d/n}\,\frac{2\eta\sigma^2}{dm}(r-l),\\
 \frac{(\bx_i-\bar\bx)^\top \bm{P}_{r:l}(\bx_i-\bar\bx)}
      {\|\bx_i-\bar\bx\|_2^2}
 &=1+O(\tau^2\sqrt{d/n}\,\frac{2\eta\sigma^2}{dm}(r-l)),\\
 \max_{i'\ne i}
 \frac{|(\bx_{i'}-\bar\bx)^\top \bm{P}_{r:l}(\bx_i-\bar\bx)|}
      {\|\bx_i-\bar\bx\|_2^2}
 &\le(\log d)^{c_{23}}/\sqrt d .
\end{aligned}
\end{equation}
Apply \eqref{eq:s2-affine-factor} with $b=0$ to
$e^{-\nu_r\bm{D}}\bm{P}_{r:0}$:
\begin{equation}\label{eq:s2-linear-projection-increment}
 \frac{\|(\bm{P}_{r:0}-\bm{P}_{l:0})^\top(\bx_i-\bar\bx)\|_2}
      {\|\bm{P}_{l:0}^\top(\bx_i-\bar\bx)\|_2}
 \lesssim \tau^2\sqrt{d/n}\,\frac{2\eta\sigma^2}{dm}(r-l)+O(d^{-J_0}).
\end{equation}
By \eqref{eq:s2-affine-factor} and \eqref{eq:s2-spectral-edge},
\[
 \|\bm{P}_{r:0}^\top\bm{D}(\bx_i-\bar\bx)\|_2
 \lesssim\tau^2\sqrt{d/n}\,\|\bm{P}_{r:0}^\top(\bx_i-\bar\bx)\|_2 .
\]
At the integers in \eqref{eq:s2-selected-integers}, use \eqref{eq:s2-row-variance-linear}
and Gaussian tails with failure probability $2m^{-3}$.
Extend between consecutive integers in \eqref{eq:s2-selected-integers} by
\eqref{eq:s2-linear-mesh} and \eqref{eq:s2-linear-projection-increment}.
\begin{equation}\label{eq:s2-short-linear-scores}
\begin{aligned}
 \max_{i,j}|a(\bx_i-\bar\bx)^\top(\bm{P}_{r:0}-\bm{P}_{T_0:0})\bk_j^{(0)}|
 &\lesssim\sqrt{\log d},\\
 \max_{i,j}|a(\bx_i-\bar\bx)^\top\bm{D}\bm{P}_{r:0}\bk_j^{(0)}|
 &\lesssim\tau^2\sqrt{d/n}\log(n/d).
\end{aligned}
\end{equation}
The additional failure probability is $d^{-\omega(1)}$.
For each $r$ strictly before the stopping iterate,
\eqref{eq:s2-centered} gives
\begin{equation}\label{eq:s2-short-score-step}
 \max_{i,j}|a(\bx_i-\bar\bx)^\top(\widetilde\bk_j^{(r+1)}-\widetilde\bk_j^{(r)})|
 \le \frac{2\eta\sigma^2}{dm}d^{c_{25}+c_{19}} .
\end{equation}
By \eqref{eq:s2-pool-state-stops}, one update increases the sum in
\eqref{eq:s2-pool-force-stop} by at most $m^{-1+o(1)}$.
Multiply \eqref{eq:s2-before-hit-step} at $k$ by
$2\eta\sigma^2\bm{P}_{r:k+1}/(dm)$ and sum over $T_0\le k<r$.
The total error is
\[
 \frac{\sqrt{\log d}}{\sqrt d\log(n/d)}\,o(1)
 +O\!\left((d^{-c_{21}}+e^{-c_{21}\log(n/d)})\frac{\log d}{\sqrt d}\right)
 =o(d^{-1/2}).
\]
Adding the initial error from \eqref{eq:s2-tracking-uniform} at
$T_0$ proves \eqref{eq:s2-pool-growth}, including at the stopping iterate.

To bound $m^{-1}\sum_g(a(\bx_i-\bar\bx)^\top\widetilde\bk_g^{(r)})^2$,
fix $j\ne l$ and set $I=[m]\setminus(\mathcal P\cup\{j,l\})$.
Conditional on the samples and $(\bk_g^{(0)})_{g\ne j,l}$,
$I$ is fixed by \eqref{eq:s2-pools}.
For $(\widetilde\bk_{g,I}^{(r)})_{g\in I}$ after $T_0$, increase the upper
and decrease the lower bound for $j\notin\mathcal P$ in
\eqref{eq:s2-pool-state-stops} by $1$, and impose
\[
\begin{aligned}
 \max_{g\in I}\|\widetilde\bk_{g,I}^{(r)}\|_2
 &\le 2(\log d)^{c_{23}}s_{T_0},\qquad
 |\lambda_I^{(r)}|+\|\bar\bk_I^{(r)}\|_2\le 2c_{18},\\
 \max_i\frac1{|I|}\sum_{g\in I}
 \big(a(\bx_i-\bar\bx)^\top\widetilde\bk_{g,I}^{(r)}\big)^2
 &\le 2d^{(\beta-1/2)/200}(\log d)^{c_{23}}s_{T_0}^2 .
\end{aligned}
\]
Integrate \eqref{eq:s2-diag}, \eqref{eq:s2-cross}, and
\eqref{eq:s2-scalar-derivative} while the scores for $g\in I$ and
$p\in\{j,l\}$ have absolute value $O(\log(n/d))$.
Using \eqref{eq:s2-deletion-field}, continue the comparisons in
\eqref{eq:s2-retained-prefix} and \eqref{eq:s2-copy-prefix} past $T_0$.
For $j,l\notin\mathcal P$, this gives
\begin{equation}\label{eq:s2-deleted-comparison-after-T0}
\begin{aligned}
 &\max_{g\in I}\|\widetilde\bk_{g,I}^{(r)}-\widetilde\bk_g^{(r)}\|_2
 +\|\bar\bk_I^{(r)}-\bar\bk^{(r)}\|_2+|\lambda_I^{(r)}-\lambda^{(r)}|\\
 &\qquad+\max_{p\in\{j,l\}}\|\widetilde\bk_{p,I}^{(r)}-\widetilde\bk_p^{(r)}\|_2
 \le m^{-1+o(1)}\exp\!\big(d^{o(1)}\tfrac{2\eta\sigma^2}{dm}(r-T_0)\big)=m^{-1+o(1)} .
\end{aligned}
\end{equation}
Equation \eqref{eq:s2-deleted-comparison-after-T0} holds at $T_0$
by \eqref{eq:s2-retained-prefix} and \eqref{eq:s2-copy-prefix}.
By \eqref{eq:s2-data} and \eqref{eq:s2-scale-floor}, its errors are smaller
than the added margins at every step. Thus the stated bounds on
$(\widetilde\bk_{g,I}^{(r)})_{g\in I\cup\{j,l\}}$,
$\bar\bk_I^{(r)}$, and $\lambda_I^{(r)}$ hold through the stopping iterate.

To apply Gaussian concentration, extend the update by projection onto
the domain in \eqref{eq:s2-test-domain}, using the bounds just specified
for $r>T_0$. Replace the update by $\bm{P}_{r+1:r}\widetilde\bk_{p,I}^{(r)}$
if $m-|I|>\sqrt m$, if
$\|\bar\bk_I^{(0)}\|>(c_3+2)\omega_0/\sqrt m$,
or once the bounds defining the restricted system fail.
For $I=\varnothing$, set the value at $r$ to $\bm{P}_{r:0}\bk_p^{(0)}$.
While \eqref{eq:s2-two-label-update} is used, sum as in
\eqref{eq:s2-common-affine}, with the step size for $\bar\bk_I$, to obtain
\[
 \|\bar\bk_I-\bar\bk_*\|_2+d|\lambda_I-\lambda_*|
 \lesssim d^{-\beta+(\beta-1/2)/200+o(1)}+(m-|I|)/m+\omega_0/\sqrt m .
\]
The enlarged upper bound on
$a(\bx_i-\bar\bx)^\top\widetilde\bk_{p,I}^{(r)}$
is below $\tfrac12\log(n/d)-c_{17}\sqrt{\log d}$.
By \eqref{eq:s2-diag-average}, the increment
$\widetilde\bk_{p,I}^{(r+1)}-\bm{P}_{r+1:r}\widetilde\bk_{p,I}^{(r)}$,
as a function of the current input $\widetilde\bk_{p,I}^{(r)}$,
has Lipschitz constant at most
\[
 \frac{2\eta\sigma^2}{dm}\tau^2\sqrt{d/n}\,o((\log d)^{-J_0}).
\]
Apply \eqref{eq:s2-propagator-extended} in
\eqref{eq:s2-propagator-sum}. Conditional on the samples and
$(\bk_g^{(0)})_{g\ne j,l}$, the extended update satisfies
\eqref{eq:s2-variance-squares}.
Since $|\mathcal P|=m^{o(1)}$, the score bounds up to and including
the stopping iterate imply
\[
\begin{aligned}
\frac1m\sum_{g\in\mathcal P}
 \big(a(\bx_i-\bar\bx)^\top\widetilde\bk_g^{(r)}\big)^2
 &\lesssim \frac{|\mathcal P|}{m}(\log d)^2=m^{-1+o(1)},\\
\left|\frac1{|\mathcal P^c|}\sum_{g\in\mathcal P^c}
          a(\bx_i-\bar\bx)^\top\widetilde\bk_g^{(r)}\right|
 &\lesssim\frac{|\mathcal P|}{|\mathcal P^c|}\log d=m^{-1+o(1)}.
\end{aligned}
\]
By \eqref{eq:s2-pair-variance} and
\eqref{eq:s2-deleted-comparison-after-T0},
\[
 \frac1m\sum_g(a(\bx_i-\bar\bx)^\top\widetilde\bk_g^{(r)})^2
 \le \frac{1}{|\mathcal P^c|^2}\sum_{j,l\notin\mathcal P}
 \big[a(\bx_i-\bar\bx)^\top(\widetilde\bk_{j,I}^{(r)}
                              -\widetilde\bk_{l,I}^{(r)})\big]^2
 +m^{-1+o(1)} ,
\]
Set the summands with $j=l$ to zero. Apply Jensen's inequality with
$|\mathcal P^c|^{-2}\le4/m^2$ and then drop the indicators
$\mathbf1_{\{j,l\notin\mathcal P\}}$ in \eqref{eq:s2-variance-squares}.
This proves \eqref{eq:s2-variance-probability} on the stopped interval
with prefactor $8+o(1)$.
For $g\notin\mathcal P$, the increments are bounded by
$(2\eta\sigma^2/(dm))d^{c_{19}}$.
Extend from the integers in \eqref{eq:s2-selected-integers} to all
intervening iterates as in the proof of \eqref{eq:s2-uniform-row-moment}.
Since $s_r=(1+o(1))s_{T_0}$,
\[
 \max_i m^{-1}\sum_g(a(\bx_i-\bar\bx)^\top\widetilde\bk_g^{(r)})^2
 \lesssim(\log d)^{2c_{11}+3}s_{T_0}^2
\]
for every $r$ up to and including the stopping iterate,
except with probability $d^{-\omega(1)}$.

Multiply \eqref{eq:s2-pool-growth} by $a(\bx_i-\bar\bx)^\top$.
Equations \eqref{eq:s2-row-product} and \eqref{eq:s2-short-linear-scores}
then bound the sum in \eqref{eq:s2-pool-force-stop} by
\begin{equation}\label{eq:s2-row-increments}
 2\left(a(\bx_i-\bar\bx)^\top\widetilde\bk_j^{(r)}
          +c_{23}\log(n/d)+o(1)\right).
\end{equation}
At the stopping iterate, \eqref{eq:s2-short-score-step} gives
$a(\bx_i-\bar\bx)^\top\widetilde\bk_j^{(r)}
\le c_{25}\log d+m^{-1+o(1)}$.
Thus \eqref{eq:s2-row-increments} is strictly below
$(4c_{25}+10)\log d$, as required in \eqref{eq:s2-pool-force-stop}.
Equations \eqref{eq:s2-row-increments} and \eqref{eq:s2-row-product} also give
\begin{equation}\label{eq:s2-first-hit-displacements}
\begin{aligned}
 \|\widetilde\bk_j^{(r)}-\bm{P}_{r:0}\widetilde\bk_j^{(0)}\|_2
 &\lesssim\log d/\sqrt d=o(s_{T_0}),\\
 \max_{l\ne i}|a(\bx_l-\bar\bx)^\top
   (\widetilde\bk_j^{(r)}-\bm{P}_{r:0}\widetilde\bk_j^{(0)})|
 &\le (\log d)^{c_{23}+O(1)}/\sqrt d+o(1)=o(1)
 \qquad(j\in\mathcal P_i).
\end{aligned}
\end{equation}
The sum in \eqref{eq:s2-pool-force-stop} is nonnegative.
Combine this fact and \eqref{eq:s2-first-hit-displacements} with
\eqref{eq:s2-pools}, \eqref{eq:s2-pool-cross},
\eqref{eq:s2-initial-centering}, and \eqref{eq:s2-short-linear-scores}:
\begin{equation}\label{eq:s2-first-hit-score-bounds}
\begin{aligned}
 a(\bx_i-\bar\bx)^\top\widetilde\bk_j^{(r)}&\ge \tfrac12\log(n/d)-o(\log(n/d)) &&(j\in\mathcal P_i),\\
 |a(\bx_l-\bar\bx)^\top\widetilde\bk_j^{(r)}|&\le c_{23}\log(n/d)
 \left(\frac{\sqrt{\log d}}{\log(n/d)}\right)^{1/6}
 +O(\sqrt{\log d}) &&(j\in\mathcal P_i,\ l\ne i),\\
 a(\bx_l-\bar\bx)^\top\widetilde\bk_j^{(r)}&\le\tfrac12\log(n/d)-\sqrt{\sqrt{\log d}\log(n/d)}
 +O(\sqrt{\log d}) &&(j\notin\mathcal P).
\end{aligned}
\end{equation}
For $j\notin\mathcal P$, the lower bound on
$a(\bx_l-\bar\bx)^\top\widetilde\bk_j^{(r)}$ follows from
\eqref{eq:s2-linear-bounds} at $T_0$ and
\eqref{eq:s2-short-linear-scores}.
Since \eqref{eq:s2-row-product} gives
$\|\bm{P}_{r:T_0}\|_{\op}=1+o(1)$, \eqref{eq:s2-first-hit-displacements}
also improves the norm bound in \eqref{eq:s2-pool-state-stops}.
The bounds in \eqref{eq:s2-pool-stops} are therefore strict at the stopping iterate.

We next bound
$a(\bx_i-\bar\bx)^\top(\widetilde\bk_j^{(r+1)}-\widetilde\bk_j^{(r)})$
for $j\in\mathcal P_i$.
For $r\ge T_0$, \eqref{eq:s2-affine-tail} gives
\[
 \frac{dm}{2\eta\sigma^2}(\bm{P}_{r+1:r}-\Ib_d)
   =-2a^2\lambda_*^{(r)}\bm{D}+O(d^{-J_0})
\]
where the error is measured in operator norm.
Apply \eqref{eq:s2-short-linear-scores}, \eqref{eq:conc-kmean} and
\eqref{eq:s2-row-increments} in \eqref{eq:s2-pool-growth}.
\[
 |a(\bx_i-\bar\bx)^\top \bm{D}\widetilde\bk_j^{(r)}|
 \lesssim \tau^2\sqrt{d/n}\,[\log(n/d)+a(\bx_i-\bar\bx)^\top\widetilde\bk_j^{(r)}]
 \qquad(j\in\mathcal P_i).
\]
Multiply \eqref{eq:s2-before-hit-step} by $a(\bx_i-\bar\bx)^\top$
and add $\frac{dm}{2\eta\sigma^2}a(\bx_i-\bar\bx)^\top
(\bm{P}_{r+1:r}-\Ib_d)\widetilde\bk_j^{(r)}$.
For $j\in\mathcal P_i$, this gives
\begin{equation}\label{eq:s2-speed}
\begin{aligned}
 &\frac{mn}{2\eta\sigma^2}
   \frac{a(\bx_i-\bar\bx)^\top(\widetilde\bk_j^{(r+1)}-\widetilde\bk_j^{(r)})}
        {(1+a(\bx_i-\bar\bx)^\top\widetilde\bk_j^{(r)})e^{a(\bx_i-\bar\bx)^\top\widetilde\bk_j^{(r)}}}\\
 &\quad=\frac{(-\lambda^{(r)})a^2\|\bx_i-\bar\bx\|_2^2}{d}
  +O\!\left(\tau^2\sqrt{n/d}\,e^{-a(\bx_i-\bar\bx)^\top\widetilde\bk_j^{(r)}}
             +d^{-c_{21}}+e^{-c_{21}\log(n/d)}\right).
\end{aligned}
\end{equation}
For large $c_{28}$, the ratio in \eqref{eq:s2-speed} lies in $[c_{21},c_{23}]$
whenever $\tfrac12\log(n/d)+c_{28}\le a(\bx_i-\bar\bx)^\top\widetilde\bk_j^{(r)}\le c_{25}\log d$.

To reach the lower endpoint
$\tfrac12\log(n/d)+c_{28}$ of \eqref{eq:s2-speed}, first use the growth
of the conditional variances in \eqref{eq:s2-linear-profile}.
Define $v(t)^2$ by linearly interpolating the quantity in
\eqref{eq:s2-linear-profile} at $t=2\eta\sigma^2r/(dm)$, and take $v(t)\ge0$.
Choose an orthonormal basis with $\bm{D}\bm{e}_k=\lambda_k(\bm{D})\bm{e}_k$.
For $r,r+1$ in the range of \eqref{eq:s2-row-product} and $\nu_r\le\nu\le\nu_{r+1}$,
\eqref{eq:s2-spectral-edge} and \eqref{eq:s2-affine-factor} give
\[
\frac{\sum_{\lambda_k(\bm{D})<c_{21}\tau^2\sqrt{d/n}}
  \lambda_k(\widehat{\bm{\Sigma}}-\bar\bx\bar\bx^\top)
       \|\bm{P}_{r:0}^\top \bm{e}_k\|_2^2 e^{2(\nu-\nu_r)\lambda_k(\bm{D})}}
 {\tr(\bm{P}_{r:0}^\top(\widehat{\bm{\Sigma}}-\bar\bx\bar\bx^\top)e^{2(\nu-\nu_r)\bm{D}}\bm{P}_{r:0})}
 \lesssim(\log d)^{3/2}e^{-2c_{21}\nu\tau^2\sqrt{d/n}}=o(1).
\]
Since $\nu_r\tau^2\sqrt{d/n}\asymp\log d$, the eigenvalues
$\lambda_k(\bm{D})<c_{21}\tau^2\sqrt{d/n}$ contribute $o(1)$ of the trace.
Thus, with $e^{-\nu_r\bm{D}}\bm{P}_{r:0}$ fixed,
$\frac{d}{d\nu}\log\operatorname{tr}
(\bm{P}_{r:0}^\top(\widehat{\bm{\Sigma}}-\bar\bx\bar\bx^\top)e^{2(\nu-\nu_r)\bm{D}}\bm{P}_{r:0})
\asymp\tau^2\sqrt{d/n}$.
Equations \eqref{eq:s2-affine-product-step} and
\eqref{eq:s2-affine-clock} give
\begin{equation}\label{eq:s2-linear-parameter-increments}
 \frac{dm}{2\eta\sigma^2}(\nu_{r+1}-\nu_r)=-2a^2\lambda_*^{(r)}\asymp1,
 \qquad
 \frac{dm}{2\eta\sigma^2}\|e^{-\nu_{r+1}\bm{D}}\bm{P}_{r+1:0}-e^{-\nu_r\bm{D}}\bm{P}_{r:0}\|_{\op}=O(d^{-J_0}).
\end{equation}
By \eqref{eq:s2-affine-factor}, $\|\bm{P}_{r:0}^{-1}e^{\nu_r\bm{D}}\|_{\op}=O(1)$.
Hence the $e^{-\nu_{r+1}\bm{D}}\bm{P}_{r+1:0}-e^{-\nu_r\bm{D}}\bm{P}_{r:0}$ estimate in \eqref{eq:s2-linear-parameter-increments}
changes the trace by relative error
$O((2\eta\sigma^2/(dm))d^{-J_0})$ per step.
Using the $\nu_{r+1}-\nu_r$ estimate in the same equation and
$v(t)\asymp\log(n/d)$ gives
\begin{equation}\label{eq:s2-linear-speed}
\dot v(t)\asymp\tau^2\sqrt{d/n}\log(n/d)
 \qquad\left(\frac{2\eta\sigma^2r}{dm}<t<\frac{2\eta\sigma^2(r+1)}{dm}\right).
\end{equation}
Let $r_J$ be the first integer $r\ge T_0$ with
$v(2\eta\sigma^2r/(dm))\ge\tfrac12\log(n/d)-(\log\log d)^2$.
By \eqref{eq:s2-checkpoint-overshoot} and \eqref{eq:s2-linear-speed}, for large $c_{23}$,
\[
\begin{aligned}
 \frac{2\eta\sigma^2}{dm}(r_J-T_0)
 &\le\frac{c_{23}\sqrt{\log d}}{4\tau^2\sqrt{d/n}\log(n/d)},\\
 0\le v\!\left(\frac{2\eta\sigma^2r_J}{dm}\right)
          -\tfrac12\log(n/d)+(\log\log d)^2
 &\lesssim \frac{2\eta\sigma^2}{dm}\tau^2\sqrt{d/n}\log(n/d)=o(1).
\end{aligned}
\]
Stop temporarily if
$\max_{i,j\in\mathcal P_i}|a(\bx_i-\bar\bx)^\top
(\widetilde\bk_j^{(r)}-\bm{P}_{r:0}\widetilde\bk_j^{(0)})|>1$.
Multiply \eqref{eq:s2-pool-growth} by $a(\bx_i-\bar\bx)^\top$
and apply \eqref{eq:s2-row-product} and \eqref{eq:s2-linear-maxima}.
For $T_0\le r\le r_J$, this gives
\[
\begin{aligned}
 &\max_{\substack{i\in[n]\\j\in\mathcal P_i}}
 \big|a(\bx_i-\bar\bx)^\top
       (\widetilde\bk_j^{(r)}-\bm{P}_{r:0}\widetilde\bk_j^{(0)})\big|\lesssim\sqrt{\log d}\,e^{-(\log\log d)^2}+o(1)=o(1).
\end{aligned}
\]
Consequently, $T_*^\circ>r_J$.
For each $i\in[n]$, choose $j_i$ attaining one of the two largest values
of $a(\bx_i-\bar\bx)^\top \bm{P}_{r_J:0}\bk_j^{(0)}$ over $j\in[m]$.
Equations \eqref{eq:s2-linear-maxima} and
\eqref{eq:s2-short-linear-scores} give
\[
 a(\bx_i-\bar\bx)^\top \bm{P}_{T_0:0}\bk_{j_i}^{(0)}
 \ge \tfrac12\log(n/d)-(\log\log d)^2-O(\sqrt{\log d}),
 \qquad j_i\in\mathcal P_i .
\]
Condition on the samples and
$(a(\bx_i-\bar\bx)^\top \bm{P}_{r_J:0}\bk_j^{(0)})_{j\in[m]}$.
For 
\[
t-2\eta\sigma^2r_J/(dm)
=O((\log\log d)^2/(\tau^2\sqrt{d/n}\log(n/d))),
\]

\eqref{eq:s2-linear-projection-increment} and
\eqref{eq:s2-row-variance-linear} give
\[
\begin{aligned}
 \angle\big(\bm{P}_{dm\,t/(2\eta\sigma^2):0}^\top(\bx_i-\bar\bx),
             \bm{P}_{r_J:0}^\top(\bx_i-\bar\bx)\big)
 &=O((\log\log d)^2/\log(n/d)),\\
 \frac{\omega_0\sqrt{2\log m}}{\sqrt d}
 \|\bm{P}_{dm\,t/(2\eta\sigma^2):0}^\top a(\bx_i-\bar\bx)\|_2&=v(t)+o(1).
\end{aligned}
\]
By Gaussian regression, the conditional mean of
$a(\bx_i-\bar\bx)^\top \bm{P}_{dm\,t/(2\eta\sigma^2):0}\bk_{j_i}^{(0)}$ is
\[
\frac{(\bx_i-\bar\bx)^\top \bm{P}_{dm\,t/(2\eta\sigma^2):0}
\bm{P}_{r_J:0}^{\top}(\bx_i-\bar\bx)}
{\|\bm{P}_{r_J:0}^{\top}(\bx_i-\bar\bx)\|_2^2}
a(\bx_i-\bar\bx)^\top \bm{P}_{r_J:0}\bk_{j_i}^{(0)}.
\]
The conditional standard deviation is
$O((\log\log d)^2/\sqrt{\log m})$.
Apply Gaussian tails at $\log d$ standard deviations at
$t=2\eta\sigma^2r/(dm)$ for the integers in
\eqref{eq:s2-selected-integers}; use
\eqref{eq:s2-linear-projection-increment} between these times and
\eqref{eq:s2-initial-centering} to subtract the initial mean:
\begin{equation}\label{eq:s2-entry-linear-comparison}
 \max_i\left|a(\bx_i-\bar\bx)^\top \bm{P}_{dm\,t/(2\eta\sigma^2):0}
       \widetilde\bk_{j_i}^{(0)}-v(t)\right|
 \lesssim \frac{(\log\log d)^4}{\log(n/d)}
          +\frac{(\log\log d)^2\log d}{\sqrt{\log m}}+o(1)=o(1).
\end{equation}

We compare $a(\bx_i-\bar\bx)^\top\widetilde\bk_j(t)$ from above
for every $j\in\mathcal P_i$, and from below for $j=j_i$, with the
solution of
\begin{equation}\label{eq:s2-entry-equation}
 z(t)=v(t)+(-\lambda_\infty)a^2\tau^2\frac dn
    \int_{2\eta\sigma^2r_J/(dm)}^t(1+z(s))e^{z(s)}\,ds .
\end{equation}
Until either one-sided difference just specified exceeds $1$, or
$z(t)=\tfrac12\log(n/d)+c_{28}+2$, \eqref{eq:s2-entry-equation} gives
\[
 \frac dn\int_{2\eta\sigma^2r_J/(dm)}^t
 \max_{\substack{i\in[n]\\j\in\mathcal P_i}}
 (1+a(\bx_i-\bar\bx)^\top\widetilde\bk_j(s))
     e^{a(\bx_i-\bar\bx)^\top\widetilde\bk_j(s)}\,ds
 \lesssim z(t)-v(t)=O((\log\log d)^2).
\]
Use \eqref{eq:conc-centered-trace}, \eqref{eq:conc-centered-cov} and the proof of
\eqref{eq:s2-haar-quadratic} with $\bm{M}=\widehat{\bm{\Sigma}}-\bar\bx\bar\bx^\top$
and exponent $(\log d)^2$ to obtain
\[
 \max_i\left|\frac{\|\bx_i-\bar\bx\|_2^2}{\tau^2d}-1\right|
 =O(\log d/\sqrt d).
\]
By \eqref{eq:s2-row-product}, for $T_0\le k<r_J\le r$,
\[
 \frac{(\bx_i-\bar\bx)^\top\bm{P}_{r:k+1}(\bx_i-\bar\bx)}
      {(\bx_i-\bar\bx)^\top\bm{P}_{r_J:k+1}(\bx_i-\bar\bx)}=1+o(1).
\]
Multiply \eqref{eq:s2-pool-growth} by $a(\bx_i-\bar\bx)^\top$ for $j\in\mathcal P_i$.
The terms with $k<r_J$ are positive and sum to $o(1)$ at $r_J$, hence also at $r$.
For $r_J\le k<r$, replace
$(-\lambda^{(k)})a^2(\bx_i-\bar\bx)^\top
\bm{P}_{r:k+1}(\bx_i-\bar\bx)/n$
by $(-\lambda_\infty)a^2\tau^2d/n$.
The bound on $\|\bx_i-\bar\bx\|_2^2$, together with
\eqref{eq:s2-row-product} and \eqref{eq:s2-common-after-T0}, bounds the
resulting integrated error by
\[
 O\!\left((\log\log d)^2\left[
  \tau^2\sqrt{d/n}\big(t-2\eta\sigma^2r_J/(dm)\big)+\frac{\log d}{\sqrt d}
       +d^{-\beta+(\beta-1/2)/200+o(1)}\right]\right)=o(1).
\]
By \eqref{eq:s2-short-score-step}, replacing the discrete sum in
\eqref{eq:s2-pool-growth} by the integral costs $m^{-1+o(1)}$.
Multiply \eqref{eq:s2-pool-growth} by $a(\bx_i-\bar\bx)^\top$ and subtract
\eqref{eq:s2-entry-equation}. Use \eqref{eq:s2-linear-maxima} for
$j\in\mathcal P_i$ and \eqref{eq:s2-entry-linear-comparison} for $j=j_i$:
\begin{equation}\label{eq:s2-entry-comparison-errors}
\begin{aligned}
 &\big[\pm(a(\bx_i-\bar\bx)^\top\widetilde\bk_j(t)-z(t))\big]_+\\
 &\quad\le o(1)+\frac{c_{23}d}{n}\int_{2\eta\sigma^2r_J/(dm)}^t
      (2+z(s))e^{z(s)}
      \big[\pm(a(\bx_i-\bar\bx)^\top\widetilde\bk_j(s)-z(s))\big]_+\,ds .
\end{aligned}
\end{equation}
The plus sign holds for all $j\in\mathcal P_i$ and the minus sign for
$j=j_i$. By \eqref{eq:s2-linear-speed} and \eqref{eq:s2-entry-equation},
\[
\begin{aligned}
 \dot z(t)&\gtrsim\tau^2\sqrt{d/n}\log(n/d)
           \left(1+e^{z(t)-\frac12\log(n/d)}\right),\\
 \frac dn\int_{2\eta\sigma^2r_J/(dm)}^t(2+z(s))e^{z(s)}\,ds
 &\lesssim\int_{-(\log\log d)^2}^{c_{28}+2}\frac{e^w}{1+e^w}\,dw=O(1).
\end{aligned}
\]
Apply Gronwall's inequality to \eqref{eq:s2-entry-comparison-errors}.
The positive part of
$a(\bx_i-\bar\bx)^\top\widetilde\bk_j(t)-z(t)$ is $o(1)$ for every
$j\in\mathcal P_i$, and that of
$z(t)-a(\bx_i-\bar\bx)^\top\widetilde\bk_{j_i}(t)$ is $o(1)$.
Hence no score reaches $c_{25}\log d$ while
$z(t)\le\tfrac12\log(n/d)+c_{28}+2$.
The time for $z$ to reach this value is
\[
 O\!\left(\frac{(\log\log d)^2}{\tau^2\sqrt{d/n}\log(n/d)}\right)
 =o\!\left(\frac{\sqrt{\log d}}{\tau^2\sqrt{d/n}\log(n/d)}\right),
\]
which is shorter than the time allowed by the stopping condition.
For
\[
 q\in\{\tfrac12\log(n/d)+c_{28},\tfrac12\log(n/d)+c_{28}+1\},
\]
\eqref{eq:s2-entry-comparison-errors} bounds the first time when
$\max_{j\in\mathcal P_i}a(\bx_i-\bar\bx)^\top\widetilde\bk_j(t)\ge q$
between $z^{-1}(q-o(1))$ and $z^{-1}(q+o(1))$.
On 
\[
\tfrac12\log(n/d)+c_{28}\le z\le\tfrac12\log(n/d)+c_{28}+1,
\]

$\dot z\asymp\tau^2\sqrt{d/n}\log(n/d)$; therefore
\begin{equation}\label{eq:s2-entry-times}
\begin{aligned}
 &\max_{i\in[n]}
 \left|\inf\left\{t\ge\frac{2\eta\sigma^2T_0}{dm}:
       \max_{j\in\mathcal P_i}a(\bx_i-\bar\bx)^\top\widetilde\bk_j(t)\ge q
        \right\}-z^{-1}(q)\right|=o\!\left((\tau^2\sqrt{d/n}\log(n/d))^{-1}\right).
\end{aligned}
\end{equation}
By \eqref{eq:s2-entry-times}, all $n$ maxima
$\max_{j\in\mathcal P_i}a(\bx_i-\bar\bx)^\top\widetilde\bk_j(t)$,
$i\in[n]$, reach $\tfrac12\log(n/d)+c_{28}$ before any of them reaches
$\tfrac12\log(n/d)+c_{28}+1$.
The time gap is $\gtrsim(\tau^2\sqrt{d/n}\log(n/d))^{-1}$.

Let $t$ be a first time when
$\max_{j\in\mathcal P_i}a(\bx_i-\bar\bx)^\top\widetilde\bk_j(t)
=\tfrac12\log(n/d)+c_{28}+1$, and choose a maximizing $j$.
At $r=\lceil dm\,t/(2\eta\sigma^2)\rceil$,
\eqref{eq:s2-short-score-step} gives
$a(\bx_i-\bar\bx)^\top\widetilde\bk_j^{(r)}
\ge\tfrac12\log(n/d)+c_{28}$.
For this fixed $j$, \eqref{eq:s2-speed} gives at every subsequent
iteration before stopping
\[
 \int_{a(\bx_i-\bar\bx)^\top\widetilde\bk_j^{(r)}}^{a(\bx_i-\bar\bx)^\top\widetilde\bk_j^{(r+1)}}
     \frac{e^{-u}}{1+u}\,du
 \gtrsim\frac{2\eta\sigma^2}{dm}\frac dn .
\]
Sum these inequalities up to the stopping iterate.
The remaining time in the variable
\[
 t=2\eta\sigma^2r/(dm)
\]
is at most
\[
 \frac nd\int_{\frac12\log(n/d)+c_{28}}^\infty\frac{e^{-u}}{1+u}\,du
 \,\cdot O(1)
 =O\!\left(\frac{1}{\sqrt{d/n}\log(n/d)}\right).
\]
The stopping iterate must therefore be $T_*^\circ$, proving
\eqref{eq:s2-first-crossing-time}.
Since $T_*^\circ=\lceil r_*\rceil$, \eqref{eq:s2-short-score-step} gives
\[
 0\le \max_{i}\max_{j\in\mathcal P_i}
      a(\bx_i-\bar\bx)^\top\widetilde\bk_j^{(T_*^\circ)}-c_{25}\log d
 \le(2\eta\sigma^2/(dm))d^{c_{25}+c_{19}}.
\]
Including the failure probabilities from Lemma~\ref{lem:s2-tracking}
and the estimates above, the total is at most
\[
 2c_1(e^{-c_2d}+d^{-2})+d^{-4}+d^{-\omega(1)}
 \le (2c_1+1)(e^{-c_2d}+d^{-2}).
\]
\end{proof}

\begin{lemma}\label{lem:s2-synchronized-scores}
Under Assumption~\ref{assumption:memorization}, for all sufficiently large
$d$, with probability at least $1-(2c_1+1)(e^{-c_2d}+d^{-2})$ over the samples
and initialization, at $T_*^\circ$ from \eqref{eq:s2-high-hit-times},
\begin{equation}\label{eq:s2-deficit}
\min_{i\in[n]}\max_{j\in\mathcal P_i}
a(\bx_i-\bar\bx)^\top\widetilde\bk_j^{(T_*^\circ)}
 \ge \left(\frac{\beta}{2}-\frac{2(\beta-1/2)}{200}\right)\log d
 -m^{-1+o(1)}.
\end{equation}
\end{lemma}
\begin{proof}
Conditional on $(\bar\bx,\widehat{\bm{\Sigma}}-\bar\bx\bar\bx^\top)$,
let $\bm{G}_{\rm frame}$ have $d$ independent standard Gaussian columns
in $\mathbf1^\perp\subset\mathbb R^n$.
Let $\bm{G}$ collect its Gaussian coordinates and the independent vectors
$(\sqrt d/\omega_0)\bk_j^{(0)}$, $j\in[m]$.
Write
\[
 [\bx_i-\bar\bx]_{i\in[n]}=\sqrt n\,(\widehat{\bm{\Sigma}}-\bar\bx\bar\bx^\top)^{1/2}\bm{V}^\top,
\]
where $\bm{V}=\bm{G}_{\rm frame}(\bm{G}_{\rm frame}^\top \bm{G}_{\rm frame})^{-1/2}$.
Differentiate $\bm{G}_{\rm frame}=\bm{V}(\bm{V}^\top \bm{G}_{\rm frame})$ and
$\bm{V}^\top \bm{V}=\Ib_d$.
If $s_{\min}(\bm{G}_{\rm frame})\ge\sqrt n/2$, then
\begin{equation}\label{eq:s2-polar-derivative}
\begin{aligned}
(\Ib_n-\bm{V}\bm{V}^\top)\dot{\bm{V}}
 &= (\Ib_n-\bm{V}\bm{V}^\top)\dot{\bm{G}}_{\rm frame}(\bm{V}^\top \bm{G}_{\rm frame})^{-1},\\
(\bm{V}^\top \bm{G}_{\rm frame})(\bm{V}^\top\dot{\bm{V}})+(\bm{V}^\top\dot{\bm{V}})(\bm{V}^\top \bm{G}_{\rm frame})
 &= \bm{V}^\top\dot{\bm{G}}_{\rm frame}-\dot{\bm{G}}_{\rm frame}^\top \bm{V},\\
\|\dot{\bm{V}}\|_F&\le c_{30}n^{-1/2}\|\dot{\bm{G}}_{\rm frame}\|_F,\qquad
\|[\dot{\bx}_i]_{i\in[n]}\|_F\le c_{30}\|\dot{\bm{G}}_{\rm frame}\|_F.
\end{aligned}
\end{equation}
Holding $(\bk_j)_{j\in[m]}$ and $\lambda$ fixed, differentiate
with respect to $\bx_i$ in direction $\dot\bx_i$.
Equation \eqref{eq:s2-gaussian-deriv} gives
\begin{equation}\label{eq:s2-data-attention-deriv}
\begin{aligned}
\dot\alpha_j(a\bx_i+\sigma\bxi)
 &=a\alpha_j(a\bx_i+\sigma\bxi)(\widetilde\bk_j-\bm{H}_i)^\top\dot\bx_i,\\
\dot{\bm{H}}_i
 &=a\sum_l\alpha_l(a\bx_i+\sigma\bxi)
   (\widetilde\bk_l-\bm{H}_i)(\widetilde\bk_l-\bm{H}_i)^\top\dot\bx_i .
\end{aligned}
\end{equation}
For $r<T_0$, use \eqref{eq:s2-initial-stops}. In \eqref{eq:s2-nonlinear-sum},
$(1+q)e^q-1-2q=O(|q|(1+|q|)e^{q_+})$.
\[
\begin{aligned}
&n^{-1/2}\|((1+a(\bx_i-\bar\bx)^\top \widetilde\bk_j)e^{a(\bx_i-\bar\bx)^\top \widetilde\bk_j}-1-2a(\bx_i-\bar\bx)^\top \widetilde\bk_j)_i\|_2 \le e^{{c_{30}}{\log(n/d)}}(\log d)^{c_{30}} {s_{r}},
\\
&\|(\bigl(a(\bx_i-\bar\bx)^\top \widetilde\bk_j\bigr)^{\cdot})_i\|_2 \le a\|\widetilde\bk_{j}\|\,\|[\dot{\bx}_i]_{i\in[n]}\|_F,
\\
&\|e^{\sigma\bxi^\top \bm{z}} (a\bx_i+\sigma\bxi)^\top\dot{\bm{H}}_i\|_p
 \le e^{c_{30}\log(n/d)}(\log d)^{c_{30}+c_{23}+1}s_r\|\dot\bx_i\|_2\left[
   \left(\frac1m\sum_g (a(\bx_i-\bar\bx)^\top \widetilde\bk_g)^2\right)^{1/2}
       +(\log d)^{c_{23}+1}s_r\right],
\\
&\|\bm{z}\| \le {c_{30}} (\log d)^{c_{23}+1}s_r .
\end{aligned}
\]
The estimate for $\dot{\bm{H}}_i$ follows from
\eqref{eq:s2-tilted-moments}.
Since $\bar\bx$ and $\widehat{\bm{\Sigma}}-\bar\bx\bar\bx^\top$ are fixed,
the derivative of \eqref{eq:s2-linear-drift} with respect to
$\bm{G}_{\rm frame}$ is zero.
Differentiating \eqref{eq:s2-nonlinear-sum} gives
\[
\begin{aligned}
-\frac{\lambda}{n}\sum_i\Bigl[&a\dot\bx_i\Bigl((1+a(\bx_i-\bar\bx)^\top\widetilde\bk_j)
 e^{a(\bx_i-\bar\bx)^\top\widetilde\bk_j}-1-2a(\bx_i-\bar\bx)^\top\widetilde\bk_j\Bigr)\\
 &+a(\bx_i-\bar\bx)\Bigl((2+a(\bx_i-\bar\bx)^\top\widetilde\bk_j)
 e^{a(\bx_i-\bar\bx)^\top\widetilde\bk_j}-2\Bigr)a\dot\bx_i^\top\widetilde\bk_j\Bigr].
\end{aligned}
\]
Cauchy--Schwarz and \eqref{eq:s2-data} bound the sum containing
$\dot\bx_i$ and the sum containing
$a\dot\bx_i^\top\widetilde\bk_j$, separately, by
\[
e^{c_{30}\log(n/d)}(\log d)^{c_{30}}s_r\|[\dot\bx_i]_{i\in[n]}\|_F/\sqrt n.
\]

In \eqref{eq:s2-denominator-remainder}, for $F=e^{(a\bx_i+\sigma\bxi)^\top \bm{u}}((Z_i^{[m]})^{-1}-1)$, the derivative at fixed
$\bm{u}=\widetilde\bk_j$ is
\[
\dot F=a\sigma^{-1}\nabla_{\bxi} F^\top\dot\bx_i .
\]
For
$F=m\alpha_j[(\bm{u}-\bm{H}_i)^\top \bm{H}_i-\bm{H}_i^\top
(\lambda(a\bx_i+\sigma\bxi)+\bar\bk+\bxi/\sigma)]$,
the dependence through $a\bx_i+\sigma\bxi$ gives
$a\sigma^{-1}\nabla_{\bxi} F^\top\dot\bx_i$;
the explicit factor $\bxi/\sigma$ contributes the correction
\[
\dot F=a\sigma^{-1}\nabla_{\bxi} F^\top\dot\bx_i+
          a\sigma^{-2}m\alpha_j(a\bx_i+\sigma\bxi)\bm{H}_i^\top\dot\bx_i .
\]
Integrate by parts in the unit directions $\bm{u}_1,\bm{u}_2,\bm{u}_3$.
\begin{equation}\label{eq:s2-gaussian-directional-ibp}
\begin{aligned}
\E_{\bxi} D_{\bxi} F[\bm{u}_1]&=\E_{\bxi}[(\bxi^\top \bm{u}_1)F],\\
\E_{\bxi} D_{\bxi}^2 F[\bm{u}_1,\bm{u}_2]
 &=\E_{\bxi}[\{(\bxi^\top \bm{u}_1)(\bxi^\top \bm{u}_2)-\bm{u}_1^\top \bm{u}_2\}F],\\
\E_{\bxi} D_{\bxi}^3 F[\bm{u}_1,\bm{u}_2,\bm{u}_3]
 &=\E_{\bxi}\big[\{(\bxi^\top \bm{u}_1)(\bxi^\top \bm{u}_2)(\bxi^\top \bm{u}_3)
   -(\bm{u}_1^\top \bm{u}_2)\bxi^\top \bm{u}_3-(\bm{u}_1^\top \bm{u}_3)\bxi^\top \bm{u}_2
   -(\bm{u}_2^\top \bm{u}_3)\bxi^\top \bm{u}_1\}F\big].
\end{aligned}
\end{equation}
Gaussian moments bound each expectation in
\eqref{eq:s2-gaussian-directional-ibp} by $c_{30}\|F\|_2$.
Apply \eqref{eq:s2-denom-mom} and \eqref{eq:s2-projected-noise} with
$(\bm{z},p)=(\bm{u},2)$.
\[
\begin{aligned}
|D_{\bx_i}[\bm{u}^\top(\lambda a\bx_i+\bar\bk)][\dot\bx_i]|
 &\le a|\lambda|(\log d)^{c_{23}+1}s_r\|\dot\bx_i\|_2,\\
D_{\bx_i}\E_{\bxi}[(m\alpha_j-1)\bm{H}_i][\dot\bx_i]
 &=a\sigma^{-1}\E_{\bxi}[(\bxi^\top\dot\bx_i)(m\alpha_j-1)\bm{H}_i].
\end{aligned}
\]
Insert \eqref{eq:s2-gaussian-directional-ibp} and the displayed
bounds on $D_{\bx_i}[\bm{u}^\top(\lambda a\bx_i+\bar\bk)]$ and
$D_{\bx_i}\E_{\bxi}[(m\alpha_j-1)\bm{H}_i]$ into
\eqref{eq:s2-denominator-remainder}:
\[
|\dot A_{ij}|+ \|\dot{\bm{E}}'_{ij}\|_2
\le e^{c_{30}\log(n/d)}(\log d)^{c_{30}}
       \left(\frac1m\sum_g \bigl(a(\bx_i-\bar\bx)^\top \widetilde\bk_g\bigr)^{2}+(\log d)^{2c_{23}+2}s_r^2+m^{-1+o(1)}\right)\|\dot\bx_i\|_2 .
\]
Sum the estimates for $\dot A_{ij}$ and $\dot{\bm{E}}'_{ij}$ over $i$,
using \eqref{eq:s2-data} and Cauchy--Schwarz.
The condition \eqref{eq:s2-initial-stops} gives
\[
\max_i m^{-1}\sum_g \bigl(a(\bx_i-\bar\bx)^\top \widetilde\bk_g\bigr)^{2}+(\log d)^{2c_{23}+2}s_r^2
\le d^{(\beta-1/2)/200}(\log d)^{c_{30}}s_r^2
\le(\log d)^{c_{30}}s_r .
\]
After extracting the linear contribution and the explicit nonlinear
term used in \eqref{eq:s2-nonlinear-sum}, differentiate the remaining
explicit coefficients in \eqref{eq:s2-tilt} with respect to $\bx_i$,
keeping $\bm{u}=\widetilde\bk_j$ fixed.
Their derivatives are bounded by
$
e^{c_{30}\log(n/d)}(\log d)^{c_{30}}(\log d)^{c_{23}+1}s_r\|\dot\bx_i\|_2
$
By \eqref{eq:s2-data-attention-deriv},
\[
\begin{aligned}
&\|\dot{\bm{H}}_i\|_2 \le4a (\log d)^{2c_{23}+2}s_r^2\|\dot\bx_i\|_2,
\\
&\left|\tfrac{d}{dt}((a\bx_i+\sigma\bxi)^\top \bm{H}_i)\right|\le a\|\dot\bx_i\|_2\left[\|\bm{H}_i\|_2+2(\log d)^{c_{23}+1}s_r\sum_g\alpha_g
                      (|(a\bx_i+\sigma\bxi)^\top\widetilde\bk_g|+|(a\bx_i+\sigma\bxi)^\top \bm{H}_i|)\right],
\\
&\frac1n\sum_i \left(\sqrt{\frac1m\sum_g \bigl(a(\bx_i-\bar\bx)^\top \widetilde\bk_g\bigr)^{2}}+(\log d)^{c_{23}+1}s_r\right)^2
  \le c_{30}(\log d)^{2c_{23}+2}s_r^2 .
\end{aligned}
\]
By Cauchy--Schwarz over $i$,
\[
\begin{aligned}
 &\frac1n\sum_i\left[
  \left(\frac1m\sum_g(a(\bx_i-\bar\bx)^\top\widetilde\bk_g)^2\right)^{1/2}
  +(\log d)^{c_{23}+1}s_r\right]\|\dot\bx_i\|_2\le c_{30}(\log d)^{c_{23}+1}s_r\|[\dot\bx_i]_{i\in[n]}\|_F/\sqrt n.
\end{aligned}
\]
Use \eqref{eq:s2-tilted-moments} at $(p,b_1,b_2)=(1,1,1)$,
\eqref{eq:s2-denom-mom} at $(\bm{z},p)=(\bm{0},1)$ and
\eqref{eq:s2-polar-derivative}:
\begin{equation}\label{eq:s2-direct-data-forcing}
\begin{aligned}
&\max_j\left\|\partial_{(\bx_i)_{i\in[n]}}\!
  \left[\frac{dm}{2\eta\sigma^2}(\widetilde\bk_j^{(r+1)}-\widetilde\bk_j^{(r)})\right]
       [[\dot{\bx}_i]_{i\in[n]}]\right\|_2\le e^{c_{30}\log(n/d)}(\log d)^{c_{30}}s_r\|\dot{\bm{G}}_{\rm frame}\|_F/\sqrt n
\qquad (r<T_0),\\
&\frac1n\sum_i\left(\|\E_{\bxi}\dot{\bm{H}}_i\|_2+
  \left|\E_{\bxi}\left[\tfrac{d}{dt}((a\bx_i+\sigma\bxi)^\top \bm{H}_i)\right]\right|\right)\le d^{o(1)}s_r^2\|\dot{\bm{G}}_{\rm frame}\|_F/\sqrt n .
\end{aligned}
\end{equation}
For $r<T_0$, vary $(\bar\bk,\lambda)$ while keeping
$(\widetilde\bk_g)_{g\in[m]}$ fixed.
In \eqref{eq:s2-centered}, replace $\bm{R}_i^{[m]}$ by its variation
$\sigma(\dot{\bar\bk}+\dot\lambda\bx)$ and apply
\eqref{eq:s2-nonlinear-sum}:
\[
\left\|\partial_{(\bar\bk,\lambda)}
 \left[\frac{dm}{2\eta\sigma^2}
   (\widetilde\bk_j^{(r+1)}-\widetilde\bk_j^{(r)})\right]
 [\dot{\bar\bk},\dot\lambda]\right\|_2
\le d^{o(1)}s_r(\|\dot{\bar\bk}\|_2+|\dot\lambda|).
\]
With $|a(\bx_i-\bar\bx)^\top \widetilde\bk_g|\le c_{25}\log d+1$ and $|\mathcal P|=m^{o(1)}$,
\eqref{eq:s2-cross} and \eqref{eq:s2-row-matrix-average} give
\[
\left\|\frac{2\eta\sigma^2}{dmn}\sum_i\sum_{g\in\mathcal P}
        \bm{A}_{ijg}^{\rm off}\dot{\widetilde\bk}_g\right\|_2
\le {\frac{2\eta\sigma^2}{dm}}m^{-1+o(1)}\max_{g\in\mathcal P}\|\dot{\widetilde\bk}_g\|_2 .
\]
Differentiate \eqref{eq:exact-mean-recursion} and \eqref{eq:exact-lambda-recursion}.
Use \eqref{eq:s2-scalar-derivative} and sum as in the proof of \eqref{eq:s2-common-affine}.
\begin{equation}\label{eq:s2-vary-common-before}
\sup_{l\le r}(\|\dot{\bar\bk}^{(l)}\|+d|\dot\lambda^{(l)}|)
\le {c_{30}}\max_j\|\dot\bk_j^{(0)}\|+
d^{o(1)}\sup_{l\le r}
\big({s_{l}}\max_g\|\dot{\widetilde\bk}_{g}^{(l)}\|+{s_{l}}^2\|\dot{\bm{G}}_{\rm frame}\|_F/\sqrt n\big).
\end{equation}
Use \eqref{eq:s2-direct-data-forcing} for the derivative with
respect to $(\bx_i)_{i\in[n]}$, and \eqref{eq:s2-diag-average} in
\eqref{eq:s2-jacobian-split} for the derivative with respect to
$(\widetilde\bk_g)_{g\in[m]}$.
\begin{equation}\label{eq:s2-fixed-frame-error}
\begin{aligned}
d^{(\beta-1/2)/200+o(1)}s_{T_0}^2+m^{-1/2+o(1)}
&\overset{\eqref{eq:s2-checkpoint},\,\eqref{eq:s2-scale}}{=}
 d^{-\beta+(\beta-1/2)/200+o(1)}=\tau^2\sqrt{d/n}\,o((\log d)^{-J_0})\qquad(J_0>0).
\end{aligned}
\end{equation}
Divide the propagated bounds by $s_r$ and apply \eqref{eq:s2-propagator}:
\[
\begin{aligned}
{\frac{2\eta\sigma^2}{dm}}\sum_{l<r}(\|{\bm{P}_{r:l+1}}\|{s_{l}}/{s_{r}})
\big[\bigl(\tau^2\sqrt{d/n}\bigr) o((\log d)^{-J_0})+d^{o(1)}{s_{l}}^2\big]
&\overset{\eqref{eq:s2-fixed-frame-error},\,\eqref{eq:s2-propagator-sum}}{=}o(1),\\
{\frac{2\eta\sigma^2}{dm}}\sum_{l<r}(\|{\bm{P}_{r:l+1}}\|{s_{l}}/{s_{r}})
 e^{{c_{30}}{\log(n/d)}}(\log d)^{c_{30}}\|\dot{\bm{G}}_{\rm frame}\|_F/\sqrt n&\le d^{o(1)}\|\dot{\bm{G}}_{\rm frame}\|_F/\sqrt n.
\end{aligned}
\]
For $l\le r\le T_0$, \eqref{eq:s2-checkpoint} gives
$s_l\le c_{30}s_{T_0}$, and \eqref{eq:s2-checkpoint-time} gives
${\frac{2\eta\sigma^2}{dm}}r\tau^2\sqrt{d/n}=O(\log d)$.
Add the contribution $\bm{P}_{r:0}\dot{\widetilde\bk}^{(0)}_g$
from differentiating the initialization.
\begin{equation}\label{eq:s2-vary-before}
\sup_{r\le T_0}{s_{r}}^{-1}\max_g\|\dot{\widetilde\bk}_{g}^{(r)}\|
\le d^{o(1)}\left(\omega_0^{-1}\max_g\|\dot\bk_g^{(0)}\|
+\|\dot{\bm{G}}_{\rm frame}\|_F/\sqrt n\right).
\end{equation}
To control the derivatives of the scores, set $w_j^{(r)}=1$ for
$T_0\le r\le T_*^\circ$, except when $j\in\mathcal P_i$ and
$a(\bx_i-\bar\bx)^\top\widetilde\bk_j^{(r)}
\ge\tfrac12\log(n/d)+c_{28}$; in that case set
\[
w_j^{(r)}=\frac{(1+\tfrac12\log(n/d)+c_{28})e^{c_{28}}\sqrt{n/d}}
{(1+a(\bx_i-\bar\bx)^\top\widetilde\bk_j^{(r)})e^{a(\bx_i-\bar\bx)^\top\widetilde\bk_j^{(r)}}}.
\]
For $j\in\mathcal P_i$,
\begin{equation}\label{eq:s2-weight-bound}
\begin{aligned}
0<w_j^{(r)}&\le1,\\
w_j^{(r)}(1+a(\bx_i-\bar\bx)^\top\widetilde\bk_j^{(r)})
e^{a(\bx_i-\bar\bx)^\top\widetilde\bk_j^{(r)}}
&\le(1+\tfrac12\log(n/d)+c_{28})e^{c_{28}}\sqrt{n/d}.
\end{aligned}
\end{equation}
For $j\in\mathcal P_i$, differentiate the explicit summand in
\eqref{eq:s2-pool-growth} with respect to $\bm{u}$, holding
$\lambda^{(r)}$ and the samples fixed:
\begin{equation}\label{eq:s2-assigned-radial-jacobian}
\begin{aligned}
\bm{\mathcal A}_j^{(r)}
 &=\left.D_{\bm{u}}\left[\frac{2\eta\sigma^2(-\lambda^{(r)})}{dmn} a(\bx_i-\bar\bx) (1+ a(\bx_i-\bar\bx)^\top \bm{u})e^{ a(\bx_i-\bar\bx)^\top \bm{u}}\right]
                          \right|_{\bm{u}=\widetilde\bk_j^{(r)}}\\
 &=\frac{2\eta\sigma^2(-\lambda^{(r)})}{dmn}(2+a(\bx_i-\bar\bx)^\top \widetilde\bk_j^{(r)})e^{a(\bx_i-\bar\bx)^\top \widetilde\bk_j^{(r)}} a^2(\bx_i-\bar\bx)(\bx_i-\bar\bx)^\top.
\end{aligned}
\end{equation}
In \eqref{eq:s2-dotted-weighted-keys}, take
$\sum_l\dot{\widetilde\bk}_l=\bm{0}$ with $\bar\bk,\lambda$ fixed.
For $\bm{u}=\widetilde\bk_j$ and $\dot{\widetilde\bk}_j=\bm{v}$,
the $l=j$ terms in $\frac{d}{dt}(m\alpha_j-e^{(a\bx_i+\sigma\bxi)^\top\bm{u}})$
and $\dot{\bm{H}}_i$ are
\[
\begin{aligned}
&(m\alpha_j(a\bx_i+\sigma\bxi)-e^{(a\bx_i+\sigma\bxi)^\top \bm{u}})(a\bx_i+\sigma\bxi)^\top \bm{v}-m\alpha_j(a\bx_i+\sigma\bxi)(\alpha_j(a\bx_i+\sigma\bxi)-m^{-1})(a\bx_i+\sigma\bxi)^\top \bm{v},\\
&(\alpha_j(a\bx_i+\sigma\bxi)-m^{-1})\bm{v}
       +\alpha_j(a\bx_i+\sigma\bxi)(\bm{u}-\bm{H}_i)(a\bx_i+\sigma\bxi)^\top \bm{v} .
\end{aligned}
\]
For $\bm{u}=\widetilde\bk_j$ and
$q=a(\bx_i-\bar\bx)^\top \bm{u}$, we have
\[
\|(\Ib_d+(a\bx_i+\sigma\bxi) \bm{u}^\top)\{\sigma(\lambda(a\bx_i+\sigma\bxi)+\bar\bk)+\bxi\}\|_2
\le c_{30}(1+q)(\sqrt d+\|\bxi\|_2)(1+|\bxi^\top \bm{u}|).
\]
Differentiate $(a\bx_i+\sigma\bxi)\bm{u}^\top$ and use
$|m\alpha_j-e^{(a\bx_i+\sigma\bxi)^\top \bm{u}}|
\le e^{(a\bx_i+\sigma\bxi)^\top \bm{u}}(Z_i^{[m]}-1)$.
For the terms containing $\bm{H}_i$ in \eqref{eq:s2-denominator-remainder},
first hold $\bm{H}_i$ fixed. Their derivative with respect to $\bm{u}$, divided
by $\sigma$, is bounded by
\[
c_{30} e^{(a\bx_i+\sigma\bxi)^\top \bm{u}}(\sqrt d+\|\bxi\|_2)^2
 \big(\|\bm{H}_i\|_2+|(a\bx_i+\sigma\bxi)^\top \bm{H}_i|+|\bxi^\top \bm{H}_i|\big)\|\bm{v}\|_2 .
\]
The $l=j$ terms from differentiating $Z_i^{[m]}$ and $\bm{H}_i$ give
$\bm{A}_{ijj}^{\rm off}\bm{v}$ in \eqref{eq:s2-jacobian-split}.
Apply \eqref{eq:s2-gaussian-shift} with $\bm{u}$ and $2\bm{u}$,
together with
$|(a\bx_i+\sigma\bxi)^\top \bm{v}|
\le\|a\bx_i+\sigma\bxi\|_2\|\bm{v}\|_2$:
$
m^{-1}(1+e^{2q})d^{O(1)}\|\bm{v}\|_2=m^{-1+o(1)}\|\bm{v}\|_2 .
$
Apply Cauchy--Schwarz, \eqref{eq:s2-denom-mom} and \eqref{eq:s2-projected-noise} at $\bm{z}=\bm{u}$, $p=2,4$. Divide by $\sigma$ and multiply by ${\frac{2\eta\sigma^2}{dm}}/n$:
\[
\begin{aligned}
&c_{30}\frac{{\frac{2\eta\sigma^2}{dm}}d}{n}(1+q)e^q
  \bigg[e^{c_{18}\log(n/d)}(\log d)^{c_{18}}
      \left(\frac1m\sum_g \bigl(a(\bx_i-\bar\bx)^\top \widetilde\bk_g\bigr)^{2}
             +(\log d)^{2c_{23}+2}s_r^2\right)+m^{-1+o(1)}\bigg]\|\bm{v}\|_2\\
&\quad\le
 \|\bm{\mathcal A}_j^{(r)}\|_{\op}\,
 d^{-\beta+(\beta-1/2)/200+o(1)}\|\bm{v}\|_2
 \qquad(j\in\mathcal P_i).
\end{aligned}
\]
In the GD update, \eqref{eq:s2-tilt} is multiplied by
$-2\eta\sigma^2/(dmn)$; its principal contribution is
$-2\eta\sigma^2\lambda a(\bx_i-\bar\bx)(1+q)e^q/(dmn)$.
For the derivative with respect to $\bm{u}$ in direction $\bm{v}$, use
\[
\begin{aligned}
D_{\bm{u}} e^{a\bx_i^\top \bm{u}+\sigma^2\|\bm{u}\|_2^2/2}[\bm{v}]
 &=e^{a\bx_i^\top \bm{u}+\sigma^2\|\bm{u}\|_2^2/2}
       ( a(\bx_i-\bar\bx)+a\bar\bx+\sigma^2\bm{u})^\top \bm{v},\\
D_{\bm{u}}[(\lambda a\bx_i+\bar\bk)^\top \bm{u}+
     (1+\sigma^2\lambda)\|\bm{u}\|_2^2][\bm{v}]
 &=(\lambda a(\bx_i-\bar\bx)+a\lambda\bar\bx+\bar\bk+
      2(1+\sigma^2\lambda)\bm{u})^\top \bm{v} .
\end{aligned}
\]
Collecting the coefficient of
$a^2(\bx_i-\bar\bx)(\bx_i-\bar\bx)^\top$ gives
\[
\begin{aligned}
\frac{-{\frac{2\eta\sigma^2}{dm}}}{n}\left(\lambda e^q+\lambda q e^q+\lambda e^q\right)
                           a^2(\bx_i-\bar\bx)(\bx_i-\bar\bx)^\top
 &=\bm{\mathcal A}_j^{(r)},\quad
|e^{a\bx_i^\top \bm{u}+\sigma^2\|\bm{u}\|_2^2/2}-e^q|\le c_{30}e^q(\log d)^{c_{23}+1}s_r,\\
|(\lambda a\bx_i+\bar\bk)^\top \bm{u}+(1+\sigma^2\lambda)\|\bm{u}\|_2^2-\lambda q|
 &\le c_{30}(\log d)^{c_{23}+1}s_r.
\end{aligned}
\]
Form $\bm{A}_{ij}^{\rm diag}$ by subtracting the linear matrix in
\eqref{eq:s2-linear-drift-row}, as in \eqref{eq:s2-jacobian-split}.
Combine the remaining products from the differentiated \eqref{eq:s2-tilt}
with the derivative estimates for \eqref{eq:s2-denominator-remainder}:
\begin{equation}\label{eq:s2-assigned-jacobian-error}
\begin{aligned}
\left\|\frac{2\eta\sigma^2}{dmn} \bm{A}_{ij}^{\rm diag}-\bm{\mathcal A}_j^{(r)}\right\|_{\op}
 &\le c_{30}\|\bm{\mathcal A}_j^{(r)}\|_{\op}
   \left((\log d)^{c_{23}+1}s_r+d^{-1/2}+e^{-q}
                    +d^{-\beta+(\beta-1/2)/200+o(1)}\right)+\frac{2\eta\sigma^2}{dm}m^{-1+o(1)}\\
 &\le(d^{-c_{31}}+e^{-c_{31}\log(n/d)})\|\bm{\mathcal A}_j^{(r)}\|_{\op}
  +{\frac{2\eta\sigma^2}{dm}}m^{-1+o(1)} .
\end{aligned}
\end{equation}
Since $q\ge\log(n/d)/3$ by \eqref{eq:s2-pool-state-stops},
use \eqref{eq:s2-row-increments} and $(2+q)e^q\le2(1+q)e^q$
to sum \eqref{eq:s2-assigned-jacobian-error} over
$T_0\le r<T_*^\circ$.
Apply \eqref{eq:s2-cross} for $l\notin\mathcal P$ and the
squared-score bound in \eqref{eq:s2-pool-state-stops}:
\[
\begin{aligned}
\frac1m\sum_{l\notin\mathcal P}|a(\bx_i-\bar\bx)^\top \widetilde\bk_l|
&\le\Bigl(\frac1m\sum_g \bigl(a(\bx_i-\bar\bx)^\top \widetilde\bk_g\bigr)^{2}\Bigr)^{1/2}
\le s_{T_0}d^{(\beta-1/2)/400+o(1)},\\
\frac{2\eta\sigma^2}{dmn}\sum_{l\notin\mathcal P}\|\bm{A}_{ijl}^{\rm off}\|
&\le {\frac{2\eta\sigma^2}{dm}}( a^2\|\bx_i-\bar\bx\|^2/n)(1+q)e^{q}s_{T_0}d^{(\beta-1/2)/400+o(1)}.
\end{aligned}
\]
For $r\ge T_0$, apply the derivation of
\eqref{eq:s2-direct-data-forcing} with \eqref{eq:s2-pool-state-stops}
to the terms indexed by $i$ with $j\notin\mathcal P_i$.
For $j\in\mathcal P_i$, differentiate \eqref{eq:s2-tilt} and
\eqref{eq:s2-denominator-remainder} with respect to $\bx_i$.
The derivative of the coefficient of $a(\bx_i-\bar\bx)$ is bounded by
$$d^{o(1)}(1+q)e^qs_r\|\dot\bx_i\|_2.$$
Since $\sqrt d\,s_r\gg1$, multiplying this bound by
$\|a(\bx_i-\bar\bx)\|_2$ also bounds the contribution from
differentiating $a(\bx_i-\bar\bx)$ itself.
\[
\begin{aligned}
 &\left\|\partial_{(\bx_i)_{i\in[n]}}
   \left[\frac{dm}{2\eta\sigma^2}(\widetilde\bk_j^{(r+1)}-\widetilde\bk_j^{(r)})\right]
   [[\dot\bx_i]_{i\in[n]}]\right\|_2\\
 &\quad\le d^{o(1)}s_{T_0}
 \left(\frac1{\sqrt n}+\sum_{i:\,j\in\mathcal P_i}
  \frac{a^2\|\bx_i-\bar\bx\|_2^2(1+a(\bx_i-\bar\bx)^\top\widetilde\bk_j^{(r)})
                        e^{a(\bx_i-\bar\bx)^\top\widetilde\bk_j^{(r)}}}{n\sqrt d}\right)
 \|\dot{\bm{G}}_{\rm frame}\|_F .
\end{aligned}
\]
Vary $(\bar\bk,\lambda)$ in \eqref{eq:s2-tilt}:
\[
\begin{aligned}
 &\left\|\partial_{(\bar\bk,\lambda)}
   \left[\frac{dm}{2\eta\sigma^2}(\widetilde\bk_j^{(r+1)}-\widetilde\bk_j^{(r)})\right]
          [\dot{\bar\bk},\dot\lambda]\right\|_2\\
 &\quad\le d^{o(1)}
 \left(s_{T_0}+\sum_{i:\,j\in\mathcal P_i}
   \frac{a^2\|\bx_i-\bar\bx\|_2^2(1+a(\bx_i-\bar\bx)^\top\widetilde\bk_j^{(r)})
                            e^{a(\bx_i-\bar\bx)^\top\widetilde\bk_j^{(r)}}}{n\sqrt d}\right)
   (\|\dot{\bar\bk}\|_2+|\dot\lambda|).
\end{aligned}
\]
From $T_0$, apply \eqref{eq:s2-scalar-derivative} for $g\notin\mathcal P$
and \eqref{eq:s2-dotted-weighted-keys} for $g\in\mathcal P$.
\[
\begin{aligned}
\sup_{T_0\le r\le T_*^\circ}(\|\dot{\bar\bk}^{(r)}\|+d|\dot\lambda^{(r)}|)
&\le {c_{30}}\bigl(\|\dot{\bar\bk}^{(T_0)}\|+d|\dot\lambda^{(T_0)}|\bigr)\\
&+d^{o(1)}\bigl(\frac{\log(n/d)}{\sqrt{\log m}}\bigr)\,\sup_{r,g}w_g^{(r)}\|\dot{\widetilde\bk}_g^{(r)}\|_2+d^{o(1)}\bigl(\frac{\log(n/d)}{\sqrt{\log m}}\bigr)^2\|\dot{\bm{G}}_{\rm frame}\|_F/\sqrt n .
\end{aligned}
\]
Use $1/w_g^{(r)}\le d^{O(c_{25})}$ and
$|\mathcal P|/m=m^{-1+o(1)}$.
For fixed $j\in\mathcal P_i$, write
$q=a(\bx_i-\bar\bx)^\top\widetilde\bk_j^{(r)}$ and
$\Delta q=a(\bx_i-\bar\bx)^\top
(\widetilde\bk_j^{(r+1)}-\widetilde\bk_j^{(r)})$.
When $q\ge\tfrac12\log(n/d)+c_{28}$, \eqref{eq:s2-speed} gives
\begin{equation}\label{eq:s2-weight-cancellation}
\begin{aligned}
&\log\frac{(1+q)e^{q}}{(1+q+\Delta q)e^{q+\Delta q}}
=-\frac{2+q}{1+q}\Delta q+O((\Delta q)^2),\\
&{\frac{2\eta\sigma^2}{dm}}(-\lambda) a^2\|\bx_i-\bar\bx\|^2 \bigl[(2+q)e^{q}\bigr]/n
=\frac{2+q}{1+q}\,{\frac{2\eta\sigma^2}{dm}}(-\lambda) a^2\|\bx_i-\bar\bx\|^2 \bigl[(1+q)e^{q}\bigr]/n,\\
&\sum_{\substack{T_0\le r<T_*^\circ\\
 a(\bx_i-\bar\bx)^\top\widetilde\bk_j^{(r)}\ge\tfrac12\log(n/d)+c_{28}}}
 \frac{2\eta\sigma^2}{dm}\tau^2\sqrt{d/n}
 \bigl(1+a(\bx_i-\bar\bx)^\top\widetilde\bk_j^{(r)}\bigr)
\\&\qquad\qquad\qquad\qquad\le c_{30}\tau^2\sqrt{d/n}\,\frac nd
 \int_{\tfrac12\log(n/d)+c_{28}-o(1)}^\infty e^{-u}\,du=O(1).
\end{aligned}
\end{equation}
Apply \eqref{eq:s2-first-crossing-time} and \eqref{eq:s2-speed} with
$a(\bx_i-\bar\bx)^\top \widetilde\bk_j^{(r)}=\max_{l,g}a(\bx_l-\bar\bx)^\top \widetilde\bk_g^{(r)}\ge \tfrac12\log(n/d)+c_{28}$:
\[
\begin{aligned}
&c_{21}{\frac{2\eta\sigma^2}{dm}}(d/n)(1+a(\bx_i-\bar\bx)^\top \widetilde\bk_j^{(r)})e^{a(\bx_i-\bar\bx)^\top \widetilde\bk_j^{(r)}}\le\Delta\bigl(a(\bx_i-\bar\bx)^\top \widetilde\bk_j\bigr)\le\Delta\max_{l,g}a(\bx_l-\bar\bx)^\top \widetilde\bk_g,
\\
&\sum_{r=T_0}^{T_*^\circ-1}\frac{2\eta\sigma^2}{dm}\tau^2\sqrt{d/n}
 \left(1+\max_{\substack{i\in[n]\\j\in\mathcal P_i}}
       a(\bx_i-\bar\bx)^\top\widetilde\bk_j^{(r)}\right)
 \le c_{30}(\log d)^{3/2}/\log(n/d)=o(\log d),\\
 &\sum_{r=T_0}^{T_*^\circ-1}
 \max_{\substack{i\in[n],\ j\in\mathcal P_i\\
 a(\bx_i-\bar\bx)^\top\widetilde\bk_j^{(r)}<\tfrac12\log(n/d)+c_{28}}}
 \|\bm{\mathcal A}_j^{(r)}\|_{\op}\le c_{30}\sqrt{\log d},\\
 &\sum_{r=T_0}^{T_*^\circ-1}
 \max_{\substack{i\in[n],\ j\in\mathcal P_i\\
 a(\bx_i-\bar\bx)^\top\widetilde\bk_j^{(r)}\ge\tfrac12\log(n/d)+c_{28}}}
 \|\bm{\mathcal A}_j^{(r)}\|_{\op}\le c_{30}\log d,\\
 &\sum_{r=T_0}^{T_*^\circ-1}\max_{\substack{i\in[n]\\j\in\mathcal P_i}}
 \left[a(\bx_i-\bar\bx)^\top
       (\widetilde\bk_j^{(r+1)}-\widetilde\bk_j^{(r)})\right]^2
 \le \frac{2\eta\sigma^2}{dm}\,d^{O(1)}\le m^{-1+o(1)} .
\end{aligned}
\]
For $q=a(\bx_i-\bar\bx)^\top\widetilde\bk_j^{(r)}
\ge\tfrac12\log(n/d)+c_{28}$, apply \eqref{eq:s2-speed} and
\eqref{eq:s2-weight-cancellation} to
$\frac{w_j^{(r+1)}}{w_j^{(r)}}(1+\|\bm{\mathcal A}_j^{(r)}\|_{\op})$:
\[
\begin{aligned}
\log\left(\frac{w_j^{(r+1)}}{w_j^{(r)}}(1+\|\bm{\mathcal A}_j^{(r)}\|_{\op})\right)
&=\|\bm{\mathcal A}_j^{(r)}\|_{\op}-\frac{2+q}{1+q}\Delta q+O\big((\Delta q)^2+\|\bm{\mathcal A}_j^{(r)}\|_{\op}^2\big).
\end{aligned}
\]
Use \eqref{eq:s2-radial-small} and sum the velocity errors in
\eqref{eq:s2-speed} at $q=a(\bx_i-\bar\bx)^\top \widetilde\bk_j^{(r)}$:
\[
\begin{aligned}
&O\!\left(\frac{(\log d)^{3/2}}{\log(n/d)}
          +\sqrt{\log d}+\frac{2\eta\sigma^2}{dm}(T_*^\circ-T_0)\tau^2\sqrt{d/n}\right)+O\bigl((d^{-c_{21}}+e^{-c_{21}\log(n/d)})\log d\bigr)+o(1)=o(\log d).
\end{aligned}
\]
Apply the argument for \eqref{eq:s2-diag-average} to
$\bm{A}_{ij}^{\rm diag}$ with $j\notin\mathcal P_i$ and
$\bm{A}_{ijg}^{\rm off}$ with $j,g\notin\mathcal P_i$.
Use \eqref{eq:s2-sparse-hypotheses} and \eqref{eq:s2-pool-state-stops}.
By \eqref{eq:s2-linear-drift-difference}, \eqref{eq:s2-common-after-T0}, and
\eqref{eq:s2-first-crossing-time}, replacing the linear part of the
GD update by $\bm{P}_{r+1:r}-\Ib_d$ contributes $o(1)$ after summation.
Insert \eqref{eq:s2-weight-bound} into \eqref{eq:s2-cross}:
\[
\begin{aligned}
&\frac{c_{23}\sqrt{\log d}}{\tau^2\sqrt{d/n}\log(n/d)}\sqrt{d/n}\left(1+\tfrac12\log(n/d)+c_{28}\right)e^{c_{28}}s_{T_0}d^{(\beta-1/2)/400+o(1)}\\
&\qquad{}
+\frac{c_{23}\sqrt{\log d}}{\tau^2\sqrt{d/n}\log(n/d)}m^{-1+o(1)}
\le d^{-\beta/2+(\beta-1/2)/400+o(1)}=o(1).
\end{aligned}
\]
For derivatives with respect to $\widetilde\bk_g$ with
$g\in\mathcal P$, apply \eqref{eq:s2-pool-cross} and \eqref{eq:s2-cross},
using $\max_g1/w_g^{(r)}\le d^{O(c_{25})}$:
\[
\frac{c_{23}\sqrt{\log d}}{\tau^2\sqrt{d/n}\log(n/d)}\,d^{O(c_{25})}|\mathcal P|\,m^{-1+o(1)}=m^{-1+o(1)}.
\]
Apply \eqref{eq:s2-weight-bound} to the derivative with respect to
$\bm{G}_{\rm frame}$:
\[
\frac{c_{23}\sqrt{\log d}}{\tau^2\sqrt{d/n}\log(n/d)}\left(n^{-1/2}+(d/n)\bigl[\left(1+\tfrac12\log(n/d)+c_{28}\right)e^{c_{28}}\sqrt{n/d}\bigr]/\sqrt d\right)=d^{-1/2+o(1)}.
\]
Iterate the inequalities for
$w_g^{(r)}\dot{\widetilde\bk}_g^{(r)}$
and substitute the displayed bounds for
$\dot{\bar\bk}^{(r)}$ and $\dot\lambda^{(r)}$:
\[
\begin{aligned}
\sup_{T_0\le r\le T_*^\circ,\,g}w_g^{(r)}\|\dot{\widetilde\bk}_g^{(r)}\|_2
&\le d^{o(1)}\max_g\|\dot{\widetilde\bk}_g^{(T_0)}\|_2+\frac{\log(n/d)}{\sqrt{\log m}}d^{o(1)}
 \left(\|\dot{\bar\bk}^{(T_0)}\|+d|\dot\lambda^{(T_0)}|+\frac{\|\dot{\bm{G}}_{\rm frame}\|_F}{\sqrt d}\right)\\
&\quad+\frac{\log^2(n/d)}{\log m}d^{o(1)}
           \sup_{T_0\le r\le T_*^\circ,\,g}w_g^{(r)}\|\dot{\widetilde\bk}_g^{(r)}\|_2 .
\end{aligned}
\]
Use \eqref{eq:s2-vary-before} and \eqref{eq:s2-vary-common-before}
at $T_0$. Since $d^{o(1)}\log^2(n/d)/\log m=o(1)$,
move the multiple of
$
\sup_{T_0\le r\le T_*^\circ,g}\allowbreak w_g^{(r)}
\|\dot{\widetilde\bk}_g^{(r)}\|_2
$
 to the left:
\begin{equation}\label{eq:s2-vary-upper}
\sup_{T_0\le r\le T_*^\circ,\,g}w_g^{(r)}\|\dot{\widetilde\bk}_{g}^{(r)}\|_2
\le \frac{\bigl(\frac{\log(n/d)}{\sqrt{\log m}}\bigr)}{\sqrt d}d^{o(1)}
\left(\frac{\sqrt d}{\omega_0}\max_g\|\dot\bk_g^{(0)}\|+\|\dot{\bm{G}}_{\rm frame}\|_F\right).
\end{equation}
At the common time $2\eta\sigma^2r_* /(dm)$, compare the largest
score for each $i$ by integrating the reciprocal of the growth factor
$(1+u)e^u$ in \eqref{eq:s2-speed}:
\begin{equation}\label{eq:s2-deficit-integral}
D_i(\bm{G})=
\int_{\substack{\min\{c_{25}\log d,\ \max\{\frac12\log(n/d)+c_{28},\\
 \max_{j\in\mathcal P_i}a(\bx_i-\bar\bx)^\top
    \widetilde\bk_j(2\eta\sigma^2r_* /(dm);\bm{G})\}\}}}
 ^{c_{25}\log d}\frac{du}{(1+u)e^u}.
\end{equation}
Use $\max\varnothing=-\infty$, and set $D_i=0$ if
$\frac{2\eta\sigma^2}{dm}(r_*-T_0)>
c_{23}\sqrt{\log d}/(\tau^2\sqrt{d/n}\log(n/d))$.
For a unit direction $\partial$ in $\bm{G}$, apply
\eqref{eq:s2-polar-derivative} and \eqref{eq:s2-vary-upper}.
By \eqref{eq:s2-short-score-step},
$w_j^{(r+1)}/w_j^{(r)}=1+O(m^{-1+o(1)})$ across each interpolation interval.
\[
\begin{aligned}
\frac{|\partial(a(\bx_i-\bar\bx)^\top \widetilde\bk_j)|}
 {(1+a(\bx_i-\bar\bx)^\top \widetilde\bk_j)e^{a(\bx_i-\bar\bx)^\top \widetilde\bk_j}}&\le\frac{e^{-c_{28}}\sqrt{d/n}}{1+\tfrac12\log(n/d)+c_{28}}
  \big(a\|\bx_i-\bar\bx\|_2w_j\|\partial \widetilde\bk_j\|_2
    +a\|\widetilde\bk_j\|_2\|\partial\bx_i\|_2\big)\\
&\quad\le d^{-\beta/2+o(1)}
 \qquad\left(a(\bx_i-\bar\bx)^\top \widetilde\bk_j\ge\tfrac12\log(n/d)+c_{28}\right).
\end{aligned}
\]
For the variable $t=2\eta\sigma^2r/(dm)$,
\eqref{eq:s2-speed} and \eqref{eq:s2-short-score-step} give
\[
\begin{aligned}
&\frac{|\tfrac{d}{dt}(a(\bx_i-\bar\bx)^\top\widetilde\bk_j(t))|}
 {(1+a(\bx_i-\bar\bx)^\top\widetilde\bk_j(t))e^{a(\bx_i-\bar\bx)^\top\widetilde\bk_j(t)}}
 \le c_{30}\frac dn
 \quad\left(a(\bx_i-\bar\bx)^\top\widetilde\bk_j(t)\ge\tfrac12\log(n/d)+c_{28}\right),\\
&\frac{\tfrac{d}{dt}(a(\bx_i-\bar\bx)^\top\widetilde\bk_j(t))}
 {(1+c_{25}\log d)e^{c_{25}\log d}}
 \ge c_{31}\frac dn
 \quad\left(a(\bx_i-\bar\bx)^\top\widetilde\bk_j(t)=c_{25}\log d\right),\\
&\left|\partial\!\left(\frac{2\eta\sigma^2r_*}{dm}\right)\right|
 \le c_{30}\frac nd\,d^{-\beta/2+o(1)} .
\end{aligned}
\]
Differentiate \eqref{eq:s2-deficit-integral} with respect to $\bm{G}$,
including the dependence of $r_*(\bm{G})$ in its lower limit.
\begin{equation}\label{eq:s2-moving-derivative}
\|\nabla D_i(\bm{G})\|_2
\le d^{-\beta/2+o(1)}+c_{30}\frac dn\,c_{30}\frac nd\,d^{-\beta/2+o(1)}
=d^{-\beta/2+o(1)}.
\end{equation}
The positive time derivative at $c_{25}\log d$ makes each local
threshold time a locally Lipschitz function of $\bm{G}$.
This also holds when the threshold is attained at
$t=2\eta\sigma^2r/(dm)$.
If several scores attain the threshold,
$2\eta\sigma^2r_*(\bm{G})/(dm)$ is the minimum of their local threshold
times; the maximum in \eqref{eq:s2-deficit-integral} is locally
Lipschitz as well.

To control changes of $\mathcal P_i$ in \eqref{eq:s2-deficit-integral}, suppose
$a(\bx_i-\bar\bx)^\top \bm{P}_{T_0:0}\bk_j^{(0)}
\le\tfrac12\log(n/d)-c_{32}\sqrt{\log d}$.
Choose $c_{32}$ using \eqref{eq:s2-short-linear-scores} so that
$a(\bx_i-\bar\bx)^\top \bm{P}_{r:0}\bk_j^{(0)}
\le\tfrac12\log(n/d)-(c_{31}+1)\sqrt{\log d}$.
Before $a(\bx_i-\bar\bx)^\top\widetilde\bk_j^{(r)}$
reaches $\tfrac12\log(n/d)-c_{31}\sqrt{\log d}$,
the projection of the sum in \eqref{eq:s2-pool-growth} is at most
\[
 O\!\left(\sqrt{\log d}\,e^{-c_{31}\sqrt{\log d}}\right)=o(1)
 \qquad(j\in\mathcal P_i).
\]
For $j\notin\mathcal P_i$, use \eqref{eq:s2-first-hit-displacements} and
the case $j\notin\mathcal P$ of \eqref{eq:s2-pool-growth}. Thus
\begin{equation}\label{eq:s2-local-class}
\sup_{T_0\le r\le T_*^\circ} a(\bx_i-\bar\bx)^\top
 \widetilde\bk_j(2\eta\sigma^2r/(dm))\le\tfrac12\log(n/d)-c_{31}\sqrt{\log d}.
\end{equation}

Conditional on $(\bar\bx,\widehat{\bm{\Sigma}}-\bar\bx\bar\bx^\top)$
satisfying \eqref{eq:conc-mean}, \eqref{eq:conc-centered-cov},
\eqref{eq:conc-centered-trace} and \eqref{eq:s2-spectral-edge},
take independent $\bm{G},\bm{G}'$ with the Gaussian distribution used above, and set
\[
\bm{G}_\theta=\bm{G}\cos\theta+\bm{G}'\sin\theta,\qquad 0\le\theta\le\pi/2 .
\]
Apply \eqref{eq:conc-kmean-distribution} and \eqref{eq:conc-gaussian-norm}
to $\bar\bk^{(0)}(\bm{G})$ and $\bar\bk^{(0)}(\bm{G}')$.
Except with probability $2e^{-d}$,
\begin{equation}\label{eq:s2-arc-initial-mean}
\begin{aligned}
\bar\bk^{(0)}(\bm{G}_\theta)
 &=\bar\bk^{(0)}(\bm{G})\cos\theta+\bar\bk^{(0)}(\bm{G}')\sin\theta,\\
\sup_{0\le\theta\le\pi/2}\|\bar\bk^{(0)}(\bm{G}_\theta)\|_2
 &\le\bigl(\|\bar\bk^{(0)}(\bm{G})\|_2^2+
              \|\bar\bk^{(0)}(\bm{G}')\|_2^2\bigr)^{1/2}
 \le(c_3+1)\omega_0/\sqrt m.
\end{aligned}
\end{equation}
Use \eqref{eq:s2-haar-quadratic} with a sufficiently small
multiple of $(\log d)^4$ to obtain \eqref{eq:s2-data}.
For fixed $\theta$, apply \eqref{eq:conc-gaussian-norm} with $t=3\log m$ to
$\sqrt d\,\bk_j^{(0)}(\bm{G}_\theta)/\omega_0$, $j\in[m]$.
Use \eqref{eq:s2-arc-initial-mean} to obtain \eqref{eq:conc-centered-init}.
The combined failure probability is
\[
O(n^2e^{-c_{17}(\log d)^4}+e^{-d}+m^{-2})=d^{-\omega(1)}.
\]
At
$\theta\in(\omega_0d^{-c_{33}}\mathbb Z\cap[0,\pi/2])\cup\{\pi/2\}$,
apply \eqref{eq:s2-haar-quadratic} to \eqref{eq:s2-projected-propagator-matrix}
and repeat the estimates in \eqref{eq:s2-short-linear-scores} and \eqref{eq:s2-pool-growth}.
Apply \eqref{eq:s2-pool-cross} with threshold
\[
\tfrac12\log(n/d)-\tfrac54
      \left(\frac{\sqrt{\log d}}{\log(n/d)}\right)^{1/2}\log(n/d).
\]
Taking a union bound over these
$O(\omega_0^{-1}d^{c_{33}})$ values of $\theta$ gives
\[
\begin{aligned}
&\Pp\left(
\begin{gathered}
\bigcup_{\substack{\theta\in(\omega_0d^{-c_{33}}\mathbb Z\cap[0,\pi/2])\\
                         {}\cup\{\pi/2\}}}
\left\{\begin{gathered}
\text{a bound in }\eqref{eq:s2-data},\eqref{eq:conc-centered-init},\\
\eqref{eq:s2-row-variance-linear},\eqref{eq:s2-linear-bounds},\eqref{eq:s2-trunc},\eqref{eq:s2-linear-maxima},\\
\eqref{eq:s2-tracking-uniform},\eqref{eq:s2-tracking-mean-scalar},
\eqref{eq:s2-uniform-row-moment},\eqref{eq:s2-row-product},\\
\eqref{eq:s2-short-linear-scores},\eqref{eq:s2-pool-stops},\eqref{eq:s2-pool-growth},\\
\eqref{eq:s2-common-after-T0},\eqref{eq:s2-first-crossing-time},\eqref{eq:s2-entry-times}
\text{ fails at }\bm{G}_\theta,\\
\text{or a bound from }\eqref{eq:s2-pool-cross}\text{ at threshold }\\
\tfrac12\log(n/d)-\tfrac54\sqrt{\sqrt{\log d}\log(n/d)}
\text{ fails at }\bm{G}_\theta
\end{gathered}\right\}\\
\bigm|\,\bar\bx,\widehat{\bm{\Sigma}}-\bar\bx\bar\bx^\top
\end{gathered}\right)\le O(\omega_0^{-1}d^{c_{33}})d^{-\omega(1)}=d^{-\omega(1)}.
\end{aligned}
\]
Apply Gaussian norm bounds to $\bm{G},\bm{G}'$ and the smallest-singular-value
bound to $(\bm{G}_\theta)_{\rm frame}$ at the displayed values of $\theta$:
\[
\begin{aligned}
\max_{g,\theta}\|(\dot{\bm{G}}_\theta)_g\|_2
 &\le\max_g\big(\|\bm{G}_g\|_2+\|\bm{G}'_g\|_2\big)\le c_{30}\sqrt d,\\
\sup_\theta\|(\dot{\bm{G}}_\theta)_{\rm frame}\|_F
 &\le\|\bm{G}_{\rm frame}\|_F+\|\bm{G}'_{\rm frame}\|_F\le c_{30}\sqrt{dn},\\
\min_{\theta\in(\omega_0d^{-c_{33}}\mathbb Z\cap[0,\pi/2])\cup\{\pi/2\}}s_{\min}((\bm{G}_\theta)_{\rm frame})
 &\ge 3\sqrt n/4 .
\end{aligned}
\]
By \eqref{eq:s2-scale}, the failure probability for these norm and
singular-value bounds is
\[
O\bigl(me^{-c_{21}d}+e^{-c_{21}dn}
     +\omega_0^{-1}d^{c_{33}}e^{-c_{21}n}\bigr)=d^{-\omega(1)}.
\]
For $|\theta-\theta_0|\le\omega_0d^{-c_{33}}$,
$\|(\bm{G}_\theta-\bm{G}_{\theta_0})_{\rm frame}\|_F
=O(\sqrt{dn}\,\omega_0d^{-c_{33}})=o(\sqrt n)$.
Thus $s_{\min}((\bm{G}_\theta)_{\rm frame})\ge\sqrt n/2$ for every $\theta$.
At each of the specified values $\theta_0$, hold fixed the sets defined
by \eqref{eq:s2-pools} with threshold
$\tfrac12\log(n/d)-\tfrac54\sqrt{\sqrt{\log d}\log(n/d)}$.
Compare the solutions for $\bm{G}_\theta$ and $\bm{G}_{\theta_0}$ up to the first
time $2\eta\sigma^2r/(dm)$, $r\in\mathbb Z$, at or after
$2\eta\sigma^2r_*(\bm{G}_{\theta_0})/(dm)+\omega_0d^{c_{35}-c_{33}}$.
Double the norm and squared-score bounds, and increase each score margin
by $1$. By \eqref{eq:s2-before-hit-step}, \eqref{eq:exact-mean-recursion},
and \eqref{eq:s2-short-score-step}, continuing the solution for
$\bm{G}_{\theta_0}$ over this added time changes its features, their mean,
their scores, and their update increments by at most
\[
 O(\omega_0d^{c_{34}+c_{35}-c_{33}})+m^{-1+o(1)}=o(\omega_0/\sqrt d).
\]
For $|\theta-\theta_0|\le\omega_0d^{-c_{33}}$, take differences $\Delta$ from $\theta_0$ to $\theta$ at each $k\le r$.
Stop at equality in the enlarged bounds in \eqref{eq:s2-initial-stops} or \eqref{eq:s2-pool-stops}, or when
$
 \max_{0\le k\le r,j}\|\Delta\widetilde\bk_j^{(k)}\|_2=\omega_0/d .
$
By \eqref{eq:s2-polar-derivative}, \eqref{eq:s2-propagator-extended} and \eqref{eq:s2-spectral-edge},
\[
\begin{aligned}
 \max_i\|\Delta\bx_i\|_2&\lesssim\sqrt{dn}\,\omega_0d^{-c_{33}},\quad
 \max_{i,j}|\Delta[a(\bx_i-\bar\bx)^\top\bm{P}_{k:0}\bk_j^{(0)}]|=o(s_k/d),\\
 \max_{i,j}|\Delta[a(\bx_i-\bar\bx)^\top\widetilde\bk_j^{(k)}]|&=o(1),\quad
 \max_{i,j}|\Delta[a(\bx_i-\bar\bx)^\top\bm{D}\widetilde\bk_j^{(k)}]|=o(\tau^2\sqrt{d/n}).
\end{aligned}
\]
At $\theta_0$, use \eqref{eq:s2-short-linear-scores} and \eqref{eq:s2-row-increments}
in \eqref{eq:s2-pool-growth}.
For $k>r_*(\bm{G}_{\theta_0})$, use \eqref{eq:s2-before-hit-step} and \eqref{eq:s2-short-score-step}.
By \eqref{eq:s2-local-class}, for $T_0\le k\le r$ with $a(\bx_i-\bar\bx)^\top\widetilde\bk_j^{(k)}\ge\tfrac12\log(n/d)+c_{28}$ at $\theta$,
\[
\begin{gathered}
 j\in\mathcal P_i(\bm{G}_{\theta_0})\cap\mathcal P_i(\bm{G}_\theta),\\
 |a(\bx_i-\bar\bx)^\top\bm{D}\widetilde\bk_j^{(k)}|
 \lesssim\tau^2\sqrt{d/n}\,[\log(n/d)+a(\bx_i-\bar\bx)^\top\widetilde\bk_j^{(k)}].
\end{gathered}
\]
Derive \eqref{eq:s2-common-after-T0} and \eqref{eq:s2-speed} up to $r$.
In the summation after \eqref{eq:s2-weight-cancellation}, replace $T_*^\circ$ by $r$.
Equations \eqref{eq:s2-polar-derivative}, \eqref{eq:s2-vary-common-before},
\eqref{eq:s2-vary-before} and \eqref{eq:s2-vary-upper} give
\[
\begin{aligned}
 &|\partial_\theta[a(\bx_i-\bar\bx)^\top\widetilde\bk_j^{(r)}]|
 +|\partial_\theta[a(\bx_i-\bar\bx)^\top \bm{P}_{r:0}\bk_j^{(0)}]|\\
 &\quad+\|\partial_\theta\widetilde\bk_j^{(r)}\|_2
 +\|\bm{P}_{r:0}\partial_\theta\widetilde\bk_j^{(0)}\|_2
 +\|\partial_\theta\bar\bk^{(r)}\|_2+d|\partial_\theta\lambda^{(r)}|
 \le d^{c_{34}}.
\end{aligned}
\]
After increasing $c_{34}$, differentiating the sums in
\eqref{eq:s2-pool-force-stop} and \eqref{eq:s2-pool-growth} with respect
to $\theta$ also gives a bound $d^{c_{34}}$.
Thus $\mathcal P_i(\bm{G}_\theta)$ is contained in the set held fixed at
$\theta_0$ with the lower threshold. If a label belongs to that set
but not to $\mathcal P_i(\bm{G}_\theta)$, then
\[
\begin{aligned}
\tfrac12\log(n/d)-\tfrac54\sqrt{\sqrt{\log d}\log(n/d)}-o(1)
 &\le a(\bx_i-\bar\bx)^\top \bm{P}_{T_0:0}\bk_j^{(0)}\\
 &<\tfrac12\log(n/d)-\sqrt{\sqrt{\log d}\log(n/d)} .
\end{aligned}
\]
For such a label, use \eqref{eq:s2-local-class} up to
$r_*(\bm{G}_{\theta_0})$ and \eqref{eq:s2-short-score-step} for the added
iterations. Compare the solutions for $\bm{G}_\theta$ and $\bm{G}_{\theta_0}$
at the same integer $r$.
By \eqref{eq:s2-row-product}, its contribution to the sum in
\eqref{eq:s2-pool-growth} has norm at most
\[
\frac{\sqrt d}{n}\,
\frac{O(\sqrt{\log d})}{\tau^2\sqrt{d/n}\log(n/d)}
\log(n/d)\,e^{\frac12\log(n/d)-c_{31}\sqrt{\log d}+o(1)}
=o(d^{-1/2}).
\]
Use \eqref{eq:s2-short-linear-scores} for the lower bound on each
score, and apply \eqref{eq:s2-pool-cross} for $l\ne i$ at threshold
$\tfrac12\log(n/d)-\tfrac54\sqrt{\sqrt{\log d}\log(n/d)}$.
For a fixed $r$, differences between $\bm{G}_\theta$ and $\bm{G}_{\theta_0}$ satisfy
\[
\begin{aligned}
 &\max_{0\le k\le r,j}\|\Delta\widetilde\bk_j^{(k)}\|_2
 \le\omega_0d^{c_{34}-c_{33}}=o(\omega_0/d),\\
 &\left|\Delta\max_j
       \|\widetilde\bk_j^{(r)}-\bm{P}_{r:0}\widetilde\bk_j^{(0)}\|_2\right|
       \le\omega_0d^{c_{34}-c_{33}}=o(\omega_0/\sqrt d),\\
 &\left|\Delta
 \left[\frac1m\sum_g(a(\bx_i-\bar\bx)^\top\widetilde\bk_g^{(r)})^2\right]^{1/2}\right|
 \le\max_g\big|\Delta[a(\bx_i-\bar\bx)^\top\widetilde\bk_g^{(r)}]\big|
 \le\omega_0d^{c_{34}-c_{33}} .
\end{aligned}
\]
By \eqref{eq:s2-scale-floor}, \eqref{eq:s2-tracking-uniform}, and
\eqref{eq:s2-first-hit-displacements}, these differences are smaller
than the added margins.
Choose $c_{35}>c_{34}+2$ and
$c_{33}>c_{34}+c_{35}+c_{25}+c_{19}+2$.
When a score lies in $[c_{25}\log d-1,c_{25}\log d+1]$,
\eqref{eq:s2-speed} gives a positive lower bound on its rate of increase.
Over the added time, the score attaining $c_{25}\log d$ for
$\bm{G}_{\theta_0}$ gains more than its variation with $\theta$.
Consequently $r_*(\bm{G}_\theta)<\infty$ for every $0\le\theta\le\pi/2$
within the enlarged time bound.

Set $\nabla D_i$ to zero where it is undefined or where
\eqref{eq:s2-moving-derivative} fails.
By \eqref{eq:s2-local-class}, replacing $\max_{j\in\mathcal P_i}$ by $\max_{j\in[m]}$
leaves $r_*$ and \eqref{eq:s2-deficit-integral} unchanged.
On arcs satisfying the enlarged bounds in \eqref{eq:s2-initial-stops} and \eqref{eq:s2-pool-stops},
$D_i$ is locally Lipschitz. Since $\bm{G}_\theta$ has a density,
the chain rule holds almost surely for almost every $\theta$. Integration gives

\[
D_i(\bm{G}')-D_i(\bm{G})
=\int_0^{\pi/2}\nabla D_i(\bm{G}_\theta)\cdot\dot{\bm{G}}_\theta\,d\theta .
\]
Conditioning only on $(\bar\bx,\widehat{\bm{\Sigma}}-\bar\bx\bar\bx^\top)$,
use $\bm{G}_\theta\perp\!\!\!\perp\dot{\bm{G}}_\theta$, \eqref{eq:s2-moving-derivative}
and Jensen's inequality with $2\,d\theta/\pi$ to obtain
\[
\begin{aligned}
\E\exp\!\left(u\int_0^{\pi/2}\nabla D_i(\bm{G}_\theta)\cdot\dot{\bm{G}}_\theta\,d\theta\right)
 &\le \frac2\pi\int_0^{\pi/2}\exp\!\left(\frac{\pi^2u^2}{8}d^{-\beta+o(1)}\right)d\theta .
\end{aligned}
\]
Apply Markov's inequality with $u>0$ and $u<0$, and take a union
bound over $i\in[n]$:
\begin{equation}\label{eq:s2-gaussian-arc}
\begin{aligned}
&\Pp\left\{\max_i|D_i(\bm{G}')-D_i(\bm{G})|>z\mid\bar\bx,(\widehat{\bm{\Sigma}}-\bar\bx\bar\bx^\top)\right\}\le d^{-\omega(1)}+2n\exp\!\left(-\frac{2z^2}{\pi^2d^{-\beta+o(1)}}\right).
\end{aligned}
\end{equation}
Conditional on $(\bar\bx,\widehat{\bm{\Sigma}}-\bar\bx\bar\bx^\top)$,
the variables $D_i$ have the same median by exchangeability.
If $D_i(\bm{G})$ is more than $z$ above or below this median,
independence gives
$|D_i(\bm{G})-D_i(\bm{G}')|>z$
with conditional probability at least $1/2$.
Multiply the bound in \eqref{eq:s2-gaussian-arc} by $2$.
For $z=d^{-\beta/2+(\beta-1/2)/200}/4$, use
$\min_iD_i(\bm{G})=0$ to obtain
\begin{equation}\label{eq:s2-first-deficit}
\max_iD_i(\bm{G})\le d^{-\beta/2+(\beta-1/2)/200}
\end{equation}
except with probability $d^{-\omega(1)}$.
If

\[
\max_{j\in\mathcal P_i}a(\bx_i-\bar\bx)^\top
\widetilde\bk_j(2\eta\sigma^2r_* /(dm);\bm{G})
\le(\beta/2-2(\beta-1/2)/200)\log d,
\]

then \eqref{eq:s2-deficit-integral} gives
\[
\begin{aligned}
D_i(\bm{G})
 &\ge \int_{(\beta/2-2(\beta-1/2)/200)\log d}^{(\beta/2-2(\beta-1/2)/200)\log d+1}
     \frac{du}{(1+u)e^u}\gtrsim \frac{d^{-\beta/2+2(\beta-1/2)/200}}{1+\log d}
 > d^{-\beta/2+(\beta-1/2)/200},
\end{aligned}
\]
This contradicts \eqref{eq:s2-first-deficit}.
Apply \eqref{eq:s2-short-score-step} between
$2\eta\sigma^2r_* /(dm)$ and
$2\eta\sigma^2\lceil r_*\rceil/(dm)$ to obtain \eqref{eq:s2-deficit}
at $T_*^\circ=\lceil r_*\rceil$.
The total failure probability is at most
$
2c_1(e^{-c_2d}+d^{-2})+d^{-4}+d^{-\omega(1)}
 \le (2c_1+1)(e^{-c_2d}+d^{-2}).
$

\end{proof}

To determine which $j\in\mathcal P_i$ reaches $c_{25}\log d$
and how far the other scores remain below it, define $\bk_j(t)$ by the
following differential equation and deletion rule.
Set $\bk_j(0)=\bk_j^{(T_0)}$, $I=[n]$, and $J=[m]$.
Use $\bar\bk_J,\widetilde\bk_{j,J},\bm{H}_i^J,\bm{R}_i^J$ as defined in
\eqref{eq:s2-variables}. While $I,J$ are unchanged, set
\begin{equation}\label{eq:s2-lambdaeq}
\lambda^{I,J}
=-\frac{1+(dn)^{-1}\sum_{i\in I}\E_{\bxi}
       [(a\bx_i+\sigma\bxi)^\top(\bar\bk_J+\bm{H}_i^J)]}
       {\sigma^2+(dn)^{-1}\sum_{i\in I}\|a\bx_i\|_2^2}.
\end{equation}
In $\nabla_{\bk_j}\|\bm{R}_i^J\|_2^2$, hold $\lambda$ fixed while
differentiating, then evaluate at $\lambda=\lambda^{I,J}$:
\begin{equation}\label{eq:s2-retained-mean-ode}
\begin{aligned}
\dot\bk_j
 &=-\frac{m}{2\sigma^2 n(-\lambda^{I,J})}\sum_{i\in I}\E_{\bxi}
       \bigl[\nabla_{\bk_j}\|\bm{R}_i^J\|_2^2\bigr]
       \qquad(j\in J),\\
\dot{\bar\bk}_J
 &=-\frac{m}{|J|n(-\lambda^{I,J})}\sum_{i\in I}
       (a\lambda^{I,J}\bx_i+\bar\bk_J+\E_{\bxi} \bm{H}_i^J).
\end{aligned}
\end{equation}
When
$\max_{j\in\mathcal P_i\cap J}a(\bx_i-\bar\bx)^\top\widetilde\bk_{j,J}
\ge c_{25}\log d$ first holds for some $i\in I$, replace $I,J$ by
\begin{equation}\label{eq:s2-reference-deletion}
\begin{aligned}
 I^+&=I^-\setminus\{i\in I^-:\max_{j\in\mathcal P_i\cap J^-}
       a(\bx_i-\bar\bx)^\top\widetilde\bk_{j,J^-}\ge c_{25}\log d\},\\
 J^+&=J^-\setminus\bigcup_{i\in I^-\setminus I^+}\mathcal P_i
 \qquad(\max\varnothing=-\infty).
\end{aligned}
\end{equation}
Keep $\bk_j(t)$ continuous for $j\in J^+$.
After subtracting the new mean $\bar\bk_{J^+}$, repeat the deletion
if the threshold inequality still holds for some $i\in I^+$.
Let $t_i$ be the time when $i$ is deleted, and write
$\widetilde\bk_j^{\rm cont}(t)=\widetilde\bk_{j,J(t)}(t)$ while
$j\in J(t)$. At $t=t_i$, use the value before deleting $i$ and
$\mathcal P_i$.
To compare these functions with GD, use the times
\begin{equation}\label{eq:s2-normalized-time}
t_r=\frac{2\eta\sigma^2}{dm}\sum_{k=T_0}^{r-1}(-\lambda^{(k)})
       \qquad(r\ge T_0).
\end{equation}
For $r\ge T_0$ and $0\le\theta\le1$, define
\[
 \widetilde\bk_j^{\rm GD}((1-\theta)t_r+\theta t_{r+1})
 =(1-\theta)\widetilde\bk_j^{(r)}+\theta\widetilde\bk_j^{(r+1)}.
\]

\begin{lemma}\label{lem:s2-reference-winners}
Under Assumption~\ref{assumption:memorization}, for all sufficiently large
$d$, with probability at least $1-(2c_1+1)(e^{-c_2d}+d^{-2})$ over the samples
and initialization, $t_i<\infty$ for every $i\in[n]$. There are distinct
$j_i\in\mathcal P_i$ such that, for every $i\in[n]$,
\begin{equation}\label{eq:s2-reference-hit-gap}
\begin{aligned}
a(\bx_i-\bar\bx)^\top \widetilde\bk_{j_i}^{\rm cont}(t_i)
 &=c_{25}\log d+O(m^{-1+o(1)}),\\
\max_{g\in\mathcal P_i\setminus\{j_i\}}
a(\bx_i-\bar\bx)^\top \widetilde\bk_g^{\rm cont}(t_i)
 &\le c_{24}\log d+O(m^{-1+o(1)}).
\end{aligned}
\end{equation}
\end{lemma}

\begin{proof}
On the event in the proof of Lemma~\ref{lem:s2-synchronized-scores},
stop when one of the following conditions holds:
\begin{equation}\label{eq:s2-reference-stops}
\begin{gathered}
 \|\bar\bk_J\|_2>c_{26},\qquad
 \max_{g\in J}\|\widetilde\bk_{g,J}\|_2>2(\log d)^{c_{23}}s_{T_0},\\
 |a(\bx_l-\bar\bx)^\top\widetilde\bk_{g,J}|>c_{26}\log(n/d)
       \quad(g\notin\mathcal P_l),\\
 a(\bx_i-\bar\bx)^\top\widetilde\bk_{g,J}\notin
       [\log(n/d)/3,c_{25}\log d+1]\quad(g\in\mathcal P_i),\\
 \max_l\frac1{|J|}\sum_{g\in J}
       (a(\bx_l-\bar\bx)^\top\widetilde\bk_{g,J})^2
       > 2d^{-(\beta-1/2)/2}.
\end{gathered}
\end{equation}
Here $i\in I$, $l\in[n]$, and $g\in J$.
For $t<\min_i t_i$, also impose \eqref{eq:s2-pool-state-stops},
allowing an additional $1$ in each score margin and doubling the norm
and squared-score bounds.
For $t\ge\min_i t_i$, stop also when
$t-\min_i t_i=d^{-\beta/2+4(\beta-1/2)/200}$.

By \eqref{eq:s2-data}, $\|\bm{H}_i^J\|_2\le\max_{g\in J}\|\widetilde\bk_{g,J}\|_2$
and $|J|\ge m-|\mathcal P|$,
\[
\left|\frac1{dn}\sum_{i\in I}\E_{\bxi}
 [(a\bx_i+\sigma\bxi)^\top(\bar\bk_J+\bm{H}_i^J)]\right|
\lesssim \frac{\|\bar\bk_J\|_2}{d}
       +\frac{\max_{g\in J}\|\widetilde\bk_{g,J}\|_2}{\sqrt d}.
\]
Since $-\lambda^{I,J}\asymp1$, differentiating the right-hand side
of \eqref{eq:s2-retained-mean-ode} under the Gaussian expectation gives
locally bounded derivatives and hence local existence while $I,J$ are fixed.
For fixed features and each update $J^-\mapsto J^+$ in
\eqref{eq:s2-reference-deletion}, including repeated updates at the
same time, we have
\begin{equation}\label{eq:s2-recenter}
\bar\bk_{J^-}-\bar\bk_{J^+}
=\frac1{|J^+|}\sum_{g\in J^-\setminus J^+}\widetilde\bk_{g,J^-},
\qquad
\sum_{J^-\mapsto J^+}\|\bar\bk_{J^-}-\bar\bk_{J^+}\|_2\le m^{-1+o(1)}.
\end{equation}
For the summands with $j\notin\mathcal P_i$, apply
\eqref{eq:s2-nonlinear-sum} and \eqref{eq:s2-weighted-moments-mean}
with features indexed by $J$. Equation \eqref{eq:s2-data} gives
\[
\begin{aligned}
\frac1n\sum_i (a(\bx_i-\bar\bx)^\top\widetilde\bk_{j,J})^2
 &\lesssim \|\widetilde\bk_{j,J}\|_2^2,\\
\frac1n\sum_i\frac1{|J|}\sum_{g\in J}
    (a(\bx_i-\bar\bx)^\top\widetilde\bk_{g,J})^2
 &\lesssim \max_{g\in J}\|\widetilde\bk_{g,J}\|_2^2.
\end{aligned}
\]
Bound
$\max_i|J|^{-1}\sum_{g\in J}
(a(\bx_i-\bar\bx)^\top\widetilde\bk_{g,J})^2$
by \eqref{eq:s2-reference-stops}.
For $j\in\mathcal P_i$, apply \eqref{eq:s2-tilt} and
\eqref{eq:s2-denominator-remainder}.
Subtract the equation for $\bar\bk_J$ from that for $\bk_j$ in
\eqref{eq:s2-retained-mean-ode}. Writing
$q=a(\bx_i-\bar\bx)^\top\widetilde\bk_{j,J}$ gives
\begin{equation}\label{eq:s2-middle-assigned}
\begin{aligned}
\|\dot{\widetilde\bk}_{j,J}\|_2
 &\le s_{T_0}d^{o(1)}\qquad(j\notin\mathcal P),\\
\dot{\widetilde\bk}_{j,J}
 &=\frac{a(\bx_i-\bar\bx)}n(1+q)e^q
   +O\!\left(s_{T_0}d^{o(1)}+
             \frac{\sqrt d}{n}(1+q)e^q\,d^{-(\beta-1/2)/4+o(1)}\right)
       \qquad(j\in\mathcal P_i).
\end{aligned}
\end{equation}
Since $m/|J|=1+m^{-1+o(1)}$, multiply
\eqref{eq:s2-middle-assigned} by $a(\bx_i-\bar\bx)^\top$.
Using $\sqrt d\,s_{T_0}=d^{(1-\beta)/2+o(1)}$ gives
\begin{equation}\label{eq:s2-middle-speed}
c_{43}\le\frac{n\dot q}{d(1+q)e^q}\le c_{40}
\qquad\left(\tfrac14\log d-1\le q\le c_{25}\log d+1\right).
\end{equation}
By \eqref{eq:s2-recenter}, later deletions can decrease $q$
by at most $m^{-1+o(1)}$ in total.
Integrate \eqref{eq:s2-middle-speed} starting from
$q(t)-m^{-1+o(1)}$. For $q(t)\ge c_{25}\log d-m^{-1+o(1)}$, this gives
\begin{equation}\label{eq:s2-short-crossing}
t_i-t\le c_{43}^{-1}\frac nd
     \int_{q(t)-m^{-1+o(1)}}^{c_{25}\log d}\frac{e^{-v}}{1+v}\,dv
     =m^{-1+o(1)} .
\end{equation}
Allow an additional $1$ in each score margin and double the norm
and squared-score bounds.
Equations \eqref{eq:s2-middle-assigned}, \eqref{eq:s2-retained-mean-ode},
and \eqref{eq:s2-recenter} then bound the changes in the features, their
mean, and their scores over a time interval of length $m^{-1/2}$ by
$m^{-1/2+o(1)}$.
For GD, the same conclusion follows from \eqref{eq:s2-speed} and
\eqref{eq:s2-short-score-step}.

For $I=[n]$ and $J=[m]$, evaluate $\lambda^{I,J}$ at
$(\bk_j^{(r)})_{j\in[m]}$ and subtract this value in
\eqref{eq:exact-lambda-recursion}:
\begin{equation}\label{eq:s2-target-track-bound}
\begin{aligned}
\lambda^+-(\lambda^{I,J})^+
 &=\left(1-2\eta\sigma^2(\sigma^2+a^2\tr\widehat{\bm{\Sigma}}/d)\right)
   (\lambda-\lambda^{I,J})+\lambda^{I,J}-(\lambda^{I,J})^+,\\
|(\lambda^{I,J})^+-\lambda^{I,J}|
 &\le \frac{2\eta\sigma^2}{dm}d^{c_{40}},\\
\sup_{T_0\le r\le T_*^\circ}
|\lambda^{(r)}-\lambda^{I,J}((\bk_j^{(r)})_{j\in[m]})|
 &\lesssim m^{-1}d^{c_{40}}+e^{-c_{43}\eta T_0}=m^{-1+o(1)} .
\end{aligned}
\end{equation}
Use \eqref{eq:s2-scalar-derivative} and
\eqref{eq:exact-mean-recursion} to bound
$|(\lambda^{I,J})^+-\lambda^{I,J}|$.
Sum the recurrence from $r=0$ and apply \eqref{eq:s2-checkpoint-time}.

Starting from $(\bk_j^{(r)})_{j\in[m]}$, compare one GD step with
\eqref{eq:s2-retained-mean-ode} over $[t_r,t_{r+1}]$.
Equations \eqref{eq:s2-diag}, \eqref{eq:s2-cross}, and
\eqref{eq:s2-assigned-jacobian-error} bound the difference by
\[
\left(\frac{2\eta\sigma^2}{dm}\right)^2d^{c_{40}}+
  \frac{2\eta\sigma^2}{dm}d^{c_{40}}|\lambda-\lambda^{I,J}|
\le \frac{2\eta\sigma^2}{dm}m^{-1+o(1)}
\]
by \eqref{eq:s2-target-track-bound}; the estimate also holds on
subintervals of $[t_r,t_{r+1}]$.
Stop if
$\max_{i,j}|a(\bx_i-\bar\bx)^\top
(\widetilde\bk_j^{\rm GD}-\widetilde\bk_{j,[m]})|=(\log d)^{-2}$.
By \eqref{eq:s2-row-increments}, replacing the two values of
$(2+q)e^q$ by either one incurs a relative error
$O((\log d)^{-2})$, whose contribution after summation is
$O((\log d)^{-1})$.
Apply \eqref{eq:s2-vary-upper}, \eqref{eq:s2-weight-cancellation}, and
\eqref{eq:s2-scalar-derivative}, then undo the factors $w_j$.
The differences in the features and their mean are bounded by
\[
 d^{O(c_{25})}
 \exp\!\left(o(\log d)+
    \frac{c_{23}\sqrt{\log d}}{\tau^2\sqrt{d/n}\log(n/d)}d^{o(1)}\right)
 \sum_{r=T_0}^{T_*^\circ-1}\frac{2\eta\sigma^2}{dm}\,m^{-1+o(1)}
 =m^{-1+o(1)}.
\]
If $t_{T_*^\circ}\le\min_i t_i$, continue $\bk_j(t)$ to
$\min_i t_i$ using \eqref{eq:s2-short-crossing}.
If $\min_i t_i<t_{T_*^\circ}$, use the GD bounds in
\eqref{eq:s2-speed} and \eqref{eq:s2-short-score-step} to continue to
$t_{T_*^\circ}$. This gives
\begin{equation}\label{eq:s2-first-comparison}
\begin{aligned}
 &|t_{T_*^\circ}-\min_i t_i|+\sup_{0\le t\le\min\{t_{T_*^\circ},\min_i t_i\}}
 \left(\max_j\|\widetilde\bk_j^{\rm GD}(t)-\widetilde\bk_{j,[m]}(t)\|_2
       +\|\bar\bk^{\rm GD}(t)-\bar\bk_{[m]}(t)\|_2\right)
 \le m^{-1+o(1)} .
\end{aligned}
\end{equation}
At a deletion time, use the value
immediately before the deletion.
Use \eqref{eq:s2-first-comparison} and the velocity bounds on the
interval between $t_{T_*^\circ}$ and $\min_i t_i$ to transfer
\eqref{eq:s2-first-deficit} to time $\min_i t_i$.
Starting from the scores in \eqref{eq:s2-deficit}, integrate
\eqref{eq:s2-middle-speed} and account for changes of mean using
\eqref{eq:s2-recenter}.
For $t$ before stopping,
\begin{equation}\label{eq:s2-reference-hit-window}
 \max_i\min(t,t_i)-\min_i t_i
 \lesssim \frac nd\big[d^{-\beta/2+(\beta-1/2)/200}+m^{-1+o(1)}\big]
 =o\!\left(d^{-\beta/2+4(\beta-1/2)/200}\right).
\end{equation}
For $j\notin\mathcal P$, integrate the first bound in
\eqref{eq:s2-middle-assigned}.
For $j\in\mathcal P_i$ with $q((\min_l t_l)^-)<\tfrac14\log d$,
integrate that equation until
$|q(t)-q((\min_l t_l)^-)|=1$ or $j$ is deleted:
\[
 d^{-\beta/2+4(\beta-1/2)/200+o(1)}
  \left(d^{1/4}+\sqrt d\,s_{T_0}\right)+m^{-1+o(1)}=o(1).
\]
If $q((\min_l t_l)^-)\ge\tfrac14\log d$, then
\eqref{eq:s2-middle-speed} and \eqref{eq:s2-recenter} keep
$q(t)\ge\tfrac14\log d-1$ until $j$ is deleted.
Integrating \eqref{eq:s2-middle-assigned} gives
\begin{equation}\label{eq:s2-middle-displacement}
\begin{aligned}
&\|\widetilde\bk_{j,J}(t)-\widetilde\bk_{j,[m]}((\min_i t_i)^-)\|_2\lesssim d^{-\beta/2+4(\beta-1/2)/200+o(1)}s_{T_0}
 +\mathbf1_{j\in\mathcal P}\frac{\log d}{\sqrt d}+m^{-1+o(1)} .
\end{aligned}
\end{equation}
For $j\in\mathcal P_i$ and $l\ne i$, multiply
\eqref{eq:s2-middle-assigned} by $a(\bx_l-\bar\bx)^\top$
and integrate. Equation \eqref{eq:s2-data} bounds the change in this
score by
$
 O\!\left((\log d)^3/\sqrt d
    +d^{-(\beta-1/2)/4+o(1)}\log d
    +d^{-\beta/2+4(\beta-1/2)/200+o(1)}\sqrt d\,s_{T_0}\right)=o(1).
$
Use \eqref{eq:s2-first-comparison}, \eqref{eq:s2-pool-state-stops} and
\eqref{eq:s2-middle-displacement} to get
\begin{equation}\label{eq:s2-middle-rms}
\begin{aligned}
&\max_i\left(\frac1{|J|}\sum_{g\in J\setminus\mathcal P}
  (a(\bx_i-\bar\bx)^\top\widetilde\bk_{g,J})^2\right)^{1/2}\\
&\quad\le s_{T_0}d^{(\beta-1/2)/200+o(1)}
  +d^{-\beta/2+4(\beta-1/2)/200+o(1)}\sqrt d\,s_{T_0}
 \le d^{-(\beta-1/2)/4}.
\end{aligned}
\end{equation}
By \eqref{eq:s2-reference-stops} and \eqref{eq:s2-retained-mean-ode},
\[
\begin{aligned}
\max_i\frac1{|J|}\sum_{g\in J\cap\mathcal P}
 (a(\bx_i-\bar\bx)^\top\widetilde\bk_{g,J})^2
 &\lesssim \frac{|\mathcal P|}{|J|}(\log d)^2=m^{-1+o(1)},\\
\|\bar\bk_J(t)-\bar\bk_{[m]}((\min_i t_i)^-)\|_2
 &\lesssim d^{-\beta/2+4(\beta-1/2)/200}.
\end{aligned}
\]
The feature, mean, and score estimates improve \eqref{eq:s2-reference-stops};
\eqref{eq:s2-reference-hit-window} excludes the time stopping condition.
Hence $t_i<\infty$ for every $i\in[n]$.

To compare one label with a system independent of its initialization,
fix $j\in\mathcal P_i$ and remove $j$ from GD and then from
\eqref{eq:s2-retained-mean-ode} and its deletion rule.
Use superscripts $(1)$ and $(2)$ for the full and deleted systems,
respectively.
Define $\widetilde\bk_{j,J^{(2)}}$ using \eqref{eq:s2-two-label-update}
up to $T_0$. After $T_0$, evaluate its right-hand side with the sum
over $i'\in I^{(2)}$, the index set $J^{(2)}$ in each softmax
denominator and average, and $\lambda=\lambda^{I^{(2)},J^{(2)}}$.
Multiply this increment by
$m/[|J^{(2)}|(2\eta\sigma^2/(dm))(-\lambda^{I^{(2)},J^{(2)}})]$
to define $d\widetilde\bk_{j,J^{(2)}}/dt$ between deletions.
At each update $J^-\mapsto J^+$ in system $(2)$, add
$\bar\bk_{J^-}-\bar\bk_{J^+}$ to $\widetilde\bk_{j,J^{(2)}}$,
as in \eqref{eq:s2-recenter}.
This variable is not used to define the softmax sums,
$I^{(2)},J^{(2)}$, or $\lambda^{I^{(2)},J^{(2)}}$.
Let $t_l^{(1)},t_l^{(2)}$ be the times when $l$ is deleted, and set
\[
 t_c=\inf\{t\ge0:
 a(\bx_i-\bar\bx)^\top\widetilde\bk_{j,J^{(2)}}(t)
 \ge c_{25}\log d\}.
\]
Include the values before and after each deletion update, including
successive updates at the same time.
Use $\inf\varnothing=\infty$ and compare up to
$\min(t_i^{(1)},t_i^{(2)},t_c)$.

By \eqref{eq:s2-retained-prefix} and \eqref{eq:s2-copy-prefix},
the differences at $T_0$ are $m^{-1+o(1)}$.
Removing $j$ changes the right-hand side of
\eqref{eq:s2-retained-mean-ode} by $m^{-1+o(1)}$, by
\eqref{eq:s2-denom-identities} and \eqref{eq:s2-tilted-moments}.
Apply the argument for \eqref{eq:s2-first-comparison} up to

\[
\min\{\min_l t_l^{(1)},\min_l t_l^{(2)},t_c\}.
\]

On an interval $(b,c)$ with no deletion in either system, set
$I=I^{(1)}\cap I^{(2)}$ and $J=J^{(1)}\cap J^{(2)}$.
Subtract the mean over $J$ in each system and write $\delta$ for the
resulting differences:
\[
 \delta(\widetilde\bk,\bar\bk,\lambda)
 =(\widetilde\bk,\bar\bk,\lambda)^{(1)}
 -(\widetilde\bk,\bar\bk,\lambda)^{(2)} .
\]
Let $\bm{f}_j$ be the difference of the two velocities minus the difference
obtained from \eqref{eq:s2-retained-mean-ode} with both index sets
replaced by $I,J$, keeping $\lambda^{I^{(1)},J^{(1)}}$ in $(1)$
and $\lambda^{I^{(2)},J^{(2)}}$ in $(2)$.
Integrate the derivatives along the line segment joining the two
values of $(\widetilde\bk,\bar\bk,\lambda)$:
\[
\frac{d}{ds}\delta\widetilde\bk_j=
 \sum_{g\in J} D_{\widetilde\bk_g}\dot{\widetilde\bk}_j\,\delta\widetilde\bk_g
 +\partial_{\bar\bk}\dot{\widetilde\bk}_j\,\delta\bar\bk
 +\partial_\lambda\dot{\widetilde\bk}_j\,\delta\lambda+\bm{f}_j
 \qquad(j\in J).
\]
For $\widetilde\bk_{j,J^{(2)}}$, include the derivative with respect
to itself and the derivatives with respect to $(\widetilde\bk_g)_{g\in J}$.
The corresponding feature derivatives before restricting to $J$ are
\[
 D_{\widetilde\bk_{j,J^{(2)}}}\dot{\widetilde\bk}_{j,J^{(2)}}\,d\widetilde\bk_{j,J^{(2)}}
 +\sum_{g\in J^{(2)}}D_{\widetilde\bk_{g,J^{(2)}}}\dot{\widetilde\bk}_{j,J^{(2)}}\,
 d\widetilde\bk_{g,J^{(2)}}.
\]
For $j\in\mathcal P_i$, put
$q_j=a(\bx_i-\bar\bx)^\top\widetilde\bk_j$ in system $(1)$.
Divide the equation for $\delta\widetilde\bk_j$ by
$(1+q_j)e^{q_j}$, project onto
$\operatorname{span}(\bx_i-\bar\bx)$ and its orthogonal complement,
and integrate:
\begin{equation}\label{eq:s2-forced-comparison}
\begin{aligned}
&\frac{\delta\widetilde\bk_j(t)}{(1+q_j(t))e^{q_j(t)}}=\frac{(\bx_i-\bar\bx)(\bx_i-\bar\bx)^\top\delta\widetilde\bk_j(b^+)}
         {\|\bx_i-\bar\bx\|_2^2(1+q_j(b^+))e^{q_j(b^+)}}+\frac{\bigl(\Ib_d-(\bx_i-\bar\bx)(\bx_i-\bar\bx)^\top/
                   \|\bx_i-\bar\bx\|_2^2\bigr)\delta\widetilde\bk_j(b^+)}
              {(1+q_j(t))e^{q_j(t)}}\\
&+\int_b^t\left[
 \frac{(\bx_i-\bar\bx)(\bx_i-\bar\bx)^\top}
  {\|\bx_i-\bar\bx\|_2^2(1+q_j(s))e^{q_j(s)}}
 +\frac{\Ib_d-(\bx_i-\bar\bx)(\bx_i-\bar\bx)^\top/\|\bx_i-\bar\bx\|_2^2}
  {(1+q_j(t))e^{q_j(t)}}\right]\\
&\cdot\left\{
 \left[D_{\widetilde\bk_j}\dot{\widetilde\bk}_j-
 \frac{(2+q_j)\dot q_j}{1+q_j}
        \frac{(\bx_i-\bar\bx)(\bx_i-\bar\bx)^\top}{\|\bx_i-\bar\bx\|_2^2}
 \right]\delta\widetilde\bk_j
 +\sum_{g\in J\setminus\{j\}}D_{\widetilde\bk_g}\dot{\widetilde\bk}_j\,\delta\widetilde\bk_g
 \right.\left.
 +\partial_{\bar\bk}\dot{\widetilde\bk}_j\,\delta\bar\bk+
 \partial_\lambda\dot{\widetilde\bk}_j\,\delta\lambda+\bm{f}_j\right\}(s)\,ds.
\end{aligned}
\end{equation}
Sum \eqref{eq:s2-forced-comparison} over intervals with no deletion.
At deletion times, \eqref{eq:s2-recenter} bounds the total change of
$\bar\bk_J$ and the sum of the relative changes in
$(1+q_j)e^{q_j}$ by $m^{-1+o(1)}$:
\[
 \sum_{J^-\mapsto J^+}\|\bar\bk_{J^-}-\bar\bk_{J^+}\|_2
 +\sum_{\substack{J^-\mapsto J^+\\q_j^-,q_j^+\ \mathrm{defined}}}\left|
 \frac{(1+q_j^+)e^{q_j^+}}{(1+q_j^-)e^{q_j^-}}-1\right|
 \le m^{-1+o(1)} .
\]

Set $t_* = \min\{\min_l t_l^{(1)},\min_l t_l^{(2)}\}$.
For $t_*<t\le\min(t_i^{(1)},t_i^{(2)},t_c)$,
$\min(t_l^{(1)},t_l^{(2)})=t_*$ implies $l\ne i$ and $j\notin\mathcal P_l$.
Apply \eqref{eq:s2-short-crossing} to $l$ and \eqref{eq:s2-reference-hit-window} to $(1)$ to get
\[
 t-t_*\le t_i^{(1)}-\min_l t_l^{(1)}+m^{-1+o(1)}
 =o(d^{-\beta/2+4(\beta-1/2)/200}).
\]
Thus \eqref{eq:s2-middle-displacement} and \eqref{eq:s2-middle-rms} apply in $(2)$ up to $t$.
For $s\ge t_*$, apply \eqref{eq:s2-data} to the integrated velocity
bound used in \eqref{eq:s2-middle-displacement}:
\begin{equation}\label{eq:s2-projection-sup}
\left[\sum_i\sup_{s:\,g\in J(s)}
  |a(\bx_i-\bar\bx)^\top\widetilde\bk_{g,J(s)}(s)|^2\right]^{1/2}
\le\sqrt n\,s_{T_0}d^{o(1)} .
\end{equation}
Square \eqref{eq:s2-projection-sup}, sum over $g$, and use
$|J(s)|=m-m^{o(1)}$:
\[
\frac1n\sum_i\sup_s\frac1{|J(s)|}\sum_{g\in J(s)}
  (a(\bx_i-\bar\bx)^\top\widetilde\bk_{g,J(s)}(s))^2
\le s_{T_0}^2d^{o(1)} .
\]
Combine this sum with the bound on
$\max_i|J(s)|^{-1}\sum_{g\in J(s)}
(a(\bx_i-\bar\bx)^\top\widetilde\bk_{g,J(s)}(s))^2$
in \eqref{eq:s2-reference-stops}:
\begin{equation}\label{eq:s2-row-window-2}
\left[\sum_i\sup_s\left(
  \frac1{|J(s)|}\sum_{g\in J(s)}
      (a(\bx_i-\bar\bx)^\top\widetilde\bk_{g,J(s)}(s))^2
                \right)^2\right]^{1/2}
\le\sqrt n\,s_{T_0}d^{o(1)}.
\end{equation}
For $i$ with
$\mathbf1_{\{s<t_i^{(1)}\}}\ne\mathbf1_{\{s<t_i^{(2)}\}}$
and $j\notin\mathcal P_i$, decompose the $i$-th contribution to the
velocity as $n^{-1}[a(\bx_i-\bar\bx)A'_{ij}+\bm{E}''_{ij}]$.
Equations \eqref{eq:s2-tilt} and \eqref{eq:s2-denominator-remainder} give
\begin{equation}\label{eq:s2-window-row}
 |A'_{ij}|+\|\bm{E}''_{ij}\|_2\le d^{o(1)}
 \left(|a(\bx_i-\bar\bx)^\top\widetilde\bk_{j,J}|
 +s_{T_0}+
 \frac1{|J|}\sum_{g\in J}(a(\bx_i-\bar\bx)^\top\widetilde\bk_{g,J})^2\right).
\end{equation}
Integrate \eqref{eq:s2-window-row} over the times when
$\mathbf1_{\{s<t_i^{(1)}\}}\ne\mathbf1_{\{s<t_i^{(2)}\}}$,
then sum over $i$ in \eqref{eq:s2-forced-comparison}.
Use \eqref{eq:s2-data}, \eqref{eq:s2-projection-sup}, and
\eqref{eq:s2-row-window-2}.
Replacing the denominators and means for $J^{(1)},J^{(2)}$ by those
for $J^{(1)}\cap J^{(2)}$ costs $m^{-1+o(1)}$, by
\eqref{eq:s2-denom-identities} and \eqref{eq:s2-recenter}.
For $t<t_*$ set $L(t)=0$. For $t\ge t_*$, define
\begin{equation}\label{eq:s2-comparison-norms}
\begin{aligned}
 L(t)&=\max_{l\in[n]}|\min(t_l^{(1)},t)-\min(t_l^{(2)},t)|,\\
 U(t)&=\max\Biggl\{
  \sup_{\substack{t_*\le s\le t\\
    g\in(J^{(1)}(s^-)\cap J^{(2)}(s^-))\setminus\mathcal P}}
  \|\delta\widetilde\bk_g(s)\|_2,
  \sup_{\substack{l\in[n],\ t_*\le s\le\min(t,t_l^{(1)},t_l^{(2)})\\
    g\in\mathcal P_l\cap((J^{(1)}(s^-)\cap J^{(2)}(s^-))\cup\{j\})\\
    q_g(t_*^-)<\tfrac14\log d}}
  \|\delta\widetilde\bk_g(s)\|_2\Biggr\},\\
 V(t)&=
  \sup_{\substack{l\in[n],\ t_*\le s\le\min(t,t_l^{(1)},t_l^{(2)})\\
    g\in\mathcal P_l\cap((J^{(1)}(s^-)\cap J^{(2)}(s^-))\cup\{j\})\quad
    q_g(t_*^-)\ge\tfrac14\log d}}
  \frac{\|\delta\widetilde\bk_g(s)\|_2}{(1+q_g(s))e^{q_g(s)}} .
\end{aligned}
\end{equation}
In the suprema, take
$g\in J^{(1)}(s^-)\cap J^{(2)}(s^-)$ and also include $g=j$
using $\widetilde\bk_{j,J^{(2)}}$.
For $g\in\mathcal P_l$, take
$t_*\le s\le\min(t,t_l^{(1)},t_l^{(2)})$; for $g\notin\mathcal P$,
take $t_*\le s\le t$. At deletion endpoints, use the values before deletion.
In $U(t)$ restrict to $g\notin\mathcal P$ or
$q_g(t_*^-)<\tfrac14\log d$; in $V(t)$ restrict to
$g\in\mathcal P_l$ with $q_g(t_*^-)\ge\tfrac14\log d$.
Stop when the absolute difference of any compared score reaches
$(\log d)^{-2}$.

Subtract \eqref{eq:s2-lambdaeq}. By \eqref{eq:s2-scalar-derivative} and
\eqref{eq:s2-tilted-moments},
\[
\begin{aligned}
|\delta\lambda(s)|
&\lesssim d^{o(1)}(\|\delta\bar\bk(s)\|_2+U(t))
 +m^{-1+o(1)}(1+V(t))+\frac1n\sum_l
 |\mathbf1_{\{s<t_l^{(1)}\}}-\mathbf1_{\{s<t_l^{(2)}\}}| .
\end{aligned}
\]
In \eqref{eq:s2-retained-mean-ode}, $\lambda^{I,J}/(-\lambda^{I,J})=-1$.
By \eqref{eq:s2-data},
\[
\frac1n\left\|\sum_l a\bx_l
  [\min(t,t_l^{(1)})-\min(t,t_l^{(2)})]\right\|_2
\lesssim L(t).
\]
Integrate the equation for $\delta\bar\bk$ in
\eqref{eq:s2-retained-mean-ode}.
Since $(t-t_*)d^{o(1)}=o(1)$, move
$(t-t_*)d^{o(1)}\sup_{t_*\le s\le t}\|\delta\bar\bk(s)\|_2$
to the left:
\begin{equation}\label{eq:s2-omitted-mean-scalar}
\begin{aligned}
\sup_{t_*\le s\le t}\|\delta\bar\bk(s)\|_2+
\int_{t_*}^t|\delta\lambda(s)|\,ds
 &\le d^{o(1)}L(t)+(t-t_*)d^{o(1)}U(t)\\
 &\quad+m^{-1+o(1)}(1+V(t)).
\end{aligned}
\end{equation}
Holding $(\widetilde\bk_g)_{g\in J}$ fixed, differentiate
$\bm{R}_i^J/(-\lambda)$ with respect to $(\bar\bk,\lambda)$:
\begin{equation}\label{eq:s2-normalized-residual-derivative}
D_{(\bar\bk,\lambda)}\left(\frac{\bm{R}_i^J}{-\lambda}\right)
 [\delta\bar\bk,\delta\lambda]
 =-\frac{\sigma\,\delta\bar\bk}{\lambda}
 +\frac{\sigma(\bar\bk+\bm{H}_i^J)+\bxi}{\lambda^2}\delta\lambda .
\end{equation}
By \eqref{eq:s2-tilt}, \eqref{eq:s2-matrix-ibp}, and \eqref{eq:s2-row-window-2},
\begin{equation}\label{eq:s2-parameter-derivative-bound}
\|\partial_{\bar\bk}\dot{\widetilde\bk}_j\|_{\op}
+\|\partial_\lambda\dot{\widetilde\bk}_j\|_2
\lesssim s_{T_0}d^{o(1)}
+\frac{(1+q_j)e^{q_j}}n(1+\sqrt d\,s_{T_0}d^{o(1)}),
\end{equation}
For $j\notin\mathcal P$, omit
$n^{-1}(1+q_j)e^{q_j}(1+\sqrt d\,s_{T_0}d^{o(1)})$.
If $j\notin\mathcal P$ or $q_j(t_*^-)<\tfrac14\log d$,
the bound in \eqref{eq:s2-parameter-derivative-bound} is
$O(s_{T_0}d^{o(1)})$.
If $j\in\mathcal P_i$ and $q_j(t_*^-)\ge\tfrac14\log d$,
then $q_j\ge\tfrac14\log d-1$ by \eqref{eq:s2-middle-speed} and \eqref{eq:s2-recenter}.
Dividing \eqref{eq:s2-parameter-derivative-bound} by $(1+q_j)e^{q_j}$ gives the upper bound $s_{T_0}d^{-1/4+o(1)}$.

Apply \eqref{eq:s2-assigned-jacobian-error} with
\eqref{eq:s2-middle-rms} and \eqref{eq:s2-middle-displacement},
while the absolute differences of the compared scores are at most
$(\log d)^{-2}$:
\[
\int\left\|D_{\widetilde\bk_j}\dot{\widetilde\bk}_j-
  \frac{(2+q_j)\dot q_j}{1+q_j}
  \frac{(\bx_i-\bar\bx)(\bx_i-\bar\bx)^\top}{\|\bx_i-\bar\bx\|_2^2}
       \right\|_{\op}\,ds=o(1).
\]
Apply \eqref{eq:s2-cross} and \eqref{eq:s2-row-matrix-average} to
$g\ne j$, and insert \eqref{eq:s2-omitted-mean-scalar} in
\eqref{eq:s2-forced-comparison}:
\[
\begin{aligned}
U(t)&\le s_{T_0}d^{o(1)}L(t)
  +O((t-t_*)d^{1/4+o(1)})U(t)+m^{-1+o(1)}(1+V(t)),\\
V(t)&\le s_{T_0}d^{-1/4+o(1)}L(t)
  +(t-t_*)d^{o(1)}U(t)+o(1)V(t)+m^{-1+o(1)}.
\end{aligned}
\]
Since $(t-t_*)d^{o(1)}=o(d^{-1/4})$, absorb the multiples of
$U(t),V(t)$ on their respective right-hand sides and substitute the
bound for $U(t)$ into that for $V(t)$:
\[
\begin{aligned}
U(t)&\le s_{T_0}d^{o(1)}L(t)+m^{-1+o(1)},\\
V(t)&\le s_{T_0}d^{-1/4+o(1)}L(t)+m^{-1+o(1)}.
\end{aligned}
\]
For $l\ne i$, suppose $t_l^{(1)}\le t_l^{(2)}$.
A label whose score is at least $c_{25}\log d$ in system $(1)$ at
$t_l^{(1)}$ has score
$q\ge c_{25}\log d-(\log d)^{-2}-m^{-1+o(1)}$
in system $(2)$ at that time.
Integrate \eqref{eq:s2-middle-speed} until $\min\{t,t_l^{(2)}\}$.
The same argument applies with $(1)$ and $(2)$ exchanged.
The elapsed time is bounded by
\[
 c_{40}\frac nd\,\frac{c_{25}\log d-q+m^{-1+o(1)}}{(1+q)e^q}
 \le d^{1/2+o(1)}V(t)+m^{-1+o(1)} .
\]
Equation \eqref{eq:s2-recenter} bounds the total decrease of the
score caused by deletions by $m^{-1+o(1)}$.
For $s<\min(t_i^{(1)},t_i^{(2)},t_c)$,
$\mathbf1_{\{s<t_i^{(1)}\}}=\mathbf1_{\{s<t_i^{(2)}\}}=1$.
Hence
\[
L(t)\le d^{1/4-\beta/2+o(1)}L(t)+m^{-1+o(1)}.
\]
Use $d^{1/4-\beta/2+o(1)}=o(1)$ to absorb the multiple of $L(t)$.
Substitute into the bounds for $U(t),V(t)$ and undo the weight using
$(1+q_g)e^{q_g}\le d^{O(c_{25})}$.
Continue to the later deletion time by \eqref{eq:s2-short-crossing}:
\begin{equation}\label{eq:s2-omitted-comparison}
\begin{aligned}
 &L(t)+\max_{g\in J^{(1)}(t)\cap J^{(2)}(t)}
  \|\widetilde\bk_{g,J^{(1)}}(t)-\widetilde\bk_{g,J^{(2)}}(t)\|_2\\
 &\qquad+\|\widetilde\bk_{j,J^{(1)}}(t)-\widetilde\bk_{j,J^{(2)}}(t)\|_2
 \le m^{-1+o(1)}
 \qquad(t\le\min(t_i^{(1)},t_i^{(2)},t_c)).
\end{aligned}
\end{equation}

Let $j_i$ maximize
$a(\bx_i-\bar\bx)^\top\widetilde\bk_{g,J^{(1)}}(t_i^{(1)})$
over $g\in\mathcal P_i$, with ties broken by independent symmetric
priorities.
Suppose $j\ne j_i$ and
$a(\bx_i-\bar\bx)^\top\widetilde\bk_{j,J^{(1)}}(t_i^{(1)})
\ge c_{24}\log d$.
Compare the systems up to $\min(t_i^{(1)},t_i^{(2)},t_c)$ using
\eqref{eq:s2-omitted-comparison} and \eqref{eq:s2-short-crossing}:
\[
\begin{aligned}
\min(t_i^{(1)},t_i^{(2)})\le t_c&\ \Longrightarrow\
 |t_i^{(1)}-t_i^{(2)}|\le m^{-1+o(1)},\\
t_c<\min(t_i^{(1)},t_i^{(2)})&\ \Longrightarrow\
 t_i^{(1)}\le t_c+m^{-1+o(1)} .
\end{aligned}
\]
If $t_c<\min(t_i^{(1)},t_i^{(2)})$, bound the change in the score
of $j_i$ between $t_c$ and $t_i^{(1)}$ and compare its value at $t_c$
in the two systems.
Together with \eqref{eq:s2-recenter}, this gives
\begin{equation}\label{eq:s2-omitted-event}
\begin{aligned}
|t_i^{(1)}-t_i^{(2)}| &\le m^{-1+o(1)},\\
a(\bx_i-\bar\bx)^\top\widetilde\bk_{j,J^{(2)}}(t_i^{(2)})
 &\ge c_{24}\log d-m^{-1+o(1)} \qquad(t_c>t_i^{(2)}).
\end{aligned}
\end{equation}
For the score bound in \eqref{eq:s2-omitted-event}, compare
$\widetilde\bk_{j,J^{(1)}}$ and $\widetilde\bk_{j,J^{(2)}}$
at $\min(t_i^{(1)},t_i^{(2)})$, then continue to the respective deletion
times using \eqref{eq:s2-short-crossing}.
If $\mathcal P_i=\{j\}$, the event $j\ne j_i$ is empty.

Hold the data, $(\bk_g^{(0)})_{g\ne j}$, and the component of
$\bk_j^{(0)}$ orthogonal to $\bm{P}_{T_0:0}^\top a(\bx_i-\bar\bx)$ fixed.
Vary only
\[
 Z=\frac{\sqrt d}{\omega_0}
 \frac{a(\bx_i-\bar\bx)^\top \bm{P}_{T_0:0}\bk_j^{(0)}}
 {\|\bm{P}_{T_0:0}^\top a(\bx_i-\bar\bx)\|_2},
 \qquad Z\sim N(0,1).
\]
Equations \eqref{eq:s2-local-class}, \eqref{eq:s2-first-comparison},
and \eqref{eq:s2-middle-assigned} imply
\[
a(\bx_i-\bar\bx)^\top\widetilde\bk_{j,J^{(1)}}(t_i^{(1)})\ge c_{24}\log d
\ \Longrightarrow\
a(\bx_i-\bar\bx)^\top \bm{P}_{T_0:0}\bk_j^{(0)}
\ge\tfrac12\log(n/d)-c_{32}\sqrt{\log d}.
\]
For $|\Delta Z|\le(\log m)^{-1/2}$, the change of any score
$a(\bx_l-\bar\bx)^\top \bm{P}_{T_0:0}\bk_j^{(0)}$ is at most
\[
 \max_l\|a(\bx_l-\bar\bx)\|_2\,\|\bm{P}_{T_0:0}\|_{\op}
         \frac{\omega_0}{\sqrt{d\log m}}
 \le d^{-\beta+o(1)}
\]
by \eqref{eq:s2-propagator}.
Thus \eqref{eq:s2-pools} and \eqref{eq:s2-pool-cross} give
$\mathcal P_l(Z+\Delta Z)=\mathcal P_l(Z)$ for every $l\in[n]$.
As $Z$ varies to $Z+\Delta Z$, replace $c_{16}$ by $c_{16}/2$ in \eqref{eq:s2-initial-stops}
and double the upper bounds on the norms, $\max_i m^{-1}\sum_g q_{ig}^2$
and $|\lambda^{(r)}|+\|\bar\bk^{(r)}\|_2$.
Up to the first equality, \eqref{eq:s2-vary-before} and \eqref{eq:s2-vary-common-before} give, for $r\le T_0$,
\[
 |\Delta Z|\sqrt d\max_g\|\partial_Z\widetilde\bk_g^{(r)}\|_2
 \le s_r d^{o(1)}/\sqrt{\log m}=o(s_r),\qquad
 |\Delta Z|(\|\partial_Z\bar\bk^{(r)}\|_2+d|\partial_Z\lambda^{(r)}|)=o(1).
\]
By \eqref{eq:s2-data} and \eqref{eq:s2-propagator}, the enlarged bounds in \eqref{eq:s2-initial-stops} remain strict.

The system with $j$ removed does not depend on $Z$.
Differentiate \eqref{eq:s2-two-label-update} with respect to $Z$ while
keeping that system fixed.
Sum \eqref{eq:s2-diag-average} using \eqref{eq:s2-propagator-sum} and
\eqref{eq:s2-retained-prefix}. For fixed $J_0>0$, this gives
\begin{equation}\label{eq:s2-tag-in}
\left\|\partial_Z\widetilde\bk_{j,J^{(2)}}(0)
 -\frac{\omega_0}{\sqrt d}\bm{P}_{T_0:0}
  \frac{\bm{P}_{T_0:0}^\top a(\bx_i-\bar\bx)}
       {\|\bm{P}_{T_0:0}^\top a(\bx_i-\bar\bx)\|_2}\right\|_2
\le \frac{s_{T_0}}{\sqrt d}o((\log d)^{-J_0}).
\end{equation}
Write $q(t)=a(\bx_i-\bar\bx)^\top
\widetilde\bk_{j,J^{(2)}}(t)$.
At $Z+\Delta Z$, substitute $\widetilde\bk_{j,J^{(2)}}(t)$ for $\widetilde\bk_j^{(r)}$
in \eqref{eq:s2-pool-state-stops} for $j\in\mathcal P_i$.
For $t<\min(t_c,\min_l t_l^{(2)})$, stop at equality in any bound on
$\|\widetilde\bk_{j,J^{(2)}}(t)\|_2$ or $a(\bx_l-\bar\bx)^\top\widetilde\bk_{j,J^{(2)}}(t)$, or if
\[
\|\widetilde\bk_{j,J^{(2)}}(t)-e^{2a^2t\bm{D}}\widetilde\bk_{j,J^{(2)}}(0)\|_2
> c_{40}\log d/\sqrt d .
\]
At $Z$, \eqref{eq:s2-first-comparison}, \eqref{eq:s2-short-crossing}, \eqref{eq:s2-omitted-event} and \eqref{eq:s2-reference-hit-window} give
\[
\begin{aligned}
 |\min_l t_l^{(2)}-t_{T_*^\circ}|+|t_i^{(2)}-t_i^{(1)}|&\le m^{-1+o(1)},\\
 t_i^{(2)}-\min_l t_l^{(2)}&=o(d^{-\beta/2+4(\beta-1/2)/200}).
\end{aligned}
\]
Changing $Z$ leaves $(t_l^{(2)})_l$ fixed.
For $t<\min(t_c,\min_l t_l^{(2)})$ at $Z+\Delta Z$, choose $T_0\le r\le T_*^\circ$
with $|t-t_r|\le m^{-1+o(1)}$ at $Z$.
By \eqref{eq:s2-common-after-T0}, \eqref{eq:s2-affine-factor},
\eqref{eq:s2-tracking-uniform} and \eqref{eq:s2-copy-prefix},
\[
 \left\|e^{2a^2t\bm{D}}\left.\widetilde\bk_{j,J^{(2)}}(0)\right|_{Z+\Delta Z}
 -\left.\bm{P}_{r:0}\widetilde\bk_j^{(0)}\right|_Z\right\|_2=o(d^{-1/2}).
\]
Use \eqref{eq:s2-trunc} at $Z$ in \eqref{eq:s2-row-energy}.
Integrate \eqref{eq:s2-before-hit-step} with $Z_i^{J^{(2)}}$ in place of $Z_i^{[m]}$
after dividing by $-\lambda^{I^{(2)},J^{(2)}}$ to obtain
\begin{equation}\label{eq:s2-copy-before-global}
\begin{aligned}
&\left\|\widetilde\bk_{j,J^{(2)}}(t)-e^{2a^2t\bm{D}}\widetilde\bk_{j,J^{(2)}}(0)
 -\int_0^t e^{2a^2(t-s)\bm{D}}\frac{a(\bx_i-\bar\bx)}n(1+q(s))e^{q(s)}\,ds\right\|_2\\
&\quad\le\frac{O(d^{-c_{21}}+e^{-c_{21}\log(n/d)})}{\sqrt d}
   \frac{a^2\|\bx_i-\bar\bx\|_2^2}{n}\int_0^t(1+q(s))e^{q(s)}\,ds
    +o(d^{-1/2}).
\end{aligned}
\end{equation}
For $l\ne i$, use \eqref{eq:s2-bulk-sparse-int}.
Equations \eqref{eq:s2-affine-tail} and \eqref{eq:s2-first-comparison}
give the linear operator $2a^2\bm{D}$ in the normalized time.
Multiply \eqref{eq:s2-copy-before-global} by $a(\bx_i-\bar\bx)^\top$.
By \eqref{eq:s2-spectral-edge},
$\frac{(\bx_i-\bar\bx)^\top e^{2a^2(t-s)\bm{D}}(\bx_i-\bar\bx)}
{\|\bx_i-\bar\bx\|_2^2}=1+o(1)$.
Move the $o(1)$ multiple of the integral to the left:
\begin{equation}\label{eq:s2-copy-force-integral}
\frac{a^2\|\bx_i-\bar\bx\|_2^2}{n}\int_0^t(1+q(s))e^{q(s)}\,ds
\lesssim q(t)+\log(n/d).
\end{equation}
Insert \eqref{eq:s2-copy-force-integral} into \eqref{eq:s2-copy-before-global}.
Use \eqref{eq:s2-haar-quadratic} with $2a^2(t-s)$ in place of $\nu_r-\nu_l$
in \eqref{eq:s2-projected-propagator-matrix}.
By \eqref{eq:s2-pool-cross} and \eqref{eq:s2-short-linear-scores} at $Z$, for large $c_{40}$,
\[
\begin{aligned}
 \|\widetilde\bk_{j,J^{(2)}}(t)-e^{2a^2t\bm{D}}\widetilde\bk_{j,J^{(2)}}(0)\|_2
 &<c_{40}\log d/\sqrt d=o(s_{T_0}),\\
 q(t)&\ge\tfrac12\log(n/d)-o(\log(n/d)),\\
 \max_{l\ne i}|a(\bx_l-\bar\bx)^\top\widetilde\bk_{j,J^{(2)}}(t)|
 &\le c_{23}\log(n/d)\left(\frac{\sqrt{\log d}}{\log(n/d)}\right)^{1/6}
 +O(\sqrt{\log d}).
\end{aligned}
\]
For $\min_l t_l^{(2)}\le t\le\min(t_c,t_i^{(2)})$, integrate \eqref{eq:s2-middle-assigned}
and apply \eqref{eq:s2-recenter} to obtain
\[
\begin{aligned}
 q(t)&\ge q((\min_l t_l^{(2)})^-)-o(1),\\
 \max_{l\ne i}|a(\bx_l-\bar\bx)^\top
 (\widetilde\bk_{j,J^{(2)}}(t)-\widetilde\bk_{j,J^{(2)}}((\min_h t_h^{(2)})^-))|&=o(1).
\end{aligned}
\]

At $Z+\Delta Z$, compare $(1)$ and $(2)$ until
$\max_{l\in[n],\,g\in J\cup\{j\}}|a(\bx_l-\bar\bx)^\top\delta\widetilde\bk_g|=(\log d)^{-2}$.
For $t\le\min(t_*,t_c)$, take left limits at $t_*$.
Applying \eqref{eq:s2-middle-speed} whenever $\max_{g\in\mathcal P}q_g\ge\tfrac14\log d$ gives
\[
 \frac dn\int_0^t\max_{g\in\mathcal P}(1+q_g(s))e^{q_g(s)}\,ds
 \le t\,d^{1/4+o(1)}+\frac{c_{25}\log d+1}{c_{43}} .
\]
By \eqref{eq:s2-retained-prefix}, \eqref{eq:s2-copy-prefix},
\eqref{eq:s2-assigned-jacobian-error} and \eqref{eq:s2-cross}, Gronwall's inequality gives
\[
 \|\delta\bar\bk(t)\|_2+\max_{g\in J\cup\{j\}}\|\delta\widetilde\bk_g(t)\|_2
 \le m^{-1+o(1)}\exp(d^{1/4+o(1)})=m^{-1+o(1)}.
\]
For $g\ne j$, $\widetilde\bk_{g,J^{(2)}}$ is independent of $Z$.
Apply \eqref{eq:s2-first-comparison} and \eqref{eq:s2-omitted-comparison} at $Z$ up to
$\min(t_{T_*^\circ},t_*,t_c)$, then \eqref{eq:s2-middle-assigned} and \eqref{eq:s2-recenter}
for at most $m^{-1+o(1)}$ more time to obtain
\[
 \max_{g\ne j}\left\|\left.\widetilde\bk_{g,J^{(1)}}(t)\right|_{Z+\Delta Z}
 -\left.\widetilde\bk_g^{(r)}\right|_Z\right\|_2\le m^{-1+o(1)}
 \qquad(|t-t_r|\le m^{-1+o(1)}\text{ at } Z).
\]
For $g=j$, use $m^{-1}\max_l|a(\bx_l-\bar\bx)^\top\widetilde\bk_{j,J^{(1)}}|^2
=O((\log d)^2/m)=o(s_{T_0}^2)$ in \eqref{eq:s2-pool-state-stops}.
For $t_*<t\le\min(t_i^{(1)},t_i^{(2)},t_c)$, \eqref{eq:s2-short-crossing} gives
\[
 t-t_*\le t_i^{(2)}-\min_l t_l^{(2)}+m^{-1+o(1)}
 =o(d^{-\beta/2+4(\beta-1/2)/200}).
\]
Thus \eqref{eq:s2-middle-displacement} and \eqref{eq:s2-middle-rms} hold up to $t$.
Repeat \eqref{eq:s2-forced-comparison} and \eqref{eq:s2-omitted-mean-scalar} to obtain
\[
 L(t)\le d^{1/2+o(1)}V(t)+m^{-1+o(1)}
 \le d^{1/4-\beta/2+o(1)}L(t)+m^{-1+o(1)}.
\]
Since $\beta>1/2$, \eqref{eq:s2-omitted-comparison} follows at $Z+\Delta Z$.
By \eqref{eq:s2-short-crossing}, $(1)$ deletes $i$ before stopping,
with $t_i^{(1)}\le\min(t_c,t_i^{(2)})+m^{-1+o(1)}$.

Differentiate the equation for $\widetilde\bk_{j,J^{(2)}}$
with respect to this variable. Separate $2a^2\bm{D}$ and the matrix
\[
 \frac{(2+q)e^q}n\,a^2(\bx_i-\bar\bx)(\bx_i-\bar\bx)^\top .
\]
The difference between this derivative and the sum of $2a^2\bm{D}$
and $n^{-1}(2+q)e^qa^2(\bx_i-\bar\bx)(\bx_i-\bar\bx)^\top$
has integrated operator norm $o((\log d)^{-J_0})$, by
\eqref{eq:s2-affine-tail}, \eqref{eq:s2-assigned-jacobian-error},
\eqref{eq:s2-diag-average}, and \eqref{eq:s2-copy-force-integral}.
For disjoint intervals $[u_b,v_b]\subset[0,t]$,
\eqref{eq:s2-spectral-edge} gives
\[
\prod_b
\frac{(\bx_i-\bar\bx)^\top e^{2a^2(v_b-u_b)\bm{D}}(\bx_i-\bar\bx)}
{\|\bx_i-\bar\bx\|_2^2}
=\exp\big[O(t\|\bm{D}\|_{\op})\big]=1+o(1).
\]
Use $\bm{D}e^{\nu_{T_0}\bm{D}}=e^{\nu_{T_0}\bm{D}}\bm{D}$ in
\eqref{eq:s2-affine-factor} to estimate the projection of
$\partial_Z\widetilde\bk_{j,J^{(2)}}(0)$ in \eqref{eq:s2-tag-in}.
Iterate Duhamel's formula and sum the resulting integrals over
$0<s_1<\cdots<s_k<t$:
\begin{equation}\label{eq:s2-copy-derivative-growth}
\begin{aligned}
\frac{\partial_Z q(t)}{\partial_Z q(0)}
 &\asymp
 \exp\!\left(\int_0^t
       \frac{a^2\|\bx_i-\bar\bx\|_2^2}n(2+q)e^q\,ds\right),\\
\frac{\|\partial_Z\widetilde\bk_{j,J^{(2)}}(t)\|_2}{\partial_Z q(t)}
 &\le\frac{(\log d)^{c_{40}}}{\sqrt d}.
\end{aligned}
\end{equation}
For the scalar integrals, use
\[
\begin{aligned}
 &\int_{0<s_1<\cdots<s_k<t}
 \prod_{h=1}^k\frac{a^2\|\bx_i-\bar\bx\|_2^2}{n}
 (2+q(s_h))e^{q(s_h)}\,ds_1\cdots ds_k=\frac1{k!}
 \left(\int_0^t\frac{a^2\|\bx_i-\bar\bx\|_2^2}{n}
 (2+q(s))e^{q(s)}\,ds\right)^k.
\end{aligned}
\]
After division by the exponential in \eqref{eq:s2-copy-derivative-growth},
Duhamel's formula bounds the error by
\[
 o((\log d)^{-J_0})\|\partial_Z\widetilde\bk_{j,J^{(2)}}(0)\|_2.
\]
Use \eqref{eq:s2-row-variance-linear} to bound

\[
a(\bx_i-\bar\bx)^\top\partial_Z\widetilde\bk_{j,J^{(2)}}(0).
\]

For $t\le\min(t_c,\min_l t_l^{(2)})$ at $Z+\Delta Z$, choose $r$ with $|t-t_r|\le m^{-1+o(1)}$ at $Z$.
By \eqref{eq:conc-kmean}, \eqref{eq:s2-spectral-edge} and \eqref{eq:s2-short-linear-scores},
\[
\begin{aligned}
 &\left|a(\bx_i-\bar\bx)^\top\bm{D}e^{2a^2t\bm{D}}
       \left.\widetilde\bk_{j,J^{(2)}}(0)\right|_{Z+\Delta Z}\right|\\
 &\quad\le \left|a(\bx_i-\bar\bx)^\top\bm{D}\bm{P}_{r:0}
     \left.\bk_j^{(0)}\right|_Z\right|+o(\tau^2\sqrt{d/n})
 \lesssim\tau^2\sqrt{d/n}\log(n/d).
\end{aligned}
\]
Use \eqref{eq:s2-copy-before-global} and \eqref{eq:s2-copy-force-integral} in
\eqref{eq:s2-before-hit-step} with $Z_i^{J^{(2)}}$ and divide by $-\lambda^{I^{(2)},J^{(2)}}$ to get
\[
\begin{aligned}
\left|\dot q-\frac{a^2\|\bx_i-\bar\bx\|_2^2}{n}(1+q)e^q\right|
 &\lesssim \tau^2\sqrt{d/n}(1+q)+(d^{-c_{21}}+e^{-c_{21}\log(n/d)})\frac dn(1+q)e^q .
\end{aligned}
\]
For $q\ge\tfrac12\log(n/d)+c_{28}$, compare the logarithmic
derivative of the exponential in \eqref{eq:s2-copy-derivative-growth}
with $\frac{d}{dt}\log((1+q)e^q)$.
Equation \eqref{eq:s2-weight-cancellation} gives
\[
 \tau^2\sqrt{d/n}\frac nd
 \int_{\frac12\log(n/d)+c_{28}}^\infty e^{-u}\,du=O(1).
\]
Use \eqref{eq:s2-copy-force-integral} to integrate the error
proportional to $(1+q)e^q$.
For $0\le t\le\min(t_c,\min_l t_l^{(2)})$, taking the left limit at $\min_l t_l^{(2)}$,
\begin{equation}\label{eq:s2-vary-lower}
\frac{\partial_Z q}{(1+q)e^q}
\gtrsim \frac{\omega_0\|\bm{P}_{T_0:0}^\top a(\bx_i-\bar\bx)\|_2}{\sqrt d}
 \frac{e^{-c_{28}}\sqrt{d/n}}{1+\tfrac12\log(n/d)+c_{28}}
\qquad\left(q\ge\tfrac12\log(n/d)+c_{28}\right).
\end{equation}
For $t\ge\min_l t_l^{(2)}$, apply
\eqref{eq:s2-forced-comparison} to
$\partial_Z\widetilde\bk_{j,J^{(2)}}$.
The variables $(\widetilde\bk_{g,J^{(2)}})_{g\in J^{(2)}}$,
$\bar\bk_{J^{(2)}}$, and $\lambda^{I^{(2)},J^{(2)}}$ have zero
$Z$-derivative because the system with $j$ removed is independent of $Z$.
Use \eqref{eq:s2-middle-rms} in \eqref{eq:s2-assigned-jacobian-error};
the integrated error is
\[
 O\!\left(d^{-\beta/2+4(\beta-1/2)/200+o(1)}(1+\sqrt d\,s_{T_0})
    +d^{-(\beta-1/2)/4+o(1)}\log d\right)=o((\log d)^{-J_0}).
\]
By \eqref{eq:s2-middle-assigned}, if $q(t)\ge c_{24}\log d-O(1)$,
then $q(s)\ge\tfrac14\log d-1$ for
$\min_l t_l^{(2)}\le s\le t$.
At every deletion time $s$, independence from $Z$ gives
$\partial_Z\widetilde\bk_{j,J^{(2)}}(s^+)
=\partial_Z\widetilde\bk_{j,J^{(2)}}(s^-)$.
Equation \eqref{eq:s2-recenter} bounds the total relative change of
$(1+q)e^q$ caused by deletions by $m^{-1+o(1)}$.
Using \eqref{eq:s2-copy-derivative-growth} in
\eqref{eq:s2-forced-comparison} makes the projected error relative $o(1)$.
Thus, up to $\min(t_i^{(2)},t_c)$,
\begin{equation}\label{eq:s2-copy-derivative}
\frac{\partial_Z q(t)}{(1+q(t))e^{q(t)}}
\ge (1-o(1))
  \left.\frac{\partial_Z q(s)}{(1+q(s))e^{q(s)}}\right|_{s=(\min_l t_l^{(2)})^-}
\qquad(c_{24}\log d-O(1)\le q(t)\le c_{25}\log d).
\end{equation}

Fix the data, the Gaussian coordinates other than $Z$, and the
independent symmetric priorities used to break ties.
Let $E$ consist of the values of $Z$ for which
\[
 j\in\mathcal P_i\setminus\{j_i\},\qquad
 a(\bx_i-\bar\bx)^\top\widetilde\bk_{j,J^{(1)}}(t_i^{(1)})\ge c_{24}\log d.
\]
In $E$, require \eqref{eq:conc-mean}, \eqref{eq:conc-centered-cov}, \eqref{eq:conc-centered-trace},
\eqref{eq:conc-kmean}, \eqref{eq:s2-spectral-edge},
\eqref{eq:s2-haar-quadratic} for \eqref{eq:s2-projected-propagator-matrix},
\eqref{eq:s2-first-deficit} and \eqref{eq:s2-deficit}.
Exclude from $E$ the $\theta=0$ term of the union over
$(\omega_0d^{-c_{33}}\mathbb Z\cap[0,\pi/2])\cup\{\pi/2\}$
in the proof of Lemma~\ref{lem:s2-synchronized-scores}.
Run $(1)$ alone with \eqref{eq:s2-reference-stops}, the enlarged bounds in
\eqref{eq:s2-pool-state-stops} before $\min_l t_l^{(1)}$ and
$t-\min_l t_l^{(1)}<d^{-\beta/2+4(\beta-1/2)/200}$ thereafter. Set
\[
 W=\left\{Z\in\mathbb R:\begin{gathered}
 T_0<\infty,\quad\mathcal P_l\cap\mathcal P_h=\varnothing\ (l\ne h),\\
 (1)\text{ deletes }i\text{ before stopping and }j_i=j
 \end{gathered}\right\}.
\]
For $z\in E$, take
\[
t=t_i^{(2)}-\frac nd\,\frac{d^{-c_{24}}}{1+c_{24}\log d}.
\]
Use \eqref{eq:s2-omitted-event} and
\eqref{eq:s2-first-comparison}. Since $-\lambda^{(r)}\asymp1$,
\eqref{eq:s2-normalized-time} converts the separation in
\eqref{eq:s2-entry-times} to the variable $t$:
\[
 t_i^{(2)}\ge t_{T_*^\circ}-m^{-1+o(1)}
 \gtrsim(\tau^2\sqrt{d/n}\log(n/d))^{-1}\gg t_i^{(2)}-t .
\]
At $Z=z\in E$, \eqref{eq:s2-short-crossing} and \eqref{eq:s2-omitted-event} give
\[
 t_c\le t\ \Longrightarrow\
 t_i^{(2)}\le t_i^{(1)}+m^{-1+o(1)}
 \le t+m^{-1+o(1)}<t_i^{(2)}.
\]
Thus $t<t_c$. Take $q(t;z)$ before any update at $t$.
Integrate \eqref{eq:s2-middle-speed} from
$\inf\{s\ge t:q(s;z)\ge\tfrac14\log d\}$ to $\min(t_c,t_i^{(2)})$,
including both sides of each update.
Using \eqref{eq:s2-omitted-event} and \eqref{eq:s2-recenter} gives
\begin{equation}\label{eq:s2-fixed-time-deficit}
\begin{aligned}
\int_{\max\{q(t;z),\frac14\log d\}}^{c_{25}\log d}\frac{e^{-v}}{1+v}\,dv
&\le \int_{c_{24}\log d-m^{-1+o(1)}}^{c_{25}\log d}\frac{e^{-v}}{1+v}\,dv+ O((d/n)(t_i^{(2)}-t))+m^{-1+o(1)}\\
&\lesssim \frac{d^{-c_{24}}}{1+c_{24}\log d}.
\end{aligned}
\end{equation}
Thus $q(t;z)\ge c_{24}\log d-O(1)$.

The system with $j$ removed, and hence $t_i^{(2)}$ and $t$, are
independent of $Z$.
For $z\le Z\le z+(\log m)^{-1/2}$ with $t_c(Z)>t$ and $q(t;Z)\ge q(t;z)$,
use \eqref{eq:s2-vary-lower}, \eqref{eq:s2-copy-derivative},
\eqref{eq:s2-row-variance-linear} and \eqref{eq:s2-checkpoint-overshoot} to obtain
\[
 -\partial_Z\int_{q(t;Z)}^{c_{25}\log d}\frac{e^{-v}}{1+v}\,dv
 =\frac{\partial_Z q(t;Z)}{(1+q(t;Z))e^{q(t;Z)}}
 \gtrsim\frac{\sqrt{d/n}}{\sqrt{\log m}}>0.
\]
Thus $q(t;Z)\ge q(t;z)$ until $t_c(Z)\le t$.
Integrating in $Z$ and using \eqref{eq:s2-fixed-time-deficit} gives
$t_c(Z)\le t$ for some $Z$ with $Z-z$ at most
\[
 O\!\left(\frac{d^{-c_{24}}}{1+c_{24}\log d}\,
 \sqrt{\log m}\sqrt{n/d}\right)
 = d^{-c_{24}+\beta+o(1)}(\log m)^{-1/2}.
\]
The times $t_l^{(2)}$ are fixed. By continuity in $Z$ before and after each
update in \eqref{eq:s2-reference-deletion},
\[
 t_c(Z)>t\quad\Longrightarrow\quad t_c(Z+\Delta Z)>t
 \qquad(|\Delta Z|\text{ sufficiently small}).
\]
At $s=t_c(Z)\le t$, evaluate $q(s;Z+\Delta Z)$ locally with the same number of updates as $q(s;Z)$.
If $q(s;Z)>c_{25}\log d$, use continuity. If $q(s;Z)=c_{25}\log d$,
\eqref{eq:s2-vary-lower} and \eqref{eq:s2-copy-derivative} give $\partial_Zq(s;Z)>0$.
Hence
\[
 t_c(Z+\Delta Z)\le s\le t\qquad(0<\Delta Z\text{ sufficiently small},\ Z+\Delta Z\le z+(\log m)^{-1/2}).
\]
Thus $\{Z:t_c(Z)\le t\}$ is a closed upper interval in $[z,z+(\log m)^{-1/2}]$.

Suppose $t_c\le t$ but $j\ne j_i$.
Compare the score of $j_i$ at $\min(t_c,t_i^{(1)})$ as in
\eqref{eq:s2-omitted-event}. This gives
$t_i^{(2)}\le t+m^{-1+o(1)}$, contradicting
$t_i^{(2)}-t\gg m^{-1+o(1)}$.
Therefore $t_c\le t$ implies $j=j_i$ on the stated interval of $Z$, and
\begin{equation}\label{eq:s2-winning-interval}
\left[z+d^{-c_{24}+\beta+o(1)}(\log m)^{-1/2},\
      z+(\log m)^{-1/2}\right]\subset W
\qquad(z\in E).
\end{equation}

Partition the real line into intervals of length
$(\log m)^{-1/2}/4$.
By \eqref{eq:s2-winning-interval}, the diameter of $E$ in each interval
is at most $d^{-c_{24}+\beta+o(1)}(\log m)^{-1/2}$.
Choose one $z\in E\cap[-3\sqrt{\log m},3\sqrt{\log m}]$ in each interval when possible.
By \eqref{eq:s2-winning-interval}, the intervals
$[z+1/(2\sqrt{\log m}),z+3/(4\sqrt{\log m})]$ lie in $W$ and cover each point at most three times.
Also,
\[
 \exp\!\left(-\frac{(Z+u)^2-Z^2}{2}\right)\asymp1
 \quad\bigl(|Z|\le3\sqrt{\log m},\ |u|\le(\log m)^{-1/2}\bigr).
\]
Conditional on the data and all other coordinates,
\[
 \Pp(E,\ |Z|\le3\sqrt{\log m})\le d^{-c_{24}+\beta+o(1)}\Pp(W).
\]
Integrate over the other Gaussian coordinates and the priorities.
Exchangeability of the labels gives $\Pp(W)\le1/m$.
Summing over $i\in[n]$ and $j\in[m]$ gives
\begin{equation}\label{eq:s2-reference-gap-probability}
 n d^{-c_{24}+\beta+o(1)}+2nm^{-7/2}=o(d^{-3}).
\end{equation}
Equation \eqref{eq:s2-recenter} bounds the excess above
$c_{25}\log d$ at each deletion by $m^{-1+o(1)}$.
Exclude the event defining $E$ for every pair $(i,j)$.
Then the score bounds in \eqref{eq:s2-reference-hit-gap} hold,
and $j_i\ne j_l$ for $i\ne l$ by \eqref{eq:s2-pool-cross}.
Combining the event in the proof of Lemma~\ref{lem:s2-synchronized-scores}
with \eqref{eq:s2-reference-gap-probability}, the total failure
probability is at most
\[
 2c_1(e^{-c_2d}+d^{-2})+d^{-4}+d^{-\omega(1)}+o(d^{-3})
 \le (2c_1+1)(e^{-c_2d}+d^{-2}).
\]
\end{proof}
For $j_i$ from Lemma~\ref{lem:s2-reference-winners}, choose $c_{39}>0$
sufficiently small and set
\[
 T_i=\inf\{r\in\mathbb Z_{\ge0}:r\ge T_i^\circ,\
           a\bx_i^\top\widetilde\bk_{j_i}^{(r)}\ge c_{39}d\},
 \qquad T_{\rm margin}=\max_i T_i .
\]

\begin{lemma}\label{lem:s2-unhit-gd}
Under Assumption~\ref{assumption:memorization}, for all sufficiently large
$d$, with probability at least $1-(2c_1+1)(e^{-c_2d}+d^{-2})$ over the
samples and initialization, the following hold for integer iterates.
For $T_*^\circ\le r\le r'\le T_{\rm margin}$,
\begin{subequations}\label{eq:s2-mean-motion}
\begin{equation}\label{eq:s2-scalar-interval}
 -\sigma^{-2}\le\lambda^{(r)}\le-\frac1{4(\sigma^2+2a^2)}.
\end{equation}
\begin{equation}
 \|\bar\bk^{(r)}\|_2\le c_{26},\qquad
 \|\bar\bk^{(r')}-\bar\bk^{(r)}\|_2
 \le c_{27}\frac{2\eta\sigma^2}{dm}(r'-r).
\end{equation}
\end{subequations}
Fix $i\in[n]$ and $j\in\mathcal P_i$. If
$a(\bx_i-\bar\bx)^\top\widetilde\bk_j^{(T_*^\circ)}\ge\tfrac14\log d$,
\begin{subequations}\label{eq:s2-unhit-high-growth}
\begin{align}
 \inf_{T_*^\circ\le r\le T_i^\circ}
 a(\bx_i-\bar\bx)^\top\widetilde\bk_j^{(r)}
 &\ge a(\bx_i-\bar\bx)^\top\widetilde\bk_j^{(T_*^\circ)}
     -O(d^{-c_{25}-20}+m^{-1+o(1)}),\label{eq:s2-unhit-high-growth-lower}\\
 a(\bx_i-\bar\bx)^\top(\widetilde\bk_j^{(r')}-\widetilde\bk_j^{(r)})
 &=\Theta\!\left(\frac{2\eta\sigma^2}{mn}
     \sum_{k=r}^{r'-1}(1+a(\bx_i-\bar\bx)^\top\widetilde\bk_j^{(k)})
                      e^{a(\bx_i-\bar\bx)^\top\widetilde\bk_j^{(k)}}\right)\notag\\
 &\quad+O(d^{-20}\log d+m^{-1+o(1)})
 \qquad(T_*^\circ\le r<r'\le T_i^\circ).
 \label{eq:s2-unhit-high-growth-cumulative}
\end{align}
\end{subequations}
If $a(\bx_i-\bar\bx)^\top\widetilde\bk_j^{(T_*^\circ)}<\tfrac14\log d$, then
\begin{equation}\label{eq:s2-low-score-motion}
 |a(\bx_i-\bar\bx)^\top(\widetilde\bk_j^{(r)}-\widetilde\bk_j^{(T_*^\circ)})|
 \le d^{-\frac{12}{25}(\beta-1/2)+o(1)}\qquad(T_*^\circ\le r<T_i^\circ).
\end{equation}
Uniformly in $i\in[n]$, $j\in\mathcal P_i$ and integers $T_*^\circ\le r<T_i^\circ$,
\begin{equation}\label{eq:s2-unhit-cross-motion}
 \max_{l\ne i}|a(\bx_l-\bar\bx)^\top
       (\widetilde\bk_j^{(r)}-\widetilde\bk_j^{(T_*^\circ)})|=o(1).
\end{equation}
\begin{equation}\label{eq:s2-outside-pool-motion}
 \max_{l\in[n],\,g\notin\mathcal P}
 \sup_{T_*^\circ\le r\le T_{\rm margin}}
 |a(\bx_l-\bar\bx)^\top(\widetilde\bk_g^{(r)}-\widetilde\bk_g^{(T_*^\circ)})|=o(1).
\end{equation}
\end{lemma}

\begin{lemma}\label{lem:s2-gd-hit-transfer}
Under Assumption~\ref{assumption:memorization}, for all sufficiently large
$d$, with probability at least $1-(2c_1+1)(e^{-c_2d}+d^{-2})$ over the
samples and initialization, $\max_i T_i^\circ<\infty$ and
\begin{equation}\label{eq:s2-gd-hit-window}
\frac{2\eta\sigma^2}{dm}(\max_i T_i^\circ-T_*^\circ)
\le c_{27}d^{-\beta/2+4(\beta-1/2)/200}.
\end{equation}
\begin{equation}\label{eq:s2-hit-comparison}
 \max_{i\in[n],\,j\in\mathcal P_i}
 \left|a(\bx_i-\bar\bx)^\top
   \bigl(\widetilde\bk_j^{(T_i^\circ)}-\widetilde\bk_j^{\rm cont}(t_i)\bigr)\right|
 =o(1).
\end{equation}
For each $i\in[n]$, $j_i$ from Lemma~\ref{lem:s2-reference-winners}
is the unique maximizer of
$a(\bx_i-\bar\bx)^\top\widetilde\bk_j^{(T_i^\circ)}$ over $j\in\mathcal P_i$, and
\begin{equation}\label{eq:s2-gd-hit-gap}
\begin{aligned}
a(\bx_i-\bar\bx)^\top\widetilde\bk_{j_i}^{(T_i^\circ)}
 &=c_{25}\log d+O(m^{-1+o(1)}),\quad
\max_{g\in\mathcal P_i\setminus\{j_i\}}
  a(\bx_i-\bar\bx)^\top\widetilde\bk_g^{(T_i^\circ)}
 &\le(c_{24}+1)\log d,\\
a\bx_i^\top\widetilde\bk_{j_i}^{(T_i^\circ)}
 &=c_{25}\log d+o(1),\qquad
 \|\widetilde\bk_{j_i}^{(T_i^\circ)}\|_2=o(1).
\end{aligned}
\end{equation}
\end{lemma}

\begin{lemma}\label{lem:s2-gd-amplification}
Under Assumption~\ref{assumption:memorization}, for all sufficiently large
$d$, with probability at least $1-(2c_1+1)(e^{-c_2d}+d^{-2})$ over the
samples and initialization, every $T_i$ is finite. For each $i\in[n]$
and integer $T_i^\circ\le r<T_i$, with $j=j_i$ and $\alpha_j$ at iterate $r$,
\begin{equation}\label{eq:s2-amplification-speed}
c_{41}\le
\frac{na\bx_i^\top(\widetilde\bk_j^{(r+1)}-\widetilde\bk_j^{(r)})}
{\eta\,\E_{\bxi}[
 \alpha_j(a\bx_i+\sigma\bxi)
 (1+a\bx_i^\top\widetilde\bk_j^{(r)}(1-\alpha_j(a\bx_i+\sigma\bxi))) ]}
\le c_{26}.
\end{equation}
For each $i\in[n]$,
\begin{align}
\frac{2\eta\sigma^2}{dm}(T_i-T_i^\circ)
&\le c_{27}\bigl(d^{-c_{25}+o(1)}+d^{c_{26}}n/m\bigr),
 \label{eq:s2-gd-amplification-time}\\
\min_{g\ne j_i}a\bx_i^\top(\bk_{j_i}^{(T_i)}-\bk_g^{(T_i)})
&\ge c_{39}d/2 . \label{eq:s2-gd-amplification-margin}
\end{align}
Over integer iterates,
\begin{equation}\label{eq:s2-amplification-transverse-total}
\sup_{T_i^\circ\le r\le T_i}
\left\|\left(\Ib_d-\frac{\bx_i\bx_i^\top}{\|\bx_i\|_2^2}\right)
  \left(\widetilde\bk_{j_i}^{(r)}-\widetilde\bk_{j_i}^{(T_i^\circ)}\right)
\right\|_2\le c_{26}c_{39}+o(1).
\end{equation}
For every $g\in\mathcal P_i\setminus\{j_i\}$,
\begin{equation}\label{eq:s2-loser-motion}
\sup_{T_i^\circ\le r\le T_{\rm margin}}\max_{l\in[n]}
\left|a(\bx_l-\bar\bx)^\top
    (\widetilde\bk_g^{(r)}-\widetilde\bk_g^{(T_i^\circ)})\right|=o(1).
\end{equation}
\end{lemma}

\begin{lemma}\label{lem:s2-gd-locking}
Under Assumption~\ref{assumption:memorization}, for all sufficiently large
$d$, with probability at least $1-(2c_1+1)(e^{-c_2d}+d^{-2})$ over the
samples and initialization, for each $i\in[n]$ and integer
$T_i\le r<T_{\rm margin}$,
\begin{equation}\label{eq:s2-locked}
\begin{aligned}
\bk_{j_i}^{(r+1)}
 &=\left(1-\frac{2\eta\sigma^2}{dn}\right)\bk_{j_i}^{(r)}
   -\frac{2\eta\sigma^2}{dn}a\lambda^{(r)}\bx_i
   +O(\eta d^{-\omega(1)}).
\end{aligned}
\end{equation}
For each $i\in[n]$ and integer $T_i\le r\le T_{\rm margin}$,
\begin{equation}\label{eq:s2-locked-margin}
 \min_{g\ne j_i}a\bx_i^\top(\bk_{j_i}^{(r)}-\bk_g^{(r)})\ge c_{39}d/4.
\end{equation}
\end{lemma}

\begin{proof}[Proof of Lemmas~\ref{lem:s2-unhit-gd}--\ref{lem:s2-gd-locking}]
Work on the event of Lemma~\ref{lem:s2-reference-winners}.
At iterate $r$, set
$I=\{i\in[n]:r<T_i^\circ\}$ and
$J=[m]\setminus\bigcup_{l:T_l^\circ\le r}\mathcal P_l$.
In the definitions \eqref{eq:s2-variables}, replace the index set $I$ by $J$.
Assume the asserted bounds at $k<r$ and verify them at $r$.
Stop if, for some $i$ with $T_i^\circ=r$,
\[
\arg\max_{g\in\mathcal P_i}
 a(\bx_i-\bar\bx)^\top\widetilde\bk_g^{(r)}\ne\{j_i\}
\quad\text{or}\quad
\max_{g\in\mathcal P_i\setminus\{j_i\}}
 a(\bx_i-\bar\bx)^\top\widetilde\bk_g^{(r)}>(c_{24}+1)\log d,
\]
or if the following time bound fails:
\begin{equation}\label{eq:s2-actual-time-stops}
\frac{2\eta\sigma^2}{dm}(r-T_*^\circ)\le
\begin{cases}
 c_{27}d^{-\beta/2+4(\beta-1/2)/200},&r<\max_i T_i^\circ,\\
 c_{27}(d^{-\beta/2+4(\beta-1/2)/200}+d^{-c_{25}+o(1)}+d^{c_{26}}n/m),&\max_i T_i^\circ\le r\le T_{\rm margin}.
\end{cases}
\end{equation}
Stop if the absolute difference in
\eqref{eq:s2-actual-comparison-stop} reaches $(\log d)^{-2}$.
When $I$ or $J$ changes, check the inequality at both one-sided limits:
\begin{equation}\label{eq:s2-actual-comparison-stop}
 |a(\bx_i-\bar\bx)^\top
  (\widetilde\bk_j^{\rm GD}(t)-\widetilde\bk_j^{\rm cont}(t))|
 \le(\log d)^{-2}
 \quad(j\in\mathcal P_i,\ t<\min(t_{T_i^\circ},t_i)).
\end{equation}
Changing $J$ changes $\widetilde\bk_{j,J}$ by
$\bar\bk_{J^-}-\bar\bk_{J^+}$; \eqref{eq:s2-recenter} bounds the
resulting score change by $m^{-1+o(1)}$.
Also stop if any of the following inequalities fails:
\begin{equation}\label{eq:s2-actual-stops}
\begin{gathered}
\max_{i:T_i^\circ\le r}\|\widetilde\bk_{j_i}\|\le {c_{26}}\sqrt d,\quad
\max_{g\notin\{j_i:T_i^\circ\le r\}}\|\widetilde\bk_g\|\le (\log d)^{c_{26}}s_{T_0},\quad
\max_{i:T_i^\circ\le r}\|(\Ib_d-\frac{\bx_{i}\bx_{i}^\top}{\|\bx_{i}\|_2^2})\widetilde\bk_{j_i}\|\le {c_{26}},\\
|a(\bx_i-\bar\bx)^\top \widetilde\bk_g|\le \tfrac{c_{26}}2\log(n/d)
\quad(g\notin\mathcal P_i\cup\{j_l:T_l^\circ\le r\}),\\
|a(\bx_i-\bar\bx)^\top \widetilde\bk_g|\le(c_{24}+\tfrac32)\log d
\,(T_i^\circ\le r,\ g\in\mathcal P_i\setminus\{j_i\}),\,
\max_i\frac1{|J|}\sum_{g\in J}(a(\bx_i-\bar\bx)^\top\widetilde\bk_{g,J})^2
 \le 2d^\frac{-(\beta-1/2)}2,\\
a(\bx_i-\bar\bx)^\top\widetilde\bk_g\ge\tfrac13\log(n/d)
 \quad(r<T_i^\circ,\,g\in\mathcal P_i),\quad
\|\bar\bk\|_2\le c_{26},\,
\min_{g\ne j_i}a\bx_i^\top(\bk_{j_i}-\bk_g)\ge c_{39}d/4
 \,(T_i\le r).
\end{gathered}
\end{equation}
Also require \eqref{eq:s2-scalar-interval}.
At $T_*^\circ$, use \eqref{eq:s2-pool-state-stops},
\eqref{eq:s2-first-hit-score-bounds} and
\eqref{eq:s2-common-after-T0}; verify the maximizing index below
by \eqref{eq:s2-hit-comparison}, using only earlier iterates.
For $r>T_*^\circ$, the time bound at $r-1$ gives
\[
 \frac{2\eta\sigma^2}{dm}(r-T_*^\circ)
 \overset{\eqref{eq:s2-actual-time-stops}\text{ at }r-1}{\le}
 c_{27}(d^{-\beta/2+4(\beta-1/2)/200}+d^{-c_{25}+o(1)}+d^{c_{26}}n/m)+\frac{2\eta\sigma^2}{dm}.
\]
For $r>T_*^\circ$, \eqref{eq:s2-gradient} and \eqref{eq:s2-raw} at $r-1$ give
$
 \max_g\|\bk_g^{(r)}-\bk_g^{(r-1)}\|_2
 \lesssim\frac\eta d\E_{\bxi}(\sqrt d+\|\bxi\|_2)^3=O(\eta\sqrt d).
$
Thus $\max_g\|\bk_g^{(r)}\|_2=O(\sqrt d)$. By \eqref{eq:s2-pool-cross},
\[
\|\bar\bk_J-\bar\bk\|_2
\le |J|^{-1}\sum_{g\notin J}\|\widetilde\bk_g\|_2
\le m^{-1+o(1)}.
\]
Suppose the maximizing index and the competitor bound have been
verified at $T_i^\circ$. If $T_i^\circ=T_*^\circ$, use
\eqref{eq:s2-short-score-step} and \eqref{eq:s2-pool-state-stops};
otherwise, use \eqref{eq:s2-retained-step-size} and
\eqref{eq:s2-actual-stops}. Then
\begin{equation}\label{eq:s2-gd-amplification-start}
\begin{gathered}
a\bx_i^\top \widetilde\bk_{j_i}^{(T_i^\circ)}=c_{25}\log d+o(1),\quad
\|\widetilde\bk_{j_i}^{(T_i^\circ)}\|_2
 \le(\log d)^{c_{26}}s_{T_0}+m^{-1+o(1)}=o(1).
\end{gathered}
\end{equation}
Fix $i$ and $l\in\{j_h:h\ne i,\ T_h^\circ\le r\}$. By
\eqref{eq:s2-actual-stops} and \eqref{eq:s2-data},
\[
 |a\bx_i^\top\widetilde\bk_l|
  +\max_{g\ne l}|\widetilde\bk_g^\top\widetilde\bk_l|
 \le c_{26}\sqrt d(\log d)^{c_{26}}=o(\log m).
\]
For $\widetilde\bk_l\ne\bm{0}$, condition on
$\bigl(\Ib_d-\widetilde\bk_l\widetilde\bk_l^\top/
\|\widetilde\bk_l\|_2^2\bigr)\bxi$ and write
$Z=\widetilde\bk_l^\top\bxi/\|\widetilde\bk_l\|_2$.
For $g\ne l$,
\[
 \partial_Z\log\alpha_g(a\bx_i+\sigma\bxi)
 =\frac{\sigma(\widetilde\bk_g-\bm{H}_i)^\top\widetilde\bk_l}{\|\widetilde\bk_l\|_2}
 \le\frac{c_{26}\sqrt d(\log d)^{c_{26}}}{\|\widetilde\bk_l\|_2}.
\]
Conditionally on the displayed projection of $\bxi$,
the derivative bound makes
\[
Z\longmapsto
\alpha_g(a\bx_i+\sigma\bxi)
\exp\!\left[
-\frac{Z^2}{2}
+\frac12\left(
 Z-\frac{c_{26}\sqrt d(\log d)^{c_{26}}}{\|\widetilde\bk_l\|_2}
\right)^2\right]
\]
nonincreasing, also after removing indices from the softmax denominator.
Comparison with the Gaussian tail gives
\[
 \E_{\bxi}[\alpha_g(a\bx_i+\sigma\bxi)
        \mathbf1_{\{\sigma\bxi^\top\widetilde\bk_l>\frac13\log m\}}]
 \le \E_{\bxi}\alpha_g(a\bx_i+\sigma\bxi)e^{-c_{41}(\log m)^2/d}.
\]
Let the softmax denominator contain $m-m^{o(1)}$ indices.
Evaluate $\alpha_l$ before removing $l$, and evaluate $\alpha_g$
either before or after removing $l$.
Jensen's inequality and \eqref{eq:s2-recenter} give
\[
\alpha_l\le m^{-1/3}
\quad\text{on}\quad
\{\|\bxi\|_2\le d^2,\ 
 \sigma\bxi^\top\widetilde\bk_l\le\tfrac13\log m\},
\]
also when $\widetilde\bk_l=\bm{0}$.
Using $\E_{\bxi}\alpha_g\ge m^{-1}e^{-c_{26}d}$, for fixed $p\ge0$,
\begin{equation}\label{eq:s2-relative}
\begin{aligned}
 \E_{\bxi}[\alpha_g(a\bx_i+\sigma\bxi)\alpha_l(a\bx_i+\sigma\bxi)
                    (\sqrt d+\|\bxi\|_2)^p]
 &\le d^{O(1)}\E_{\bxi}\alpha_g\big(m^{-1/3}+e^{-c_{41}(\log m)^2/d}\big)
       +e^{-c_{41}d^4}\\&\le \E_{\bxi}\alpha_g\,d^{-\omega(1)} .
\end{aligned}
\end{equation}
Removing $l$ from the softmax denominator gives
\begin{equation}\label{eq:s2-delete-probability}
\begin{gathered}
\frac{\alpha_{j}(a\bx_i+\sigma\bxi)}{\sum_{g\in [m]\setminus\{l\}}\alpha_g(a\bx_i+\sigma\bxi)}-\alpha_{j}(a\bx_i+\sigma\bxi)=\frac{\alpha_{j}(a\bx_i+\sigma\bxi)}{\sum_{g\in [m]\setminus\{l\}}\alpha_g(a\bx_i+\sigma\bxi)}\alpha_{l}(a\bx_i+\sigma\bxi),\\
\begin{aligned}
&\sum_g \alpha_{g}(a\bx_i+\sigma\bxi)\bk_g-\sum_{g\ne l}\frac{\alpha_{g}(a\bx_i+\sigma\bxi)}{\sum_{g\in [m]\setminus\{l\}}\alpha_g(a\bx_i+\sigma\bxi)}\bk_g\\
&\quad{}=\alpha_{l}(a\bx_i+\sigma\bxi)\Big(\bk_l-\sum_{g\ne l}\frac{\alpha_{g}(a\bx_i+\sigma\bxi)}{\sum_{g\in [m]\setminus\{l\}}\alpha_g(a\bx_i+\sigma\bxi)}\bk_g\Big).
\end{aligned}
\end{gathered}
\end{equation}
Apply \eqref{eq:s2-relative} in \eqref{eq:s2-delete-probability}:
\[
 \E_{\bxi}\alpha_j
 \ge(1-d^{-\omega(1)})\,\E_{\bxi}\!\left[\frac{\alpha_j}{1-\alpha_l}\right].
\]
Set
$J'=[m]\setminus\{j_l:l\ne i,\ T_l^\circ\le r\}$ and $j=j_i$.
By \eqref{eq:s2-relative}, \eqref{eq:s2-delete-probability}
and \eqref{eq:s2-gradient}, replacing the softmax denominator
$[m]$ by $J'$ changes $\E_{\bxi}\alpha_j$,
$\E_{\bxi}[\alpha_j(1-\alpha_j)]$ and the expected gradient in
\eqref{eq:s2-gradient} by
$O(\E_{\bxi}\alpha_j\,d^{-\omega(1)})$.
Use \eqref{eq:s2-variables} on $J'$ with $\lambda_{J'}=\lambda$.
Gaussian integration by parts in \eqref{eq:s2-gradient} gives
\begin{equation}\label{eq:s2-ibp}
\begin{aligned}
\E_{\bxi}[(\nabla_{\bxi}\alpha_j)^\top \bm{R}_i^{J'}]
 &=\sigma\E_{\bxi}[(\nabla_{\bxi}\alpha_j)^\top
                         (\lambda a\bx_i+\bar\bk_{J'}+\bm{H}_i^{J'})]+(1+\sigma^2\lambda)\E_{\bxi}\tr D_{\bxi}^2\alpha_j .
\end{aligned}
\end{equation}
Apply \eqref{eq:s2-matrix-ibp} to $(\nabla_{\bxi}\alpha_j)^\top \bm{R}_i^{J'}/\sigma$:
\begin{equation}\label{eq:s2-ibp2}
\begin{aligned}
 \E_{\bxi}\frac{\nabla_{\bk_j}\|\bm{R}_i^{J'}\|_2^2}{2\sigma}
 &=a\bx_i\left(\sigma\lambda\E_{\bxi}\alpha_j+
              \sigma^{-1}\E_{\bxi}[(\nabla_{\bxi}\alpha_j)^\top \bm{R}_i^{J'}]\right)+\sigma\E_{\bxi}[\alpha_j(\bar\bk_{J'}+\bm{H}_i^{J'})]
                  +2(1+\sigma^2\lambda)\E_{\bxi}\nabla_{\bxi}\alpha_j\\
 +\sigma\E_{\bxi}[D_{\bxi}^2\alpha_j&(\lambda a\bx_i+\bar\bk_{J'}+\bm{H}_i^{J'})
                         +(D_{\bxi} \bm{H}_i^{J'})^\top\nabla_{\bxi}\alpha_j]+(1+\sigma^2\lambda)\E_{\bxi}\nabla_{\bxi}\tr D_{\bxi}^2\alpha_j .
\end{aligned}
\end{equation}
For $T_i^\circ\le r<T_i$, put
$q=a\bx_i^\top\widetilde\bk_{j_i}^{(r)}$.
By \eqref{eq:s2-gd-amplification-start} and
\eqref{eq:s2-amplification-speed} at $T_i^\circ\le k<r$,
$c_{25}\log d-1\le q<c_{39}d$.
Choose $c_{39}$ with $c_{26}c_{39}<1/2$. Summing \eqref{eq:s2-amplification-transverse} over $T_i^\circ\le k<r$ gives
\[
 \left\|\left(\Ib_d-\frac{\bx_i\bx_i^\top}{\|\bx_i\|_2^2}\right)
 \widetilde\bk_{j_i}^{(r)}\right\|_2\le o(1)+c_{26}q/d<1.
\]
Equations \eqref{eq:s2-recenter} and \eqref{eq:s2-actual-stops} give
\begin{equation}\label{eq:s2-j-geometry}
\begin{aligned}
 \max_{g\in J'\setminus\{j\}}|a\bx_i^\top\widetilde\bk_{g,J'}|
 &\le(c_{24}+2)\log d+c_{26}\log(n/d)\le q/2,\\
 \nabla_{\bxi}\log\frac{\alpha_j}{1-\alpha_j}
 &=\sigma\left(\widetilde\bk_{j,J'}-
      \sum_{g\in J'\setminus\{j\}}\frac{\alpha_g}{1-\alpha_j}\widetilde\bk_{g,J'}\right),\\
 \frac{\sigma q}{2}\le a\bx_i^\top\nabla_{\bxi}\log\frac{\alpha_j}{1-\alpha_j}
 &\le c_{26}q,\qquad
 \left\|\nabla_{\bxi}\log\frac{\alpha_j}{1-\alpha_j}\right\|_2^2
 \le c_{26}(1+q^2/d),\\
 \left\|\left(\Ib_d-\frac{\bx_i\bx_i^\top}{\|\bx_i\|_2^2}\right)
        \nabla_{\bxi}\log\frac{\alpha_j}{1-\alpha_j}\right\|_2
 &\le c_{26}.
\end{aligned}
\end{equation}
Differentiate the formula for
$\nabla_{\bxi}\log(\alpha_j/(1-\alpha_j))$ in
\eqref{eq:s2-j-geometry}, and use the bound on
$\max_{g\in J'\setminus\{j\}}\|\widetilde\bk_{g,J'}\|_2$
from \eqref{eq:s2-actual-stops} and \eqref{eq:s2-recenter}:
\[
\begin{aligned}
 &D_{\bxi}^2\log\frac{\alpha_j}{1-\alpha_j}
 =-\sigma^2\sum_{g\in J'\setminus\{j\}}\frac{\alpha_g}{1-\alpha_j}
                           \widetilde\bk_{g,J'}\widetilde\bk_{g,J'}^\top+\sigma^2\left(\sum_{g\in J'\setminus\{j\}}\frac{\alpha_g}{1-\alpha_j}\widetilde\bk_{g,J'}\right)
        \left(\sum_{g\in J'\setminus\{j\}}\frac{\alpha_g}{1-\alpha_j}\widetilde\bk_{g,J'}\right)^\top,\\
 &\left\|D_{\bxi}^2\log\frac{\alpha_j}{1-\alpha_j}\right\|_{\op}
 +\left|\tr D_{\bxi}^2\log\frac{\alpha_j}{1-\alpha_j}\right|
 \lesssim(\log d)^{2c_{26}}s_{T_0}^2,\quad\left\|\nabla_{\bxi}\tr D_{\bxi}^2\log\frac{\alpha_j}{1-\alpha_j}\right\|_2
 \lesssim(\log d)^{3c_{26}}s_{T_0}^3 .
\end{aligned}
\]
By the product rule and \eqref{eq:s2-gaussian-deriv},
\[
\begin{aligned}
 \frac{D_{\bxi}^2\alpha_j}{\alpha_j(1-\alpha_j)}
 &=D_{\bxi}^2\log\frac{\alpha_j}{1-\alpha_j}
 +(1-2\alpha_j)\nabla_{\bxi}\log\frac{\alpha_j}{1-\alpha_j}
                \left(\nabla_{\bxi}\log\frac{\alpha_j}{1-\alpha_j}\right)^\top,\\
 \sigma D_{\bxi} \bm{H}_i^{J'}
 &=-(1-\alpha_j)D_{\bxi}^2\log\frac{\alpha_j}{1-\alpha_j}
 +\alpha_j(1-\alpha_j)\nabla_{\bxi}\log\frac{\alpha_j}{1-\alpha_j}
                \left(\nabla_{\bxi}\log\frac{\alpha_j}{1-\alpha_j}\right)^\top .
\end{aligned}
\]
Multiply the formulas for $D_{\bxi}^2\alpha_j$ and
$D_{\bxi} \bm{H}_i^{J'}$ by $a\bx_i^\top$, and differentiate
$\tr D_{\bxi}^2\alpha_j$ with respect to $\bxi$:
\[
\begin{aligned}
 &\left|a\bx_i^\top D_{\bxi}^2\alpha_j
                  (\lambda a\bx_i+\bar\bk_{J'}+\bm{H}_i^{J'})\right|
 \lesssim \alpha_j(1-\alpha_j)(q^2+d(\log d)^{2c_{26}}s_{T_0}^2),\\
 &\left|a\bx_i^\top\nabla_{\bxi}\tr D_{\bxi}^2\alpha_j\right|
 +\left|a\bx_i^\top(D_{\bxi} \bm{H}_i^{J'})^\top\nabla_{\bxi}\alpha_j\right|\lesssim \alpha_j(1-\alpha_j)(q+q^3/d+d(\log d)^{2c_{26}}s_{T_0}^2).
\end{aligned}
\]
For $\bm{v}\perp\bx_i$, $\|\bm{v}\|_2=1$,
\[
\begin{aligned}
 \left|\bm{v}^\top D_{\bxi}^2\alpha_j(\lambda a\bx_i+\bar\bk_{J'}+\bm{H}_i^{J'})\right|
 &\lesssim q\alpha_j(1-\alpha_j),\\
 \left|\bm{v}^\top\nabla_{\bxi}\tr D_{\bxi}^2\alpha_j\right|
 +\left|\bm{v}^\top(D_{\bxi} \bm{H}_i^{J'})^\top\nabla_{\bxi}\alpha_j\right|
 &\lesssim(1+q^2/d)\alpha_j(1-\alpha_j).
\end{aligned}
\]
Substitute these bounds for $D_{\bxi}^2\alpha_j$,
$\nabla_{\bxi}\tr D_{\bxi}^2\alpha_j$ and $D_{\bxi} \bm{H}_i^{J'}$
into \eqref{eq:s2-ibp} and \eqref{eq:s2-ibp2}:
\begin{equation}\label{eq:s2-amplification-own-gradient}
\begin{aligned}
 a\bx_i^\top\E_{\bxi}\frac{\nabla_{\bk_j}\|\bm{R}_i^{J'}\|_2^2}{2\sigma}
 &=\lambda\|a\bx_i\|_2^2\E_{\bxi}[\sigma\alpha_j+a\bx_i^\top\nabla_{\bxi}\alpha_j]\\
 &\quad+O\!\left((\sqrt d+q)\E_{\bxi}\alpha_j
        +(d+q^2+q^3/d)\E_{\bxi}[\alpha_j(1-\alpha_j)]\right),\\
 \left\|\left(\Ib_d-\frac{\bx_i\bx_i^\top}{\|\bx_i\|_2^2}\right)
              \E_{\bxi}\frac{\nabla_{\bk_j}\|\bm{R}_i^{J'}\|_2^2}{2\sigma}\right\|_2
 &\lesssim \E_{\bxi}[\alpha_j(1+q(1-\alpha_j))].
\end{aligned}
\end{equation}
Evaluate the weights on $[m]$.
Sum \eqref{eq:s2-amplification-transverse} over $T_i^\circ\le k<r$,
where it holds by induction.
Use \eqref{eq:s2-pool-state-stops} if $T_i^\circ=T_*^\circ$,
and \eqref{eq:s2-actual-stops} with
\eqref{eq:s2-retained-step-size} otherwise:
\[
\begin{aligned}
 \max_{l\ne i}|a\bx_l^\top\widetilde\bk_j|
 &\lesssim\log(n/d)+q(\log d)^{c_{26}}/\sqrt d,\\
 \|\widetilde\bk_j\|_2^2&\lesssim 1+q^2/d .
\end{aligned}
\]
Use \eqref{eq:s2-gaussian-shift} for $q\le2\log m$. For $q>2\log m$, split at
$\sigma\bxi^\top\widetilde\bk_j=\tfrac13\log m$ using \eqref{eq:s2-scale}:
\[
 \E_{\bxi}[\alpha_j(a\bx_l+\sigma\bxi)(\sqrt d+\|\bxi\|_2)^p]
 \le d^{p/2}
 \begin{cases}
 O(m^{-1}e^{c_{26}\log(n/d)+o(q)}),&q\le2\log m,\\
 d^{-\omega(1)},&q>2\log m
 \end{cases}
 \qquad(l\ne i,\ 0\le p\le4).
\]
By \eqref{eq:s2-gaussian-shift} and \eqref{eq:s2-actual-stops},
\[
 \E_{\bxi}\sum_{g\notin\{j_l:T_l^\circ\le r\}}
 e^{(a\bx_i+\sigma\bxi)^\top\widetilde\bk_g}
 \le m e^{(c_{26}/2)\log(n/d)+o(1)}
       +|\mathcal P|e^{(c_{24}+2)\log d+c_{26}\log(n/d)}
 \le 2m e^{c_{26}\log(n/d)} .
\]
Apply Markov's inequality to the displayed sum.
For $l\ne i$ with $T_l^\circ\le r$, bound
$\sigma\bxi^\top\widetilde\bk_{j_l}$ by Gaussian tails at
$\tfrac12\log m$:
\[
 \Pp_{\bxi}\!\left\{\sum_{g\ne j}e^{(a\bx_i+\sigma\bxi)^\top\widetilde\bk_g}
       \le c_{26}m e^{c_{26}\log(n/d)},\
       (a\bx_i+\sigma\bxi)^\top\widetilde\bk_j
         \ge q-c_{26}(1+q/\sqrt d)\right\}\ge c_{41}.
\]
On this event, bound $\alpha_j(a\bx_i+\sigma\bxi)$ from below
using its softmax formula, then take expectation:
\begin{equation}\label{eq:s2-largest-p}
 \E_{\bxi}\alpha_j(a\bx_i+\sigma\bxi)
 \ge c_{41}\min(1,m^{-1}e^{q-c_{26}\log(n/d)-c_{26}(1+q/\sqrt d)}).
\end{equation}
By \eqref{eq:s2-gradient}, \eqref{eq:exact-mean-recursion} and \eqref{eq:s2-largest-p},
\[
\begin{aligned}
 &\frac{\|\bar\bk^+-\bar\bk\|_2+
       \frac{2\eta\sigma}{dn}\sum_{l\ne i}
                 \|\E_{\bxi}[(2\sigma)^{-1}\nabla_{\bk_j}\|\bm{R}_l^{[m]}\|_2^2]\|_2}
        {\eta\E_{\bxi}[\alpha_j(1+q(1-\alpha_j))]/(dn)}\\&\le\begin{cases}
 O\!\left(nd^{3/2} e^{c_{26}\log(n/d)+o(q)}(e^{-q}+m^{-1})\right)
       =o(1), &q\le2\log m,\\
 d^{-\omega(1)},&q>2\log m .
 \end{cases}
\end{aligned}
\]
For small $c_{39}$, \eqref{eq:s2-amplification-own-gradient} and
\eqref{eq:s2-delete-probability} in \eqref{eq:s2-raw} give
\eqref{eq:s2-amplification-speed} and
\begin{equation}\label{eq:s2-amplification-transverse}
\left\|\left(\Ib_d-\frac{\bx_i\bx_i^\top}{\|\bx_i\|_2^2}\right)
       (\widetilde\bk_j^+-\widetilde\bk_j)\right\|
\le \frac{c_{26}}d\,a\bx_i^\top(\widetilde\bk_j^+-\widetilde\bk_j).
\end{equation}
By \eqref{eq:s2-amplification-speed}, $0<q^+-q=O(\eta d/n)=o(1)$ and
\[
 \frac{2\eta\sigma^2}{dm}
 \overset{\eqref{eq:s2-largest-p}}{\lesssim}
 \frac n{dm}\max\{1,e^{\log m-q+c_{26}\log(n/d)+c_{26}(1+q/\sqrt d)}\}
       (q^+-q).
\]
For $c_{25}\log d-1\le H\le c_{39}d$, sum over
$T_i^\circ\le k<\min(r,T_i)$ with
$a\bx_i^\top\widetilde\bk_j^{(k)}\ge H$.
Since $q^+-q=o(1)$, comparison with the integral gives
\begin{equation}\label{eq:s2-amplification-integral}
\begin{aligned}
 &\frac{2\eta\sigma^2}{dm}
  \#\{k:T_i^\circ\le k<\min(r,T_i),\ a\bx_i^\top\widetilde\bk_j^{(k)}\ge H\}\\
 &\lesssim\frac n{dm}\int_H^{c_{39}d+1}
 \max\{1,e^{\log m-q+c_{26}\log(n/d)+c_{26}(1+q/\sqrt d)}\}\,dq\lesssim \frac nm+\frac nd
 e^{c_{26}\log(n/d)-H+c_{26}(1+H/\sqrt d)} .
\end{aligned}
\end{equation}
If $T_i\le r$, take $H=c_{25}\log d-1$ in
\eqref{eq:s2-amplification-integral} to obtain
\eqref{eq:s2-gd-amplification-time}.
Taking $H=(c_{25}+c_{42})\log d$, with $c_{42}>c_{40}+22$, gives
\begin{equation}\label{eq:s2-amplification-last}
 \frac{2\eta\sigma^2}{dm}
 \#\{k:T_i^\circ\le k<\min(r,T_i),\
           a\bx_i^\top\widetilde\bk_j^{(k)}> (c_{25}+c_{42})\log d\}
 \le d^{-c_{25}-c_{42}+o(1)}+d^{c_{26}}n/m .
\end{equation}
Sum \eqref{eq:s2-amplification-transverse} over
$T_i^\circ\le k<\min(r,T_i)$, obtaining
\eqref{eq:s2-amplification-transverse-total} when $T_i\le r$.
If $q\le(c_{25}+c_{42})\log d$, decompose the displacement
along and perpendicular to $\bx_i$ and use
\eqref{eq:s2-amplification-transverse}:
\begin{equation}\label{eq:s2-early-amplification-motion}
\begin{aligned}
 \|\widetilde\bk_{j_i}^{(r)}-\widetilde\bk_{j_i}^{(T_i^\circ)}\|_2
 &\le (q-a\bx_i^\top\widetilde\bk_{j_i}^{(T_i^\circ)})
      \left(\frac1{a\|\bx_i\|_2}+\frac{c_{26}}d\right)\lesssim \frac{\log d}{\sqrt d}.
\end{aligned}
\end{equation}

Use \eqref{eq:s2-denom-identities} and \eqref{eq:s2-gaussian-shift} with $\bm{v}=\widetilde\bk_{g}$:
\begin{equation}\label{eq:s2-other-key-attention}
\E_{\bxi}[\alpha_{g}(a\bx_i+\sigma\bxi)(\sqrt d+\|\bxi\|)^p]
\le \frac{{c_{22}(p)} d^{p/2}}{m}e^{a\bx_i^\top \widetilde\bk_{g}+\sigma^2\|\widetilde\bk_{g}\|^2/2}
\qquad(0\le p\le4).
\end{equation}
For $g\notin\{j_l:T_l^\circ\le k\}$, use \eqref{eq:s2-other-key-attention}
in \eqref{eq:s2-gradient} on $T_i^\circ\le k<r\le T_i$:
\begin{equation}\label{eq:s2-other-key-step-norm}
 \frac m{\sigma n}\left\|\E_{\bxi}\frac{\nabla_{\bk_g}\|\bm{R}_i^{[m]}\|_2^2}{2\sigma}\right\|_2
 \lesssim\frac{d^{3/2}}n e^{(c_{24}+2)\log d+c_{26}\log(n/d)}.
\end{equation}
Fix $g\notin\{j_l:T_l^\circ<r\}$.
Bound the projection on $a(\bx_l-\bar\bx)$ using
\eqref{eq:s2-other-key-step-norm}, sum over $T_i^\circ\le k<r\le T_i$,
and apply \eqref{eq:s2-amplification-integral}:
\begin{equation}\label{eq:s2-other-key-drift}
\begin{aligned}
&\sum_{k=T_i^\circ}^{r-1}\max_{\substack{l\in[n]\\g'\in J(k)\cup\{g\}}}
 \left|\left.
  \frac{2\eta\sigma}{dn}\,a(\bx_l-\bar\bx)^\top
  \E_{\bxi}\!\left[\frac{\nabla_{\bk_{g'}}\|\bm{R}_i^{[m]}\|_2^2}{2\sigma}\right]
 \right|_{\bm\theta=\bm\theta^{(k)}}\right|\\
&\quad\lesssim\frac{d^2}n e^{(c_{24}+2)\log d+c_{26}\log(n/d)}\bigl(d^{-c_{25}+o(1)}+d^{c_{26}}n/m\bigr) .
\end{aligned}
\end{equation}
To estimate the update for $r\ge T_i$, fix
$i\in[n]$, $j\in[m]$, $c_{36}>0$ and $c_{37}\ge1$ such that
\begin{equation}\label{eq:hard-margin-attention-assumptions}
 \min_{g\ne j}a\bx_i^\top(\bk_j-\bk_g)\ge c_{36}d,\qquad
 \max_g\|\bk_g\|_2\le c_{37}\sqrt d .
\end{equation}
In $\alpha_j(a\bx_i+\sigma\bxi)$, divide the
numerator and denominator by $e^{(a\bx_i+\sigma\bxi)^\top\bk_j}$.
A Gaussian tail bound gives
\[
\begin{aligned}
 1-\alpha_j(a\bx_i+\sigma\bxi)
 &\le m e^{-c_{36}d/2}
 \quad\text{if }\max_{g\ne j}\sigma\bxi^\top(\bk_g-\bk_j)\le c_{36}d/2,\\
 \Pp_{\bxi}\!\left\{\max_{g\ne j}\sigma\bxi^\top(\bk_g-\bk_j)>c_{36}d/2\right\}
 &\le m e^{-c_{36}^2d/(32\sigma^2c_{37}^2)}.
\end{aligned}
\]
For $0\le p\le8$ integer, use $\E_{\bxi}\|\bxi\|_2^{2p}=\prod_{h=0}^{p-1}(d+2h)$
and Cauchy--Schwarz:
\begin{equation}\label{eq:hard-margin-weighted-attention}
\begin{aligned}
 &\E_{\bxi}[(1-\alpha_j(a\bx_i+\sigma\bxi))(\sqrt d+\|\bxi\|_2)^p]\le c_{38} d^{p/2}
 \left[m e^{-c_{36}d/2}+m e^{-c_{36}^2d/(32\sigma^2c_{37}^2)}\right]^{1/2}.
\end{aligned}
\end{equation}
Insert $\|\sum_h\alpha_h\bk_h-\bk_j\|_2\le
2c_{37}\sqrt d(1-\alpha_j)$ in \eqref{eq:s2-gradient}. For $g\ne j$
use $\alpha_g\le1-\alpha_j$. For $|\lambda|=O(1)$,
\begin{equation}\label{eq:hard-margin-gradients}
\begin{aligned}
 &\max_g\left\|
 \E_{\bxi}\frac{\nabla_{\bk_g}\|\bm{R}_i^{[m]}\|_2^2}{2\sigma}
      -\mathbf1_{\{g=j\}}\sigma(a\lambda\bx_i+\bk_j)\right\|_2+\left|\E_{\bxi}[(a\bx_i+\sigma\bxi)^\top
              \textstyle\sum_g\alpha_g(a\bx_i+\sigma\bxi)\bk_g]
                     -a\bx_i^\top\bk_j\right|\\
 &\lesssim (1+c_{37})^2\E_{\bxi}[(1-\alpha_j(a\bx_i+\sigma\bxi))
                         (\sqrt d+\|\bxi\|_2)^3].
\end{aligned}
\end{equation}
For $T_i^\circ\le r$ and $l\ne i$, \eqref{eq:s2-actual-stops} and
\eqref{eq:s2-data} give
\[
 |a\bx_l^\top\widetilde\bk_{j_i}|
 =O(\sqrt d(\log d)^{c_{26}})=o(\log m),
 \qquad \|\widetilde\bk_{j_i}\|_2=O(\sqrt d).
\]
Split at $\sigma\bxi^\top\widetilde\bk_{j_i}=\tfrac13\log m$ in
\eqref{eq:s2-denom-identities}. For $0\le p\le4$,
\begin{equation}\label{eq:s2-foreign-selected-attention}
 \E_{\bxi}[\alpha_{j_i}(a\bx_l+\sigma\bxi)(\sqrt d+\|\bxi\|_2)^p]
 \lesssim d^{p/2}\big(m^{-1/3}+e^{-c_{41}(\log m)^2/d}\big)
 =d^{-\omega(1)}.
\end{equation}
For $T_i\le r<T_{\rm margin}$, use \eqref{eq:hard-margin-gradients} with
$c_{36}=c_{39}/4,c_{37}=2c_{26}+1$. Equations \eqref{eq:s2-gradient},
\eqref{eq:s2-foreign-selected-attention} and \eqref{eq:s2-raw}
give \eqref{eq:s2-locked}.

To verify the margin at $T_i$, use
\eqref{eq:s2-actual-stops} at $T_i-1$.
For $g\in J$, apply \eqref{eq:s2-retained-step-size}.
For $T_l^\circ<T_i$ and $g\in\mathcal P_l\setminus\{j_l\}$,
use \eqref{eq:s2-actual-stops} at $T_i-1$, then \eqref{eq:s2-other-key-attention} in
\eqref{eq:s2-gradient} and \eqref{eq:s2-raw} to obtain
\[
 \max_h|a\bx_h^\top\widetilde\bk_g^{(T_i-1)}|=O(\log d),\qquad
 \|\bk_g^{(T_i)}-\bk_g^{(T_i-1)}\|_2\le\frac{\eta}{m}d^{O(1)}.
\]
For $g=j_l$, apply \eqref{eq:s2-amplification-speed} and
\eqref{eq:s2-amplification-transverse} if $T_l^\circ\le T_i-1<T_l$,
and \eqref{eq:s2-locked} if $T_l<T_i$.
Together with \eqref{eq:s2-data}, this gives
\[
 \min_{g\ne j_i}a\bx_i^\top(\bk_{j_i}^{(T_i)}-\bk_g^{(T_i)})
 \ge c_{39}d-O(\sqrt d(\log d)^{c_{26}})>c_{39}d/2 .
\]
Start from \eqref{eq:s2-gd-amplification-margin}. Choose $c_{39}$ with
$4c_{39}d\le a^2\min_i\|\bx_i\|_2^2/[4(\sigma^2+2a^2)]$.
Project \eqref{eq:s2-locked} along and perpendicular to $\bx_i$:
\begin{equation}\label{eq:s2-locked-projection-step}
\begin{aligned}
 a\bx_i^\top\bk_{j_i}^+
 &=\left(1-\frac{2\eta\sigma^2}{dn}\right)a\bx_i^\top\bk_{j_i}
  +\frac{2\eta\sigma^2}{dn}(-\lambda)a^2\|\bx_i\|_2^2
  +O(\eta\sqrt d\,d^{-\omega(1)}),\\
 \left\|\left(\Ib_d-\frac{\bx_i\bx_i^\top}{\|\bx_i\|_2^2}\right)\bk_{j_i}^+\right\|_2
 &\le\left(1-\frac{2\eta\sigma^2}{dn}\right)
      \left\|\left(\Ib_d-\frac{\bx_i\bx_i^\top}{\|\bx_i\|_2^2}\right)\bk_{j_i}\right\|_2
      +O(\eta d^{-\omega(1)}).
\end{aligned}
\end{equation}
At $T_i$, \eqref{eq:s2-amplification-speed} gives
$a\bx_i^\top\bk_{j_i}^{(T_i)}=c_{39}d+O(\sqrt d)$.
By \eqref{eq:s2-amplification-transverse-total},
$\|(\Ib_d-\bx_i\bx_i^\top/\|\bx_i\|_2^2)
  \bk_{j_i}^{(T_i)}\|_2=O(1)$.
The errors in \eqref{eq:s2-locked-projection-step}, summed with
the contraction factor, are bounded by
\[
 \eta\sqrt d\,d^{-\omega(1)}
 \sum_{k\ge0}\left(1-\frac{2\eta\sigma^2}{dn}\right)^k=d^{-\omega(1)} .
\]
By \eqref{eq:s2-locked-projection-step}, \eqref{eq:s2-scalar-interval} and
\eqref{eq:s2-data}, for $T_i\le r\le T_{\rm margin}$,
\begin{equation}\label{eq:s2-locked-projections}
\begin{aligned}
 c_{39}d/3\le a\bx_i^\top\bk_{j_i}^{(r)}
 &\le a^2\sigma^{-2}\|\bx_i\|_2^2+d^{-\omega(1)},\\
 \left\|\left(\Ib_d-\frac{\bx_i\bx_i^\top}{\|\bx_i\|_2^2}\right)\bk_{j_i}^{(r)}
       \right\|_2 &\le c_{26},\quad
 \max_{l\ne i}|a\bx_l^\top\bk_{j_i}^{(r)}|
 \le c_{26}\sqrt d(\log d)^{c_{26}} .
\end{aligned}
\end{equation}
By \eqref{eq:s2-affine-tail} and \eqref{eq:s2-common-after-T0}, at $T_*^\circ$,
\[
 -\sigma^{-2}+c_{41}\le\lambda^{(T_*^\circ)}
 \le-(\sigma^2+2a^2)^{-1}+o(1),\qquad
 \|\bar\bk^{(T_*^\circ)}\|_2=O(1).
\]
We next verify \eqref{eq:s2-scalar-interval}.
For $r\ge T_i$, apply \eqref{eq:hard-margin-gradients} with $j=j_i$.
For $r<T_i$, integrate $\bxi^\top \bm{H}_i$ by parts and substitute
$D_{\bxi} \bm{H}_i$ from \eqref{eq:s2-gaussian-deriv}, using
\[
\sum_g\alpha_g(a\bx_i+\sigma\bxi)\|\widetilde\bk_g-\bm{H}_i\|_2^2
 =\sum_g\alpha_g(a\bx_i+\sigma\bxi)\|\widetilde\bk_g\|_2^2-\|\bm{H}_i\|_2^2 .
\]
For $T_i^\circ\le r<T_i$, use
\eqref{eq:s2-j-geometry} and
\eqref{eq:s2-amplification-transverse-total} with
$a\bx_i^\top\widetilde\bk_{j_i}<c_{39}d$.
For $l\ne i$ with $T_l^\circ\le r$, use
\eqref{eq:s2-foreign-selected-attention}.
Summing over $g\in[m]$ gives
\[
\begin{aligned}
\E_{\bxi} (a\bx_i+\sigma\bxi)^\top\textstyle\sum_g \alpha_{g}(a\bx_i+\sigma\bxi)\bk_g
 &=a\bx_i^\top\bar\bk+\sum_g a\bx_i^\top \widetilde\bk_{g}\,\E_{\bxi} \alpha_{g}(a\bx_i+\sigma\bxi)
+\sigma^2 \E_{\bxi}\sum_g \alpha_{g}(a\bx_i+\sigma\bxi)\|\widetilde\bk_{g}-\bm{H}_{i}\|^2
\\
&\le {c_{26}}\sqrt d+{c_{39}}d+{c_{26}}\log d+{c_{26}}(1+{c_{39}}^2d)+d^{-\omega(1)} .
\end{aligned}
\]
Take $c_{39}+c_{26}c_{39}^2<a^2\sigma^{-2}c_{17}^2/2$.
By \eqref{eq:s2-denom-identities}, \eqref{eq:conc-centered-trace} and
\eqref{eq:conc-mean}, the update \eqref{eq:exact-lambda-recursion} satisfies
\[
\begin{aligned}
 \left.\frac{\lambda^+-\lambda}{2\eta\sigma^2}\right|_{\lambda=-\sigma^{-2}}
 &=-\frac1{dn}\sum_i
 \left(\E_{\bxi}[(a\bx_i+\sigma\bxi)^\top
               \textstyle\sum_g\alpha_g(a\bx_i+\sigma\bxi)\bk_g]
          -a^2\sigma^{-2}\|\bx_i\|_2^2\right)\\
 &\ge c_{41}/n-d^{-\omega(1)}>0\qquad(r<T_{\rm margin}),\\
 \left.\frac{\lambda^+-\lambda}{2\eta\sigma^2}\right|_{
                   \lambda=-1/[4(\sigma^2+2a^2)]}
 &\le -1+\frac{\sigma^2+a^2\tr(\widehat{\bm{\Sigma}})/d}{4(\sigma^2+2a^2)}
            +O(d^{-1})<0 .
\end{aligned}
\]
The $\lambda$ update has slope
$1-2\eta\sigma^2(\sigma^2+a^2\tr(\widehat{\bm{\Sigma}})/d)\in(0,1)$,
so the endpoint inequalities preserve \eqref{eq:s2-scalar-interval}
through $r=T_{\rm margin}$.
To bound \eqref{eq:exact-mean-recursion}, use
\eqref{eq:s2-amplification-transverse-total},
\eqref{eq:s2-locked-projections} and
\eqref{eq:s2-foreign-selected-attention}:
\begin{equation}\label{eq:s2-mean-increment-projections}
\begin{gathered}
\frac{\bigl|\bx_i^\top\E_{\bxi}\sum_g \alpha_{g}(a\bx_i+\sigma\bxi)\bk_g\bigr|}{\|\bx_i\|_2^2}\le {c_{26}},\\
\left\|
\left(\Ib_d-\frac{\bx_i\bx_i^\top}{\|\bx_i\|_2^2}\right)
\E_{\bxi}\sum_g \alpha_{g}(a\bx_i+\sigma\bxi)\bk_g\right\|_2
\le {c_{26}}(1+\|\bar\bk\|_2).
\end{gathered}
\end{equation}
Apply \eqref{eq:s2-data} to the sum of the projections along $\bx_i$:
\begin{equation}\label{eq:s2-mean-projection-sum}
\frac1n\left\|\sum_i \frac{\bx_i\bx_i^\top}{\|\bx_i\|_2^2}
   \E_{\bxi} \sum_g \alpha_{g}(a\bx_i+\sigma\bxi)\bk_g\right\|_2\le {c_{26}}.
\end{equation}
Substitute \eqref{eq:s2-mean-increment-projections}
and \eqref{eq:s2-mean-projection-sum} into
\eqref{eq:exact-mean-recursion}. For $T_*^\circ\le r<T_{\rm margin}$,
\begin{equation}\label{eq:s2-mean-bounded-step}
\|\bar\bk^+-\bar\bk\|\le c_{26}{\frac{2\eta\sigma^2}{dm}}(1+\|\bar\bk\|).
\end{equation}
Sum \eqref{eq:s2-mean-bounded-step} over the interval
in \eqref{eq:s2-actual-time-stops}.
Use $t_r$ from \eqref{eq:s2-normalized-time}, and set
$t_*=\min\{t_{T_*^\circ},\min_i t_i\}$.
For $j\in J$, keep $J$ fixed during the update from $r$ to $r+1$.
Subtract from \eqref{eq:s2-raw} its average over $g\in J$:
\begin{equation}\label{eq:s2-recentered-update}
(\widetilde\bk_{j,J})^+-\widetilde\bk_{j,J}
=-\frac{2\eta\sigma}{dn}\sum_i\E_{\bxi}\!\left[
    \left(\nabla_{\bk_j}-\frac1{|J|}\sum_{g\in J}\nabla_{\bk_g}\right)
                  \frac{\|\bm{R}_i^{[m]}\|_2^2}{2\sigma}\right].
\end{equation}
For $T_i\le r$ and $j\in J$, all $g\in J$ differ from $j_i$. By
\eqref{eq:hard-margin-gradients} and \eqref{eq:hard-margin-weighted-attention},
\begin{equation}\label{eq:s2-completed-row-field}
\left\|\E_{\bxi}\left[
 \left(\nabla_{\bk_j}-\frac1{|J|}\sum_{g\in J}\nabla_{\bk_g}\right)
                  \frac{\|\bm{R}_i^{[m]}\|_2^2}{2\sigma}\right]\right\|_2
 \le c_{40}e^{-c_{43}d}.
\end{equation}
The sum of \eqref{eq:s2-completed-row-field} over
$i$ with $T_i\le r$, multiplied by $m/n$, is
$O(me^{-c_{43}d})$.
For $i\in I$ and $\lambda_J=\lambda$, substitute
\eqref{eq:s2-delete-probability} into \eqref{eq:s2-gradient}.
Use \eqref{eq:s2-relative} for
$l\in\{j_h:h\ne i,\ T_h^\circ\le r\}$.
For $g,l\notin\{j_h:T_h^\circ\le r\}$, use
\eqref{eq:s2-gaussian-shift} with
$\bm{v}=\widetilde\bk_g+\widetilde\bk_l$ and
\eqref{eq:s2-recenter}, using the norm bound in \eqref{eq:s2-actual-stops}:
\[
\E_{\bxi}\!\left[
 \frac{\alpha_g(a\bx_i+\sigma\bxi)}{\sum_{k\ne l}\alpha_k(a\bx_i+\sigma\bxi)}\,
 \alpha_l(a\bx_i+\sigma\bxi)(\sqrt d+\|\bxi\|_2)^3\right]
 \le \frac{d^{c_{40}}}{m^2}.
\]
Sum over
$l\notin J$ with $l\notin\{j_h:T_h^\circ\le r\}$,
of which there are $m^{o(1)}$, and over
$l\in\{j_h:h\ne i,\ T_h^\circ\le r\}$:
\begin{equation}\label{eq:s2-retained-row-field}
\begin{aligned}
&\frac mn\left\|\sum_{i\in I}\E_{\bxi}\!\left[
  \left(\nabla_{\bk_j}-\frac1{|J|}\sum_{g\in J}\nabla_{\bk_g}\right)
       \frac{\|\bm{R}_i^{[m]}\|_2^2-\|\bm{R}_i^J\|_2^2}{2\sigma}\right]\right\|_2=O(m^{-1+o(1)}+d^{-\omega(1)}).
\end{aligned}
\end{equation}
For $T_i^\circ\le r<T_i$ with
$a\bx_i^\top\widetilde\bk_{j_i}\le(c_{25}+c_{42})\log d$,
apply \eqref{eq:s2-window-row} to the $i$th summand in
\eqref{eq:s2-recentered-update} for $j\notin\mathcal P_i$.
The steps with
$(c_{25}+c_{42})\log d<a\bx_i^\top\widetilde\bk_{j_i}<c_{39}d$
will be bounded in \eqref{eq:s2-excluded-motion} using their total
duration from \eqref{eq:s2-amplification-last}.
Substitute \eqref{eq:s2-retained-row-field} into
\eqref{eq:s2-recentered-update} and use
\[
\frac1{|J|Z_i^J}\sum_{g\in J}
 e^{(a\bx_i+\sigma\bxi)^\top\widetilde\bk_{g,J}}(\widetilde\bk_{g,J}-\bm{H}_i^J)
=\bm{H}_i^J-\bm{H}_i^J=\bm{0}.
\]
For $j\in J$ with
$a\bx_l^\top\widetilde\bk_j\le c_{25}\log d+O(1)$ for every $l$,
apply \eqref{eq:s2-other-key-attention} at $p=1,3$ in
\eqref{eq:s2-recentered-update}, keeping the set $J$ at iterate $r$
fixed during the update:
\begin{equation}\label{eq:s2-retained-step-size}
 \max_{j\in J}
 \left(\|\bk_j^+-\bk_j\|_2+\|\widetilde\bk_{j,J}^+-\widetilde\bk_{j,J}\|_2
 +\max_l|a(\bx_l-\bar\bx)^\top
              (\widetilde\bk_{j,J}^+-\widetilde\bk_{j,J})|\right)
 \le\frac{2\eta\sigma^2}{dm}d^{c_{40}}.
\end{equation}
Here $c_{40}$ does not depend on $c_{42}$.
Sum \eqref{eq:s2-retained-step-size} over the steps counted in \eqref{eq:s2-amplification-last}, and then over $i\in[n]$:
\begin{equation}\label{eq:s2-excluded-motion}
\begin{aligned}
&\sum_{i=1}^n\sum_{\substack{T_i^\circ\le k<\min(r,T_i)\\
             a\bx_i^\top\widetilde\bk_{j_i}^{(k)}>
                     (c_{25}+c_{42})\log d}}
 \max_{j\in J(k)}\Bigl(
   \|\widetilde\bk_{j,J(k)}^{(k+1)}-\widetilde\bk_{j,J(k)}^{(k)}\|_2
  +\max_l\bigl|a(\bx_l-\bar\bx)^\top
   (\widetilde\bk_{j,J(k)}^{(k+1)}-\widetilde\bk_{j,J(k)}^{(k)})\bigr|\Bigr)\\
&\quad\le d^{c_{40}} n\big(d^{-c_{25}-c_{42}+o(1)}+d^{c_{26}}n/m\big)
 \le d^{-c_{25}-20}\qquad(c_{42}>c_{40}+22).
\end{aligned}
\end{equation}
Consider steps $r$ for which
$a\bx_l^\top\widetilde\bk_{j_l}^{(r)}
\le(c_{25}+c_{42})\log d$ whenever $T_l^\circ\le r<T_l$.
Remove these $j_l$ using \eqref{eq:s2-delete-probability}.
By \eqref{eq:s2-early-amplification-motion} and the projection
bounds used in \eqref{eq:s2-retained-step-size},
\[
\|\widetilde\bk_{j_l}^{(r)}\|_2
\le(\log d)^{c_{26}}s_{T_0}+O(\log d/\sqrt d),
\qquad
|a\bx_i^\top\widetilde\bk_{j_l}^{(r)}|=O(\log d).
\]
Removing each such index changes the right-hand side of
\eqref{eq:s2-unhit-step} by $d^{O(1)}/m$.
For $T_l\le r$, use \eqref{eq:s2-completed-row-field};
for $r<T_l^\circ$, use \eqref{eq:s2-retained-row-field}.
Sum \eqref{eq:s2-window-row} over $l$ using \eqref{eq:s2-data}
and the bound on
$|J|^{-1}\sum_{g\in J}
(a(\bx_l-\bar\bx)^\top\widetilde\bk_{g,J})^2$
in \eqref{eq:s2-actual-stops}, as in
\eqref{eq:s2-middle-assigned}.
Keep $J$ fixed during the step, and for $j\in\mathcal P_i$ put
$q=a(\bx_i-\bar\bx)^\top\widetilde\bk_{j,J}^{(r)}$. Then
\begin{equation}\label{eq:s2-unhit-step}
\frac{dm(\widetilde\bk_{j,J}^{(r+1)}-\widetilde\bk_{j,J}^{(r)})}
     {2\eta\sigma^2(-\lambda^{(r)})}
=
\begin{cases}
 \begin{aligned}
 &\frac{a(\bx_i-\bar\bx)}n(1+q)e^q\\
 &+O\!\left(s_{T_0}d^{o(1)}+
   d^{-(\beta-1/2)/4+o(1)}\frac{\sqrt d}n(1+q)e^q\right)
 \end{aligned}& j\in\mathcal P_i,\\
 O(s_{T_0}d^{o(1)})& j\notin\mathcal P .
\end{cases}
\end{equation}
For $j\in\mathcal P_i$ with
$a(\bx_i-\bar\bx)^\top\widetilde\bk_j^{(T_*^\circ)}
\ge\tfrac14\log d$, stop additionally at the first $r\le T_i^\circ$
with $a(\bx_i-\bar\bx)^\top\widetilde\bk_j^{(r)}
<\tfrac14\log d-\tfrac12$.
On earlier steps not counted in \eqref{eq:s2-excluded-motion},
\eqref{eq:s2-recenter} gives $q\ge\tfrac14\log d-1$, and
\[
 \frac{\sqrt d\,s_{T_0}d^{o(1)}}{(d/n)(1+q)e^q}
 \le d^{1/4-\beta/2+o(1)}=o(1).
\]
Thus \eqref{eq:s2-unhit-step} and \eqref{eq:s2-scalar-interval} give
\begin{equation}\label{eq:s2-gd-high-speed}
 c_{43}\le
 \frac{mn\,a(\bx_i-\bar\bx)^\top
   (\widetilde\bk_{j,J}^{(r+1)}-\widetilde\bk_{j,J}^{(r)})}
      {2\eta\sigma^2(1+q)e^q}
 \le c_{40}.
\end{equation}
Equations \eqref{eq:s2-excluded-motion} and
\eqref{eq:s2-recenter} bound the total decrease by
$O(d^{-c_{25}-20}+m^{-1+o(1)})=o(1)$.
Together with \eqref{eq:s2-gd-high-speed}, this excludes
$a(\bx_i-\bar\bx)^\top\widetilde\bk_j^{(r)}
<\tfrac14\log d-\tfrac12$ for $r\le T_i^\circ$ and gives
\eqref{eq:s2-unhit-high-growth-lower}.
Sum \eqref{eq:s2-gd-high-speed} over those $k$ with $r\le k<r'$ that are not counted in \eqref{eq:s2-excluded-motion},
using \eqref{eq:s2-recenter} to replace
$a(\bx_i-\bar\bx)^\top\widetilde\bk_{j,J}^{(k)}$
by $a(\bx_i-\bar\bx)^\top\widetilde\bk_j^{(k)}$.
The sum of
$(d/n)(1+a(\bx_i-\bar\bx)^\top\widetilde\bk_j^{(k)})
 e^{a(\bx_i-\bar\bx)^\top\widetilde\bk_j^{(k)}}$
over the steps counted in \eqref{eq:s2-excluded-motion},
multiplied by $2\eta\sigma^2/(dm)$, is at most
\[
 O\!\left(\frac dn\,d^{-c_{25}-20}(1+c_{25}\log d)d^{c_{25}}\right)
 =O(d^{-20}\log d)
\]
by \eqref{eq:s2-amplification-last}. This gives
\eqref{eq:s2-unhit-high-growth-cumulative}.

Suppose
$a(\bx_i-\bar\bx)^\top\widetilde\bk_j^{(T_*^\circ)}
<\tfrac14\log d$.
For $T_*^\circ\le r<T_i^\circ$, sum \eqref{eq:s2-unhit-step} from $T_*^\circ$ up to the first iterate at or before $r$ at which the absolute change of this score reaches $1$, or up to $r$ if no such iterate exists.
The absolute change is bounded by
\[
 O\!\left(d^{-\beta/2+4(\beta-1/2)/200} d^{o(1)}(\sqrt d\,s_{T_0}+d^{1/4})
        +d^{-c_{25}-20}+m^{-1+o(1)}\right)
 \le d^{-\frac{12}{25}(\beta-1/2)+o(1)}=o(1).
\]
This proves \eqref{eq:s2-low-score-motion}.
In both initial-score ranges, multiply
\eqref{eq:s2-unhit-step} by $2\eta\sigma^2(-\lambda^{(k)})/(dm)$.
Equations \eqref{eq:s2-unhit-high-growth-cumulative} and
\eqref{eq:s2-low-score-motion} bound by $O(\log d/\sqrt d)$
the sum of the norms of the increments proportional to
$a(\bx_i-\bar\bx)$.
For $l\ne i$, their projection on $a(\bx_l-\bar\bx)$ is
$O((\log d)^3/\sqrt d)$ by \eqref{eq:s2-data}.
Project the $O(\cdot)$ term in \eqref{eq:s2-unhit-step} on
$a(\bx_l-\bar\bx)$ and add
\eqref{eq:s2-excluded-motion}, \eqref{eq:s2-recenter}:
\[
 d^{-(\beta-1/2)/4+o(1)}\log d
 +d^{-\beta/2+4(\beta-1/2)/200}\sqrt d\,s_{T_0}d^{o(1)}+d^{-c_{25}-20}+m^{-1+o(1)}=o(1).
\]
This gives \eqref{eq:s2-unhit-cross-motion}.
For $g\notin\mathcal P$, sum its update in
\eqref{eq:s2-unhit-step} over $T_*^\circ\le k<r$.
Use \eqref{eq:s2-actual-time-stops},
\eqref{eq:s2-excluded-motion} and \eqref{eq:s2-recenter}
to obtain, for $r\le T_{\rm margin}$,
\[
 \|\widetilde\bk_g^{(r)}-\widetilde\bk_g^{(T_*^\circ)}\|_2
 \lesssim d^{-\beta/2+4(\beta-1/2)/200} s_{T_0}d^{o(1)}+d^{-c_{25}-20}+m^{-1+o(1)}.
\]
Project onto $a(\bx_l-\bar\bx)$ to obtain
\eqref{eq:s2-outside-pool-motion}.
Combine the displacement bound with the average of
$(a(\bx_i-\bar\bx)^\top\widetilde\bk_g)^2$ at $T_*^\circ$
in \eqref{eq:s2-pool-state-stops}, using
\eqref{eq:s2-recenter} when $J$ changes:
\begin{equation}\label{eq:s2-gd-rms}
\begin{aligned}
 &\max_i\left[\frac1{|J|}\sum_{g\in J\setminus\mathcal P}
       (a(\bx_i-\bar\bx)^\top\widetilde\bk_{g,J})^2\right]^{1/2}\\
 &\qquad\le s_{T_0}d^{(\beta-1/2)/200+o(1)}
   +d^{-\beta/2+4(\beta-1/2)/200}\sqrt d\,s_{T_0}d^{o(1)}+O(d^{-c_{25}-19})
   \le d^{-(\beta-1/2)/4}.
\end{aligned}
\end{equation}
Since $\max_g\|\bk_g^{(r)}\|_2=O(\sqrt d)$, \eqref{eq:s2-data} and \eqref{eq:s2-pool-cross} give
\[
\max_i\frac1{|J|}\sum_{g\in J\cap\mathcal P}
 (a(\bx_i-\bar\bx)^\top\widetilde\bk_{g,J})^2
\le m^{-1+o(1)}.
\]
Squaring \eqref{eq:s2-gd-rms} and adding this estimate gives a strict
improvement of the bound on
$
 |J|^{-1}\sum_{g\in J}
 (a(\bx_i-\bar\bx)^\top\widetilde\bk_{g,J})^2
$
in \eqref{eq:s2-actual-stops}.
Evaluate $\lambda^{I,J}$ in \eqref{eq:s2-lambdaeq}
at $(\bk_g^{(r)})_{g\in[m]}$ and subtract it from both sides of
\eqref{eq:exact-lambda-recursion}. For $i\notin I$,
\begin{equation}\label{eq:s2-removed-scalar-term}
\begin{aligned}
&\frac{\|a\bx_i\|_2^2\lambda^{I,J}
 +\E_{\bxi}[(a\bx_i+\sigma\bxi)^\top\sum_g\alpha_g(a\bx_i+\sigma\bxi)\bk_g]}{dn}\\
&\quad=
 \begin{cases}
 \displaystyle
 \frac{\|a\bx_i\|_2^2}{dn}
 \left(\lambda^{I,J}+\frac{\bx_i^\top\bk_{j_i}}{a\|\bx_i\|_2^2}\right)
 +O(d^{-\omega(1)}/n),&T_i\le r,\\
 O(1/n),&r<T_i.
 \end{cases}
\end{aligned}
\end{equation}
The two cases in \eqref{eq:s2-removed-scalar-term}
follow from \eqref{eq:hard-margin-weighted-attention} for $r\ge T_i$
and from
$\E_{\bxi}\|a\bx_i+\sigma\bxi\|_2\max_g\|\bk_g\|_2=O(d)$
for $T_i^\circ\le r<T_i$.
For $i\in I$, \eqref{eq:s2-relative} and
\eqref{eq:s2-other-key-attention} give
\begin{equation}\label{eq:s2-retained-mean-deletion}
 \E_{\bxi}\!\left[
 (1+\|a\bx_i+\sigma\bxi\|_2)\max_g\|\bk_g\|_2
               \sum_{g\notin J}\alpha_g(a\bx_i+\sigma\bxi)\right]
 \le m^{-1+o(1)}+d^{-\omega(1)} .
\end{equation}
Insert \eqref{eq:s2-removed-scalar-term}, \eqref{eq:s2-retained-mean-deletion}
and \eqref{eq:s2-delete-probability} in \eqref{eq:exact-lambda-recursion}.
Project \eqref{eq:s2-locked} onto $\bx_i$:
\begin{align}
|\lambda^+-(\lambda^{I,J})^+|
&\le\left(1-2\eta\sigma^2(\sigma^2+a^2\tr\widehat{\bm{\Sigma}}/d)\right)
            |\lambda-\lambda^{I,J}|+\frac{2\eta\sigma^2}{dn}
 \sum_{i:T_i\le r}a^2\|\bx_i\|_2^2
   \left|\lambda^{I,J}+\frac{\bx_i^\top\bk_{j_i}}{a\|\bx_i\|_2^2}\right|\notag\\
&+O\!\left(\frac\eta n\#\{i:T_i^\circ\le r<T_i\}
          +\eta d^{-\omega(1)}\right)+|(\lambda^{I,J})^+-\lambda^{I,J}|,
 \label{eq:s2-filter-step}\\
\left|(\lambda^{I,J})^++\frac{\bx_i^\top\bk_{j_i}^+}{a\|\bx_i\|_2^2}\right|
&\le\left(1-\frac{2\eta\sigma^2}{dn}\right)
   \left|\lambda^{I,J}+\frac{\bx_i^\top\bk_{j_i}}{a\|\bx_i\|_2^2}\right|
   +\frac{2\eta\sigma^2}{dn}|\lambda-\lambda^{I,J}|\notag\\
&\quad+|(\lambda^{I,J})^+-\lambda^{I,J}|+O(\eta d^{-\omega(1)})
 \qquad(T_i\le r).
\label{eq:s2-completed-scalar-step}
\end{align}
For the current induction iterate $r$, sum over
$T_*^\circ\le k<r$. Equation \eqref{eq:s2-amplification-integral} gives
\[
 \frac{2\eta\sigma^2}{dm}
 \sum_{k=T_*^\circ}^{r-1}
 \frac{\#\{i:T_i^\circ\le k<T_i\}}{n}\lesssim d^{-c_{25}+o(1)}+d^{c_{26}}n/m .
\]
In \eqref{eq:s2-lambdaeq} use \eqref{eq:s2-dotted-weighted-keys}
and \eqref{eq:s2-retained-step-size} between deletions:
\begin{equation}\label{eq:s2-scalar-target-variation}
\begin{aligned}
\big|(\lambda^{I,J})^{(k+1)}-(\lambda^{I,J})^{(k)}\big|
 &\lesssim \frac{2\eta\sigma^2}{dm}d^{c_{40}}
  +\frac1n\#\{i:T_i^\circ=k+1\}
  +\frac{d^{c_{40}}}{m}\sum_{i:T_i^\circ=k+1}|\mathcal P_i|,\\
\sum_{k=T_*^\circ}^{r-1}
 \big|(\lambda^{I,J})^{(k+1)}-(\lambda^{I,J})^{(k)}\big|
 &\le d^{O(1)} .
\end{aligned}
\end{equation}
For $i$ with $T_i<r$, sum
\eqref{eq:s2-completed-scalar-step} over $T_i\le k<r$:
\begin{equation}\label{eq:s2-z-integral}
\begin{aligned}
\frac{2\eta\sigma^2}{dm}\sum_{k=T_i}^{r-1}
 \left|(\lambda^{I,J})^{(k)}
       +\frac{\bx_i^\top\bk_{j_i}^{(k)}}{a\|\bx_i\|_2^2}\right|
&\le\frac{2\eta\sigma^2}{dm}\sum_{k=T_i}^{r-1}
 \big|\lambda^{(k)}-(\lambda^{I,J})^{(k)}\big|\\
&\quad+\frac nm\left(c_{40}+\sum_{k=T_*^\circ}^{r-1}
 \big|(\lambda^{I,J})^{(k+1)}-(\lambda^{I,J})^{(k)}\big|\right)
   +d^{-\omega(1)} .
\end{aligned}
\end{equation}
Insert \eqref{eq:s2-z-integral} in the sum of \eqref{eq:s2-filter-step}:
\[
\begin{aligned}
  \frac{2\eta\sigma^2}{dm}\sum_{k=T_*^\circ}^{r-1}
  \big|\lambda^{(k)}-(\lambda^{I,J})^{(k)}\big|
 &\le\frac{a^2\tr(\widehat{\bm{\Sigma}})/d}{\sigma^2+a^2\tr(\widehat{\bm{\Sigma}})/d}
      \frac{2\eta\sigma^2}{dm}\sum_{k=T_*^\circ}^{r-1}
  \big|\lambda^{(k)}-(\lambda^{I,J})^{(k)}\big|\\
 &\qquad\quad+O(d^{-c_{25}+o(1)}+d^{c_{26}}n/m)+d^{-\omega(1)} .
\end{aligned}
\]
Move the term with coefficient
$a^2\tr(\widehat{\bm{\Sigma}})/
(d\sigma^2+a^2\tr(\widehat{\bm{\Sigma}}))<1$ to the left.
Using \eqref{eq:s2-normalized-time}, for
$s=(1-\theta)t_k+\theta t_{k+1}$, $0\le\theta\le1$, define
\[
(\lambda^{\rm GD}(s),\bar\bk^{\rm GD}(s))
=(1-\theta)(\lambda^{(k)},\bar\bk^{(k)})
 +\theta(\lambda^{(k+1)},\bar\bk^{(k+1)}).
\]
Keep $I,J$ at their values at $k$ on $[t_k,t_{k+1})$.
Convexity and \eqref{eq:s2-scalar-target-variation} give
\begin{equation}\label{eq:s2-filter-int}
 \int_{t_{T_*^\circ}}^{t}|\lambda^{\rm GD}(s)-\lambda^{I,J}(s)|\,ds
 \lesssim d^{-c_{25}+o(1)}+d^{c_{26}}n/m+d^{-\omega(1)}
 \qquad(t_{T_*^\circ}\le t\le t_r).
\end{equation}
Equation \eqref{eq:s2-filter-int} remains valid if
$\lambda^{\rm GD}(s)$ is replaced by $\lambda^{(k)}$ for
$s\in[t_k,t_{k+1})$.
Apply \eqref{eq:s2-comparison-norms} to the continuous
solution and GD interpolation, using values before removal.
For $g\in\mathcal P_l$, take
$q_g(s)=a(\bx_l-\bar\bx)^\top\widetilde\bk_g^{\rm cont}(s)$,
$t_l^{(1)}=t_l$ and $t_l^{(2)}=t_{T_l^\circ}$
($t_l^{(2)}=\infty$ when $T_l^\circ>r$).
\[
 g\in J^{(1)}(s^-)\cap J^{(2)}(s^-),\qquad
 J^{(b)}(s^-)=[m]\setminus\bigcup_{l:t_l^{(b)}<s}\mathcal P_l
 \quad(b=1,2).
\]
For $t_*\le s\le\min\{t_r,\max(t_{T_*^\circ},\min_i t_i)\}$,
\eqref{eq:s2-first-comparison} gives $s-t_*\le m^{-1+o(1)}$.
For $(1)$ use \eqref{eq:s2-middle-assigned}, \eqref{eq:s2-retained-mean-ode} and \eqref{eq:s2-recenter}.
For GD, use \eqref{eq:exact-mean-recursion} with \eqref{eq:s2-before-hit-step} for $k<T_*^\circ$
and \eqref{eq:s2-retained-step-size} for $T_*^\circ\le k<r$. Thus
\[
 \max_{g\in J^{(1)}(s^-)\cap J^{(2)}(s^-)}
 \|\widetilde\bk_g^{\rm GD}(s)-\widetilde\bk_g^{\rm cont}(s)\|_2
 +\|\bar\bk^{\rm GD}(s)-\bar\bk_{J^{(1)}(s^-)}(s)\|_2\le m^{-1+o(1)}.
\]
For $g\in\mathcal P_l$ and
$t_*\le s\le\min(t,t_l,t_{T_l^\circ})$,
\[
\begin{cases}
 q_g(s)\le\tfrac14\log d+1
 &\quad\bigl(q_g(t_*^-)<\tfrac14\log d\bigr),\\
 q_g(s)\ge\tfrac14\log d-1
 &\quad\bigl(q_g(t_*^-)\ge\tfrac14\log d\bigr)
\end{cases}
\]
by \eqref{eq:s2-middle-speed} and \eqref{eq:s2-middle-displacement}.

For $r\ge T_i$, decompose
$\bk_{j_i}+a\lambda\bx_i$ into its component along $\bx_i$
and its orthogonal component:
\begin{equation}\label{eq:s2-mean-after-margin}
\bk_{j_i}+a\lambda\bx_i
 =
 \left(\Ib_d-\frac{\bx_i\bx_i^\top}{\|\bx_i\|_2^2}\right)\bk_{j_i}
 +a\left(\lambda+\frac{\bx_i^\top\bk_{j_i}}{a\|\bx_i\|_2^2}\right)\bx_i .
\end{equation}
For $t\ge t_{T_i}$ use \eqref{eq:s2-locked}, \eqref{eq:s2-z-integral}
and \eqref{eq:s2-filter-int}:
\[
\begin{aligned}
\int_{t_{T_i}}^t
 \left\|\left(\Ib_d-\frac{\bx_i\bx_i^\top}{\|\bx_i\|_2^2}\right)
                  \bk_{j_i}\right\|_2\,ds&\lesssim n/m+d^{-\omega(1)},\\
\int_{t_{T_i}}^t
 \left|\lambda+\frac{\bx_i^\top\bk_{j_i}}{a\|\bx_i\|_2^2}\right|\,ds
 &\lesssim d^{-c_{25}+o(1)}+d^{c_{26}}n/m+d^{-\omega(1)} .
\end{aligned}
\]
Integrate the coefficients of $\bx_i$ in
\eqref{eq:s2-mean-after-margin} and
\eqref{eq:s2-mean-increment-projections}, then apply
\eqref{eq:s2-data} to the sum over $i$.
For $s\in[t_k,t_{k+1})$, evaluate the GD parameters at $k$:
\[
 \left\|\frac1n\sum_i\int_{t_{T_i^\circ}}^t
 \frac{a\lambda\bx_i+\E_{\bxi}\sum_g\alpha_g(a\bx_i+\sigma\bxi)\bk_g}{-\lambda}\,ds
 \right\|_2
 \overset{\eqref{eq:s2-amplification-integral},\,\eqref{eq:hard-margin-weighted-attention}}
          {\lesssim} d^{-c_{25}+o(1)}+d^{c_{26}}n/m+d^{-\omega(1)} .
\]
For $t<t_{T_i^\circ}$, set the integral with lower endpoint
$t_{T_i^\circ}$ equal to zero.
For $i\in I$, substitute \eqref{eq:s2-retained-mean-deletion}
and \eqref{eq:s2-delete-probability} into
\eqref{eq:exact-mean-recursion}.
Apply \eqref{eq:s2-omitted-mean-scalar} and
\eqref{eq:s2-filter-int}, using $\lambda^{(k)}$ on
$[t_k,t_{k+1})$:
\begin{equation}\label{eq:s2-mean-and-lambda-difference}
\begin{aligned}
\sup_{t_*\le s\le t}\|\delta\bar\bk(s)\|_2
+\int_{t_*}^t|\delta\lambda(s)|\,ds&\le d^{o(1)}(L(t)+d^{-c_{25}+o(1)}+d^{c_{26}}n/m)+(t-t_*)d^{o(1)}U(t)\\
&\quad+m^{-1+o(1)}(1+V(t))+d^{-\omega(1)}.
\end{aligned}
\end{equation}
Use the intersections of the GD and continuous
sets $I,J$ in \eqref{eq:s2-forced-comparison}.
Multiply \eqref{eq:s2-unhit-step} by
$
 \frac{2\eta\sigma^2(-\lambda^{(k)})}{dm}
$
and sum the norms of the resulting GD increments up to removal, including
\eqref{eq:s2-recenter} when $J$ changes.
By \eqref{eq:s2-unhit-high-growth-cumulative},
\eqref{eq:s2-low-score-motion} and
\eqref{eq:s2-excluded-motion},
\[
 O\!\left(\frac{\log d}{\sqrt d}+d^{-\beta/2+4(\beta-1/2)/200} s_{T_0}d^{o(1)}
                 +d^{-c_{25}-20}+m^{-1+o(1)}\right)=s_{T_0}d^{o(1)} .
\]
Use \eqref{eq:s2-middle-displacement} for
$\widetilde\bk_{g,J}^{\rm cont}$.
Together with \eqref{eq:s2-middle-rms} and \eqref{eq:s2-gd-rms},
this verifies \eqref{eq:s2-projection-sup} and
\eqref{eq:s2-row-window-2}.
For $j\in\mathcal P_i$, compare for $s<\min(t_i,t_{T_i^\circ})$.
For $l\ne i$, use \eqref{eq:s2-window-row}.
Remove $j_l$ when $T_l^\circ\le k<T_l$ and
$a\bx_l^\top\widetilde\bk_{j_l}^{(k)}
\le(c_{25}+c_{42})\log d$, using
\eqref{eq:s2-retained-row-field} as in \eqref{eq:s2-unhit-step};
use \eqref{eq:s2-completed-row-field} when $T_l\le k$.
For each $l$, the intervals on which its contribution differs between the two equations have total length at most $L(t)+O(d^{-c_{25}+o(1)}+d^{c_{26}}n/m)$.
Integrate its coefficient of $a(\bx_l-\bar\bx)$ over these intervals, then apply \eqref{eq:s2-data} to the sum over $l$ in \eqref{eq:s2-forced-comparison}.
The bounds, respectively without and with division by
$(1+q_g)e^{q_g}$, are
\[
\begin{aligned}
& s_{T_0}d^{o(1)}(L(t)+d^{-c_{25}+o(1)}+d^{c_{26}}n/m)
\quad\bigl(g\notin\mathcal P
\ \text{or}\ 
 g\in\mathcal P_l,\ q_g(t_*^-)<\tfrac14\log d\bigr),\\
& s_{T_0}d^{-1/4+o(1)}(L(t)+d^{-c_{25}+o(1)}+d^{c_{26}}n/m)
\quad\bigl(g\in\mathcal P_l,\ q_g(t_*^-)\ge\tfrac14\log d\bigr).
\end{aligned}
\]
On $[t_k,t_{k+1})$ whenever some $h\in[n]$ satisfies
$T_h^\circ\le k<T_h$ and
$(c_{25}+c_{42})\log d
<a\bx_h^\top\widetilde\bk_{j_h}^{(k)}<c_{39}d$,
apply \eqref{eq:s2-middle-assigned}:
\[
\begin{aligned}
& \|\dot{\widetilde\bk}_g^{\rm cont}\|_2
 \le d^{1/4+o(1)}
\quad\bigl(g\notin\mathcal P
\ \text{or}\ 
 g\in\mathcal P_l,\ q_g(t_*^-)<\tfrac14\log d\bigr),\\
& \frac{\|\dot{\widetilde\bk}_g^{\rm cont}\|_2}{(1+q_g)e^{q_g}}
 \le d^{o(1)}
\quad\bigl(g\in\mathcal P_l,\ q_g(t_*^-)\ge\tfrac14\log d\bigr).
\end{aligned}
\]
Integrate these velocities over the time in
\eqref{eq:s2-amplification-last} and add
\eqref{eq:s2-excluded-motion}, obtaining
$O(d^{-c_{25}-19+o(1)})$.
For $T_*^\circ\le k<r$ and $t_k\le s<t_{k+1}$, use $\lambda^{(k)}$
in \eqref{eq:s2-forced-comparison} by \eqref{eq:s2-filter-int}.
By \eqref{eq:s2-retained-step-size}, \eqref{eq:s2-mean-bounded-step}
and \eqref{eq:s2-recenter},
\[
 \max_{g\in J(k)}\|\widetilde\bk_g^{\rm GD}(s)-\widetilde\bk_{g,J(k)}^{(k)}\|_2
 +\|\bar\bk^{\rm GD}(s)-\bar\bk_{J(k)}^{(k)}\|_2\le m^{-1+o(1)}.
\]

For $g\in\mathcal P_i$ with
$q_g(t_*^-)\ge\tfrac14\log d$, apply
\eqref{eq:s2-assigned-jacobian-error} on the line segment between
the two configurations at time $s$, both after subtracting
$\bar\bk_J$, as in \eqref{eq:s2-forced-comparison}.
Use \eqref{eq:s2-middle-rms}, \eqref{eq:s2-gd-rms} and
\eqref{eq:s2-actual-comparison-stop}:
\[
\begin{aligned}
 &\int\left\|D_{\widetilde\bk_g}\dot{\widetilde\bk}_g
   -\frac{(2+q_g)\dot q_g}{1+q_g}
        \frac{(\bx_i-\bar\bx)(\bx_i-\bar\bx)^\top}{\|\bx_i-\bar\bx\|_2^2}
        \right\|_{\op}\,ds\\
 &\quad\lesssim
 \left(d^{-(\beta-1/2)/4+o(1)}+(\log d)^{-2}\right)
  \underbrace{\int (d/n)(2+q_g)e^{q_g}\,ds}_{O(\log d)\text{ by }\eqref{eq:s2-middle-speed}}
 +(t-t_*)d^{o(1)}=o(1).
\end{aligned}
\]
For $g\in\mathcal P_i$ with $q_g(t_*^-)\ge\tfrac14\log d$, and
$t_*\le s\le v<\min(t_i,t_{T_i^\circ})$,
\eqref{eq:s2-middle-speed} and \eqref{eq:s2-recenter} give
\[
 \frac{(1+q_g(s))e^{q_g(s)}}{(1+q_g(v))e^{q_g(v)}}\le1+m^{-1+o(1)} .
\]
In \eqref{eq:s2-forced-comparison}, use \eqref{eq:s2-cross} and
\eqref{eq:s2-row-matrix-average} for $g\ne j$, and
\eqref{eq:s2-parameter-derivative-bound} with
\eqref{eq:s2-mean-and-lambda-difference} for $\bar\bk,\lambda$:
\[
\begin{aligned}
U(t)&\le s_{T_0}d^{o(1)}(L(t)+d^{-c_{25}+o(1)}+d^{c_{26}}n/m)
\\
 &\quad+O((t-t_*)d^{1/4+o(1)})U(t)+m^{-1+o(1)}V(t)
 +m^{-1+o(1)}+d^{-c_{25}-10},\\
V(t)&\le s_{T_0}d^{-1/4+o(1)}(L(t)+d^{-c_{25}+o(1)}+d^{c_{26}}n/m)
\\
 &\quad+(t-t_*)d^{o(1)}U(t)+o(1)V(t)+m^{-1+o(1)}+d^{-c_{25}-10}.
\end{aligned}
\]
Absorb $o(1)V(t)$ in the inequality for $V(t)$,
substitute the resulting bound into the inequality for $U(t)$,
and use $(t-t_*)d^{o(1)}=o(d^{-1/4})$
to absorb $o(1)U(t)$:
\begin{equation}\label{eq:s2-comparison}
\begin{aligned}
U(t)&\le s_{T_0}d^{o(1)}(L(t)+d^{-c_{25}+o(1)}+d^{c_{26}}n/m)+m^{-1+o(1)}+d^{-c_{25}-10},\\
V(t)&\le s_{T_0}d^{-1/4+o(1)}(L(t)+d^{-c_{25}+o(1)}+d^{c_{26}}n/m)+m^{-1+o(1)}+d^{-c_{25}-10}.
\end{aligned}
\end{equation}

Fix $i$ with $\min\{t_i,t_{T_i^\circ}\}\le t$.
If $t_i\le t_{T_i^\circ}$, take $j=j_i$ and set
$q=a(\bx_i-\bar\bx)^\top\widetilde\bk_j^{\rm GD}(t_i)$.
If $t_{T_i^\circ}<t_i$, choose
\[
j\in\arg\max_{g\in\mathcal P_i}
 a(\bx_i-\bar\bx)^\top\widetilde\bk_g^{(T_i^\circ)},
\qquad
q=a(\bx_i-\bar\bx)^\top
 \widetilde\bk_j^{\rm cont}(t_{T_i^\circ}).
\]
In either case, evaluate both configurations before removal:
\[
c_{25}\log d-q\le
\min\{(\log d)^{-2},\,O(\sqrt d(1+q)e^q V(t))\}+O(m^{-1+o(1)}).
\]
If $t_i\le t_{T_i^\circ}$, use
\eqref{eq:s2-gd-high-speed}; otherwise integrate
\eqref{eq:s2-middle-speed}.
Continue to $\min\{t,\max(t_i,t_{T_i^\circ})\}$.
If the GD interpolation reaches $c_{25}\log d$ at $s$, use
the smallest integer $k$ with $t_k\ge s$.
Add the decreases in \eqref{eq:s2-excluded-motion} and
\eqref{eq:s2-recenter}, the time in
\eqref{eq:s2-amplification-last}, and the two incomplete
$[t_k,t_{k+1})$ intervals bounded by
\eqref{eq:s2-retained-step-size}:
\begin{equation}\label{eq:s2-lag}
L(t)\lesssim\frac nd\sqrt d\,V(t)+d^{-c_{25}-20}+m^{-1+o(1)} .
\end{equation}
Insert \eqref{eq:s2-comparison} in \eqref{eq:s2-lag} and absorb
$d^{1/4-\beta/2+o(1)}L(t)$:
\begin{equation}\label{eq:s2-transfer-size}
 L(t)+\sqrt d\,V(t)\le d^{-c_{25}+1/4-\beta/2+o(1)},\qquad
 U(t)\le d^{-c_{25}-\beta/2+o(1)}.
\end{equation}
By \eqref{eq:s2-first-comparison} and \eqref{eq:s2-transfer-size},
\[
\begin{aligned}
 &\max_i\max_{j\in\mathcal P_i}\ \sup_{0\le s\le\min(t,t_i,t_{T_i^\circ})}
 \big|a(\bx_i-\bar\bx)^\top(\widetilde\bk_j^{\rm GD}(s)
                            -\widetilde\bk_j^{\rm cont}(s))\big|\\
 &\qquad\lesssim\sqrt d\left(U(t)+d^{c_{25}+o(1)}V(t)\right)+m^{-1+o(1)}
 =o((\log d)^{-2}).
\end{aligned}
\]

If $t_i\le t_{T_i^\circ}\le t$, use \eqref{eq:s2-transfer-size}.
If $t_{T_i^\circ}<t_i$, integrate \eqref{eq:s2-middle-speed} using
\eqref{eq:s2-recenter}:
\[
 t_i-t_{T_i^\circ}\lesssim\frac nd\,
 \frac{d^{1/4-\beta/2+o(1)}+m^{-1+o(1)}}
      {(1+c_{25}\log d)d^{c_{25}}}
 \le d^{-c_{25}+1/4-\beta/2+o(1)} .
\]
On
$[\min(t_i,t_{T_i^\circ}),\max(t_i,t_{T_i^\circ})]$,
\eqref{eq:s2-unhit-step},
\eqref{eq:s2-middle-assigned},
\eqref{eq:s2-excluded-motion} and \eqref{eq:s2-recenter}
bound the change of
$a(\bx_i-\bar\bx)^\top\widetilde\bk_j^{\rm GD}$ if $t_i\le t_{T_i^\circ}$, and of
$a(\bx_i-\bar\bx)^\top\widetilde\bk_j^{\rm cont}$ if $t_{T_i^\circ}<t_i$,
for each $j\in\mathcal P_i$, using the value before removal at the upper endpoint, by
\[
 d^{c_{25}+o(1)}d^{-c_{25}+1/4-\beta/2+o(1)}
     +O(d^{-c_{25}-20}+m^{-1+o(1)})=o(1).
\]
Thus \eqref{eq:s2-hit-comparison} holds for every $i$
with $T_i^\circ\le r$.
Combining it with \eqref{eq:s2-reference-hit-gap}, for
$g\in\mathcal P_i\setminus\{j_i\}$,
\[
\begin{aligned}
 a(\bx_i-\bar\bx)^\top
 (\widetilde\bk_{j_i}^{(T_i^\circ)}-\widetilde\bk_g^{(T_i^\circ)})
 &\ge(c_{25}-c_{24})\log d-o(1)>0,\\
 a(\bx_i-\bar\bx)^\top\widetilde\bk_g^{(T_i^\circ)}
 &\le c_{24}\log d+o(1).
\end{aligned}
\]
For $T_i\le r$, use $c_{26}c_{39}<1/2$ in
\eqref{eq:s2-amplification-transverse-total}.
For fixed $g\notin\{j_l:T_l^\circ\le r\}$, sum
\eqref{eq:s2-other-key-drift} over $i$ with $T_i^\circ<r$
and upper endpoint $\min(r,T_i)$, then subtract its average
over $g\in J$:
\[
 d^2 e^{(c_{24}+2)\log d+c_{26}\log(n/d)}\bigl(d^{-c_{25}+o(1)}+d^{c_{26}}n/m\bigr)
 =d^{c_{24}+4-c_{25}+o(1)}=o(1).
\]
For $g\in\mathcal P_i\setminus\{j_i\}$, sum from $k=T_i^\circ$ to $r-1$.
For each $l$, use \eqref{eq:s2-window-row} and \eqref{eq:s2-retained-row-field}
on $J\cup\{g\}$ when $k<T_l^\circ$, \eqref{eq:s2-other-key-drift} when
$\max(T_i^\circ,T_l^\circ)\le k<\min(r,T_l)$,
and \eqref{eq:s2-completed-row-field} when $T_l\le k$.
Apply \eqref{eq:s2-data} and \eqref{eq:s2-recenter}:
\[
\begin{aligned}
&\max_l\left|a(\bx_l-\bar\bx)^\top
  (\widetilde\bk_g^{(r)}-\widetilde\bk_g^{(T_i^\circ)})\right|\\
&\quad\lesssim
 d^{-\beta/2+4(\beta-1/2)/200}\sqrt d\,s_{T_0}d^{o(1)}+d^{c_{24}+4-c_{25}+o(1)}
 +m^{-1+o(1)}+d^{-\omega(1)}=o(1).
\end{aligned}
\]
This proves \eqref{eq:s2-loser-motion}.
For $g\in\mathcal P_i\setminus\{j_i\}$,
\eqref{eq:s2-retained-step-size} extends
$a(\bx_i-\bar\bx)^\top\widetilde\bk_g^{(k)}
\ge\tfrac13\log(n/d)$ from $k<T_i^\circ$ to $k=T_i^\circ$
up to an $m^{-1+o(1)}$ error.
If $T_i^\circ=T_*^\circ$, use \eqref{eq:s2-pool-state-stops}.
Combining this with \eqref{eq:s2-loser-motion} and the competitor
bound in \eqref{eq:s2-gd-hit-gap}, for $T_i^\circ\le r$,
\[
 \tfrac14\log(n/d)\le a(\bx_i-\bar\bx)^\top\widetilde\bk_g^{(r)}
 \le(c_{24}+1)\log d+o(1).
\]
For fixed $g\notin\{j_i:T_i^\circ\le r\}$,
sum over $T_*^\circ\le k<r$ using \eqref{eq:s2-unhit-step},
\eqref{eq:s2-other-key-step-norm} and
\eqref{eq:s2-completed-row-field}:
\[
\begin{aligned}
\max_{g\notin\{j_i:T_i^\circ\le r\}}
\|\widetilde\bk_g^{(r)}-\widetilde\bk_g^{(T_*^\circ)}\|_2&\lesssim d^{-\beta/2+4(\beta-1/2)/200} s_{T_0}d^{o(1)}+\frac{\log d}{\sqrt d}\\
&+\frac{d^{c_{24}+4-c_{25}+o(1)}}{\sqrt d}+m^{-1+o(1)}
=o(s_{T_0}).
\end{aligned}
\]
Take $c_{26}>c_{23}$ to obtain the bound on
$\max_{g\notin\{j_i:T_i^\circ\le r\}}\|\widetilde\bk_g^{(r)}\|_2$
in \eqref{eq:s2-actual-stops}.
For $r<T_i^\circ$ and $g\in\mathcal P_i$,
\eqref{eq:s2-first-hit-score-bounds},
\eqref{eq:s2-unhit-high-growth-lower} and
\eqref{eq:s2-low-score-motion} preserve
$a(\bx_i-\bar\bx)^\top\widetilde\bk_g^{(r)}
\ge\tfrac13\log(n/d)$.
For $g\in\mathcal P_l$ with $l\ne i$, combine
\eqref{eq:s2-pool-state-stops} with
\eqref{eq:s2-unhit-cross-motion},
\eqref{eq:s2-loser-motion}, and the step from $T_l^\circ-1$
to $T_l^\circ$ in \eqref{eq:s2-retained-step-size} when
$T_l^\circ>T_*^\circ$.
For $g\notin\mathcal P$, combine
\eqref{eq:s2-pool-state-stops} with
\eqref{eq:s2-outside-pool-motion}. Then
\[
\max_{i,\ g\notin\mathcal P_i,\ g\notin\{j_l:T_l^\circ\le r\}}|a(\bx_i-\bar\bx)^\top \widetilde\bk_g|
\le O(\log(n/d))+O(\sqrt{\log d})+o(1)<\tfrac{c_{26}}2\log(n/d).
\]
For $T_i^\circ\le r$, combine \eqref{eq:s2-amplification-transverse-total},
\eqref{eq:s2-locked-projections} and \eqref{eq:s2-mean-bounded-step}:
\[
\begin{aligned}
 \|\widetilde\bk_{j_i}^{(r)}\|_2&<c_{26}\sqrt d,\\
 \left\|\left(\Ib_d-\frac{\bx_i\bx_i^\top}{\|\bx_i\|_2^2}\right)
             \widetilde\bk_{j_i}^{(r)}\right\|_2
 &\le 2\sup_{T_*^\circ\le k\le r}\|\bar\bk^{(k)}\|_2+c_{26}c_{39}+o(1)<c_{26}.
\end{aligned}
\]
At $T_i$ use \eqref{eq:s2-gd-amplification-margin}. For $r>T_i$, use
\eqref{eq:s2-data}, \eqref{eq:s2-locked-projections} and
\eqref{eq:s2-amplification-transverse-total}:
\[
\begin{aligned}
\min_{g\ne j_i}a\bx_i^\top(\bk_{j_i}-\bk_g)
&\ge c_{39}d/3-\max_{g\ne j_i}|a\bx_i^\top\bk_g|\\
&\ge c_{39}d/3-O(\sqrt d(\log d)^{c_{26}})>c_{39}d/4 .
\end{aligned}
\]
This proves \eqref{eq:s2-locked-margin}.
At iterate $r$, \eqref{eq:s2-gd-rms} and
\eqref{eq:s2-scalar-interval} also hold.
Summing \eqref{eq:s2-mean-bounded-step} gives
\eqref{eq:s2-mean-motion}.
It remains to verify the time bound
\eqref{eq:s2-actual-time-stops} at $r$.
Equations \eqref{eq:s2-normalized-time} and
\eqref{eq:s2-comparison-norms} give
\[
\begin{aligned}
\frac{2\eta\sigma^2}{dm}\left(\max_i\min(r,T_i^\circ)-T_*^\circ\right)
 &\lesssim\max_i\min(t_r,t_{T_i^\circ})-t_{T_*^\circ}\\
 &\le \max_i t_i-\min_i t_i+L(t_r)+|t_{T_*^\circ}-\min_i t_i|\\
 &=o(d^{-\beta/2+4(\beta-1/2)/200})
\end{aligned}
\]
by \eqref{eq:s2-reference-hit-window},
\eqref{eq:s2-transfer-size} and \eqref{eq:s2-first-comparison}.
If $\max_lT_l^\circ\le r\le T_{\rm margin}$, choose $i$ with
$T_i\ge r$. Equation \eqref{eq:s2-amplification-integral} gives
\[
 \frac{2\eta\sigma^2}{dm}(r-\max_l T_l^\circ)
 \le \frac{2\eta\sigma^2}{dm}(\min(r,T_i)-T_i^\circ)
 \lesssim \bigl(d^{-c_{25}+o(1)}+d^{c_{26}}n/m\bigr) .
\]
This strictly improves \eqref{eq:s2-actual-time-stops}
for large $c_{27}$.
If $T_i^\circ=T_*^\circ$, use \eqref{eq:s2-short-score-step} and
\eqref{eq:s2-pool-state-stops}.
If $T_i^\circ>T_*^\circ$, apply \eqref{eq:s2-retained-step-size}
to the update from $T_i^\circ-1$ to bound the threshold excess:
\[
 0\le \max_{g\in\mathcal P_i}
 a(\bx_i-\bar\bx)^\top\widetilde\bk_g^{(T_i^\circ)}-c_{25}\log d
 \le\frac{2\eta\sigma^2}{dm}d^{c_{40}}+m^{-1+o(1)}
 =m^{-1+o(1)} .
\]
The bound on
$\|\widetilde\bk_{j_i}^{(T_i^\circ)}\|_2$ and the value of
$a\bx_i^\top\widetilde\bk_{j_i}^{(T_i^\circ)}$
in \eqref{eq:s2-gd-hit-gap} follow from
\eqref{eq:s2-gd-amplification-start}.

Thus \eqref{eq:s2-actual-time-stops},
\eqref{eq:s2-actual-comparison-stop},
\eqref{eq:s2-actual-stops} and \eqref{eq:s2-scalar-interval},
and the score conditions at $T_i^\circ=r$, hold at $r$.
The induction continues.
If some $T_i^\circ$ or $T_i$ were infinite,
\eqref{eq:s2-actual-time-stops} would fail for large $r$.
Hence $T_{\rm margin}<\infty$.
\end{proof}

\begin{lemma}\label{lem:late-margin}
Under Assumption~\ref{assumption:memorization}, for all sufficiently large
$d$, with probability at least $1-(2c_1+1)(e^{-c_2d}+d^{-2})$ over the
samples and initialization, the $j_i$ are distinct and
$T_{\rm pop}<T_{\rm margin}<\infty$. There is $c_{46}>1$ depending only
on $a,\sigma$ such that
\begin{align}
T_{\rm margin}-T_{\rm pop}
&\le\frac{c_{46}dm}{\eta\tau^2\sqrt{d/n}}
   \left[1+\log\frac{\{\log(n/d)\}^2}
        {8a^2\tau^2(1-1/m)\omega_0^2\log m}\right],\notag\\
\min_{i,\ g\ne j_i}a\bx_i^\top
   (\bk_{j_i}^{(T_{\rm margin})}-\bk_g^{(T_{\rm margin})})
&\ge c_{46}^{-1}d .\label{eq:margin-deterministic}
\end{align}
At $T_{\rm margin}$,
\begin{align}
 -c_{46}\le\lambda^{(T_{\rm margin})}&\le-c_{46}^{-1},\quad
 \|\bar\bk^{(T_{\rm margin})}\|_2\le c_{46},\quad
 \max_g\|\bk_g^{(T_{\rm margin})}\|_2\le c_{46}\sqrt d,
 \label{eq:margin-parameters}\\
 \max_{\substack{i\in[n]\\g\notin\{j_1,\ldots,j_n\}}}
             a\bx_i^\top\bk_g^{(T_{\rm margin})}
 &\le c_{46}\log m .\label{eq:margin-inactive-projection}
\end{align}
Also,
\begin{equation}\label{eq:margin-remaining-norm}
 \max_{g\notin\{j_1,\ldots,j_n\}}
       \|\bk_g^{(T_{\rm margin})}\|_2\le c_{46}.
\end{equation}
\end{lemma}

\begin{proof}
On the event of Lemma~\ref{lem:s2-reference-winners},
the indices $j_i$ are distinct.
Lemma~\ref{lem:s2-gd-hit-transfer} shows that $j_i$ also maximizes
$a(\bx_i-\bar\bx)^\top\widetilde\bk_j^{(T_i^\circ)}$
over $j\in\mathcal P_i$.
By \eqref{eq:s2-population-before-checkpoint},
\eqref{eq:s2-first-crossing-time} and
Lemma~\ref{lem:s2-gd-amplification},
\[
 T_{\rm pop}<T_0<T_*^\circ\le\max_i T_i^\circ\le T_{\rm margin}<\infty.
\]
Evaluate \eqref{eq:s2-locked-margin} at $T_{\rm margin}$. Add the times
from \eqref{eq:s2-checkpoint}, \eqref{eq:s2-first-crossing-time},
\eqref{eq:s2-gd-hit-window} and \eqref{eq:s2-gd-amplification-time}:
\[
\begin{aligned}
T_{\rm margin}-T_{\rm pop}
&\le (T_0-T_{\rm pop})+(T_*^\circ-T_0)+(\max_iT_i^\circ-T_*^\circ)+\max_i(T_i-T_i^\circ),\\
\frac{2\eta\sigma^2}{dm}(T_{\rm margin}-T_{\rm pop})
&\lesssim
 \frac{1+\log\dfrac{\{\log(n/d)\}^2}{\omega_0^2\log m}}
      {\tau^2\sqrt{d/n}}
 +\frac{\sqrt{\log d}}{\tau^2\sqrt{d/n}\log(n/d)}\\
&\quad+d^{-\beta/2+4(\beta-1/2)/200}+d^{-c_{25}+o(1)}+d^{c_{26}}n/m .
\end{aligned}
\]
By \eqref{eq:s2-scale},
\[
 \frac{\sqrt{\log d}}{\log(n/d)}+
 \tau^2\sqrt{d/n}\left(d^{-\beta/2+4(\beta-1/2)/200}
                 +d^{-c_{25}+o(1)}+d^{c_{26}}n/m\right)=o(1).
\]
Since $\log(8a^2\tau^2(1-1/m))=O(1)$,
the two logarithmic expressions in
\eqref{eq:margin-deterministic} and \eqref{eq:s2-checkpoint}
differ by $O(1)$.

At $T_{\rm margin}$, \eqref{eq:s2-mean-motion},
\eqref{eq:s2-scalar-interval}, and \eqref{eq:s2-actual-stops}
give \eqref{eq:margin-parameters}.
For $g\notin\{j_1,\ldots,j_n\}$, \eqref{eq:s2-actual-stops},
\eqref{eq:s2-mean-motion} and \eqref{eq:s2-checkpoint} give
\[
 \|\bk_g^{(T_{\rm margin})}\|_2
 \le\|\bar\bk^{(T_{\rm margin})}\|_2
       +(\log d)^{c_{26}}s_{T_0}
 \le c_{26}+o(1)\le c_{46},
\]
after increasing $c_{46}$ so that $c_{46}\ge c_{26}+2$.
Equations \eqref{eq:margin-remaining-norm} and \eqref{eq:s2-data} give
\[
 a\bx_i^\top\bk_g^{(T_{\rm margin})}
 \le a\|\bx_i\|_2\|\bk_g^{(T_{\rm margin})}\|_2
 =O(\sqrt d)=o(\log m).
\]
\end{proof}

\begin{lemma}\label{lem:s2-gd-convergence}\label{lem:s2-convergence}
Under Assumption~\ref{assumption:memorization}, for all sufficiently large
$d$, with probability at least $1-(2c_1+1)(e^{-c_2d}+d^{-2})$ over the
samples and initialization, there are $c_{49}>1$ and $c_{50}>0$ such that
for every integer $0\le r-T_{\rm margin}\le \eta^{-1}e^{c_{50}d/8}$ and $i\in[n]$,
\begin{align}
 \bk_{j_i}^{(r+1)}
 &=\left(1-\frac{2\eta\sigma^2}{dn}\right)\bk_{j_i}^{(r)}
   -\frac{2\eta\sigma^2}{dn}a\lambda^{(r)}\bx_i+O(\eta e^{-c_{50}d}),
   \label{eq:s2-conv-keys}\\
 \lambda^{(r+1)}-\lambda^{(r)}
 &=-2\eta\sigma^2\left[1+\sigma^2\lambda^{(r)}
 +\frac1{dn}\sum_l a\bx_l^\top(\bk_{j_l}^{(r)}+a\lambda^{(r)}\bx_l)\right]
 +O(\eta e^{-c_{50}d}).
 \label{eq:s2-conv-lambda}
\end{align}
For every integer $r$ in this range,
\begin{align}
 \min_{i,\ g\ne j_i}a\bx_i^\top(\bk_{j_i}^{(r)}-\bk_g^{(r)})
 &\ge c_{49}^{-1}d,\notag\\
 \max_{g\notin\{j_1,\ldots,j_n\}}
 \|\bk_g^{(r)}-\bk_g^{(T_{\rm margin})}\|_2
 &\le e^{-d/c_{49}},\label{eq:s2-unselected-static}\\
 |\lambda^{(r)}+\sigma^{-2}|
 &\le c_{49}e^{-\eta(r-T_{\rm margin})/(c_{49}dn)}+e^{-d/c_{49}},\notag\\
 \|\bk_{j_i}^{(r)}-a\sigma^{-2}\bx_i\|_2
 &\le c_{49}\sqrt d\,e^{-\eta(r-T_{\rm margin})/(c_{49}dn)}+e^{-d/c_{49}}
 \qquad(i\in[n]),\label{eq:s2-conv-individual-key}\\
 \mathcal L_{\rm train}(\bm\theta^{(r)})
 &\le c_{49}e^{-2\eta(r-T_{\rm margin})/(c_{49}dn)}+e^{-d/c_{49}}.
 \label{eq:s2-conv-loss}
\end{align}
Define
\begin{equation}\label{eq:empirical-time-definition}
 T_{\rm emp}:=T_{\rm margin}
                  +\left\lceil\frac{d^2n}{\eta}\right\rceil.
\end{equation}
Then
\begin{align}
 0<T_{\rm emp}-T_{\rm pop}
 &\le \frac{c_{46}dm}{\eta\tau^2\sqrt{d/n}}
       \left[1+\log
       \frac{\{\log(n/d)\}^2}
            {8a^2\tau^2(1-1/m)\omega_0^2\log m}\right]
       +\left\lceil\frac{d^2n}{\eta}\right\rceil\le \frac m\eta d^{1+o(1)}.
 \label{eq:empirical-time-bound}
\end{align}
For every integer
\begin{equation}\label{eq:empirical-persistence-interval}
 T_{\rm emp}\le r\le T_{\rm emp}
                    +\left\lfloor\frac{e^{c_{50}d/8}}{2\eta}\right\rfloor,
\end{equation}
the following inequalities hold:
\begin{align}
 |\lambda^{(r)}+\sigma^{-2}|&\le e^{-d/c_{49}},
 \label{eq:empirical-lambda-persistent}\\
 \|\bk_{j_i}^{(r)}-a\sigma^{-2}\bx_i\|_2
 &\le e^{-d/c_{49}}\qquad(i\in[n]),
 \label{eq:empirical-keys-persistent}\\
 0\le\mathcal L_{\rm train}(\bm\theta^{(r)})
 &\le e^{-d/c_{49}},
 \label{eq:empirical-train-persistent}\\
 \mathcal L_{\rm test}(\bm\theta^{(r)})
       -\mathcal L_{\rm test}^{\star}
 &\ge\frac{a^4\tau^4}{2\sigma^2(\sigma^2+a^2\tau^2)}
 \ge\frac{a^4}{2\sigma^2C_0^4}>0.
 \label{eq:empirical-test-lower}
\end{align}
\end{lemma}

\begin{proof}
Work on the event used in the proof of
Lemma~\ref{lem:late-margin}.
For integers $0\le r-T_{\rm margin}\le \eta^{-1}e^{c_{50}d/8}$,
proceed by induction on $r$, assuming the following inequalities
only at $T_{\rm margin}\le k<r$:
\begin{equation}\label{eq:s2-conv-stops}
\begin{gathered}
-c_{51}\le\lambda\le-\min\!\left(\frac1{2c_{46}},
                             \frac1{4(\sigma^2+2a^2)}\right),\qquad
\max_g\|\bk_g\|_2\le c_{52}\sqrt d,\\
\min_{i,\ g\ne j_i}a\bx_i^\top(\bk_{j_i}-\bk_g)\ge c_{53}d .
\end{gathered}
\end{equation}
At $r=T_{\rm margin}$,
\eqref{eq:margin-parameters} and \eqref{eq:margin-deterministic}
imply \eqref{eq:s2-conv-stops}.
For $T_{\rm margin}\le k<r$, apply
\eqref{eq:hard-margin-gradients} and
\eqref{eq:hard-margin-weighted-attention} with
$j=j_i$, $c_{36}=c_{53}$ and $c_{37}=c_{52}$.
Since $\log m=o(d)$ by \eqref{eq:s2-scale}, substitution into
\eqref{eq:s2-raw} and \eqref{eq:exact-lambda-recursion}
gives \eqref{eq:s2-conv-keys} and \eqref{eq:s2-conv-lambda}
at those $k$.
For $g\notin\{j_1,\ldots,j_n\}$, sum
\eqref{eq:hard-margin-gradients} over $T_{\rm margin}\le k<r$
and use $\eta(r-T_{\rm margin})\le e^{c_{50}d/8}$:
\begin{equation}\label{eq:s2-conv-inactive-drift}
 \|\bk_g^{(r)}-\bk_g^{(T_{\rm margin})}\|_2
 \lesssim (r-T_{\rm margin})\eta e^{-c_{50}d}
 \le e^{-7c_{50}d/8}=o(e^{-c_{50}d/2}).
\end{equation}

Project \eqref{eq:s2-conv-keys} onto $a\bx_i$ and subtract the update for $j_l$:
\begin{equation}\label{eq:s2-conv-proj-recurrences}
\begin{aligned}
 a\bx_i^\top\bk_{j_i}^+
 &=\left(1-\frac{2\eta\sigma^2}{dn}\right)a\bx_i^\top\bk_{j_i}
   +\frac{2\eta\sigma^2}{dn}(-\lambda)a^2\|\bx_i\|_2^2
   +O(\eta\sqrt d\,e^{-c_{50}d}),\\
 a\bx_i^\top(\bk_{j_i}^+-\bk_{j_l}^+)
 &=\left(1-\frac{2\eta\sigma^2}{dn}\right)
       a\bx_i^\top(\bk_{j_i}-\bk_{j_l})\\
 &\quad+\frac{2\eta\sigma^2}{dn}(-\lambda)a^2
           (\|\bx_i\|_2^2-\bx_i^\top\bx_l)
        +O(\eta\sqrt d\,e^{-c_{50}d})\qquad(l\ne i).
\end{aligned}
\end{equation}
For $l\ne i$, \eqref{eq:s2-data} and
\eqref{eq:s2-conv-stops} give
$(-\lambda)a^2(\|\bx_i\|_2^2-\bx_i^\top\bx_l)\ge c_{54}d$.
Sum \eqref{eq:margin-deterministic} over $g\ne j_i$ and divide
by $m$, using
$m^{-1}\sum_g\bk_g^{(T_{\rm margin})}
=\bar\bk^{(T_{\rm margin})}$:
\[
 a\bx_i^\top\bk_{j_i}^{(T_{\rm margin})}
 \ge (1-1/m)c_{46}^{-1}d+a\bx_i^\top\bar\bk^{(T_{\rm margin})}
 \ge c_{54}d .
\]
Take $c_{51}>\max(c_{46},2/\sigma^2,c_{46}/(a c_{17}))$. Summing
\eqref{eq:s2-conv-proj-recurrences} and \eqref{eq:s2-conv-keys} geometrically gives
\begin{equation}\label{eq:s2-conv-proj-bounds}
\begin{aligned}
 \min_{i\ne l}a\bx_i^\top(\bk_{j_i}-\bk_{j_l}),\
 \min_i a\bx_i^\top\bk_{j_i}
 &\ge c_{54}d-O(dn\sqrt d\,e^{-c_{50}d}),\\
 a\bx_i^\top\bk_{j_i}
 &\le c_{51}a^2\|\bx_i\|_2^2+O(dn\sqrt d\,e^{-c_{50}d}),\\
 \|\bk_{j_i}\|_2
 &\le \max\{\|\bk_{j_i}^{(T_{\rm margin})}\|_2,c_{51}a\|\bx_i\|_2\}
                  +O(dn e^{-c_{50}d}).
\end{aligned}
\end{equation}
By \eqref{eq:conc-centered-trace} and
\eqref{eq:s2-data}, $\tr(\widehat{\bm{\Sigma}})/d\le2$.
Evaluate \eqref{eq:s2-conv-lambda} at the two endpoints of the
$\lambda$ interval in \eqref{eq:s2-conv-stops}, and use
\eqref{eq:s2-conv-proj-bounds}:
\[
\begin{aligned}
 \left.\frac{\lambda^+-\lambda}{2\eta\sigma^2}\right|_{\lambda=-c_{51}}
 &\ge \sigma^2c_{51}-1-O(e^{-c_{50}d/2})>0,\\
 \left.\frac{\lambda^+-\lambda}{2\eta\sigma^2}\right|_{
     \lambda=-\min\{(2c_{46})^{-1},[4(\sigma^2+2a^2)]^{-1}\}}
 &\le -1+\frac{\sigma^2+a^2\tr(\widehat{\bm{\Sigma}})/d}{4(\sigma^2+2a^2)}
                +O(e^{-c_{50}d})<0 .
\end{aligned}
\]
The $\lambda$ update has slope
$1-2\eta\sigma^2(\sigma^2+a^2\tr(\widehat{\bm{\Sigma}})/d)\in(0,1)$,
so its endpoint inequalities preserve the interval in
\eqref{eq:s2-conv-stops}.
For $g\notin\{j_1,\ldots,j_n\}$, use
\eqref{eq:margin-inactive-projection},
\eqref{eq:s2-conv-inactive-drift} and
\eqref{eq:s2-conv-proj-bounds}:
\[
 a\bx_i^\top(\bk_{j_i}-\bk_g)
 \ge c_{54}d-c_{46}\log m-O(dn\sqrt d\,e^{-c_{50}d/2})>c_{54}d/2 .
\]
Choose $c_{52}>\max(c_{46},c_{51}ac_{18})+1$ and
$0<c_{53}<\min\{c_{54}/2,\sigma^2,2\sigma^4/(1+4a^2)\}$.
The estimates above verify \eqref{eq:s2-conv-stops} at $r$.
Induction proves \eqref{eq:s2-conv-keys} and
\eqref{eq:s2-conv-lambda} for every integer
$0\le r-T_{\rm margin}\le \eta^{-1}e^{c_{50}d/8}$.

After omitting the $O(\eta e^{-c_{50}d})$ errors,
\eqref{eq:s2-conv-keys} and \eqref{eq:s2-conv-lambda}
are gradient descent with step size $\eta$ for
\begin{equation}\label{eq:s2-quadratic}
 (1+\sigma^2\lambda)^2+\frac{\sigma^2}{dn}
                      \sum_i\|\bk_{j_i}+\lambda a\bx_i\|_2^2.
\end{equation}
For arbitrary $v\in\mathbb R$ and
$\bm{v}_i\in\mathbb R^d$ $(i\in[n])$, the Hessian of
\eqref{eq:s2-quadratic} satisfies the following bounds.
Use $\|\bm{v}_i\|_2^2\le2\|\bm{v}_i+va\bx_i\|_2^2+
2v^2a^2\|\bx_i\|_2^2$ and
$\tr(\widehat{\bm{\Sigma}})/d\le2$:
\begin{equation}\label{eq:s2-conv-hessian-form}
\begin{aligned}
 c_{53}\left(v^2+\frac1{dn}\sum_i\|\bm{v}_i\|_2^2\right)
 &\le 2\sigma^4v^2+\frac{2\sigma^2}{dn}\sum_i\|\bm{v}_i+va\bx_i\|_2^2\\
 &\le 2\sigma^2(\sigma^2+4a^2+2)
           \left(v^2+\frac1{dn}\sum_i\|\bm{v}_i\|_2^2\right).
\end{aligned}
\end{equation}
By \eqref{eq:s2-conv-hessian-form}, the Hessian of
\eqref{eq:s2-quadratic} has eigenvalues in
$[c_{53}/(dn),\eta^{-1}]$ for large $C_0$.
Each step without perturbation multiplies the square root of
\eqref{eq:s2-quadratic} by at most $1-c_{53}\eta/(dn)$.
Iterate from \eqref{eq:margin-parameters}, adding the errors in
\eqref{eq:s2-conv-keys} and \eqref{eq:s2-conv-lambda}:
\begin{equation}\label{eq:s2-conv-exponential}
\begin{aligned}
 &\left[(1+\sigma^2\lambda^{(r)})^2+
       \frac{\sigma^2}{dn}\sum_i\|\bk_{j_i}^{(r)}+\lambda^{(r)}a\bx_i\|_2^2
       \right]^{1/2}\\
 &\quad\lesssim\left(1-\frac{c_{53}\eta}{dn}\right)^{r-T_{\rm margin}}
   +\eta\sqrt n\,e^{-c_{50}d}
      \sum_{l=0}^{r-T_{\rm margin}-1}\left(1-\frac{c_{53}\eta}{dn}\right)^l\\
 &\quad\lesssim e^{-c_{53}\eta(r-T_{\rm margin})/(dn)}+e^{-c_{50}d/3}.
\end{aligned}
\end{equation}
Subtract $a\sigma^{-2}\bx_i$ in \eqref{eq:s2-conv-keys}:
\begin{equation}\label{eq:s2-conv-key-error-update}
\begin{aligned}
 \bk_{j_i}^{(r+1)}-a\sigma^{-2}\bx_i
 &=\left(1-\frac{2\eta\sigma^2}{dn}\right)
          (\bk_{j_i}^{(r)}-a\sigma^{-2}\bx_i)-\frac{2\eta\sigma^2}{dn}a\bx_i(\lambda^{(r)}+\sigma^{-2})
       +O(\eta e^{-c_{50}d}).
\end{aligned}
\end{equation}
Since $c_{53}<\sigma^2$ and $\eta/(dn)=o(1)$,
\[
 e^{-c_{53}\eta/(dn)}-\left(1-\frac{2\eta\sigma^2}{dn}\right)
 \ge\frac{\eta\sigma^2}{dn}.
\]
Sum \eqref{eq:s2-conv-key-error-update} using \eqref{eq:s2-conv-exponential}:
\begin{equation}\label{eq:s2-conv-key-decay}
\begin{aligned}
 \|\bk_{j_i}^{(r)}-a\sigma^{-2}\bx_i\|_2
 &\lesssim\sqrt d\left(1-\frac{2\eta\sigma^2}{dn}\right)^{r-T_{\rm margin}}+\frac{\eta\sqrt d}{dn}\sum_{k=T_{\rm margin}}^{r-1}
       \left(1-\frac{2\eta\sigma^2}{dn}\right)^{r-1-k}
             e^{-c_{53}\eta(k-T_{\rm margin})/(dn)}\\
 &+\sqrt d\,e^{-c_{50}d/3}+dn\,e^{-c_{50}d}\lesssim\sqrt d\,e^{-c_{53}\eta(r-T_{\rm margin})/(dn)}+e^{-c_{50}d/4}.
\end{aligned}
\end{equation}

Finally, \eqref{eq:hard-margin-weighted-attention} with $p=0$ gives
\begin{equation}\label{eq:s2-conv-loss-remainder}
\begin{aligned}
 &\frac{\sigma^2}{dn}\sum_i\E_{\bxi}
 \left\|\sum_{g\ne j_i}
       \alpha_g(a\bx_i+\sigma\bxi)(\bk_g-\bk_{j_i})\right\|_2^2\le\frac{4\sigma^2}{d}\max_g\|\bk_g\|_2^2
                 \max_i\E_{\bxi}[1-\alpha_{j_i}(a\bx_i+\sigma\bxi)]
 \le e^{-c_{50}d/2}.
\end{aligned}
\end{equation}
In $\mathcal L_{\rm train}(\bm\theta^{(r)})$, write
$\sum_g\alpha_g\bk_g
=\bk_{j_i}+\sum_{g\ne j_i}\alpha_g(\bk_g-\bk_{j_i})$.
Apply \eqref{eq:s2-conv-loss-remainder} and
$\E_{\bxi}\bxi=\bm{0}$, $\E_{\bxi}\|\bxi\|_2^2=d$:
\begin{equation}\label{eq:s2-conv-training-decay}
\begin{aligned}
 \mathcal L_{\rm train}(\bm\theta^{(r)})
 &\le\frac2{dn}\sum_i\E_{\bxi}
     \left\|\sigma(\bk_{j_i}^{(r)}+a\lambda^{(r)}\bx_i)
                   +(1+\sigma^2\lambda^{(r)})\bxi\right\|_2^2+2e^{-c_{50}d/2}\\
 &\overset{\eqref{eq:s2-quadratic},\,\eqref{eq:s2-conv-exponential}}{\lesssim}
     e^{-2c_{53}\eta(r-T_{\rm margin})/(dn)}+e^{-c_{50}d/4}.
\end{aligned}
\end{equation}
Increase $c_{49}$ in \eqref{eq:s2-unselected-static},
\eqref{eq:s2-conv-individual-key} and \eqref{eq:s2-conv-loss},
and require $c_{49}>\max\{2/c_{53},8/c_{50}\}$.

By \eqref{eq:empirical-time-definition} and
$n=d^{1+o(1)}$,
\begin{equation}\label{eq:persistence-time-inclusion}
 \eta\left(T_{\rm emp}-T_{\rm margin}
       +\left\lfloor\frac{e^{c_{50}d/8}}{2\eta}\right\rfloor\right)
 \le d^2n+\eta+\tfrac12e^{c_{50}d/8}\le e^{c_{50}d/8}.
\end{equation}
For every $r$ in \eqref{eq:empirical-persistence-interval},
$\eta(r-T_{\rm margin})/(dn)\ge d$. Hence
\[
 \sqrt d\,e^{-c_{53}\eta(r-T_{\rm margin})/(dn)}+e^{-c_{50}d/4}
 \le\sqrt d\,e^{-c_{53}d}+e^{-c_{50}d/4}
 =o(e^{-d/c_{49}}).
\]
Equations \eqref{eq:s2-conv-exponential},
\eqref{eq:s2-conv-key-decay}, and \eqref{eq:s2-conv-training-decay}
therefore prove \eqref{eq:empirical-lambda-persistent}--%
\eqref{eq:empirical-train-persistent}.
Combining \eqref{eq:empirical-time-definition} with the bound for
$T_{\rm margin}-T_{\rm pop}$ in \eqref{eq:margin-deterministic}
gives \eqref{eq:empirical-time-bound}, using
\[
\begin{gathered}
 \frac1{\tau^2}\sqrt{\frac nd}=d^{o(1)},\qquad
 \frac{dn}{m}=o(1),\\
 1+\log\frac{\{\log(n/d)\}^2}
               {8a^2\tau^2(1-1/m)\omega_0^2\log m}
 =(1+2\gamma-\beta)\log d+O(\log\log d).
\end{gathered}
\]

It remains to evaluate the test loss. Fix an integer $r$ in
\eqref{eq:empirical-persistence-interval} and condition on the training
samples and initialization. The test input satisfies
\[
 a\bx+\sigma\bxi\sim
 \mathcal N(a\bmu,(\sigma^2+a^2\tau^2)\Ib_d).
\]
Equations \eqref{eq:margin-remaining-norm},
\eqref{eq:s2-unselected-static} and \eqref{eq:s2-conv-stops} imply
\begin{equation}\label{eq:test-key-norms}
 \max_{g\notin\{j_1,\ldots,j_n\}}\|\bk_g^{(r)}\|_2
       \le c_{46}+1,\qquad
 \max_{g\in[m]}\|\bk_g^{(r)}\|_2\le c_{52}\sqrt d.
\end{equation}
Since $\|\bmu\|_2,\sigma^2+a^2\tau^2\le1$ and
$\log m\gg\sqrt d$, Gaussian tail bounds give
\begin{align}
 \Pp_{\bx\sim P_0,\bxi}\!\left\{\max_{i\in[n]}
       \bk_{j_i}^{(r)\top}(a\bx+\sigma\bxi)>\tfrac14\log m\right\}
 &\le n\exp\!\left[-\frac{(\log m)^2}{128c_{52}^2d}\right],
 \notag\\
 \Pp_{\bx\sim P_0,\bxi}\{\|a\bx+\sigma\bxi\|_2>3\sqrt d\}
 &\le e^{-d/2}.
 \label{eq:test-gaussian-events}
\end{align}
When neither event in \eqref{eq:test-gaussian-events} occurs,
\begin{equation}\label{eq:test-attention-mass}
 \sum_{i=1}^n\alpha_{j_i}^{(r)}(a\bx+\sigma\bxi)
 \le\frac{n m^{1/4}}
          {(m-n)e^{-3(c_{46}+1)\sqrt d}}
 \le m^{-1/2}.
\end{equation}
The bound $m^{-1/2}$ uses $\log n+\sqrt d=o(\log m)$.
Apply \eqref{eq:test-key-norms}, \eqref{eq:test-gaussian-events},
and \eqref{eq:test-attention-mass}:
\begin{align}
 &\E_{\bx\sim P_0,\bxi}
       \left\|\sum_{g=1}^m
           \alpha_g^{(r)}(a\bx+\sigma\bxi)\bk_g^{(r)}\right\|_2^2
 \notag\\
 &\quad\le
 2(c_{46}+1)^2+\frac{2c_{52}^2d}{m}
 +c_{52}^2d\left[
 e^{-d/2}+n\exp\!\left(-\frac{(\log m)^2}{128c_{52}^2d}\right)\right]
 \le 2(c_{46}+1)^2+1.
 \label{eq:test-attention-second-moment}
\end{align}
Here $(\log m)^2/d\asymp d^{2\beta-1}\gg\log d$.
The bound $2(c_{46}+1)^2+1$ is independent of $r$, so
\eqref{eq:test-attention-second-moment} holds throughout
\eqref{eq:empirical-persistence-interval}.

Using $\nabla\log p_{\rm pop}(\bm y)
=-(\bm y-a\bmu)/(\sigma^2+a^2\tau^2)$, write
\begin{align}
 &\bm s_{\bm\theta^{(r)}}(a\bx+\sigma\bxi)
                 -\nabla\log p_{\rm pop}(a\bx+\sigma\bxi)\notag\\
 &\quad=\left(\lambda^{(r)}+\frac1{\sigma^2+a^2\tau^2}\right)
                        (a\bx+\sigma\bxi-a\bmu)
 +a\lambda^{(r)}\bmu
 +\sum_g\alpha_g^{(r)}(a\bx+\sigma\bxi)\bk_g^{(r)}.
 \label{eq:test-score-difference}
\end{align}
The triangle inequality, \eqref{eq:test-score-difference},
\eqref{eq:test-dsm-identity}, and
\eqref{eq:test-attention-second-moment} give
\begin{align}
 &\left|
 \sqrt{\mathcal L_{\rm test}(\bm\theta^{(r)})
                 -\mathcal L_{\rm test}^{\star}}
 -\sigma\sqrt{\sigma^2+a^2\tau^2}
        \left|\lambda^{(r)}+\frac1{\sigma^2+a^2\tau^2}\right|
 \right|\notag\\
 &\quad\le\frac{\sigma}{\sqrt d}
       \left(a|\lambda^{(r)}|\|\bmu\|_2
                +\sqrt{2(c_{46}+1)^2+1}\right).
 \label{eq:test-excess-square-root}
\end{align}
By \eqref{eq:empirical-lambda-persistent},
\eqref{eq:test-excess-square-root}, and $|\lambda^{(r)}|\le c_{51}$,
\[
\begin{aligned}
 \sqrt{\mathcal L_{\rm test}(\bm\theta^{(r)})
                 -\mathcal L_{\rm test}^{\star}}
 &\ge\frac{a^2\tau^2}{\sigma\sqrt{\sigma^2+a^2\tau^2}}
       -\sigma\sqrt{\sigma^2+a^2\tau^2}\,e^{-d/c_{49}}-\frac{\sigma}{\sqrt d}
       \left(ac_{51}+\sqrt{2(c_{46}+1)^2+1}\right)\\
 &\ge\frac{a^2\tau^2}
             {\sqrt2\sigma\sqrt{\sigma^2+a^2\tau^2}}
\end{aligned}
\]
for all sufficiently large $d$, since $\tau\ge C_0^{-1}$.
Squaring and using $\sigma^2+a^2\tau^2\le1$ gives
\eqref{eq:empirical-test-lower}.
\end{proof}

\bibliography{ref}

\bibliographystyle{ims}

\end{document}